\documentclass[10pt,twocolumn,letterpaper]{article}
\ifdefined\pdfcompresslevel
\fi
\usepackage[pagenumbers]{cvpr}
\usepackage{amsmath,amssymb,booktabs,graphicx,xcolor}
\usepackage{placeins}
\usepackage{adjustbox,caption,array}
\usepackage{algorithm,algpseudocode}

\usepackage{microtype}

\definecolor{cvprblue}{rgb}{0.21,0.49,0.74}
\usepackage[breaklinks,colorlinks,allcolors=cvprblue]{hyperref}
\def\confName{CVPR}
\def\confYear{2027}

\title{Semantics Without Borders: Dual-Timescale Knowledge Consolidation for Bidirectional Cross-Domain Class-Incremental Segmentation}

\author{%
  Lulu Shi$^{1}$\quad Yaqi Shang$^{1}$\quad Chunchao Li$^{2}$\quad Xudong Kang$^{1}$\quad Puhong Duan$^{1}$\\[2pt]
  {\normalsize $^{1}$Hunan University, China\qquad $^{2}$Beijing Institute of Control Engineering, China}\\[1pt]
  {\small\sffamily
    \href{mailto:nudtersll@126.com}{nudtersll@126.com}\hspace{1em}%
    \href{mailto:syq77@hnu.edu.cn}{syq77@hnu.edu.cn}\hspace{1em}%
    \href{mailto:lcc@nudt.edu.cn}{lcc@nudt.edu.cn}\hspace{1em}%
    \href{mailto:xudong_kang@163.com}{xudong\_kang@163.com}\hspace{1em}%
    \href{mailto:puhong_duan@hnu.edu.cn}{puhong\_duan@hnu.edu.cn}%
  }
}

\usepackage{etoolbox}
\makeatletter
\patchcmd{\@maketitle}{\vspace*{24pt}}{\vspace*{14pt}}{}{\PackageWarning{DTBC}{Title spacing unchanged}}
\patchcmd{\@maketitle}{\vspace*{12pt}}{\vspace*{6pt}}{}{\PackageWarning{DTBC}{Author spacing unchanged}}
\makeatother

\begin{document}
\maketitle
\begin{abstract}
Real-world multimodal remote sensing segmentation must accommodate both an expanding set of land-cover classes and regional domain shifts. Although substantial progress has been made in addressing these challenges separately, new-class annotations often become available sequentially across different regions, requiring models to jointly acquire new classes, retain historical knowledge, and generalize across regions. This motivates bidirectional cross-domain class-incremental segmentation, where old classes must be recognized in new regions and newly learned classes in earlier regions. To address this challenge, we propose Dual-Timescale Bidirectional Cross-Domain (DTBC), a replay-free framework that couples rapid class acquisition with gradual semantic consolidation. DTBC consists of Bidirectional Semantic Consolidation (BSC), which consolidates short-term predictions in a long-term network under complementary and joint feature masking while preserving historical knowledge, and Progressive Class Differentiation (PCD), which progressively differentiates the unknown representation into new-class queries while protecting historical queries and reducing interference from incomplete annotations. Experiments on the AUGS2BER and KHA2KIP benchmarks demonstrate state-of-the-art performance in bidirectional cross-domain class-incremental segmentation, supporting cross-region class recognition while mitigating catastrophic forgetting.
\end{abstract}

\section{Introduction}
\label{sec:intro}

Multimodal remote sensing image segmentation assigns a land-cover label to each pixel by combining hyperspectral, multispectral, and synthetic aperture radar observations~\cite{hong2023crosscity}. Owing to its ability to exploit complementary spectral, spatial, and structural information, it has been widely applied to urban land-use analysis~\cite{yuan2024fusu}, environmental monitoring~\cite{toker2022dynamicearthnet}, and agricultural mapping~\cite{garnot2021pastis,tarasiou2023tsvit}. However, conventional semantic segmentation methods typically assume a fixed label space. As mapping requirements evolve, new land-cover classes are continually introduced, making repeated retraining on all accumulated annotations computationally expensive. To address this challenge, class-incremental learning (CIL) enables models to acquire new classes sequentially while retaining previously learned knowledge~\cite{rebuffi2017icarl,zhou2024class,cermelli2020mib,kim2024eclipse}.

\begin{figure}[!t]
    \centering
    \makebox[\linewidth][r]{\includegraphics[width=1.03\linewidth,trim=28bp 4bp 24bp 22bp,clip]{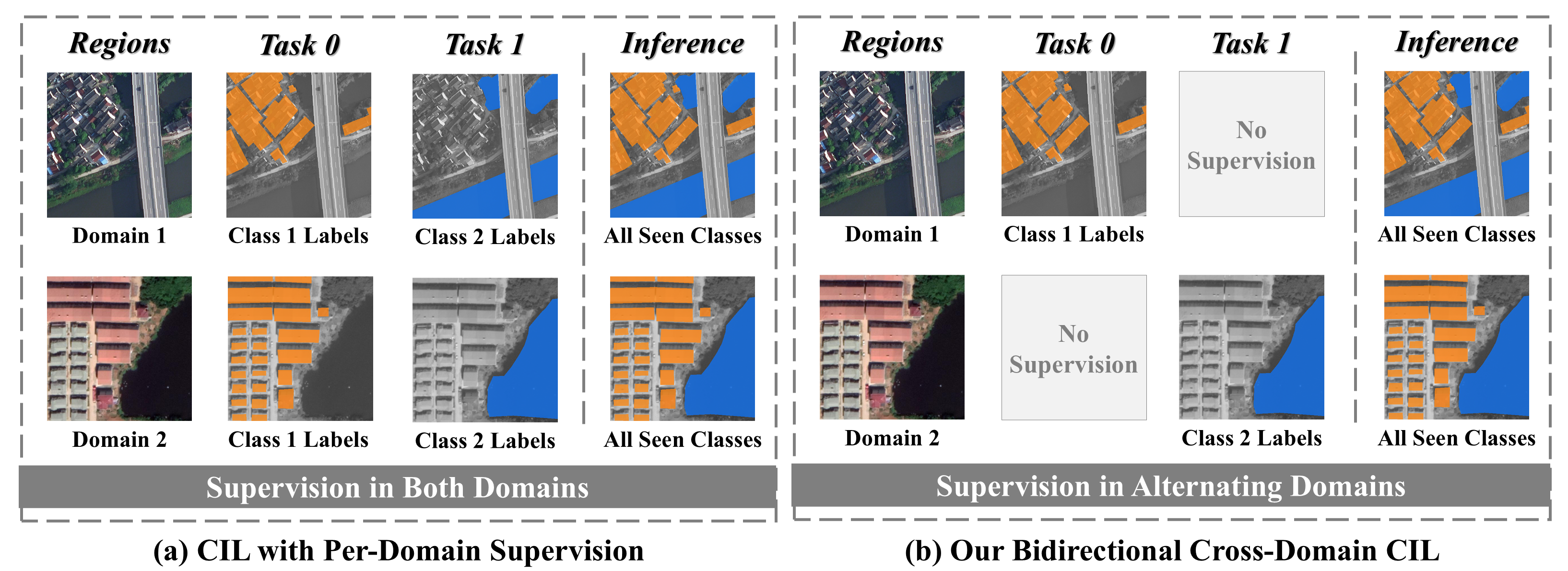}}
    \caption{Our motivation: learning classes in one domain to recognize them in both. (a) Per-domain CIL requires supervision for each new class in both domains. (b) Our bidirectional cross-domain CIL learns new classes in alternating domains while retaining and recognizing all seen classes in both.}
    \label{fig:motivation}
\end{figure}

In addition to learning new classes, remote sensing models must address domain shifts across geographic regions~\cite{hong2023crosscity}. In the per-domain setting illustrated in Fig.~\ref{fig:motivation}(a), each domain maintains a separate model that requires local annotations to learn new classes. Extending recognition of the same classes across regions therefore incurs repeated annotation and model-update costs. This raises a question: can a class learned with supervision from a single domain be recognized across domains? Motivated by XIL~\cite{choi2026xil}, we introduce a \emph{bidirectional cross-domain class-incremental segmentation (BC-CIS)} setting, in which new classes are learned sequentially with supervision from alternating domains. As illustrated in Fig.~\ref{fig:motivation}(b), classes learned in Domain~1 should also be recognized in Domain~2, and vice versa. A single model must therefore segment all seen classes in both domains.

Realizing this objective poses two challenges in multimodal remote sensing. First, regional shifts alter the spectral, spatial, and structural evidence associated with each class. Adaptation to the current region may reinforce dependence on region-specific observations and disrupt previously learned semantics, limiting bidirectional generalization. Second, incremental annotations label only new classes, leaving pixels of historical and unseen classes unlabeled within the same image. Expanding the classifier under this ambiguity can disrupt old-class decision boundaries and hinder the differentiation of new classes from the remaining unknown category. These challenges call for a framework that consolidates transferable semantics across regions while progressively expanding the class space without compromising established knowledge.

To address these challenges, we propose \textbf{D}ual-\textbf{T}imescale \textbf{B}idirectional \textbf{C}ross-Domain (DTBC), a replay-free framework for multimodal bidirectional cross-domain class-incremental segmentation. Our core idea is to decouple rapid new-class acquisition from gradual consolidation of transferable semantics, allowing class knowledge to accumulate across regions. A short-term network learns new classes from complete multimodal observations, while a long-term network consolidates their semantics under perturbed observations and retains historical knowledge. The resulting long-term model supports recognition of old classes in new regions and new classes in earlier regions.

DTBC consists of two complementary components. The first is \textbf{B}idirectional \textbf{S}emantic \textbf{C}onsolidation (BSC), which constructs diverse observation views by applying complementary modality masking and joint spatial masking to the long-term network's modality-specific features. Guided by the short-term network's predictions from complete observations, the long-term network recovers new-class responses from perturbed views, encouraging robustness to changes in sensor evidence. To preserve old-class knowledge during adaptation, historical response distillation constrains deviations from the preceding long-term model's predictions, while importance-weighted parameter constraints limit changes to parameters critical for previously learned classes. The second is \textbf{P}rogressive \textbf{C}lass \textbf{D}ifferentiation (PCD), which expands the class space by progressively differentiating a reserved unknown representation into new-class queries. Historical queries in the long-term network remain fixed, while new queries are initialized from the preceding unknown representation and specialized through current supervision. Supervision for unlabeled pixels allows historical or unknown class assignments rather than enforcing a single background label. This preserves established class references while reducing interference from incomplete incremental annotations.

Experiments on two multimodal cross-domain dataset pairs, AUGS2BER and KHA2KIP, demonstrate the effectiveness of DTBC in supporting bidirectional cross-domain recognition while mitigating forgetting throughout class-incremental learning.

Our main contributions are as follows:
\begin{itemize}
    \item We propose DTBC, a replay-free framework that couples rapid class acquisition with gradual semantic consolidation for bidirectional cross-domain class-incremental segmentation.
    \item We introduce BSC to consolidate transferable semantics through short-to-long prediction guidance under feature masking, while preserving historical responses and protecting parameters important to previously learned classes.
    \item We develop PCD to progressively differentiate the unknown representation into new-class queries while preserving historical queries, enabling class expansion with reduced interference from incomplete annotations.
\end{itemize}

\section{Related Work}
\label{sec:related}
\paragraph{Cross-domain segmentation.}
Cross-domain segmentation aims to maintain pixel-level recognition under distribution shifts. Domain adaptation uses target-domain observations during training, whereas domain generalization seeks to generalize to unseen domains without accessing their data during training~\cite{hoyer2024domain}. Representative adaptation strategies include adversarial alignment~\cite{tsai2018adaptsegnet}, pseudo-label-based self-training~\cite{tranheden2021dacs,hoyer2022daformer}, and prediction consistency under perturbations~\cite{hoyer2023mic}. Domain generalization instead diversifies training appearances~\cite{yue2019drpc}, suppresses style-sensitive feature statistics~\cite{choi2021robustnet}, or selectively adapts pretrained representations~\cite{wei2024rein,yun2025soma}. Selective adaptation exploits foundation-model knowledge while preserving transferable representations. In remote sensing, regional distribution shifts are further complicated by heterogeneous sensor characteristics. Representative methods combine multimodal fusion with adversarial adaptation or category-level covariance regularization~\cite{hong2023crosscity,wu2022dca}. These methods primarily operate within a fixed label space, leaving historical knowledge retention during class expansion largely unaddressed.

\paragraph{Class-incremental segmentation.}
Class-incremental segmentation sequentially incorporates new classes into pixel-level prediction while mitigating catastrophic forgetting. Existing approaches broadly rely on regularization, parameter isolation, or replay~\cite{zhou2024class}. Distillation-based regularization preserves previous predictions and spatial relationships, often supplemented with pseudo-labels to recover supervision for old classes~\cite{cermelli2020mib,douillard2021plop,cermelli2023comformer}. A central challenge is background semantic shift: pixels without current-class annotations may belong to historical or future classes rather than true background. Parameter-isolation strategies reduce interference through frozen backbones, protected classifiers, or task-specific prompts~\cite{cha2021ssul,kim2024eclipse}, although restricting parameter updates may limit adaptation to new data. Replay-based methods revisit representative exemplars, instance-level memories, or generated samples~\cite{zhu2023memory,yin2025eir,maracani2021recall}, at the cost of additional storage or sample generation.

\section{Method}
\label{sec:method}

\begin{figure*}[t]
\centering
\includegraphics[width=0.78\textwidth]{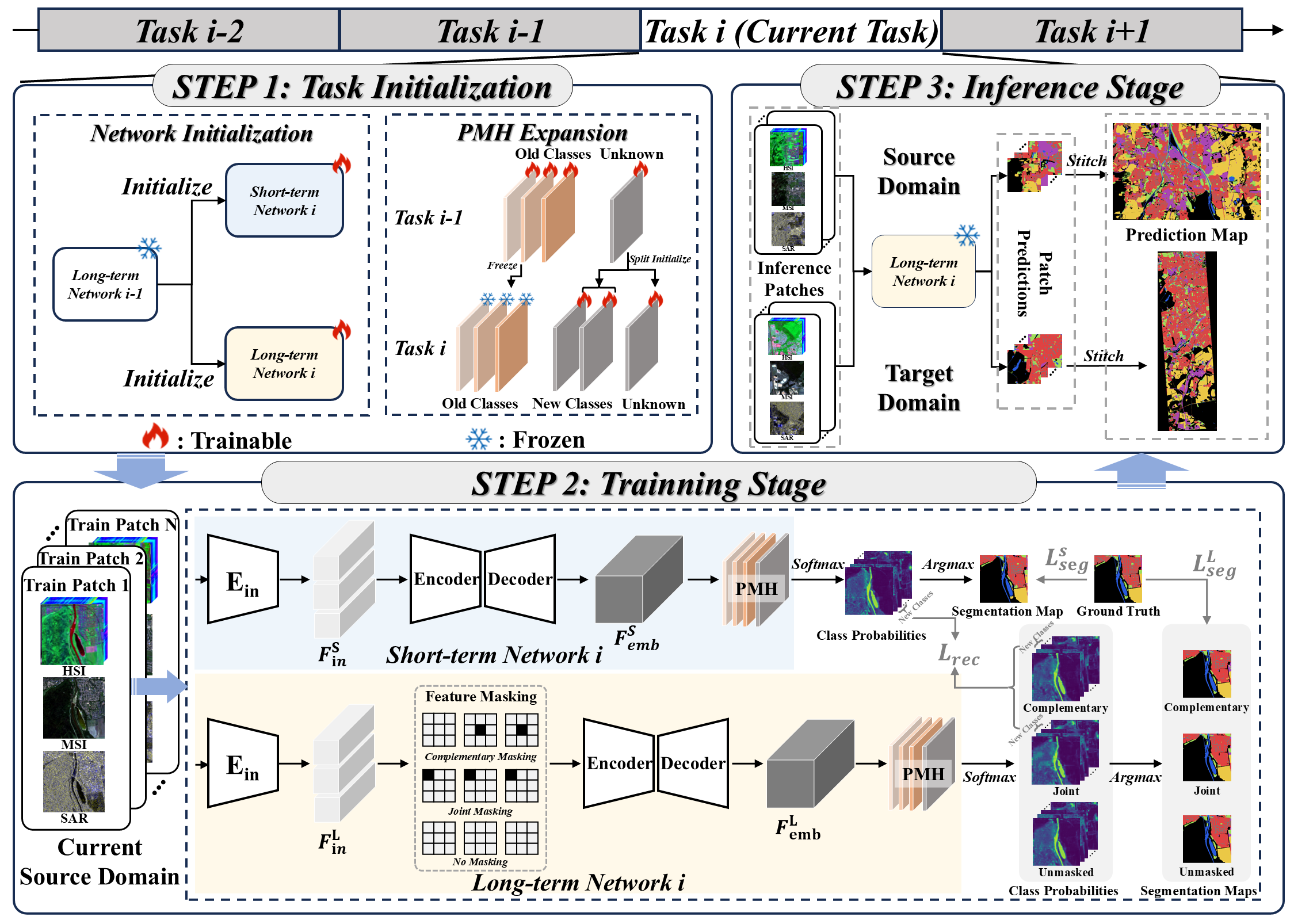}
\caption{DTBC at task $t$. \textbf{Step 1: Initialization.} The preceding long-term model initializes both networks, and PCD expands the PMH. \textbf{Step 2: Training.} The short-term network processes complete observations; the long-term network processes unmasked and masked features. Detached short-term predictions supervise masked semantic recovery. Historical constraints are defined in Eqs.~\eqref{eq:history} and~\eqref{eq:protection}. Segmentation maps are visualizations. \textbf{Step 3: Inference.} Long-term patch predictions are assembled into scene-level maps for both regions.}
\label{fig:mainframework}
\end{figure*}

\subsection{Problem Formulation and Overview}
\label{sec:overview}
We define bidirectional cross-domain class-incremental segmentation over a task stream with new classes annotated sequentially in alternating regions: $\mathcal T=\{(d_t,\mathcal D_t,\mathcal N_t)\}_{t=0}^{T-1}$, where $d_t$, $\mathcal D_t$, and $\mathcal N_t$ denote the current region, its multimodal training set, and the newly annotated classes, respectively. Regions may recur, but new-class sets are disjoint. The seen and historical class sets are $\mathcal C_t=\bigcup_{s=0}^{t}\mathcal N_s$ and $\mathcal O_t=\mathcal C_{t-1}$, respectively, with $\mathcal O_0=\varnothing$.

At task $t$, only $\mathcal D_t$ is available; historical images are not replayed. Each sample contains spatially registered observations $X=\{X^m\}_{m=1}^{M}$, where $X^m\in\mathbb R^{H\times W\times C_m}$ and $C_m$ is the channel count of modality $m$. Within the valid training footprint, $\Omega_t^{\rm lab}$ contains pixels labeled with classes in $\mathcal N_t$, while $\Omega_t^{\rm un}$ contains pixels whose class identities are withheld.

\paragraph{Dual-timescale framework.}
DTBC comprises a short-term network $S_t$ for rapid new-class acquisition and a long-term network $L_t$ for gradual semantic consolidation (Fig.~\ref{fig:mainframework}). They share the same architecture but have separate parameters, initialized from the preceding long-term model at each incremental transition. 

\begin{figure}[t]
\centering
\includegraphics[width=0.8\columnwidth]{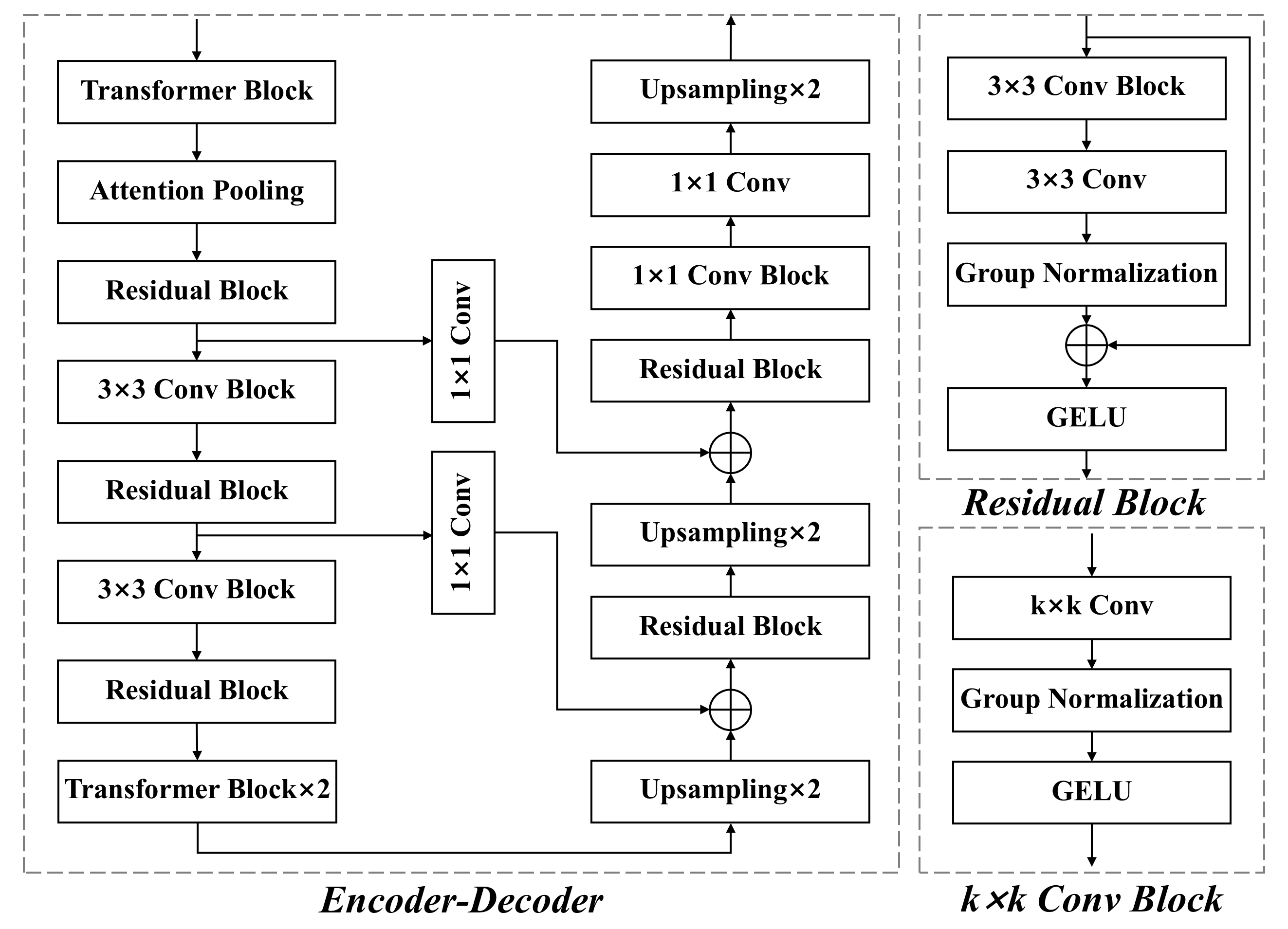}
\caption{Encoder--decoder architecture and constituent blocks used by both networks.}
\label{fig:detailnetwork}
\end{figure}

The input encoder $E_{\mathrm{in}}$ uses independently parameterized modality branches, each containing a $3\times3$ convolution block and a residual block. Branches configured for spectral encoding prepend a $1\times1$ projection block; the dataset-specific assignments are given in Sec.~B.1 of the supplementary material. Convolution blocks comprise convolution, group normalization, and GELU. Branch $m$ produces $F_{\mathrm{in}}^m=E_{\mathrm{in}}^m(X^m)\in\mathbb R^{h\times w\times d}$, where $h$, $w$, and $d$ denote spatial dimensions and channel width. An encoder--decoder fuses these features into pixel embeddings $F_{\mathrm{emb}}\in\mathbb R^{H\times W\times D}$ (Fig.~\ref{fig:detailnetwork}). A prototype matching head (PMH) in each network predicts over $\mathcal C_t\cup\{u_t\}$, where $u_t$ denotes the unknown category (Sec.~\ref{sec:pcd}). Superscripts $S$ and $L$ identify the short- and long-term networks, respectively.

\subsection{Bidirectional Semantic Consolidation}
\paragraph{Observation perturbation.}
Complementary and joint masking perturb the long-term input features before multimodal fusion. Let $f_{\mathrm{in},p}^{L,m}=F_{\mathrm{in}}^{L,m}[p,:]$ denote the feature vector of modality $m$ at location $p$, and $B_{\rm c}$ and $B_{\rm j}$ be binary block masks marking selected locations. At these locations, complementary masking retains one modality $m_p$ sampled uniformly per block, whereas joint masking removes all modalities:
\begin{equation}
\begin{aligned}
\widetilde f_{\mathrm{in},p}^{L,m,{\rm c}}&=[1-B_{{\rm c},p}\mathbf1(m\ne m_p)]f_{\mathrm{in},p}^{L,m},\\
\widetilde f_{\mathrm{in},p}^{L,m,{\rm j}}&=(1-B_{{\rm j},p})f_{\mathrm{in},p}^{L,m}.
\end{aligned}
\label{eq:masks}
\end{equation}
The unmasked, complementary-masked, and jointly masked views form $\mathcal R=\{0,{\rm c},{\rm j}\}$.

\paragraph{Short-to-long semantic recovery.}
Detached unmasked predictions from $S_t$ supervise the masked outputs of $L_t$. For network $a\in\{S,L\}$, let $p_{a,p}^{r}$ denote its class-probability vector at pixel $p$ in view $r$, and $\pi_{a,p}^{r}$ its temperature-$\tau$ distribution normalized over $\mathcal N_t$. The reliability weight $w_p$ is the unit-temperature confidence of $S_t$ when its current-class prediction is correct, and zero otherwise. The recovery loss is
\begin{equation}
\mathcal L_{\rm rec}=\frac{\tau^2}{2}\sum_{r\in\{{\rm c},{\rm j}\}}
\left\langle w_p D_{\rm KL}\!\left(
\operatorname{sg}[\pi_{S,p}^{0}]\Vert\pi_{L,p}^{r}\right)\right\rangle_{\rm bal,r}.
\label{eq:recovery}
\end{equation}
Here $\operatorname{sg}$ denotes stop-gradient; $\langle\cdot\rangle_{\rm bal,r}$ averages over affected labeled pixels within each class, then over represented classes. For a single new class, this conditional KL is zero; masked segmentation and historical constraints remain active. 

\paragraph{Historical semantic consolidation.}
For $t>0$, the frozen preceding long-term model provides unmasked predictions $\bar p_p$ over $\mathcal O_t\cup\{u_{t-1}\}$. A current class-probability vector $z$ is mapped to this output space by aggregating new and unknown classes:
\begin{equation}
\mathcal G_t(z)(c)=\begin{cases}
z(c),&c\in\mathcal O_t,\\
z(u_t)+\sum_{j\in\mathcal N_t}z(j),&c=u_{t-1}.
\end{cases}
\label{eq:collapse}
\end{equation}
Historical response distillation uses all three views:
\begin{equation}
\mathcal L_{\rm hist}=\frac{1}{|\mathcal R|}\sum_{r\in\mathcal R}
\frac{\sum_{p\in\Omega_t^{\rm un}}\nu_p
D_{\rm KL}(\bar p_p\Vert\mathcal G_t(p_{L,p}^{r}))}
{\sum_{p\in\Omega_t^{\rm un}}\nu_p},
\label{eq:history}
\end{equation}
where $\nu_p$ is an entropy-based confidence weight with a positive floor. 

Accumulated importance $I_{t-1,j}$ weights the regularization of each trainable perception-parameter tensor $\Theta_j$ in $L_t$:
\begin{equation}
\mathcal L_{\rm imp}=\frac{1}{J}\sum_{j=1}^{J}
\left\langle I_{t-1,j}\odot
\left(\frac{\Theta_j-\bar\Theta_{t-1,j}}{s_{t-1,j}}\right)^{\odot2}\right\rangle,
\label{eq:protection}
\end{equation}
where $J$ is the number of perception-parameter tensors, $\bar\Theta_{t-1,j}$ is the preceding-task value of $\Theta_j$, $s_{t-1,j}$ normalizes its scale, and $\langle\cdot\rangle$ averages tensor elements. Importance is estimated from squared class-specific batch gradients and accumulated across tasks.

The BSC loss is
\begin{equation}
\mathcal L_{\rm BSC}=\lambda_{\rm rec}\mathcal L_{\rm rec}
+\lambda_{\rm hist}\mathcal L_{\rm hist}
+\lambda_{\rm imp}\mathcal L_{\rm imp}.
\label{eq:bsc}
\end{equation}

\subsection{Progressive Class Differentiation}
\label{sec:pcd}
\paragraph{Prototype-based prediction.}
The PMH represents each class $c$ by $K$ learnable queries $q_{c,k}\in\mathbb R^D$ and a bias $b_c$. For pixel embedding $f_{\mathrm{emb},p}=F_{\mathrm{emb}}[p,:]$, cosine matching yields
\begin{equation}
\ell_{p,c}=\log\!\left[\frac{1}{K}\sum_{k=1}^{K}
\exp\!\left(\gamma\widehat f_{\mathrm{emb},p}^{\top}\widehat q_{c,k}\right)\right]+b_c,
\label{eq:matching}
\end{equation}
where hats denote unit normalization and $\gamma$ is a fixed logit scale. Softmax over $\mathcal C_t\cup\{u_t\}$ yields class probabilities $p_p(c)$. Class queries are shared across regions.

\paragraph{Reference-preserving expansion.}
At each incremental transition, historical queries and biases in $L_t$ are frozen. New-class and remaining unknown queries are initialized from the preceding unknown representation. For $c\in\mathcal N_t\cup\{u_t\}$,
\begin{equation}
\begin{aligned}
q^{\rm init}_{t,c,k}&=q^L_{t-1,u_{t-1},k},\\
b^{\rm init}_{t,c}&=b^L_{t-1,u_{t-1}}-\log(|\mathcal N_t|+1).
\end{aligned}
\label{eq:split}
\end{equation}
The bias correction preserves the preceding unknown category's summed exponential logits at initialization. Only new-class and unknown queries and their biases are updated in the long-term PMH.

\paragraph{Ambiguity-aware supervision.}
Labeled pixels use class-weighted cross-entropy over $\mathcal C_t\cup\{u_t\}$. Unlabeled pixels are supervised through the combined probability of the admissible set $\mathcal O_t\cup\{u_t\}$:
\begin{equation}
\mathcal L_{\rm set}=-\frac{1}{|\Omega_t^{\rm un}|}
\sum_{p\in\Omega_t^{\rm un}}\log\!\left[
 p_p(u_t)+\sum_{c\in\mathcal O_t}p_p(c)\right].
\label{eq:set}
\end{equation}
The segmentation loss $\mathcal L_{\rm seg}$ is a weighted sum of cross-entropy and Eq.~\eqref{eq:set} across fused and auxiliary sensor predictions.

\subsection{Optimization and Inference}
Let $\mathcal L_{\rm seg}^{a,r}$ denote the segmentation loss of network $a\in\{S,L\}$ on view $r$. The short-term network uses the unmasked view, $\mathcal L_{\rm seg}^{S}=\mathcal L_{\rm seg}^{S,0}$, while the long-term network averages the losses over all three views, $\mathcal L_{\rm seg}^{L}=|\mathcal R|^{-1}\sum_{r\in\mathcal R}\mathcal L_{\rm seg}^{L,r}$. After the base-task warm-up, each iteration first updates $S_t$, then updates $L_t$ using detached predictions from $S_t$:
\begin{equation}
\mathcal L_S=\mathcal L_{\rm seg}^{S},\qquad
\mathcal L_L=\mathcal L_{\rm seg}^{L}+\mathcal L_{\rm BSC}.
\label{eq:total}
\end{equation}
For $t>0$, shared perception parameters in $L_t$ use learning rate $\alpha\eta_L$ ($0<\alpha\le1$); new-class and unknown queries and biases use the base rate $\eta_L$. During base-task warm-up, only $S_t$ is optimized and its parameters are copied to $L_t$ after each update. The base task omits $\mathcal L_{\rm hist}$ and $\mathcal L_{\rm imp}$. Parameter importance is updated after each task. 

Inference uses only the long-term fused output, $\widehat y_p=\arg\max_{c\in\mathcal C_t}\ell_{L,p,c}$, without region or per-pixel task identifiers. 

\section{Experiments}
\label{sec:experiments}
\subsection{Datasets and Evaluation Protocol}
\label{sec:exp_setup}
Experiments use two multimodal region pairs: AUGS2BER (Augsburg--Berlin), comprising HSI, MSI, and SAR observations with 13 land-cover classes~\cite{hong2023crosscity}; and KHA2KIP (Khabarovsk--Kippa Ring), selected from DFC2020 with MSI and SAR observations and 7 retained classes~\cite{robinson2021dfc}.

\paragraph{Data partitions.}
Each region is divided into nonoverlapping $128\times128$ tiles according to the splits in Table~\ref{tab:datasets}. KHA2KIP is first partitioned into $512\times512$ geospatial groups before tile extraction. All methods use the same fixed splits (base seed 42), with no overlap between training and test pixels. AUGS2BER is normalized using statistics from the Augsburg training data, whereas KHA2KIP uses fixed sensor scaling.

\paragraph{Incremental protocol.}
\label{sec:protocol}
Each task stream follows $A\rightarrow B\rightarrow A$, with class schedules given in Table~\ref{tab:schedule}. Here $A$ and $B$ denote the first and second regions listed for each dataset in Table~\ref{tab:datasets}, and T denotes a task. Only current-class labels are available during training; historical and unseen-class identities are withheld. DTBC does not replay historical images. After each task, all seen classes are evaluated on each region's held-out test split. Decoding excludes the unknown logit, without region or per-pixel task identifiers. Pixels belonging to unseen classes or lacking reference labels are excluded from evaluation. Evaluation reports OA, mIoU, and mF1 (\%) separately for each region.

\begin{table}[!htb]
\centering
\setlength{\aboverulesep}{1pt}
\setlength{\belowrulesep}{1pt}
\renewcommand{\arraystretch}{1.05}
\begin{minipage}[t]{0.49\linewidth}
\vspace{0pt}
\centering
\captionsetup{font=small,skip=3pt}
\caption{Spatial Data Splits.}
\label{tab:datasets}
\fontsize{7}{8}\selectfont
\setlength{\tabcolsep}{1.5pt}
\begin{tabular*}{\linewidth}{@{\extracolsep{\fill}}lr@{}}
\toprule
Region & Train/Val/Test\\
\midrule
\multicolumn{2}{c}{\textit{AUGS2BER}}\\
Augsburg & 52/8/17\\
Berlin & 77/33/30\\
\midrule
\multicolumn{2}{c}{\textit{KHA2KIP}}\\
Khabarovsk & 1192/352/400\\
Kippa Ring & 1624/536/576\\
\bottomrule
\end{tabular*}
\end{minipage}\hfill
\begin{minipage}[t]{0.48\linewidth}
\vspace{0pt}
\centering
\captionsetup{font=small,skip=3pt}
\caption{Class supervision across tasks.}
\label{tab:schedule}
\fontsize{7}{8}\selectfont
\setlength{\tabcolsep}{1.5pt}
\begin{tabular*}{\linewidth}{@{\extracolsep{\fill}}cccc@{}}
\toprule
Task & Region & New & Seen\\
\midrule
\multicolumn{4}{c}{\textit{AUGS2BER}}\\
0 & A & 1--7 & 1--7\\
1 & B & 8--10 & 1--10\\
2 & A & 11--13 & 1--13\\
\midrule
\multicolumn{4}{c}{\textit{KHA2KIP}}\\
0 & A & 1--4 & 1--4\\
1 & B & 5--6 & 1--6\\
2 & A & 7 & 1--7\\
\bottomrule
\end{tabular*}
\end{minipage}
\end{table}

\subsection{Implementation Details}
DTBC is trained from scratch on an RTX 4090 using AdamW with cosine learning-rate decay. Tasks~0, 1, and 2 use 100, 80, and 80 epochs, respectively. The initial short- and long-term base learning rates are $2\times10^{-4}$ and $1\times10^{-4}$ in Task~0, and $5\times10^{-4}$ and $2.5\times10^{-4}$ in subsequent tasks, respectively. During incremental tasks, the long-term shared perception parameters use $\alpha=0.1$. Additional experimental settings and method details are provided in Secs.~A and~B of the supplementary material, respectively.

\subsection{Comparison with State-of-the-Art Methods}
\begin{table}[!t]
\setlength{\aboverulesep}{1.5pt}
\setlength{\belowrulesep}{1.5pt}
\renewcommand{\arraystretch}{0.94}

\centering\footnotesize
\caption{Quantitative comparison under the 7--3--3 BC-CIS protocol on AUGS2BER (\%).}
\label{tab:ab_all_tasks}
\setlength{\tabcolsep}{1.5pt}
\begin{tabular*}{\linewidth}{@{\extracolsep{\fill}}lrrrrrr@{}}
\toprule
 & \multicolumn{3}{c}{Augsburg} & \multicolumn{3}{c}{Berlin}\\
\cmidrule(lr){2-4}\cmidrule(lr){5-7}
Method & OA & mIoU & mF1 & OA & mIoU & mF1\\
\midrule
\multicolumn{7}{c}{\textit{Task 0}}\\
JASCL & 64.91 & 40.03 & 52.78 & 53.62 & 23.83 & 35.02\\
XIL & 62.61 & 32.40 & 43.06 & 28.11 & 10.12 & 16.43\\
GeCo & 68.67 & 42.46 & 54.46 & 54.78 & 23.72 & 34.68\\
SoMA & 68.18 & 42.44 & 54.67 & 53.68 & 20.03 & 29.52\\
DCA & 61.41 & 30.96 & 42.04 & 44.56 & 12.62 & 18.39\\
SJT-Net & 48.59 & 18.95 & 27.67 & 42.98 & 16.15 & 24.94\\
\textbf{Ours} & \textbf{72.83} & \textbf{49.98} & \textbf{63.47} & \textbf{64.33} & \textbf{36.64} & \textbf{49.53}\\
\midrule
\multicolumn{7}{c}{\textit{Task 1}}\\
JASCL & 29.84 & 9.28 & 15.57 & 14.79 & 3.70 & 6.65\\
XIL & 48.78 & 18.62 & 26.08 & 26.27 & 7.13 & 12.05\\
GeCo & 18.17 & 2.21 & 3.73 & 15.43 & 3.42 & 5.82\\
SoMA & 18.09 & 2.31 & 3.83 & 14.10 & 2.50 & 4.41\\
DCA & 18.30 & 3.09 & 4.93 & 15.00 & 3.68 & 5.78\\
SJT-Net & 16.50 & 2.86 & 4.76 & 12.38 & 2.61 & 4.56\\
\textbf{Ours} & \textbf{66.46} & \textbf{38.15} & \textbf{50.45} & \textbf{63.02} & \textbf{31.60} & \textbf{43.89}\\
\midrule
\multicolumn{7}{c}{\textit{Task 2}}\\
JASCL & 47.38 & 17.07 & 24.82 & 38.96 & 12.10 & 18.80\\
XIL & 45.53 & 13.90 & 19.72 & 23.74 & 5.23 & 8.83\\
GeCo & 3.07 & 0.25 & 0.49 & 6.91 & 0.55 & 1.02\\
SoMA & 3.11 & 0.27 & 0.53 & 7.27 & 1.15 & 2.14\\
DCA & 2.85 & 0.25 & 0.48 & 5.29 & 0.46 & 0.87\\
SJT-Net & 3.53 & 0.27 & 0.52 & 7.21 & 0.55 & 1.03\\
\textbf{Ours} & \textbf{57.05} & \textbf{28.79} & \textbf{39.08} & \textbf{57.63} & \textbf{24.06} & \textbf{33.87}\\
\bottomrule
\end{tabular*}
\end{table}

\begin{figure}[!t]
\centering\scriptsize
\setlength{\tabcolsep}{0pt}
\renewcommand{\arraystretch}{1.0}
\begin{tabular*}{\linewidth}{@{\extracolsep{\fill}}l*{8}{c}@{}}
 & \textbf{GT} & \textbf{JASCL} & \textbf{XIL} & \textbf{GeCo} & \textbf{SoMA} & \textbf{DCA} & \textbf{SJT-Net} & \textbf{Ours}\\[1mm]
\textbf{T0} & \includegraphics[width=0.105\linewidth]{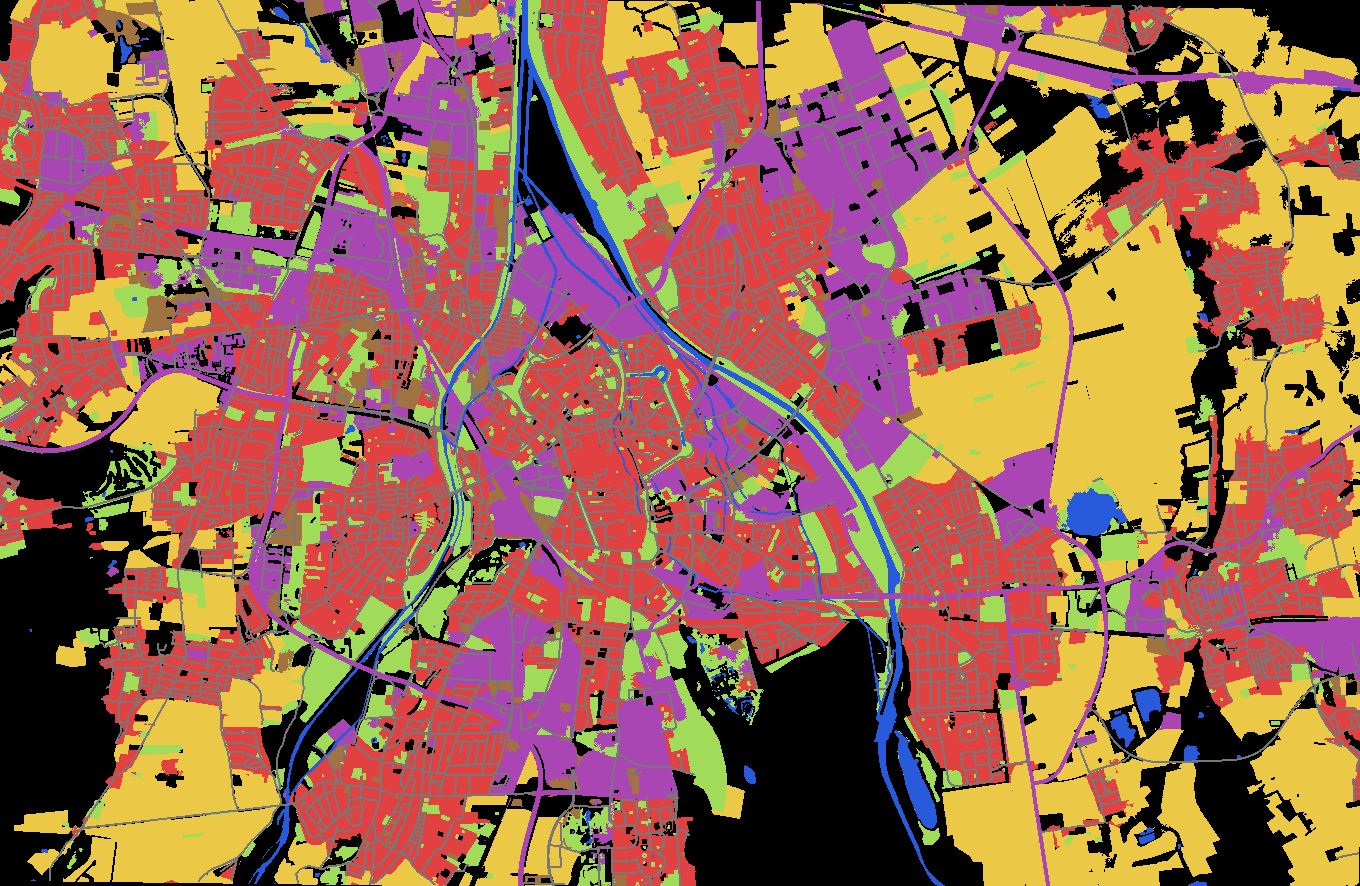} & \includegraphics[width=0.105\linewidth]{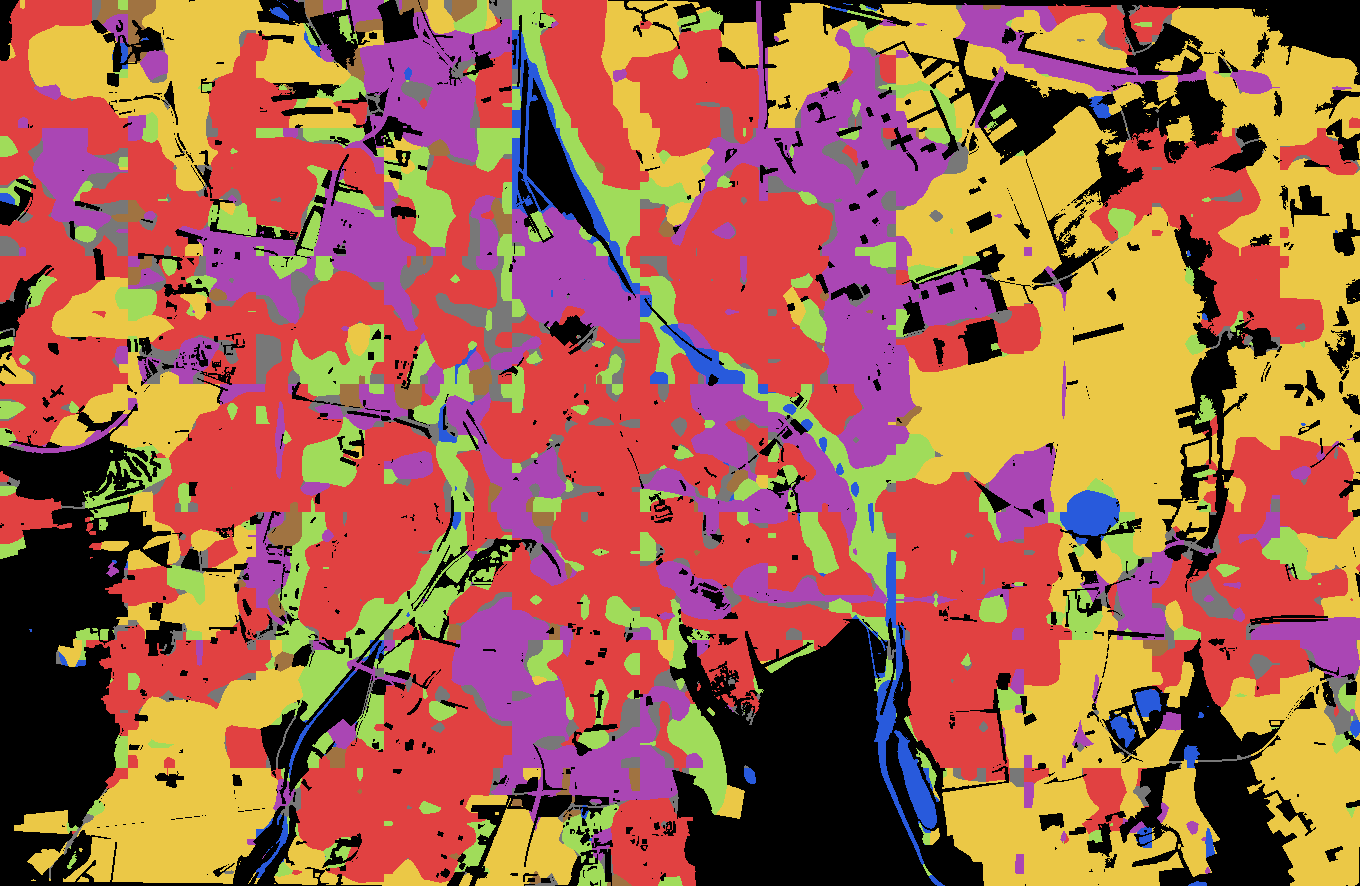} & \includegraphics[width=0.105\linewidth]{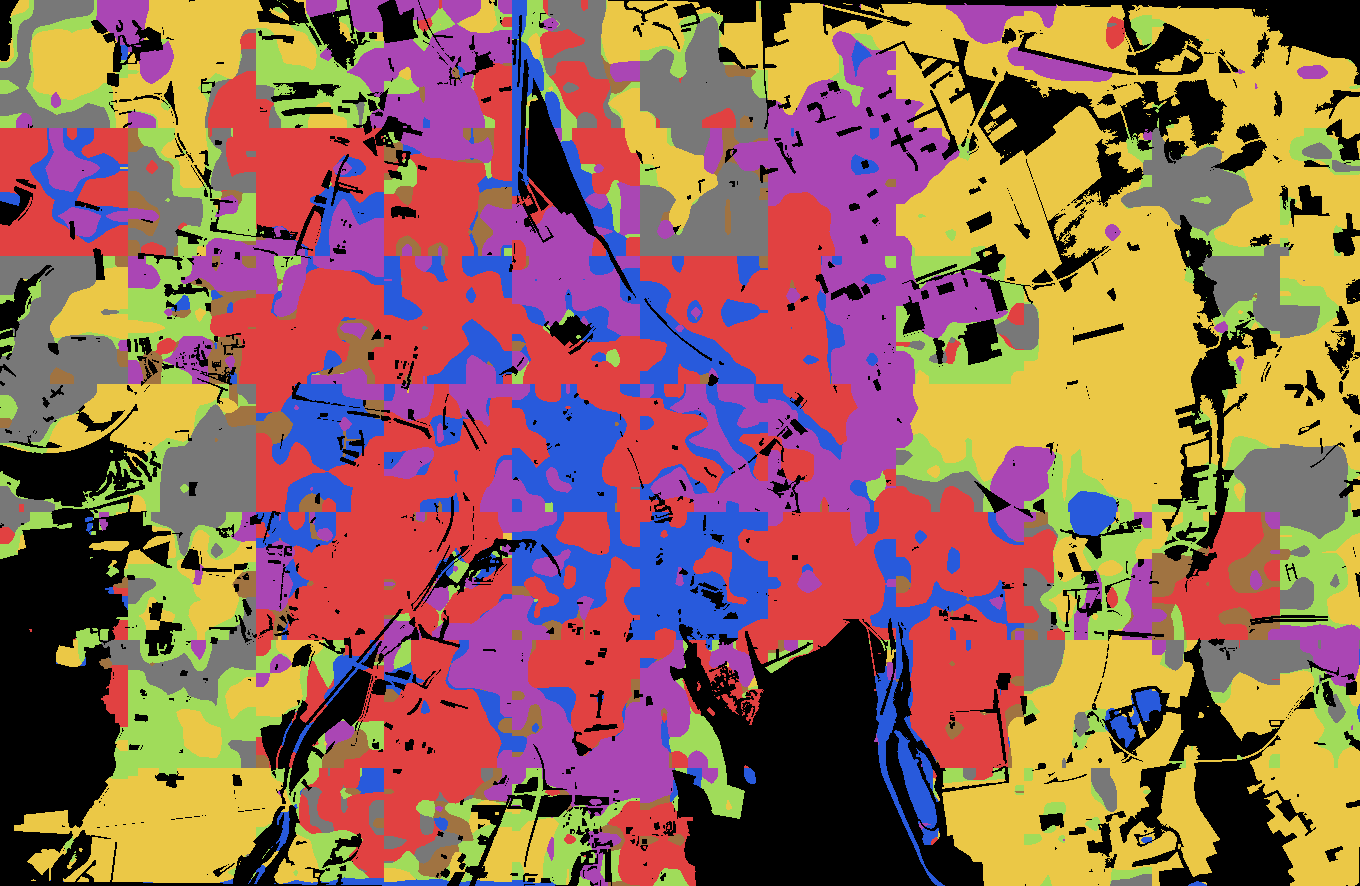} & \includegraphics[width=0.105\linewidth]{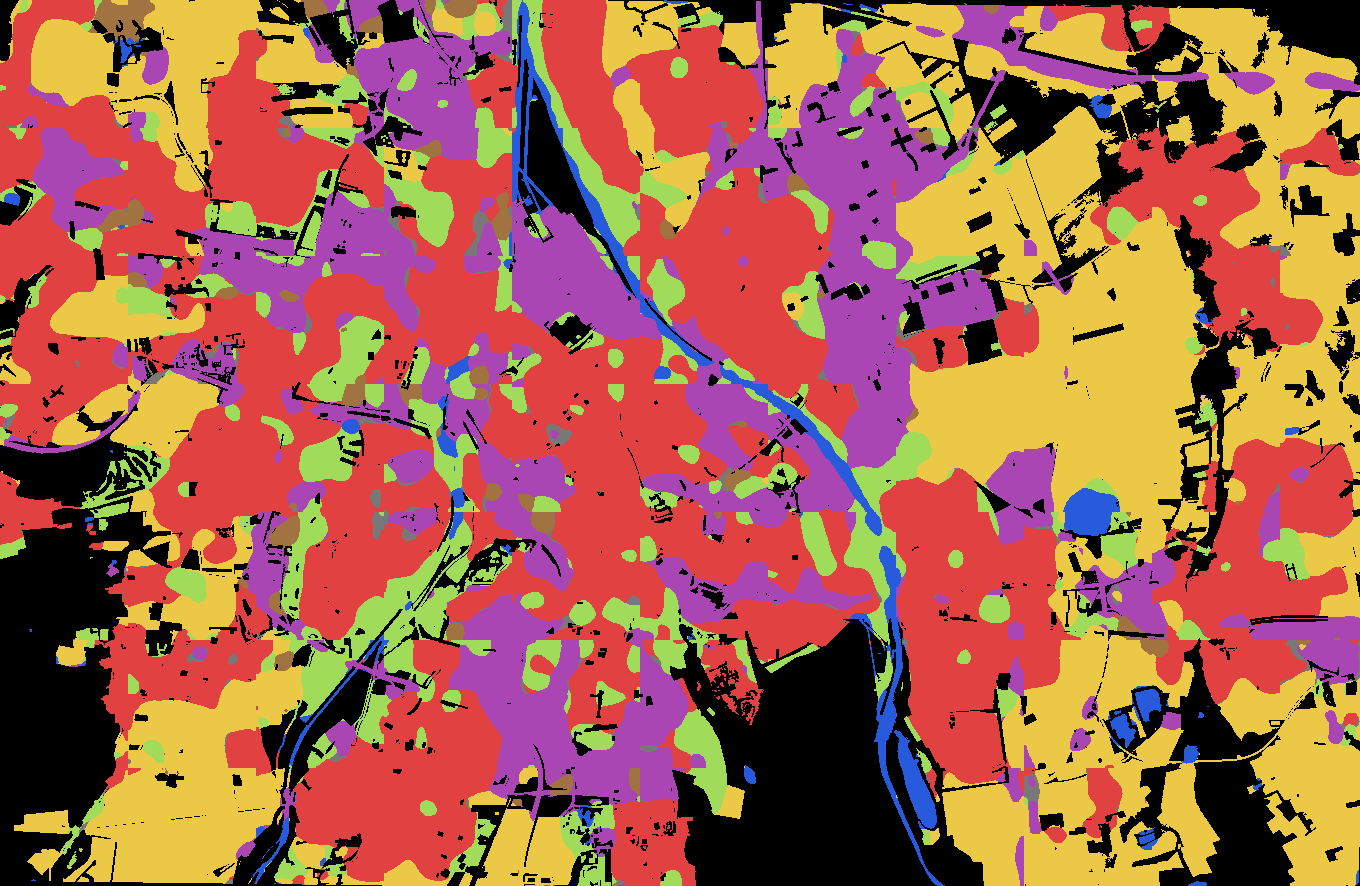} & \includegraphics[width=0.105\linewidth]{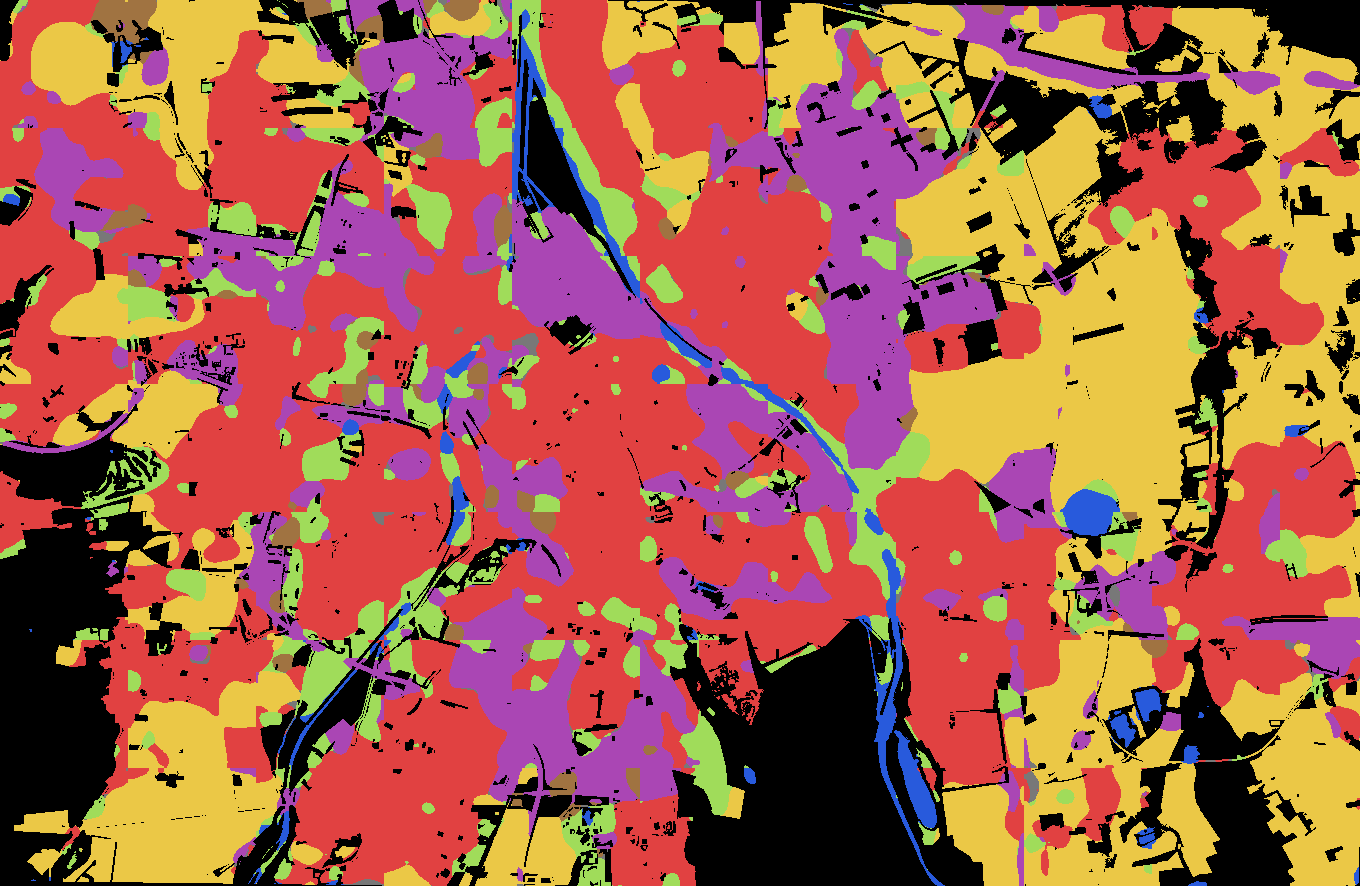} & \includegraphics[width=0.105\linewidth]{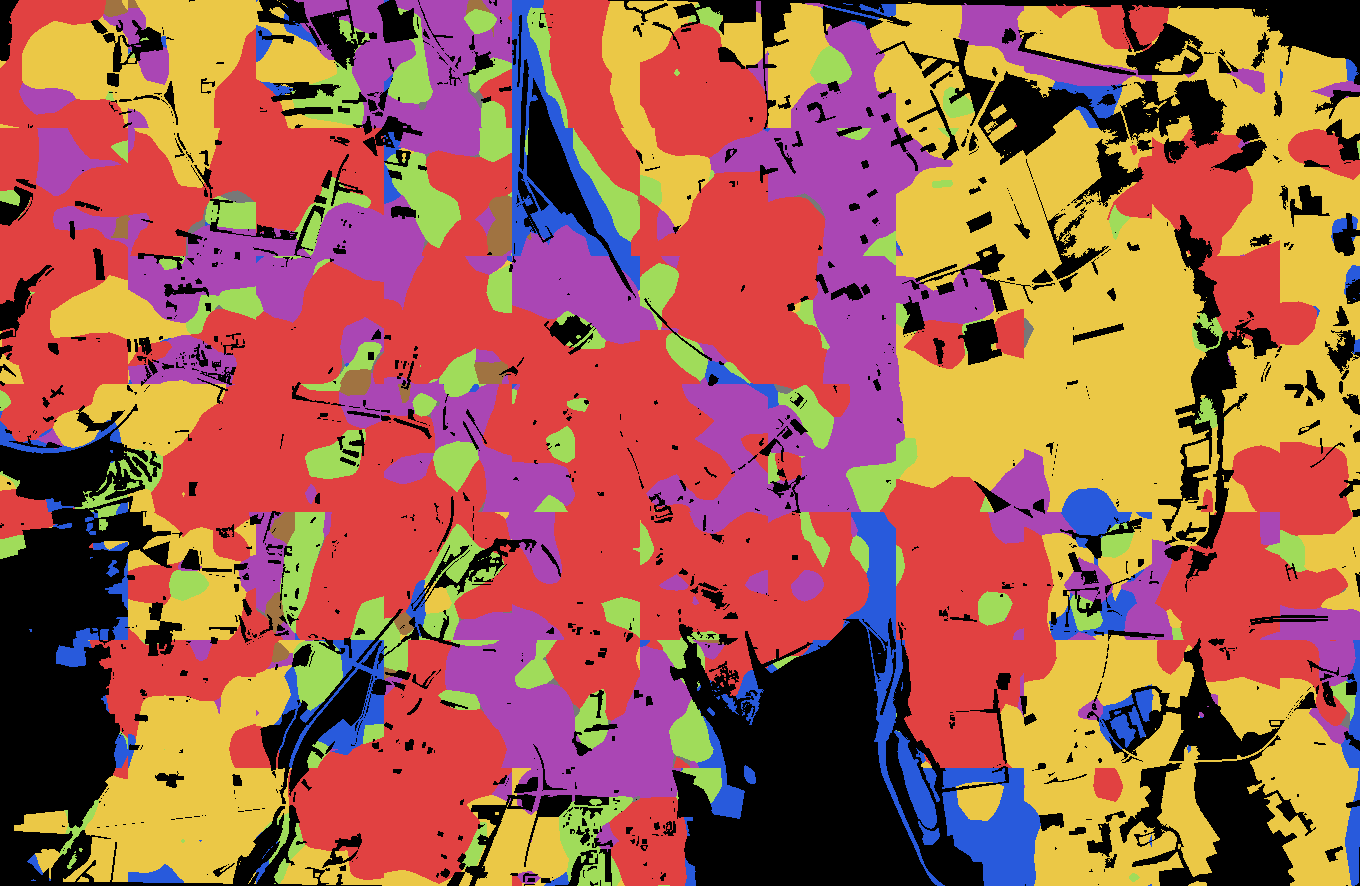} & \includegraphics[width=0.105\linewidth]{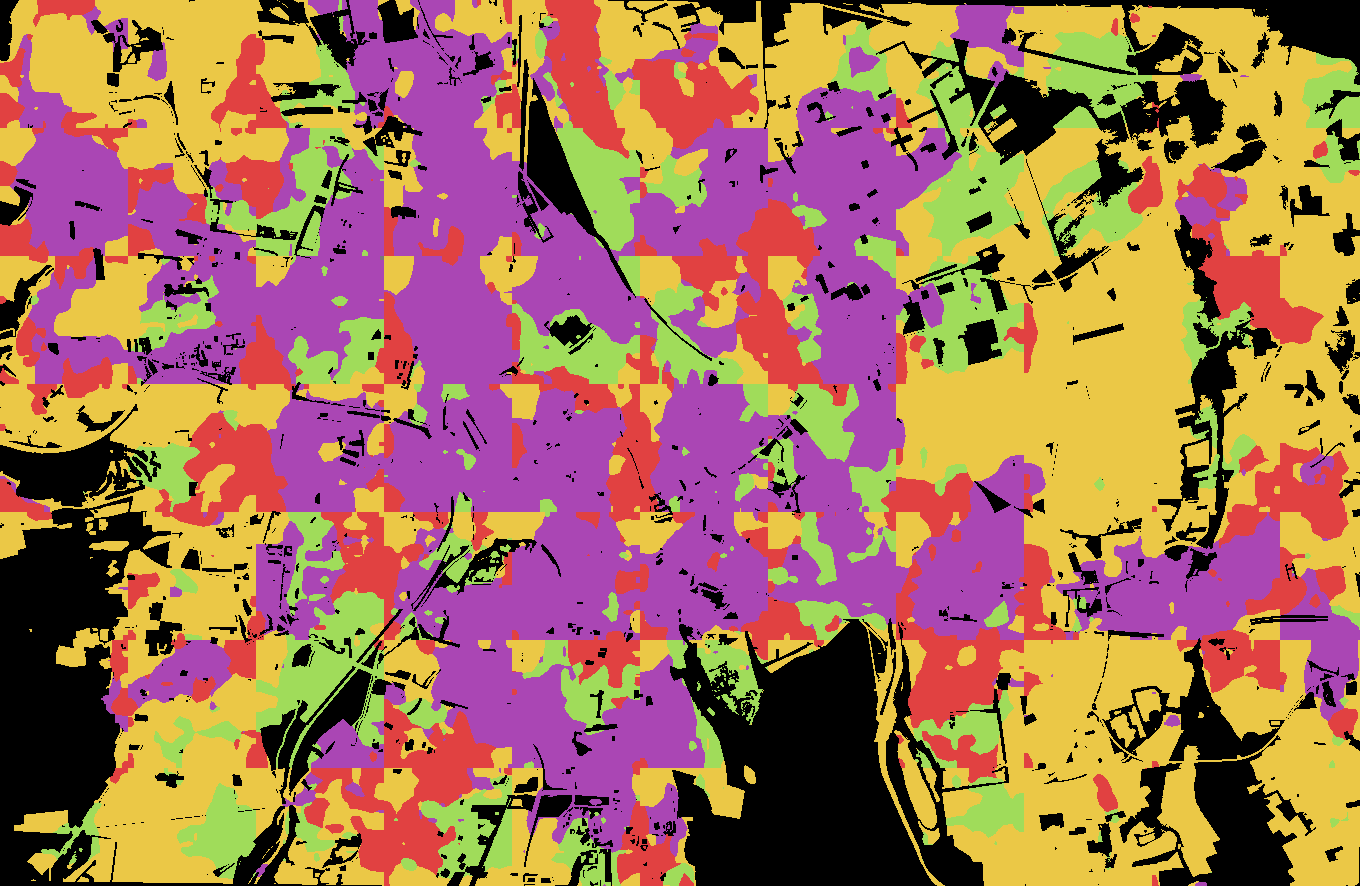} & \includegraphics[width=0.105\linewidth]{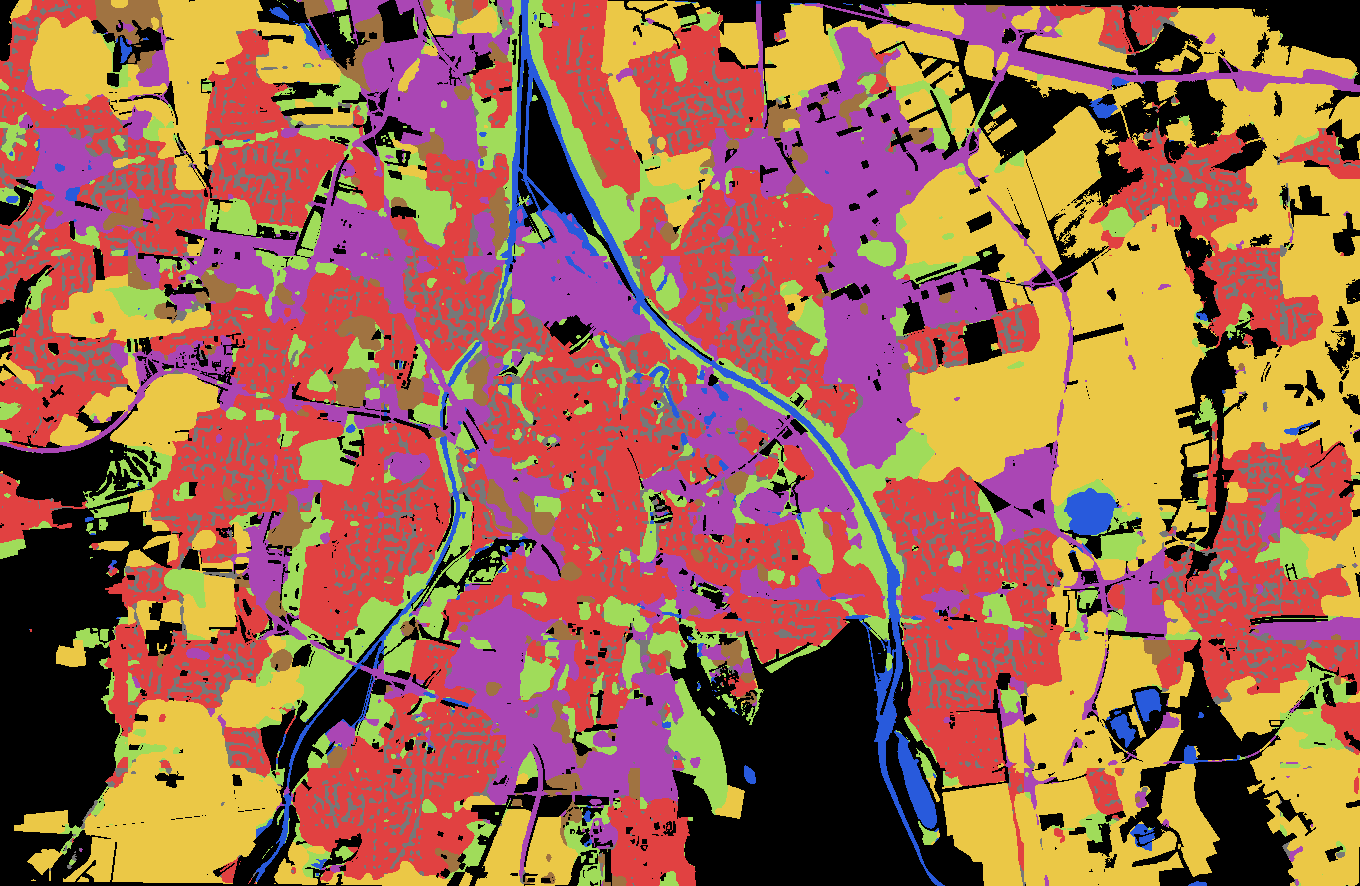}\\[1mm]
\textbf{T1} & \includegraphics[width=0.105\linewidth]{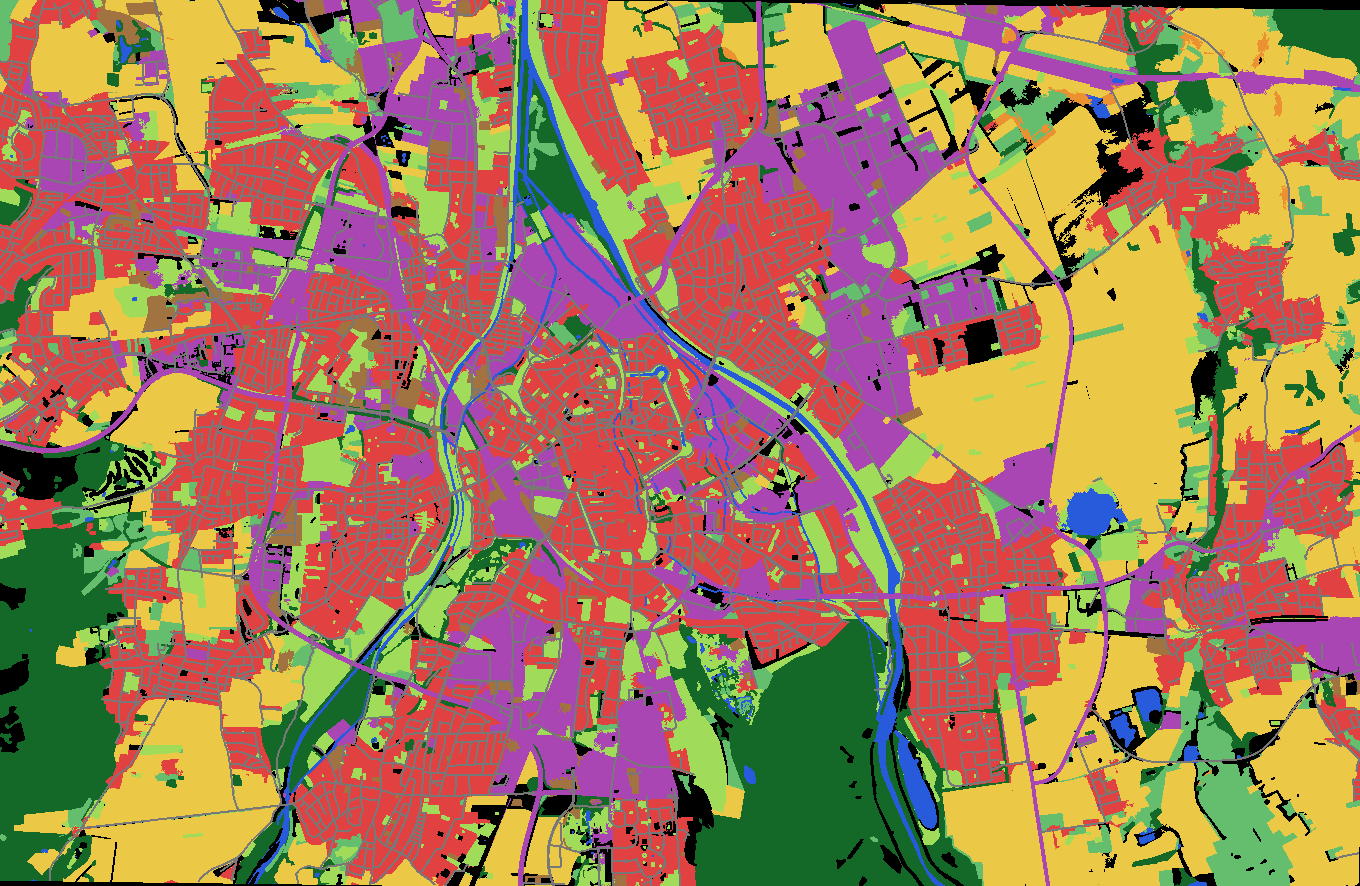} & \includegraphics[width=0.105\linewidth]{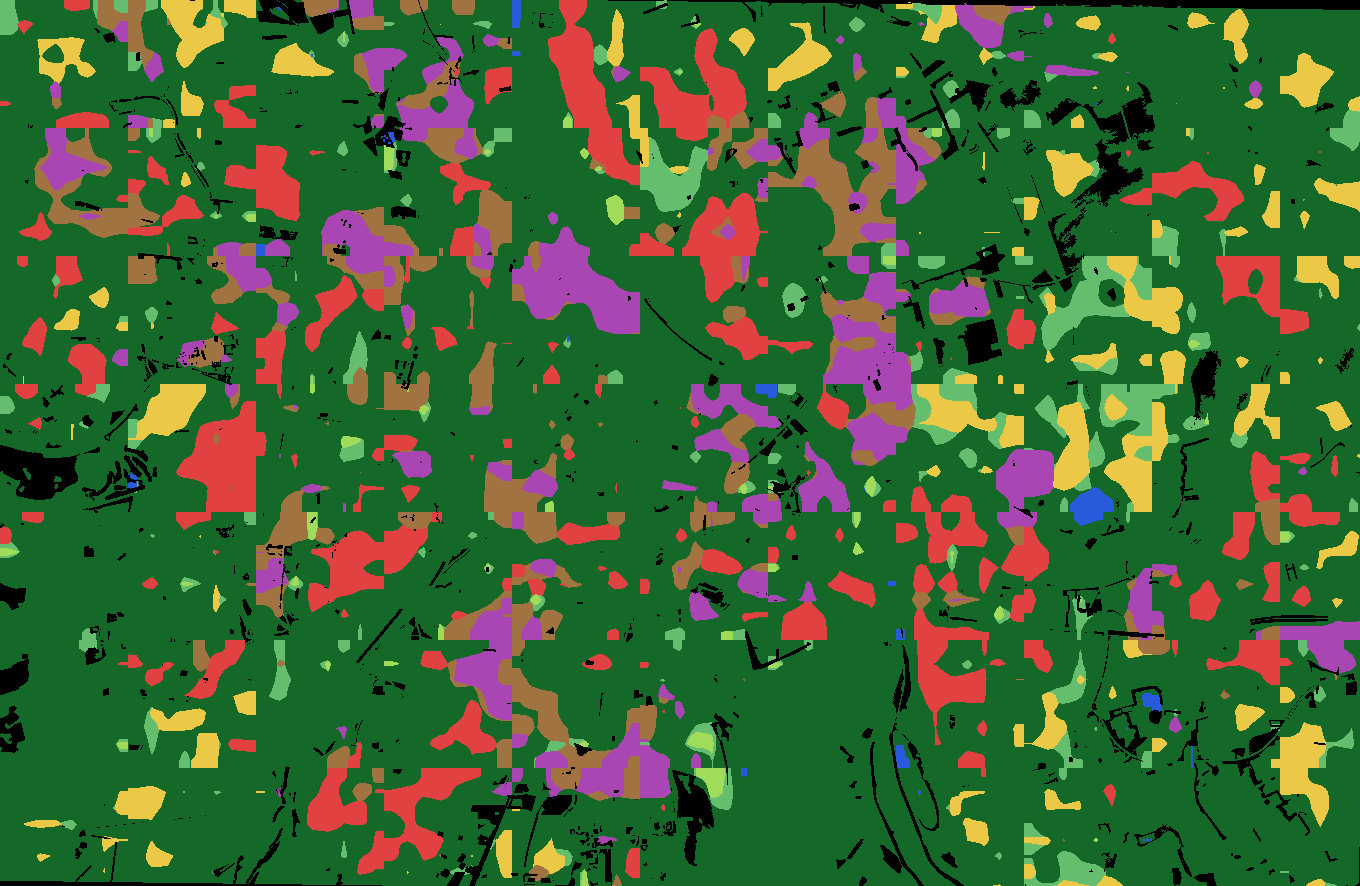} & \includegraphics[width=0.105\linewidth]{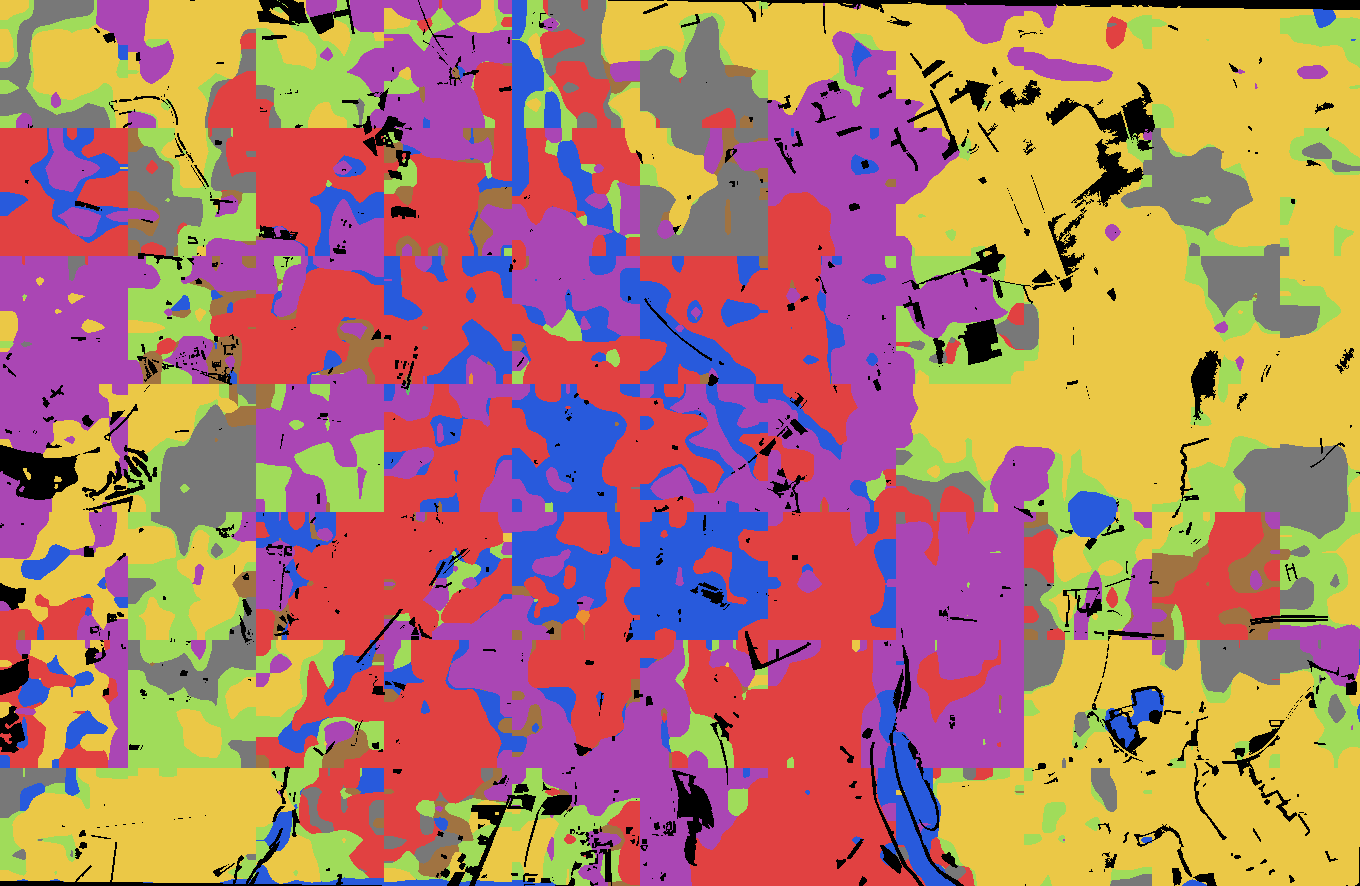} & \includegraphics[width=0.105\linewidth]{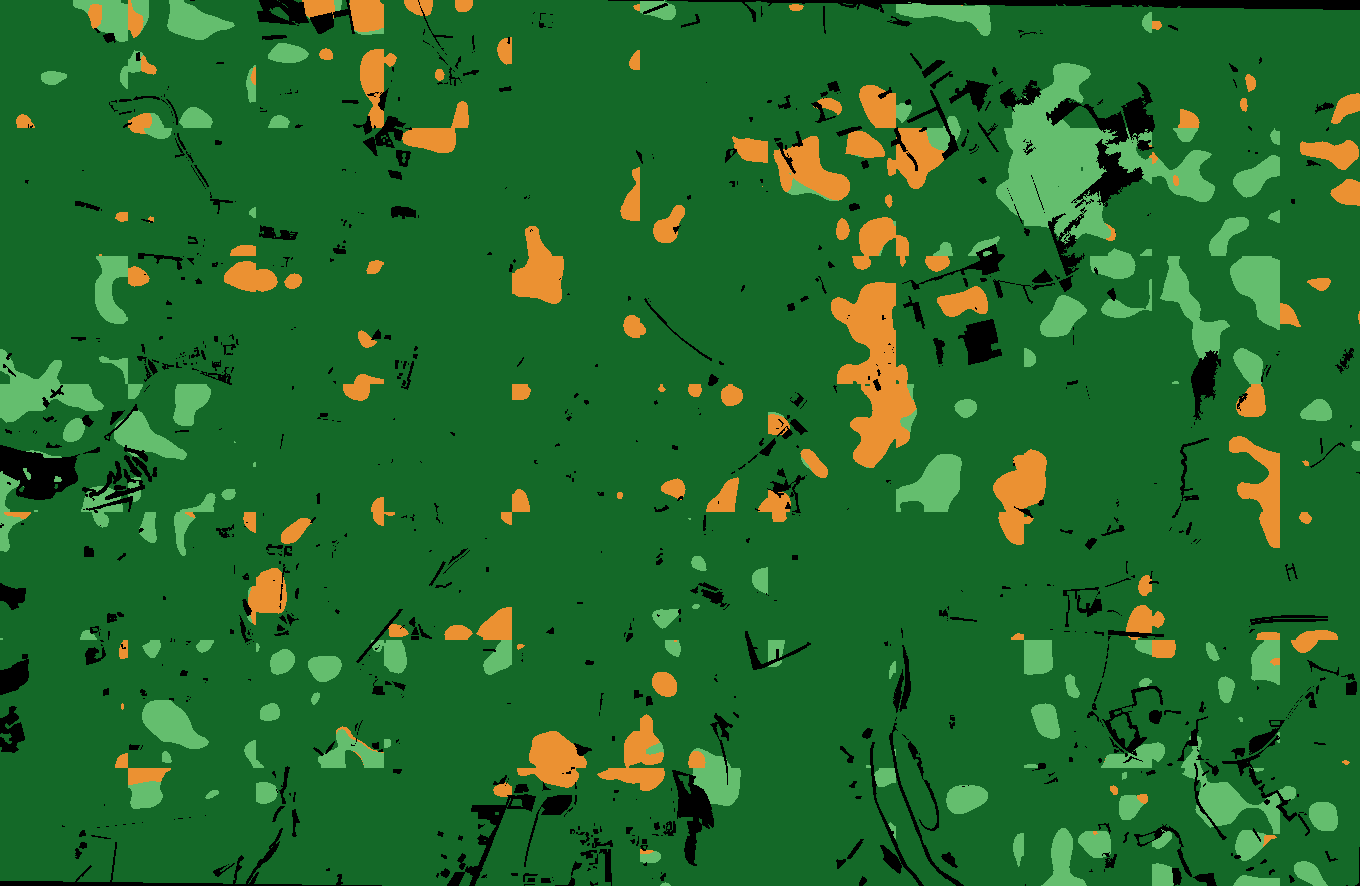} & \includegraphics[width=0.105\linewidth]{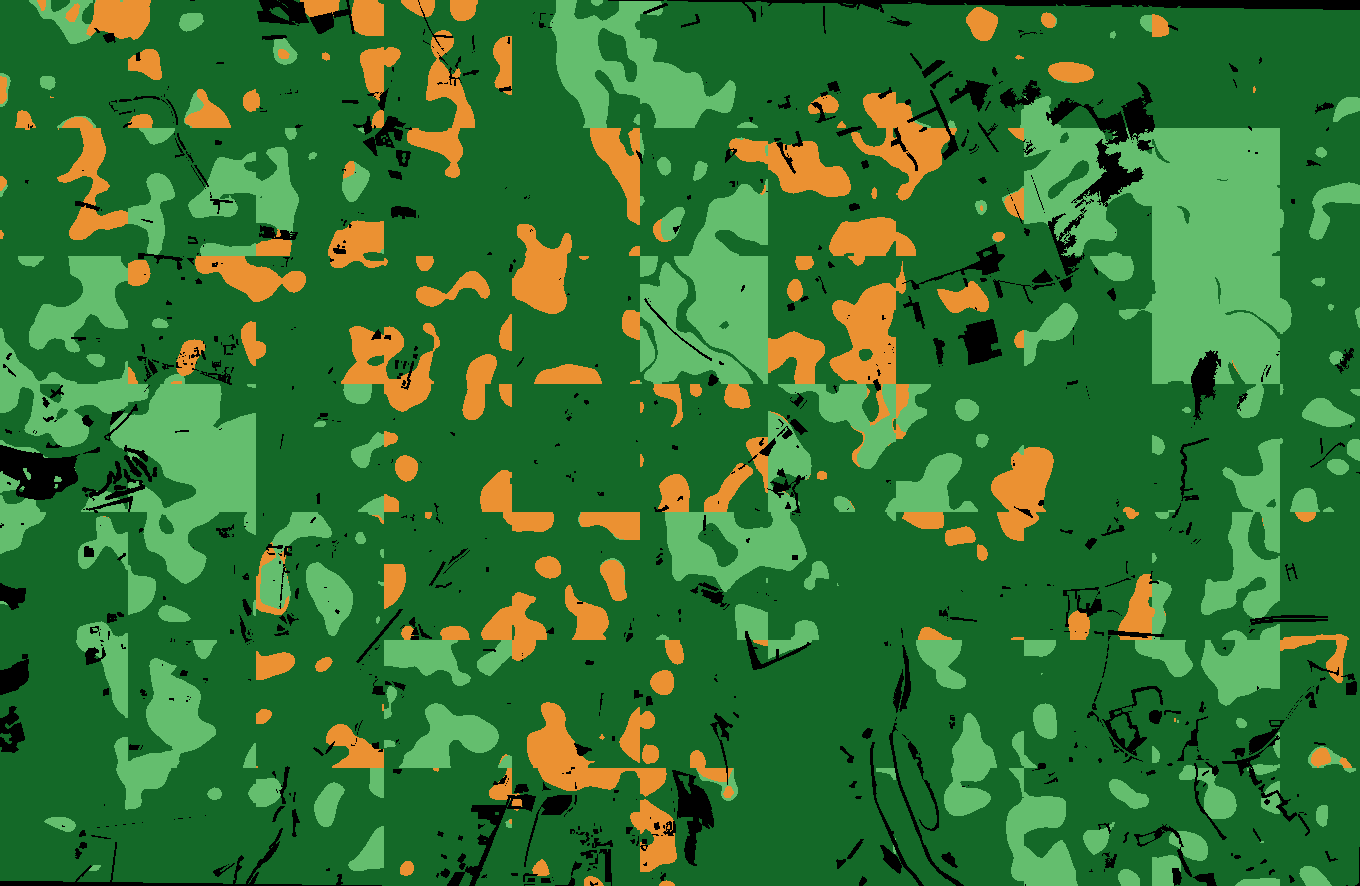} & \includegraphics[width=0.105\linewidth]{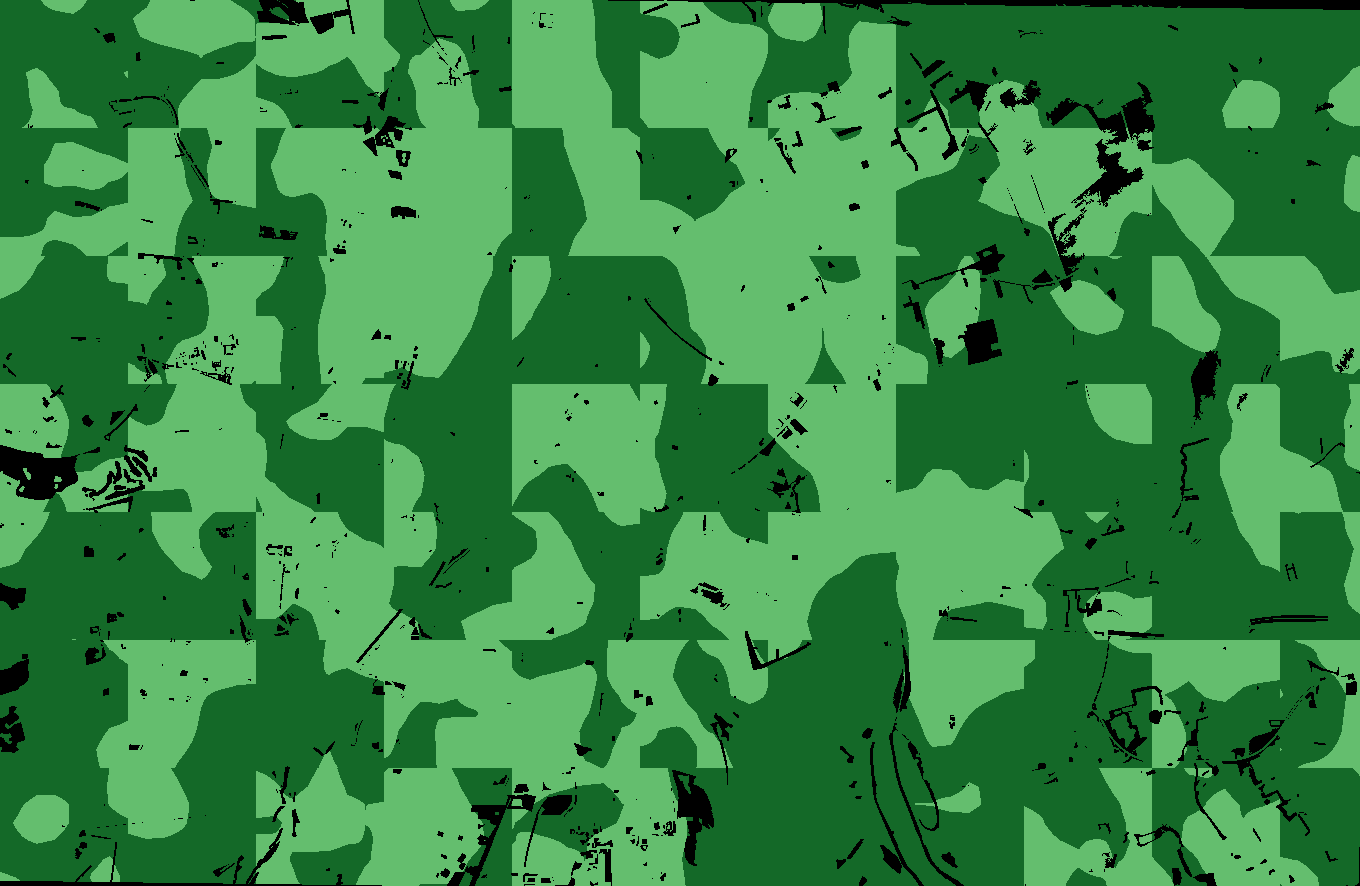} & \includegraphics[width=0.105\linewidth]{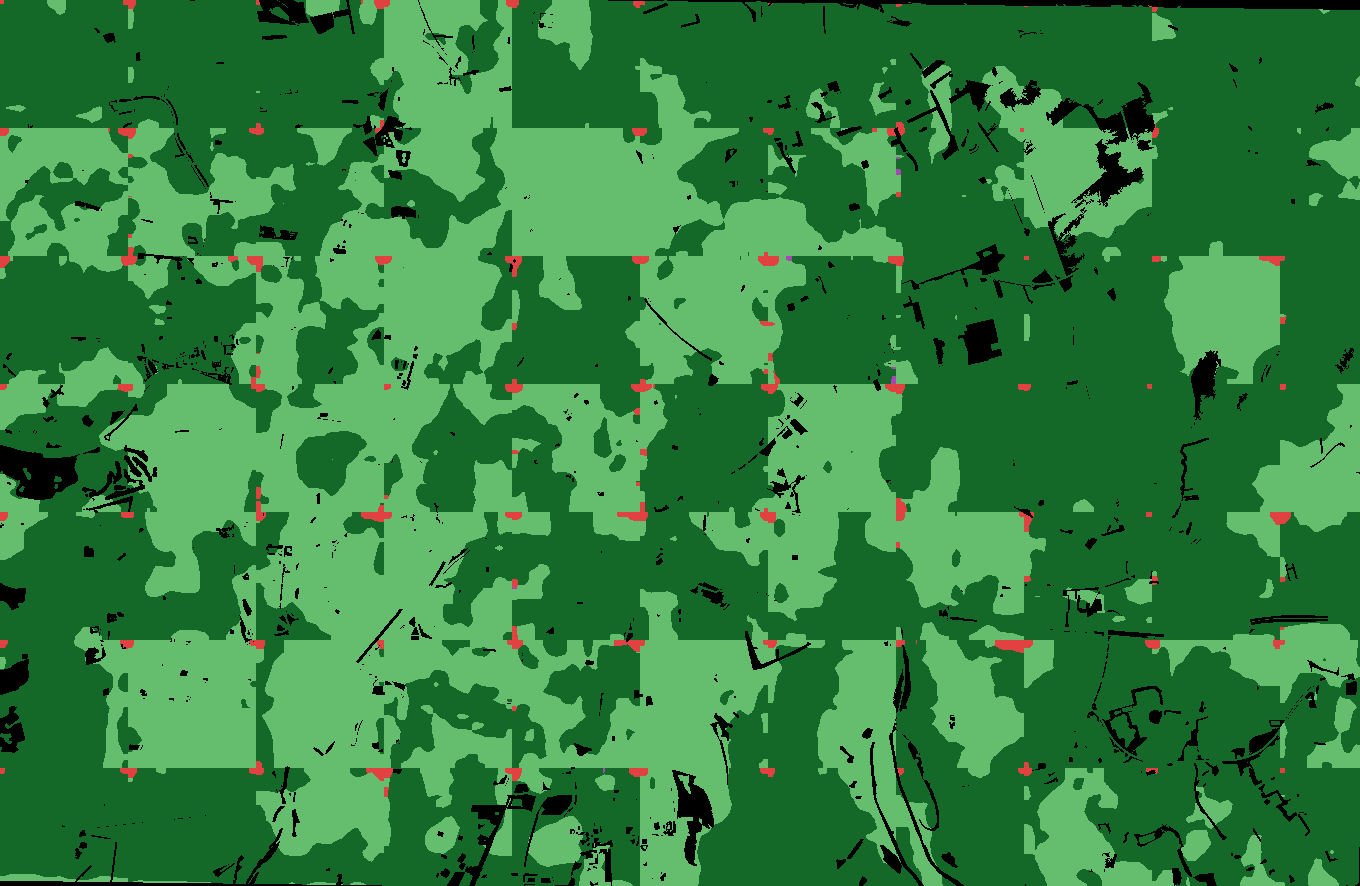} & \includegraphics[width=0.105\linewidth]{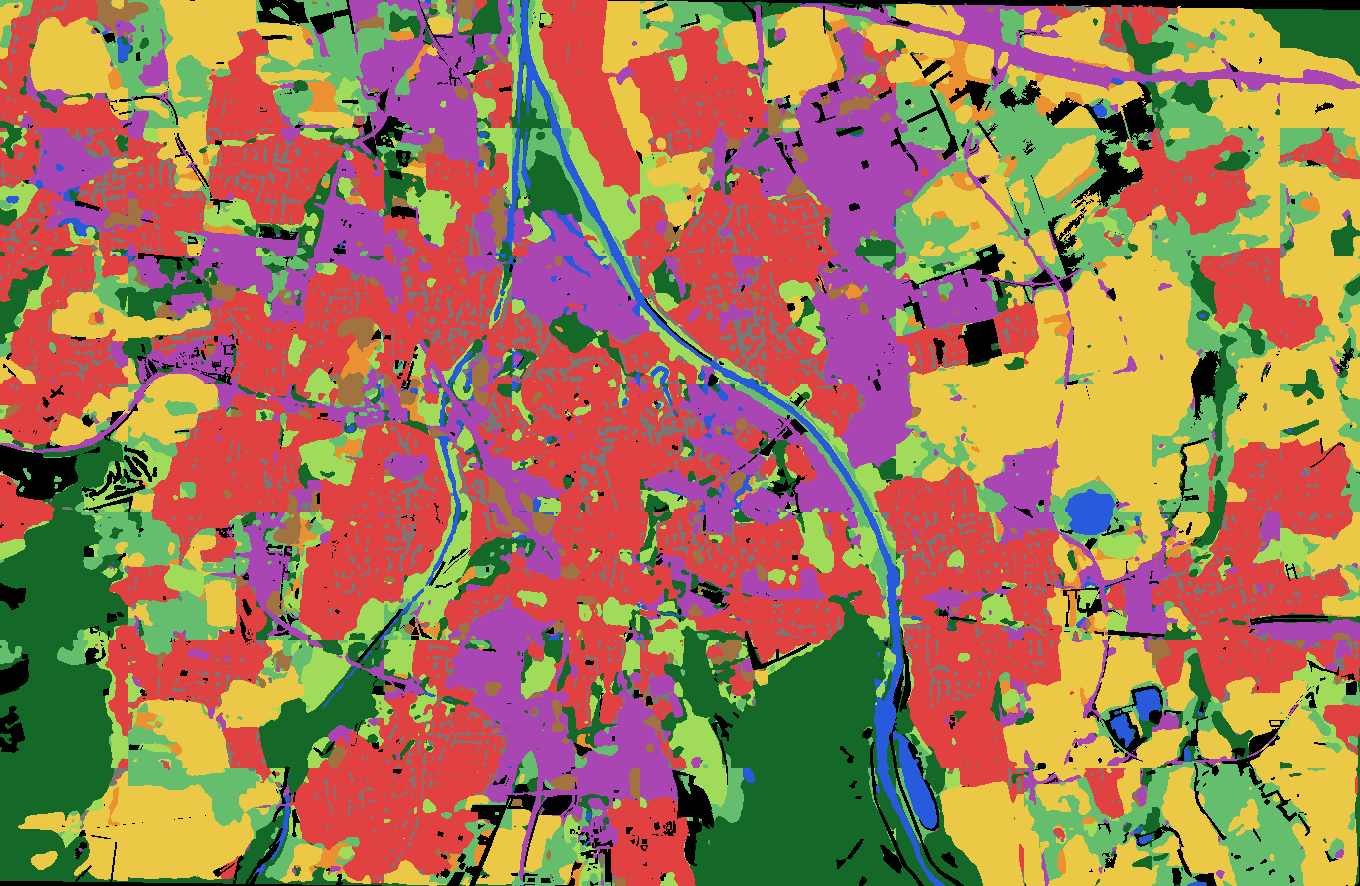}\\[1mm]
\textbf{T2} & \includegraphics[width=0.105\linewidth]{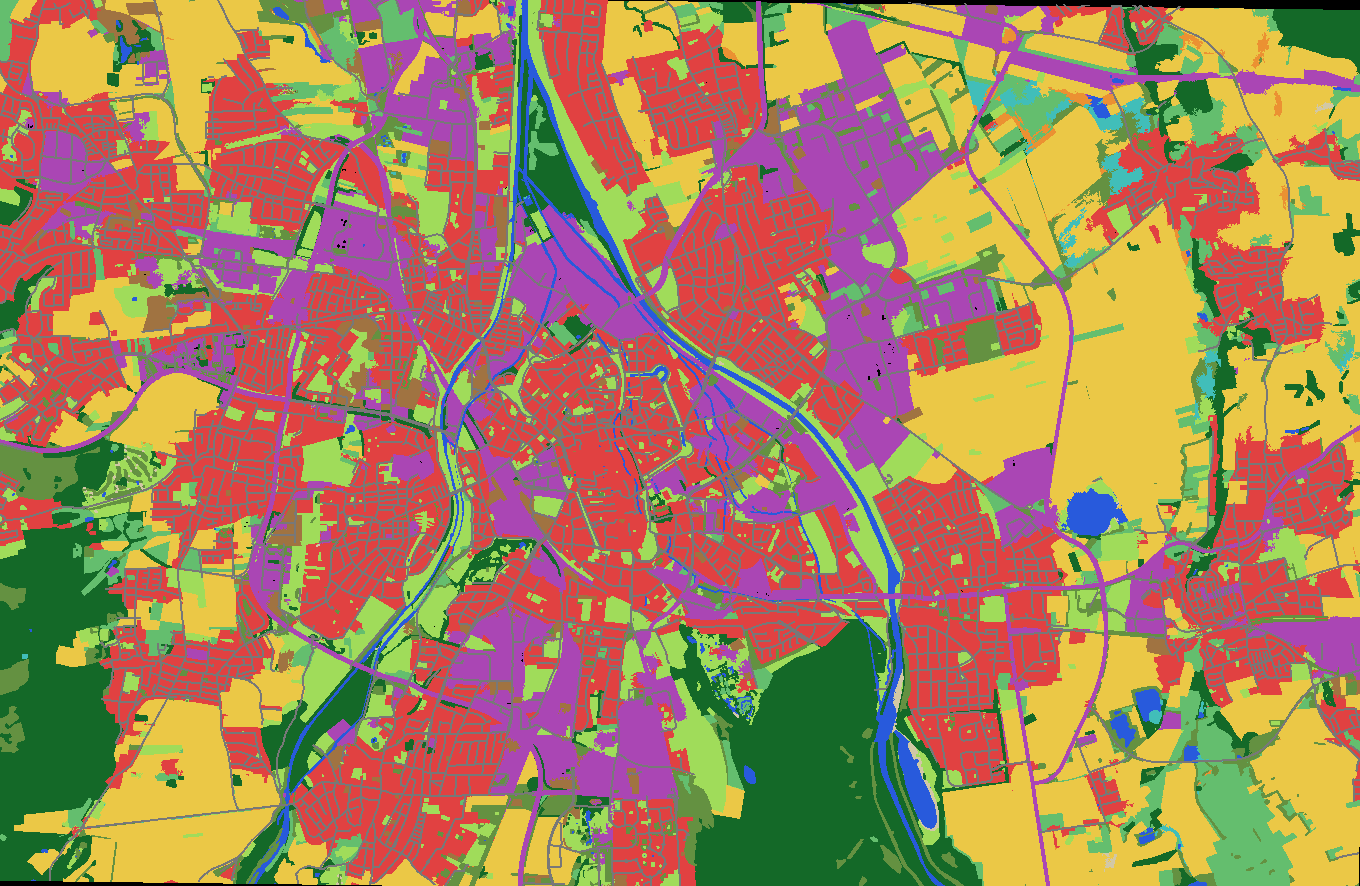} & \includegraphics[width=0.105\linewidth]{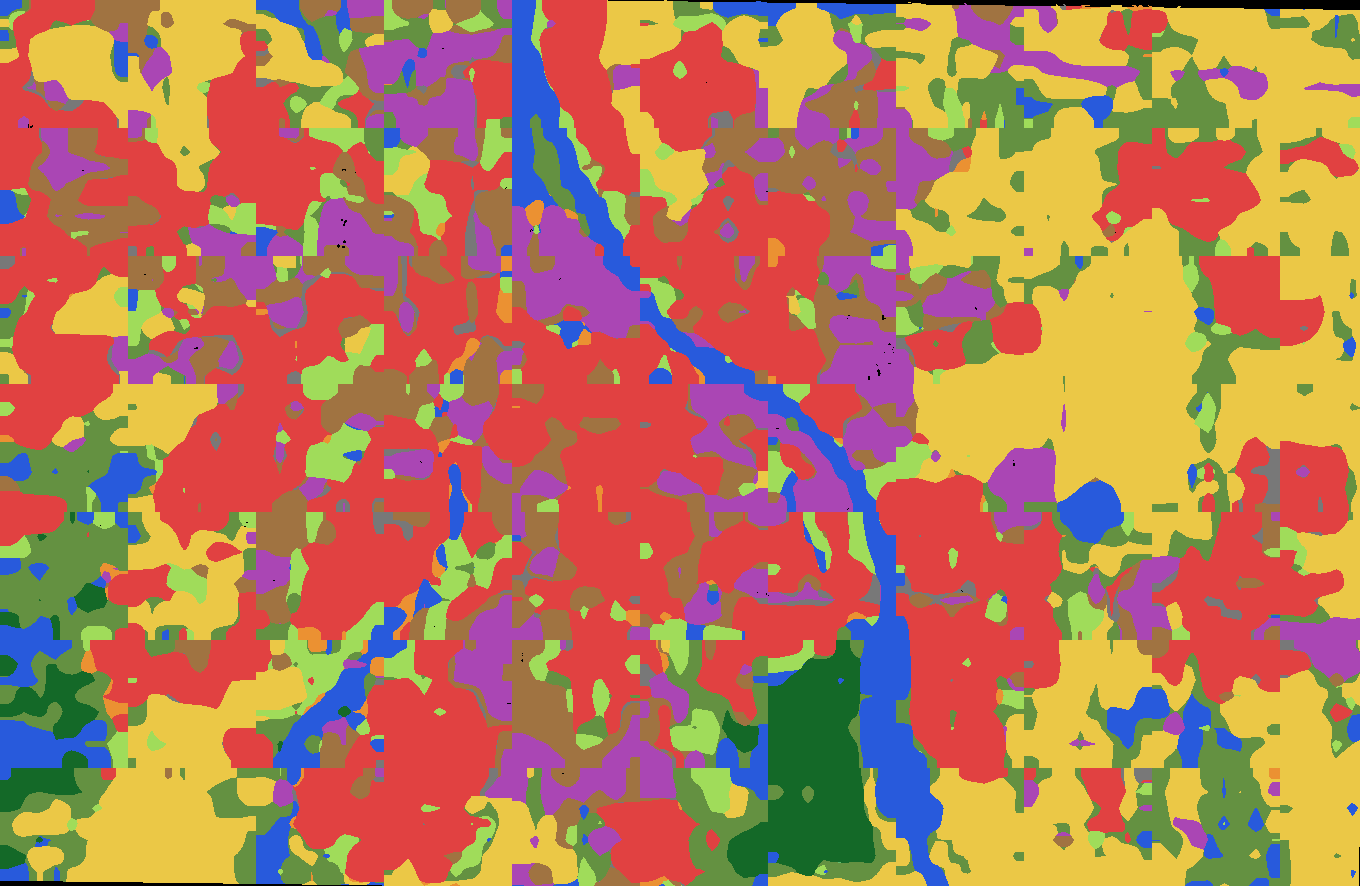} & \includegraphics[width=0.105\linewidth]{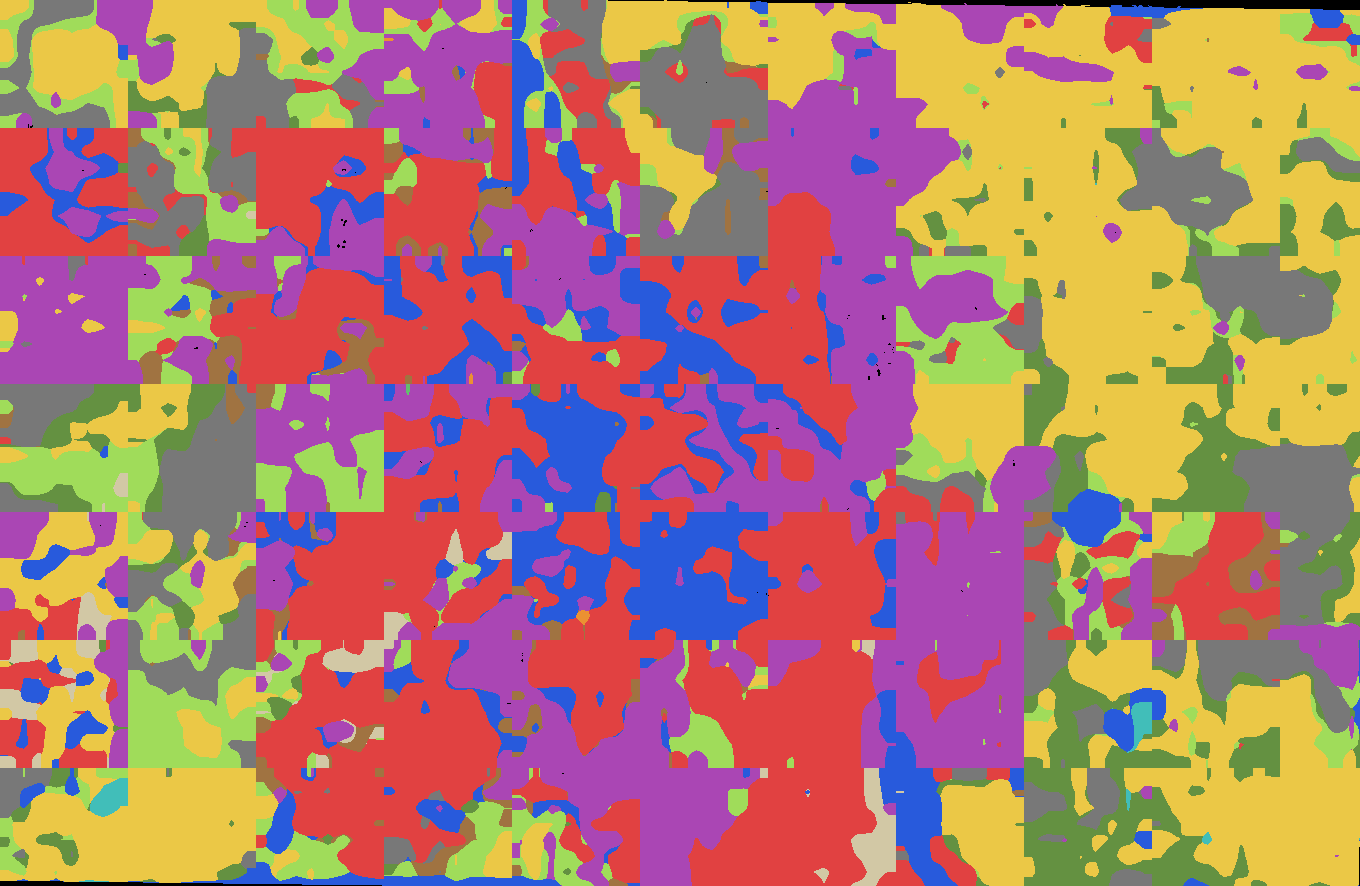} & \includegraphics[width=0.105\linewidth]{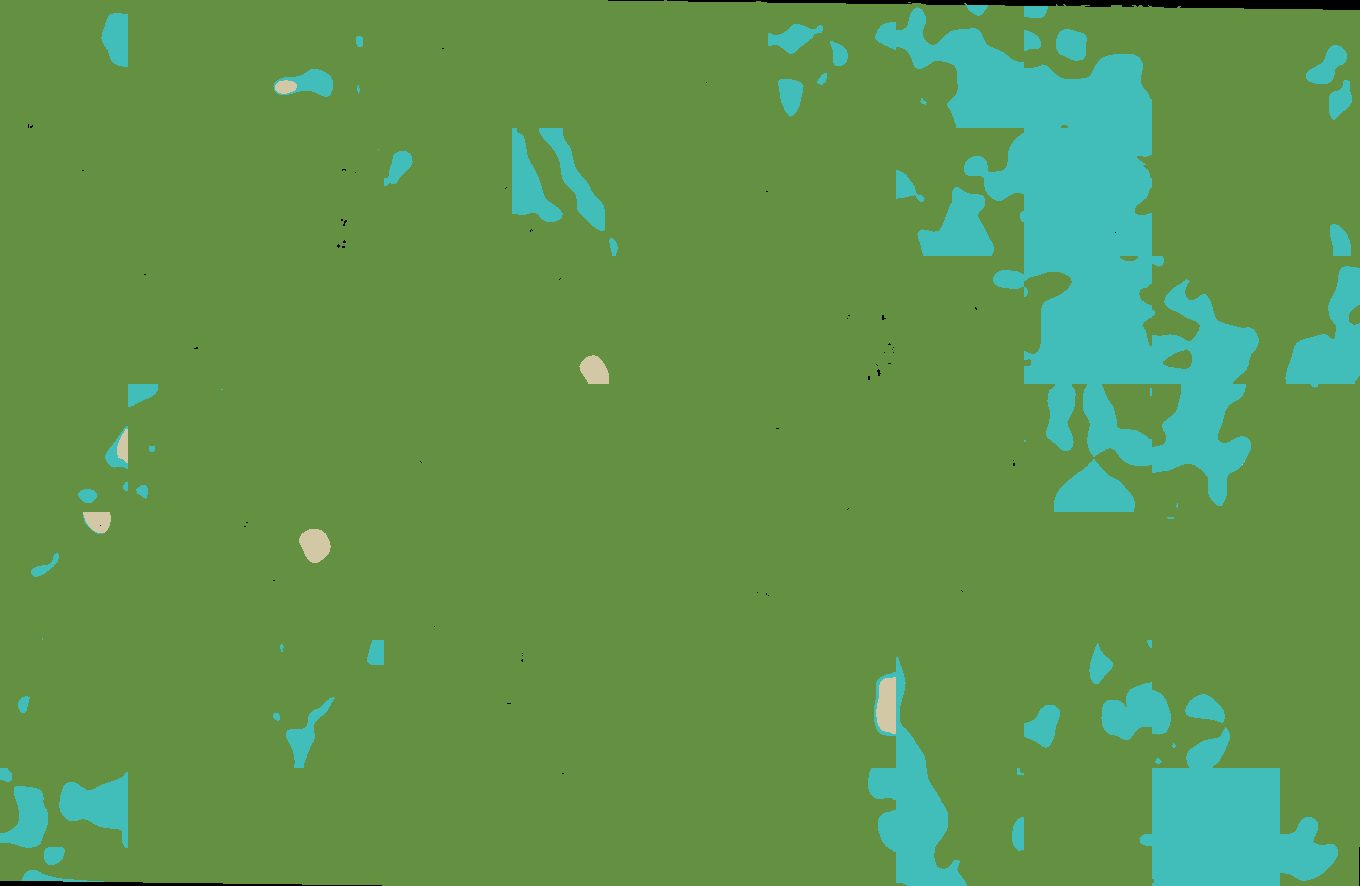} & \includegraphics[width=0.105\linewidth]{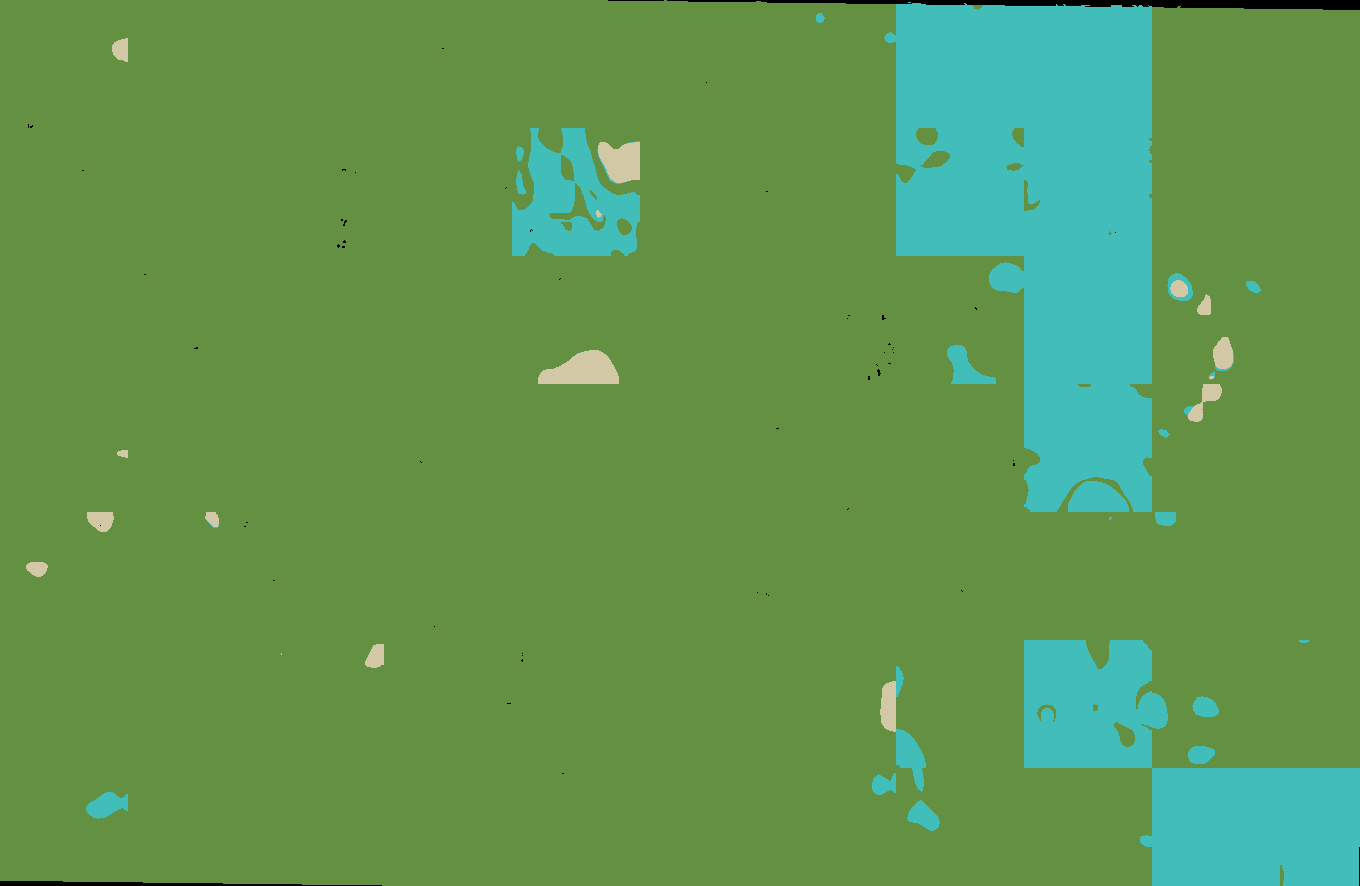} & \includegraphics[width=0.105\linewidth]{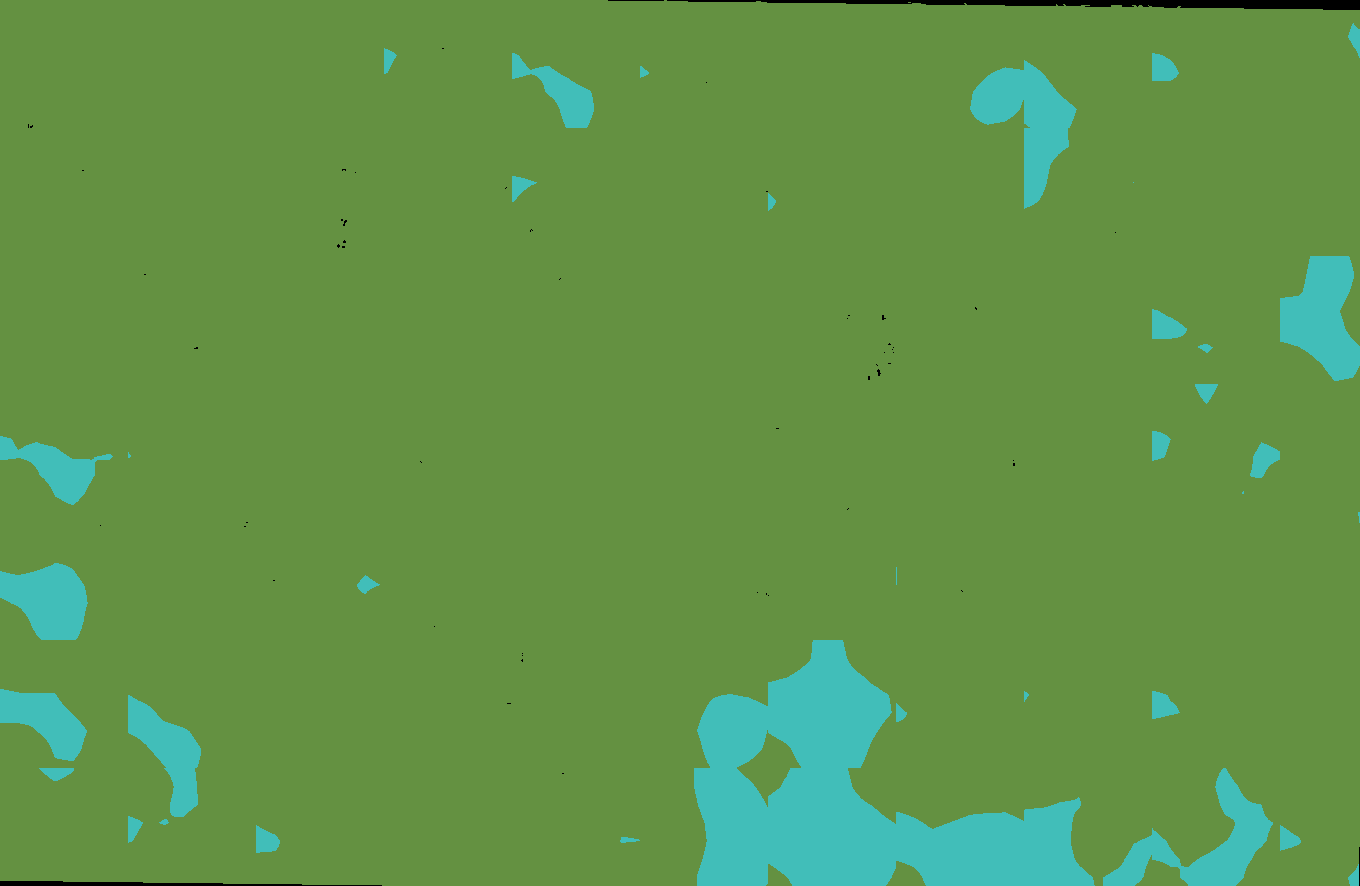} & \includegraphics[width=0.105\linewidth]{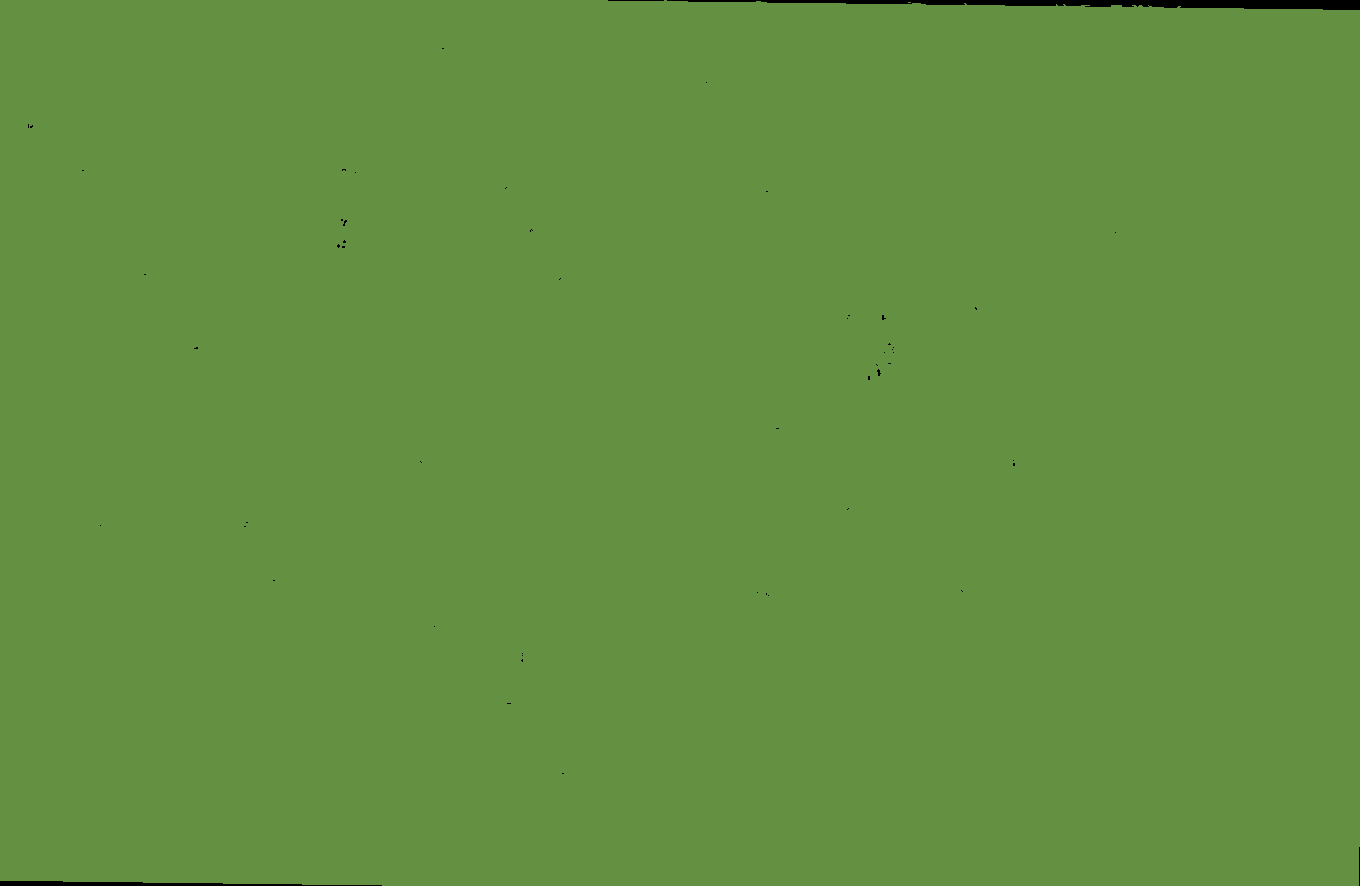} & \includegraphics[width=0.105\linewidth]{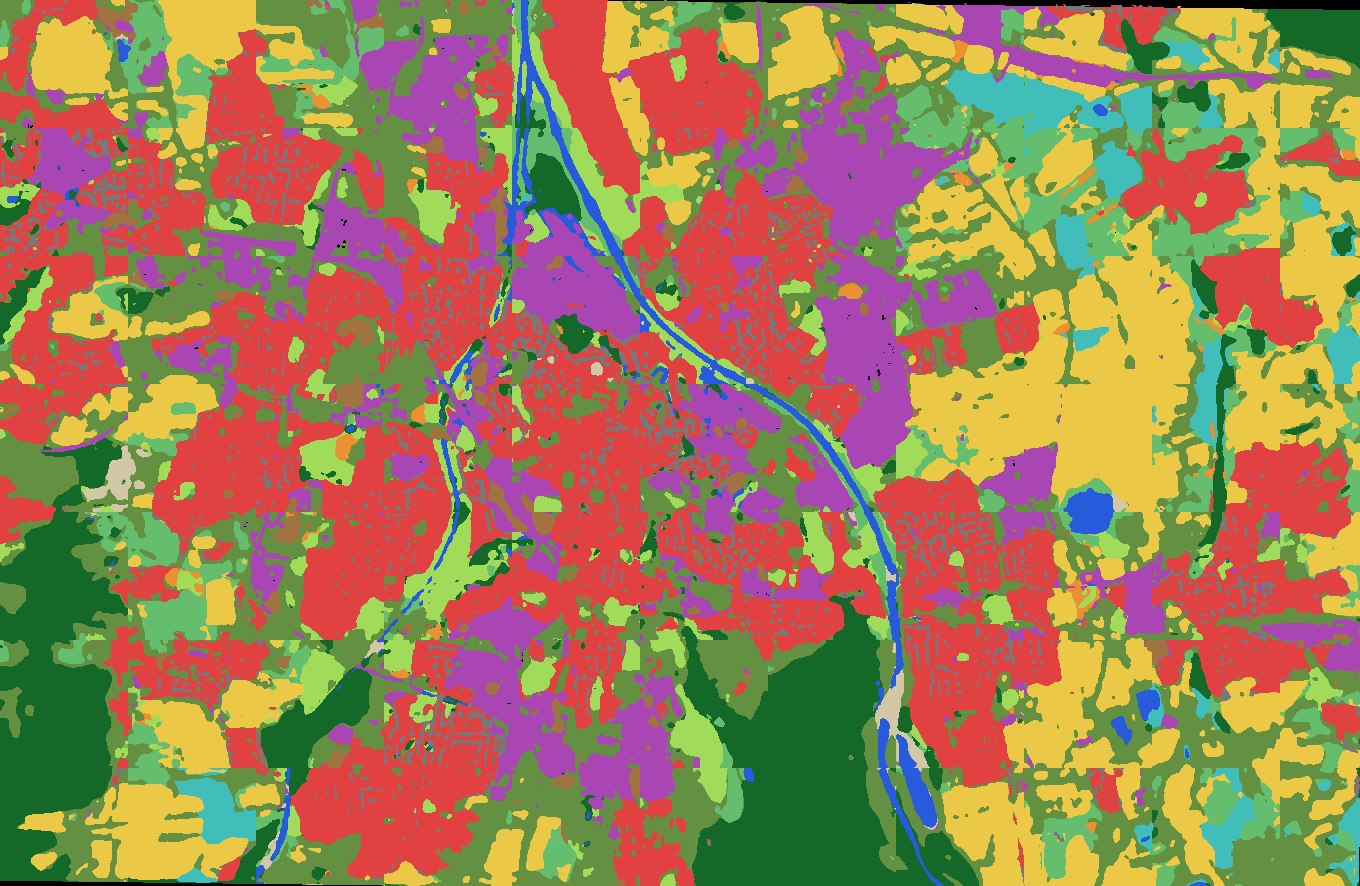}\\[1mm]
\end{tabular*}
\caption{Qualitative comparison across incremental tasks in Augsburg (AUGS2BER). The color legend is provided in Fig.~\ref{fig:ab_berlin_tasks}.}
\label{fig:ab_augsburg_tasks}
\end{figure}

\begin{figure}[!t]
\centering\scriptsize
\setlength{\tabcolsep}{0pt}
\renewcommand{\arraystretch}{1.0}
\begin{tabular*}{\linewidth}{@{\extracolsep{\fill}}l*{8}{c}@{}}
 & \textbf{GT} & \textbf{JASCL} & \textbf{XIL} & \textbf{GeCo} & \textbf{SoMA} & \textbf{DCA} & \textbf{SJT-Net} & \textbf{Ours}\\[1mm]
\textbf{T0} & \includegraphics[width=0.105\linewidth]{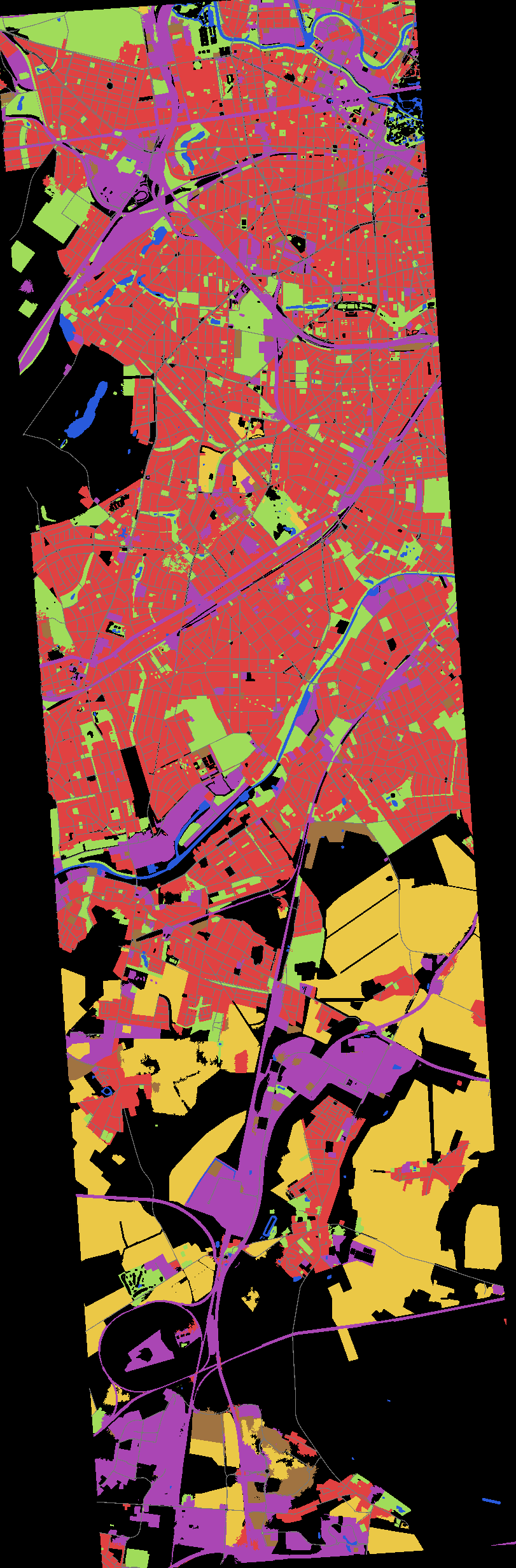} & \includegraphics[width=0.105\linewidth]{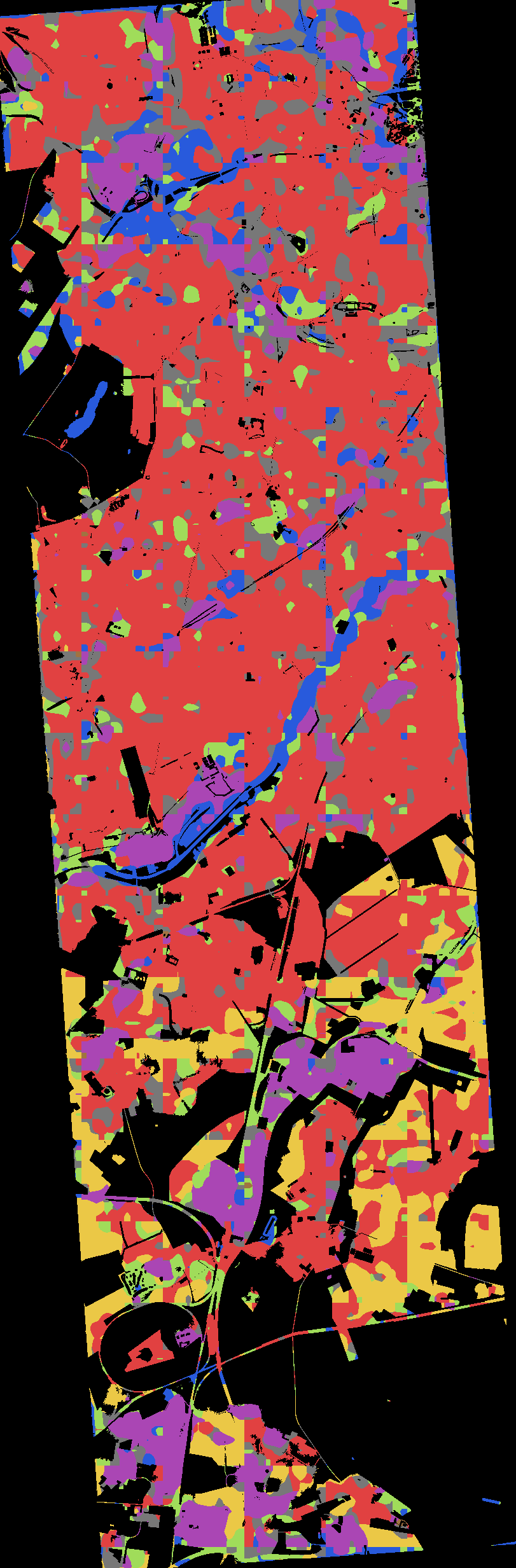} & \includegraphics[width=0.105\linewidth]{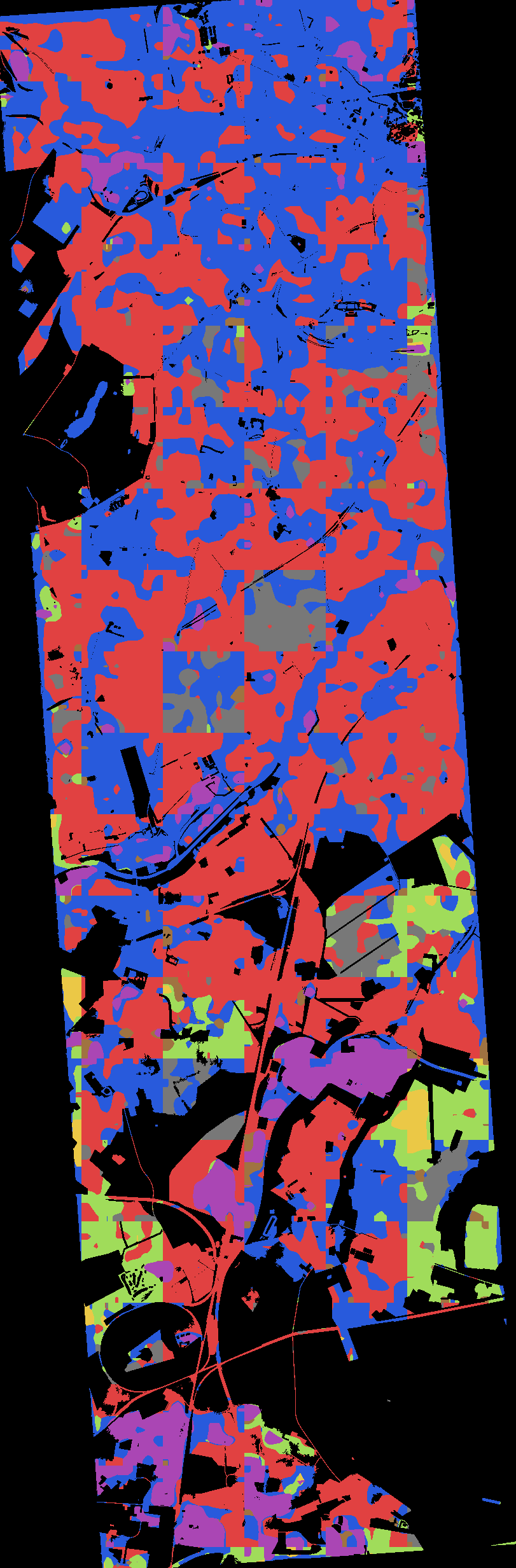} & \includegraphics[width=0.105\linewidth]{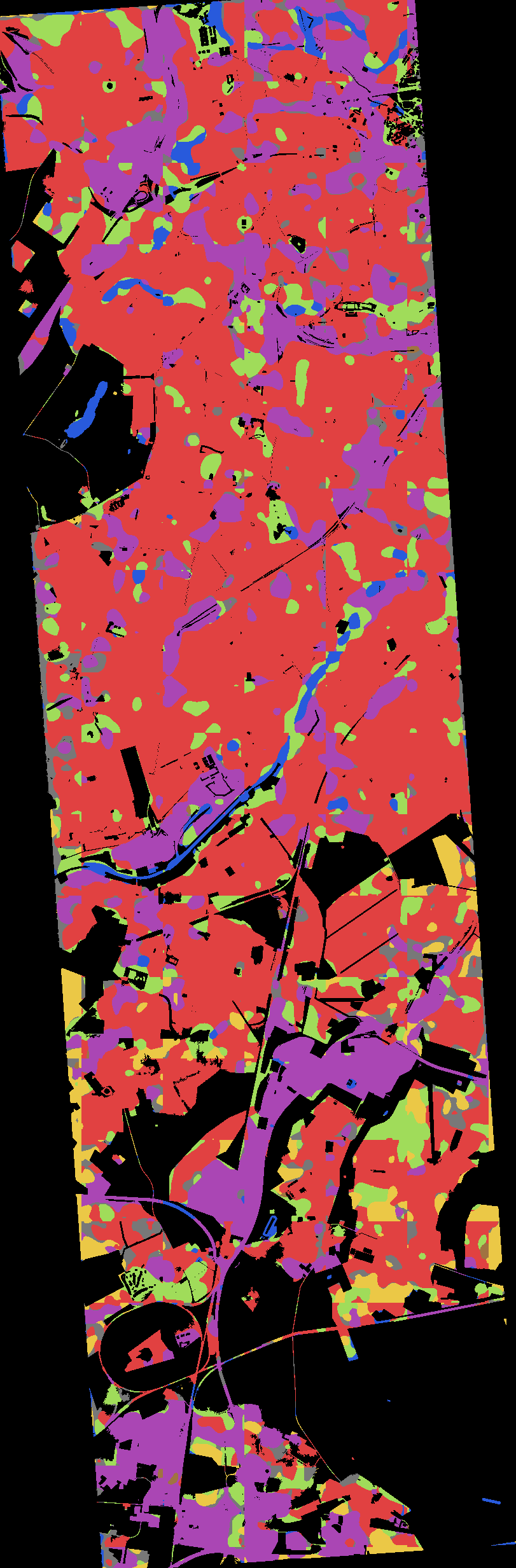} & \includegraphics[width=0.105\linewidth]{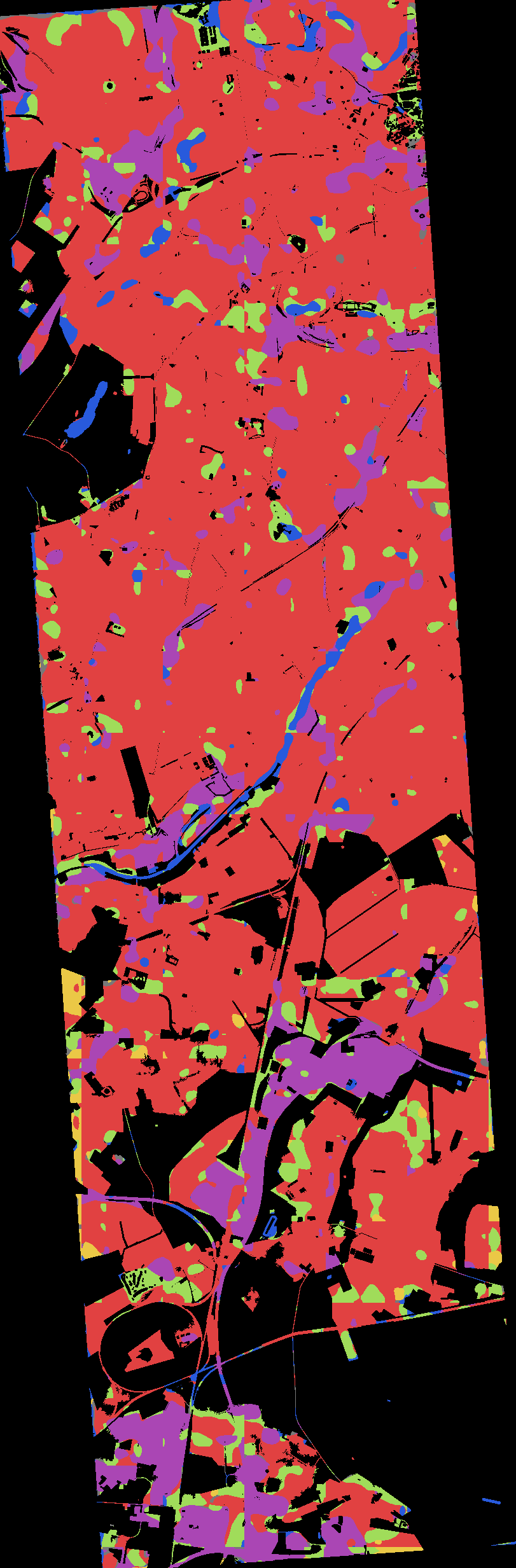} & \includegraphics[width=0.105\linewidth]{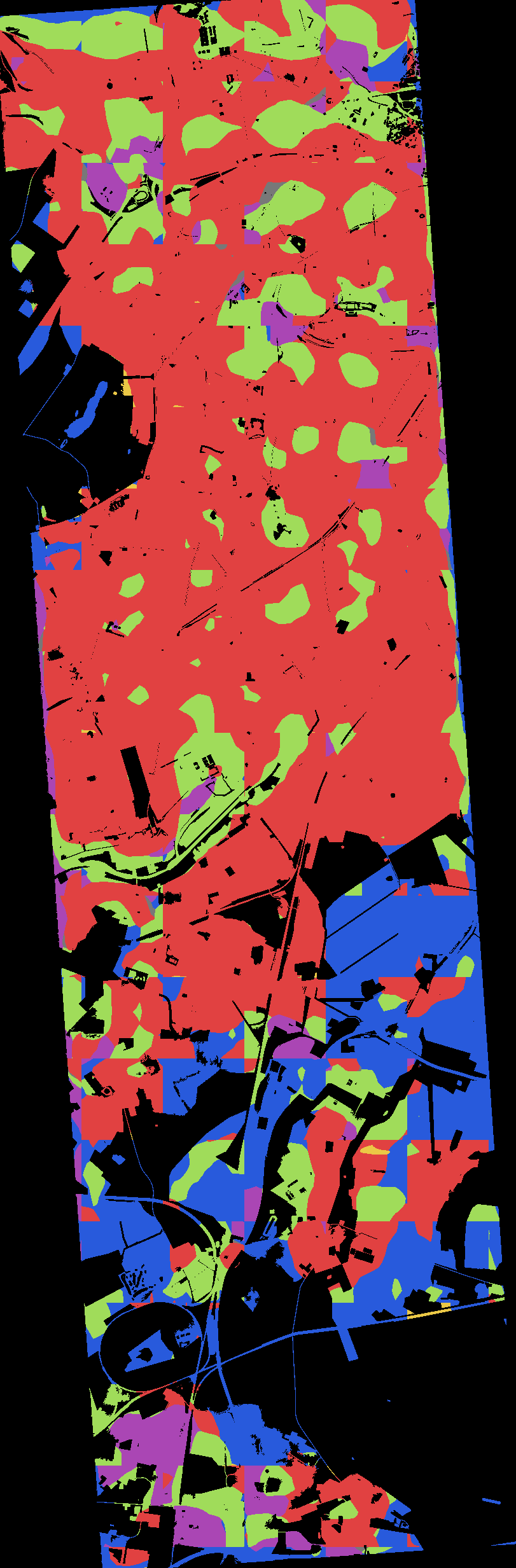} & \includegraphics[width=0.105\linewidth]{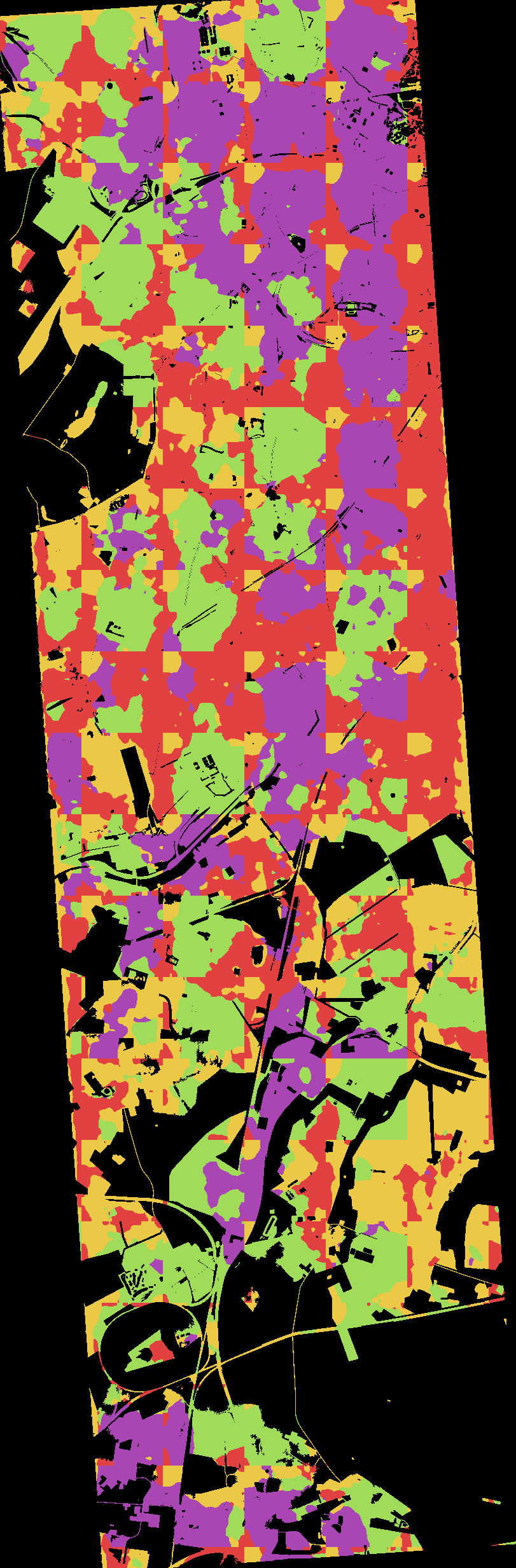} & \includegraphics[width=0.105\linewidth]{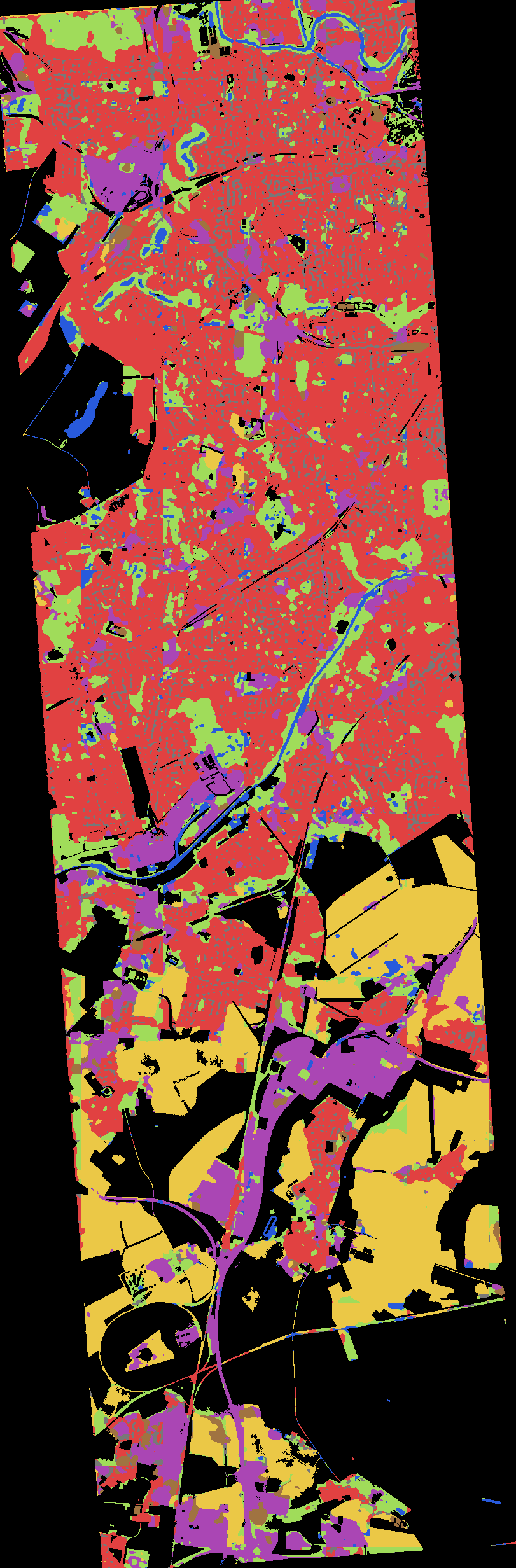}\\[1mm]
\textbf{T1} & \includegraphics[width=0.105\linewidth]{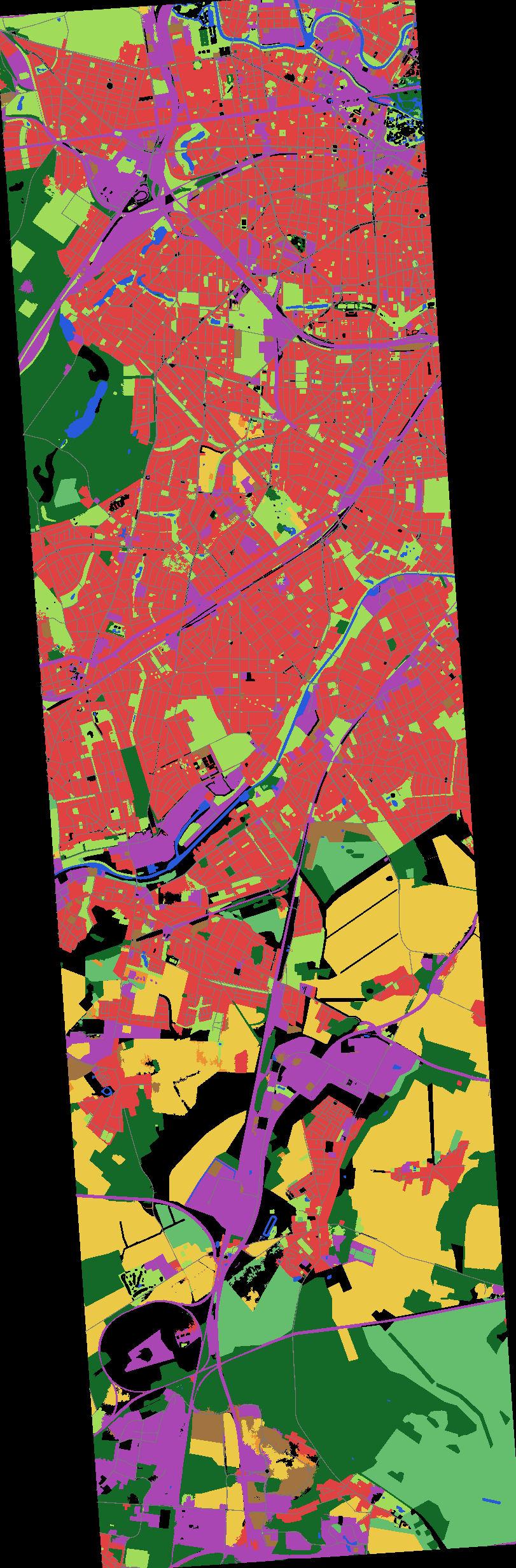} & \includegraphics[width=0.105\linewidth]{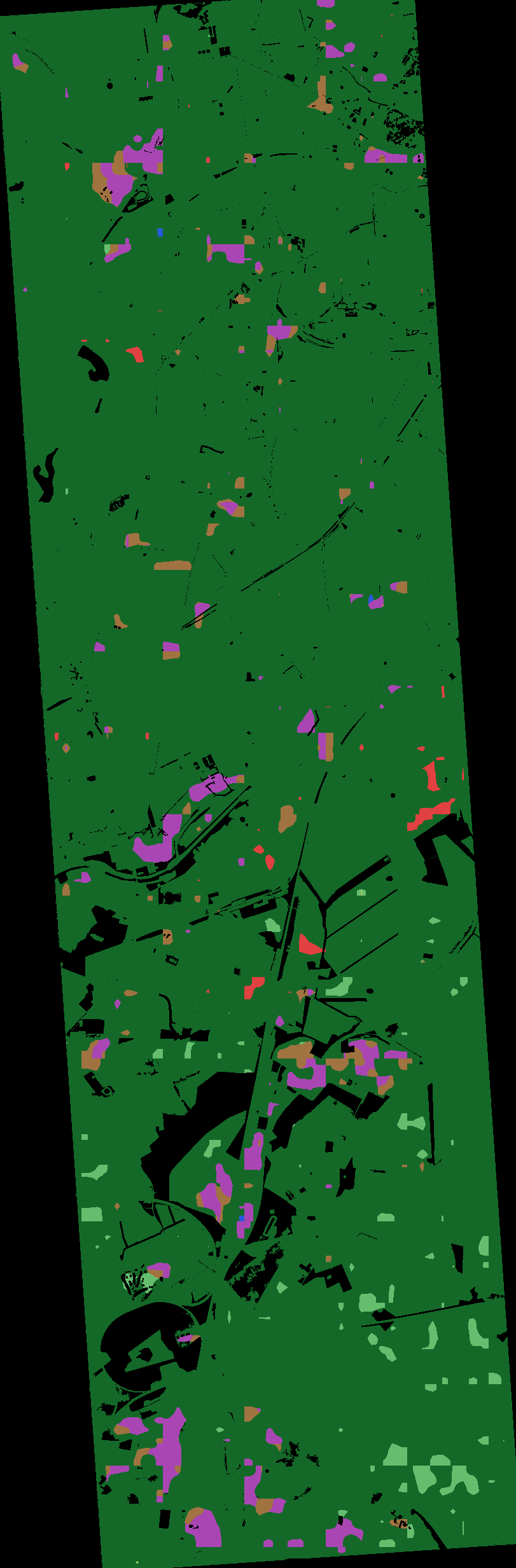} & \includegraphics[width=0.105\linewidth]{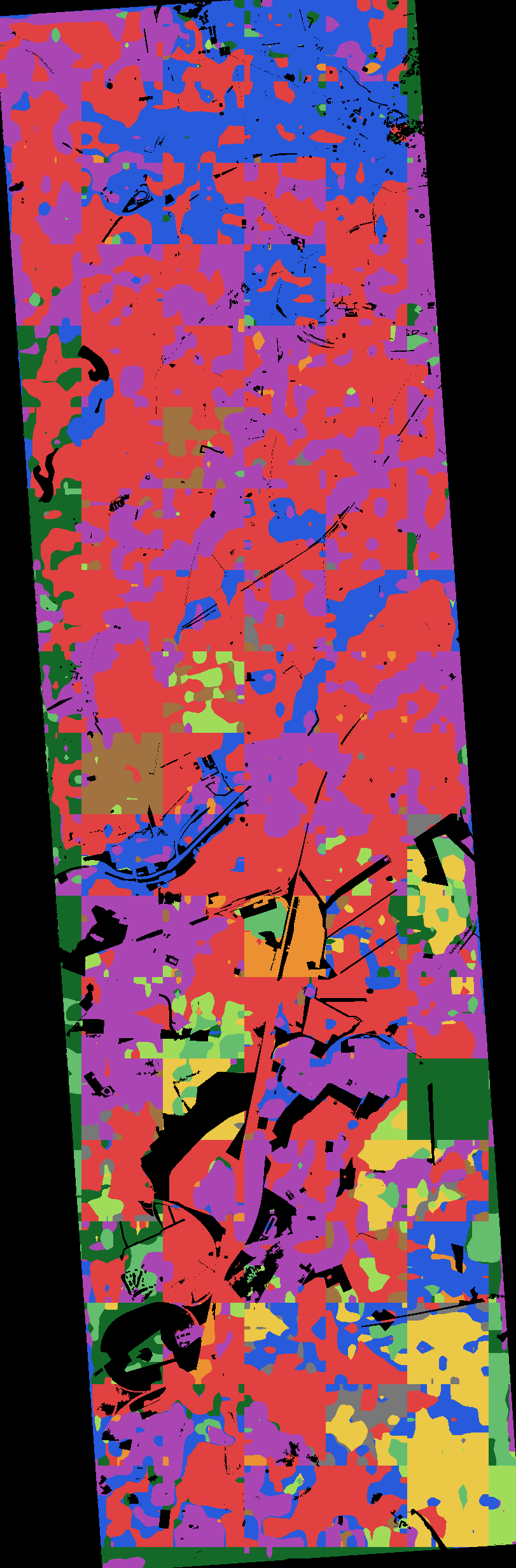} & \includegraphics[width=0.105\linewidth]{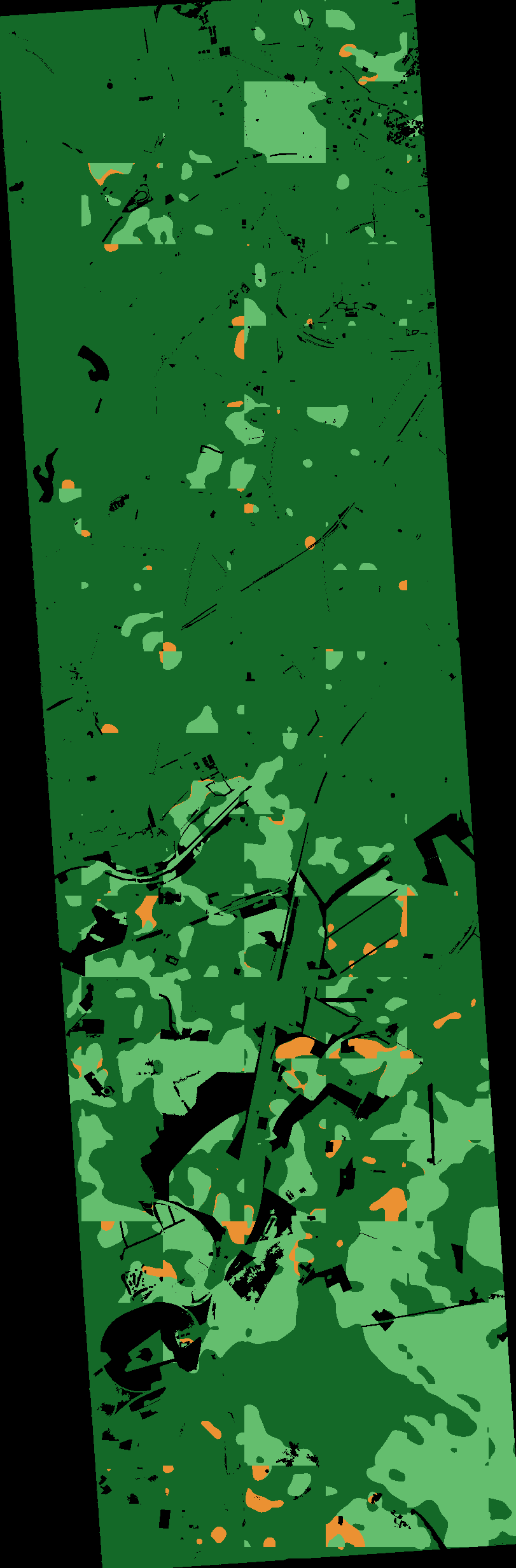} & \includegraphics[width=0.105\linewidth]{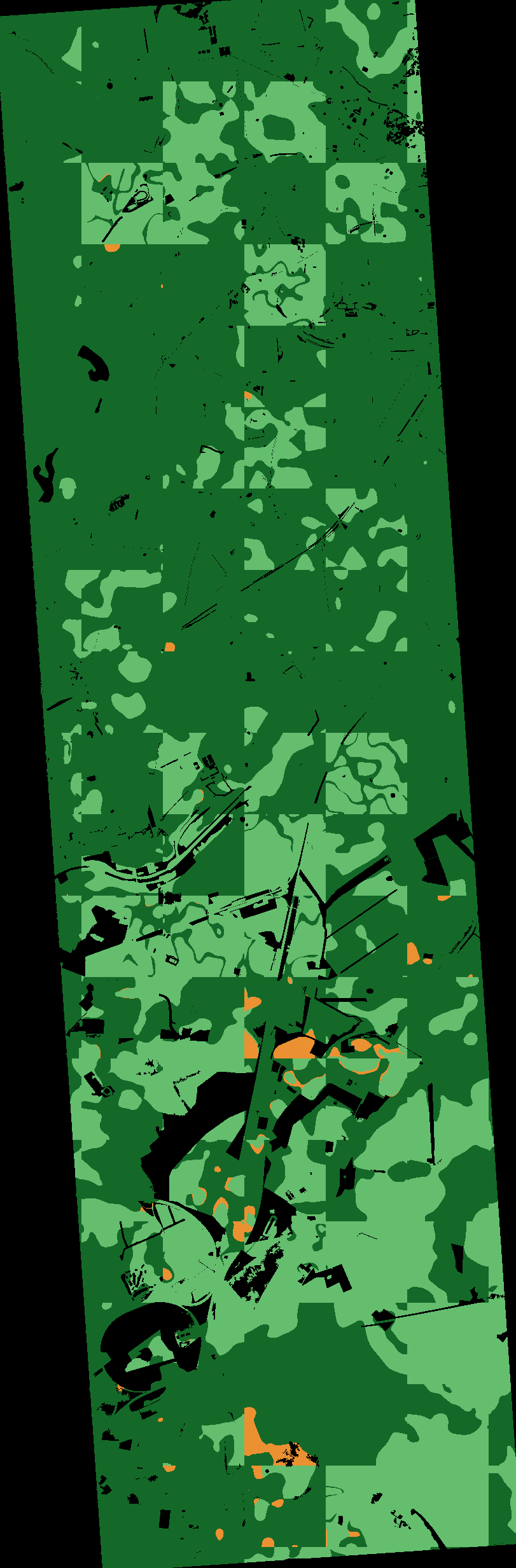} & \includegraphics[width=0.105\linewidth]{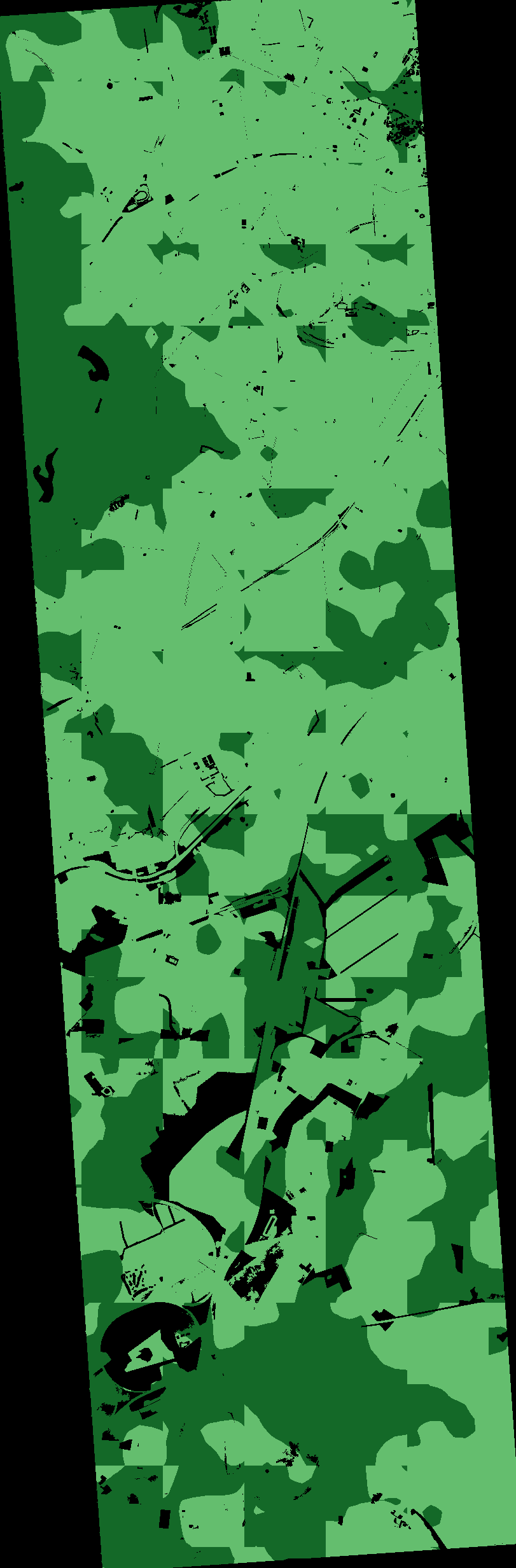} & \includegraphics[width=0.105\linewidth]{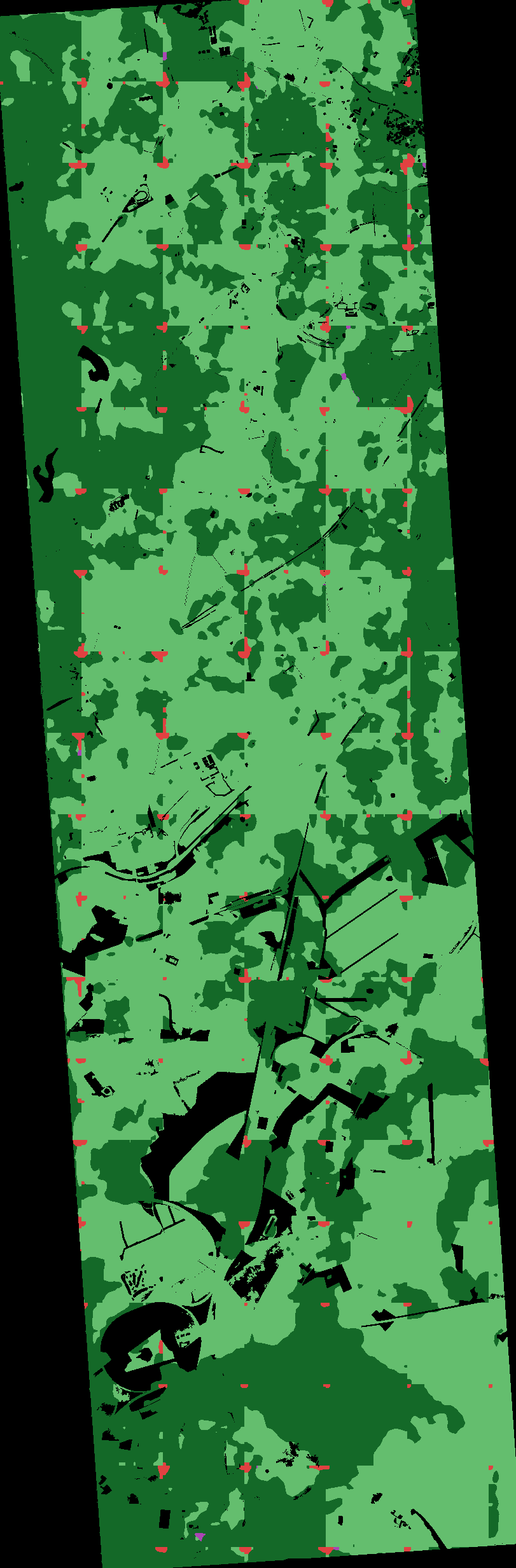} & \includegraphics[width=0.105\linewidth]{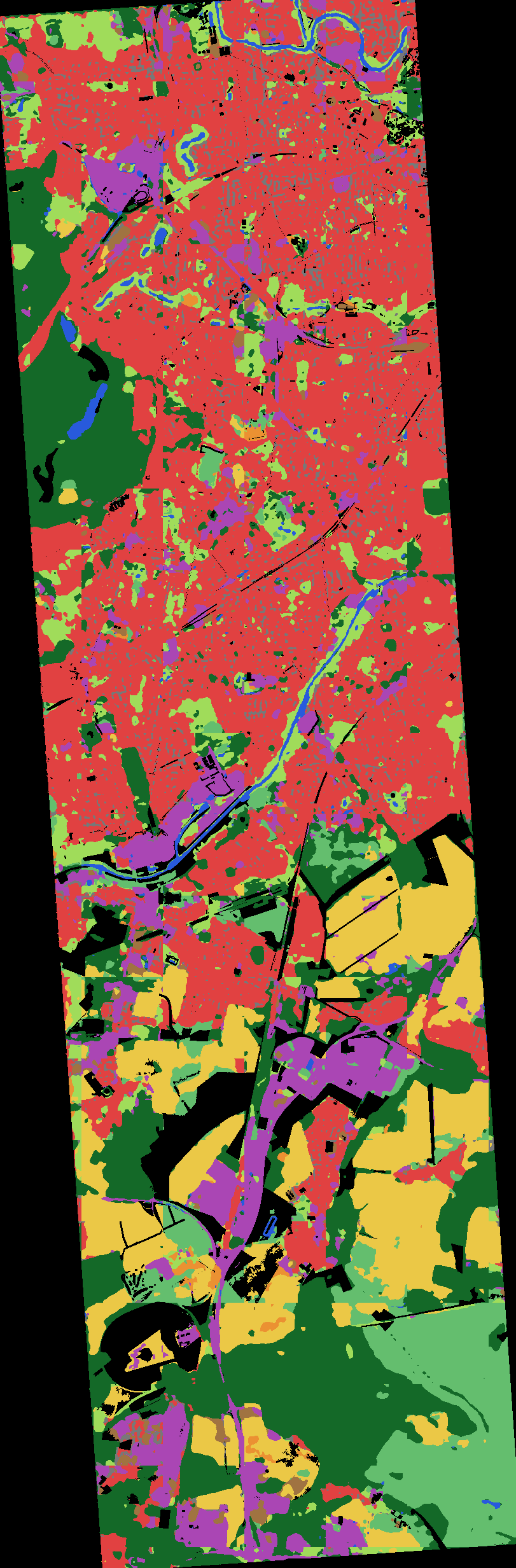}\\[1mm]
\textbf{T2} & \includegraphics[width=0.105\linewidth]{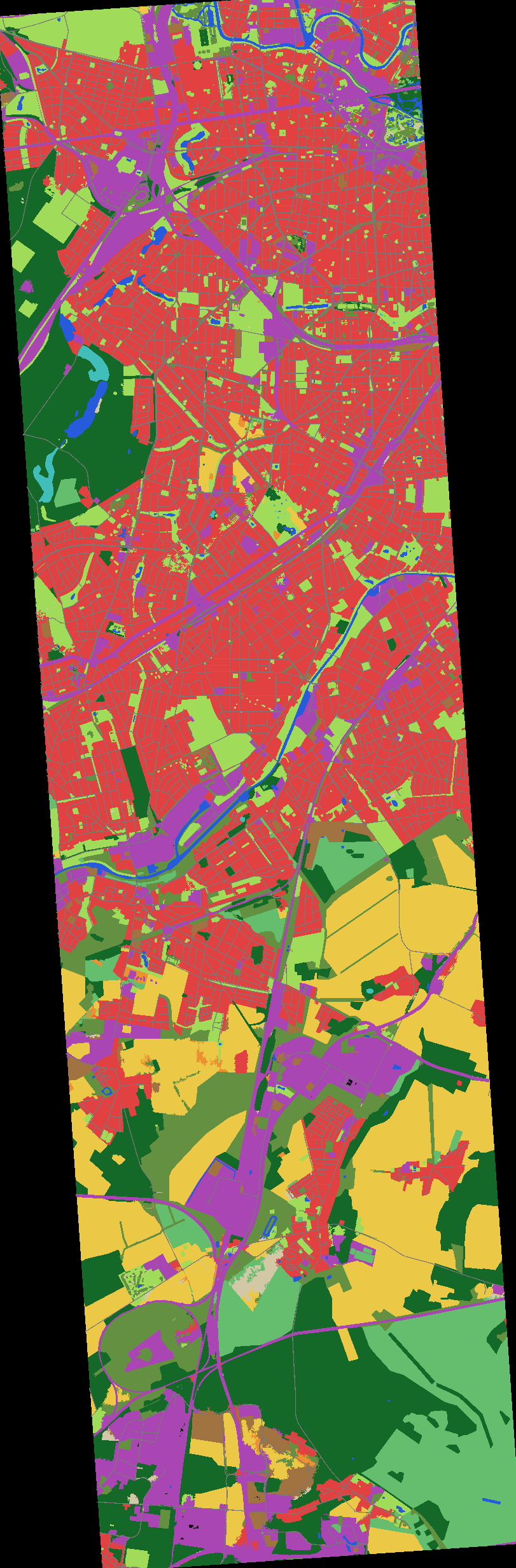} & \includegraphics[width=0.105\linewidth]{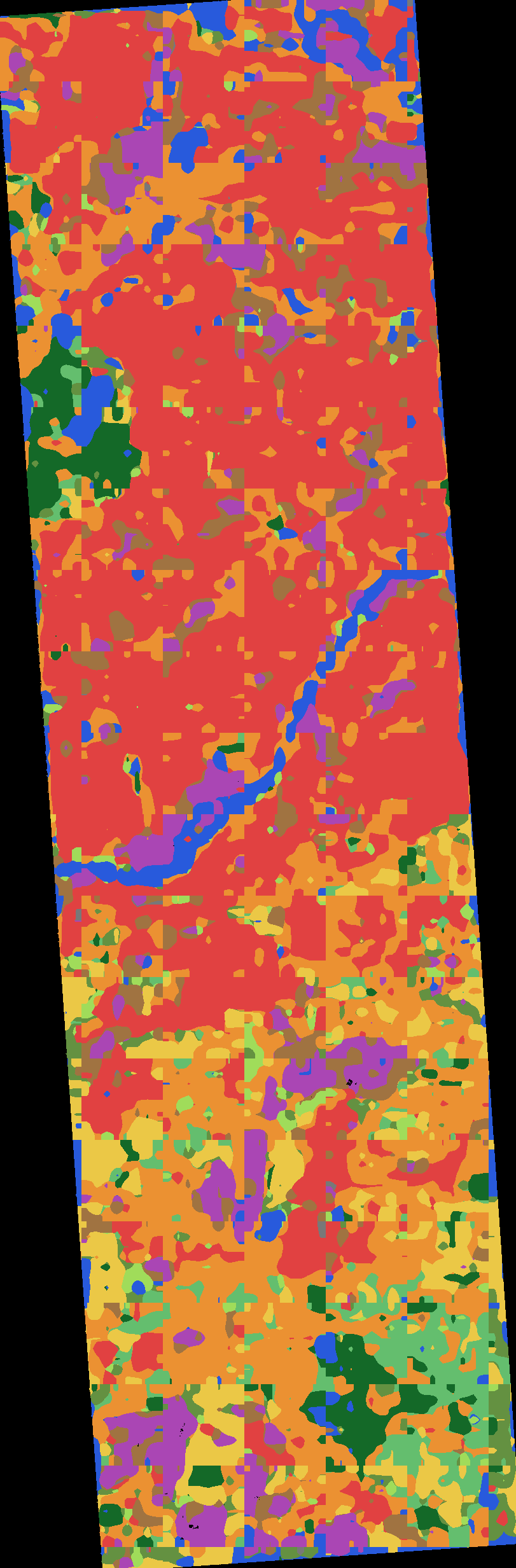} & \includegraphics[width=0.105\linewidth]{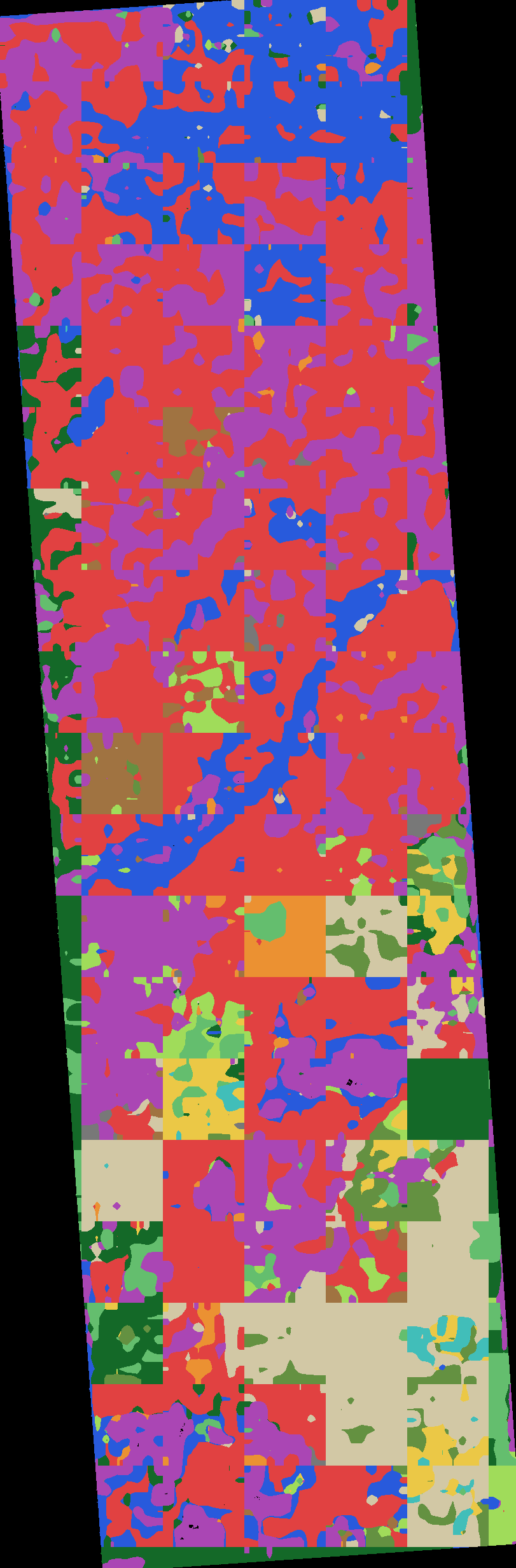} & \includegraphics[width=0.105\linewidth]{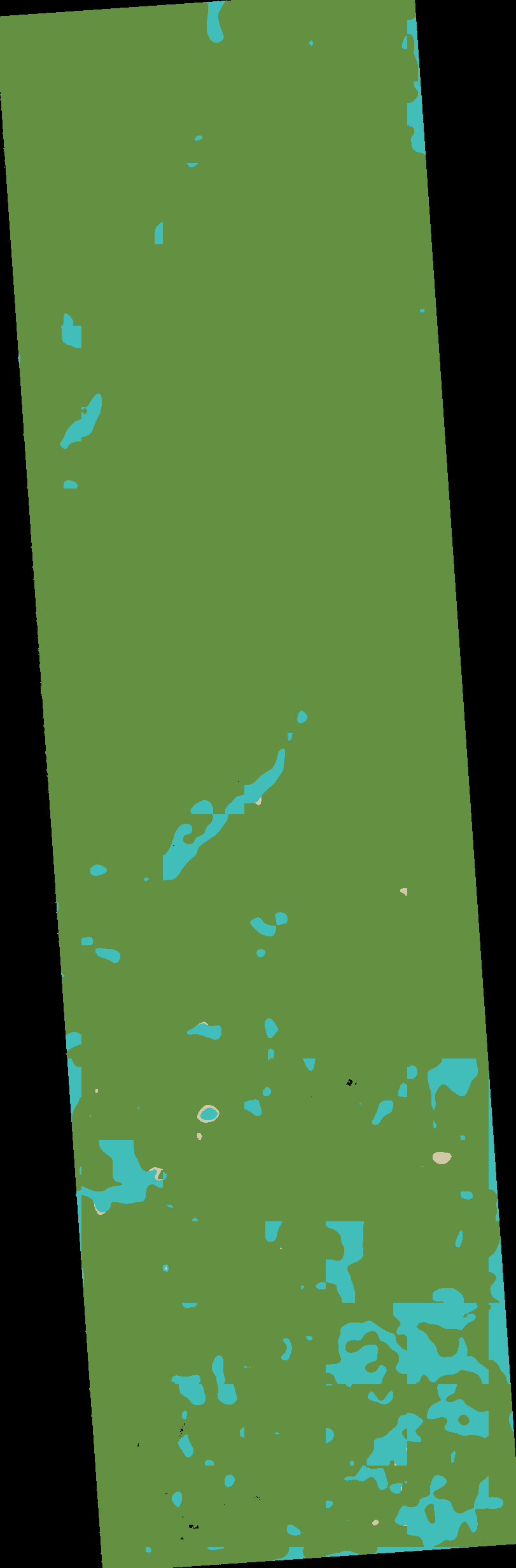} & \includegraphics[width=0.105\linewidth]{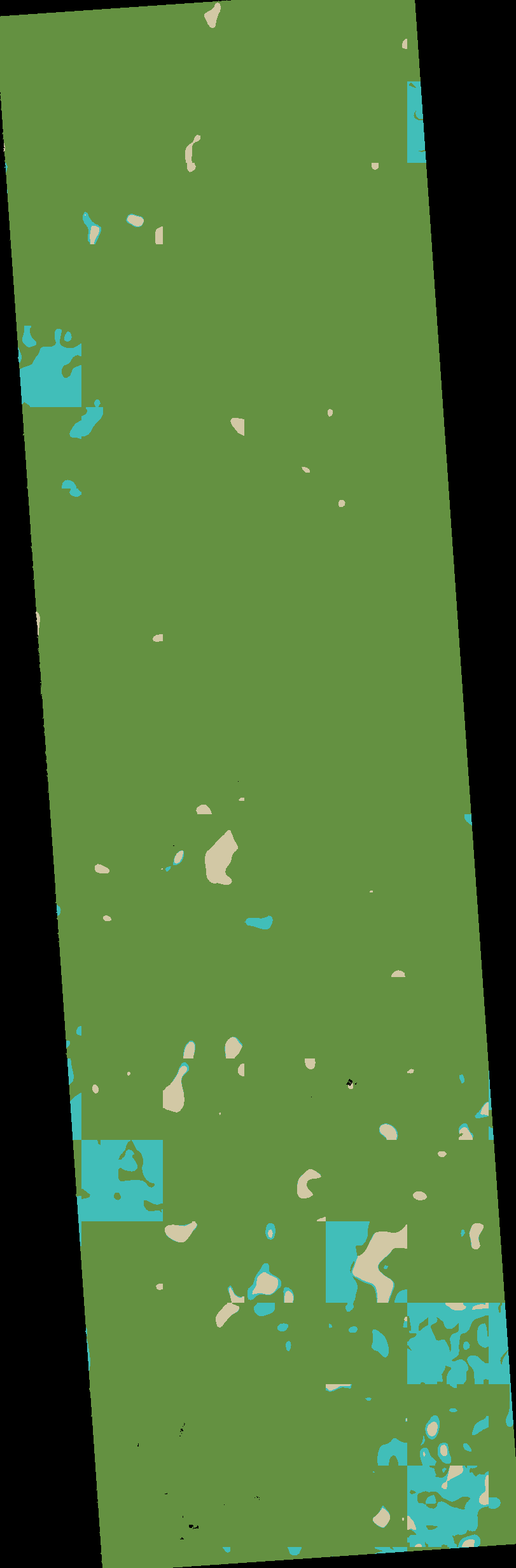} & \includegraphics[width=0.105\linewidth]{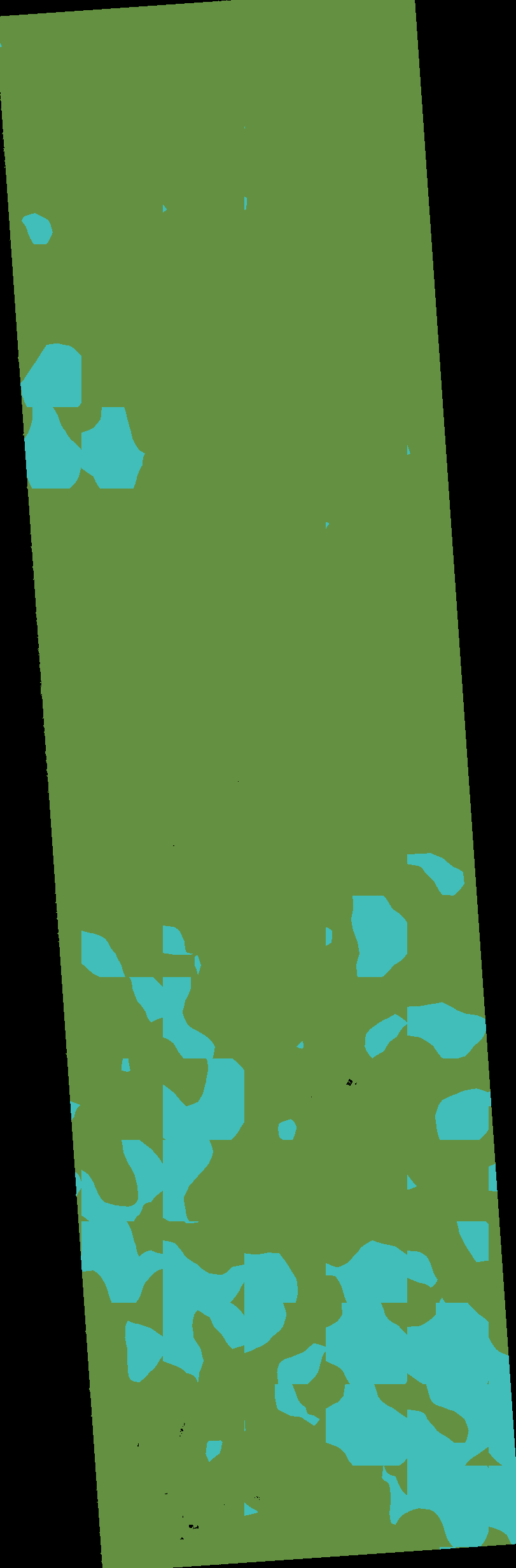} & \includegraphics[width=0.105\linewidth]{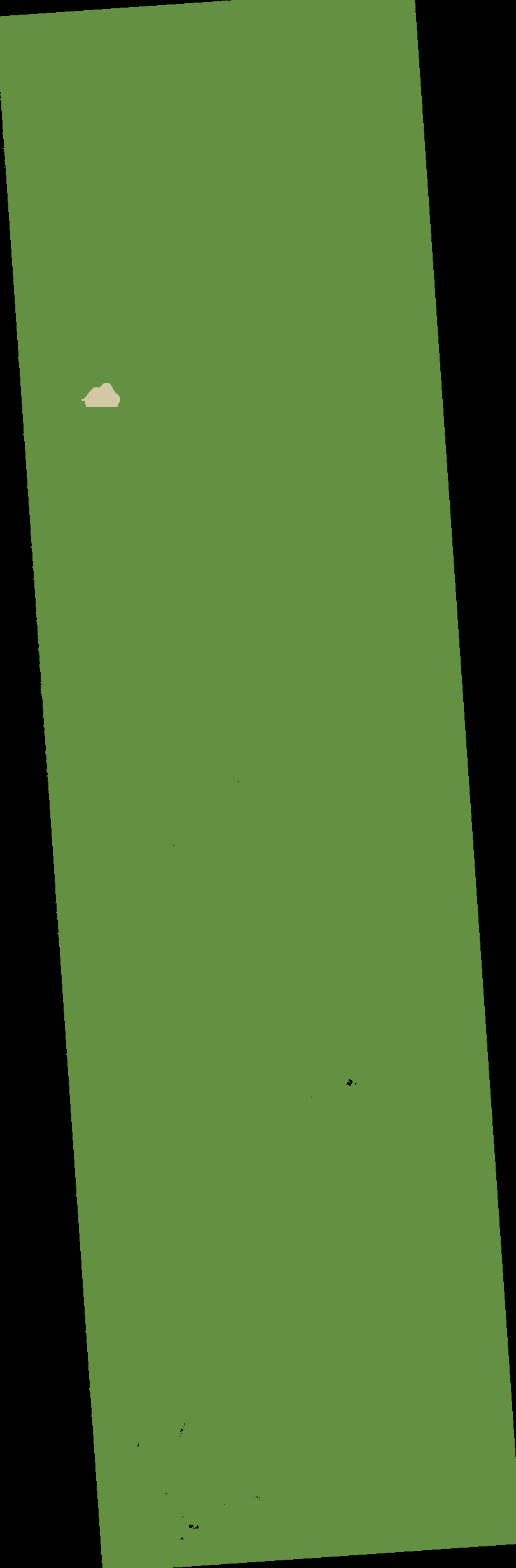} & \includegraphics[width=0.105\linewidth]{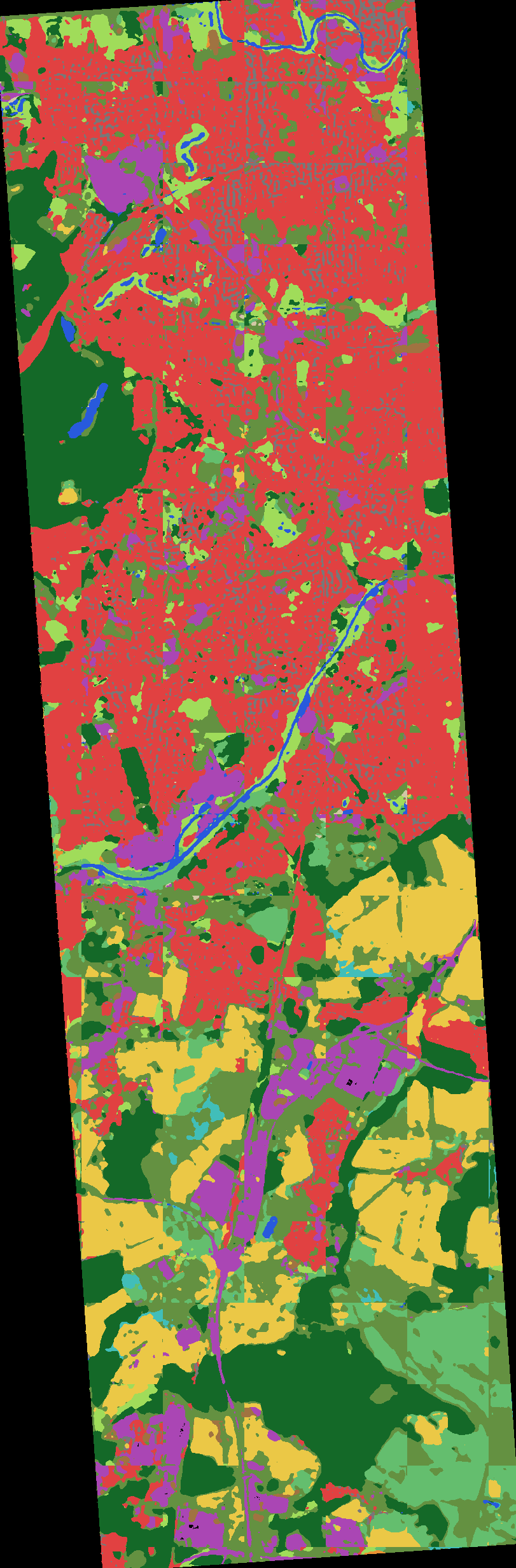}\\[1mm]
\end{tabular*}
\par\vspace{1mm}
\hfill\begin{minipage}{0.95\linewidth}
\begingroup
\fontsize{6}{6.5}\selectfont\normalfont\setlength{\fboxsep}{0.5pt}
\setlength{\tabcolsep}{0pt}
\renewcommand{\arraystretch}{1}
\begin{tabular}{@{}cccc@{}}
\colorbox[RGB]{40,90,220}{\parbox[c][2.1em][c]{\dimexpr0.25\linewidth-2\fboxsep\relax}{\centering\color{black}1 Surface water}} & \colorbox[RGB]{120,120,120}{\parbox[c][2.1em][c]{\dimexpr0.25\linewidth-2\fboxsep\relax}{\centering\color{black}2 Street}} & \colorbox[RGB]{225,65,65}{\parbox[c][2.1em][c]{\dimexpr0.25\linewidth-2\fboxsep\relax}{\centering\color{black}3 Urban fabric}} & \colorbox[RGB]{170,70,180}{\parbox[c][2.1em][c]{\dimexpr0.25\linewidth-2\fboxsep\relax}{\centering\color{black}4 Ind./comm. transport}}\\
\colorbox[RGB]{160,115,65}{\parbox[c][2.1em][c]{\dimexpr0.25\linewidth-2\fboxsep\relax}{\centering\color{black}5 Mine / dump / construction}} & \colorbox[RGB]{160,220,90}{\parbox[c][2.1em][c]{\dimexpr0.25\linewidth-2\fboxsep\relax}{\centering\color{black}6 Artificial vegetation}} & \colorbox[RGB]{235,200,70}{\parbox[c][2.1em][c]{\dimexpr0.25\linewidth-2\fboxsep\relax}{\centering\color{black}7 Arable land}} & \colorbox[RGB]{235,145,50}{\parbox[c][2.1em][c]{\dimexpr0.25\linewidth-2\fboxsep\relax}{\centering\color{black}8 Permanent crops}}\\
\colorbox[RGB]{100,190,110}{\parbox[c][2.1em][c]{\dimexpr0.25\linewidth-2\fboxsep\relax}{\centering\color{black}9 Pastures}} & \colorbox[RGB]{20,105,40}{\parbox[c][2.1em][c]{\dimexpr0.25\linewidth-2\fboxsep\relax}{\centering\color{black}10 Forests}} & \colorbox[RGB]{100,145,65}{\parbox[c][2.1em][c]{\dimexpr0.25\linewidth-2\fboxsep\relax}{\centering\color{black}11 Shrub}} & \colorbox[RGB]{210,200,165}{\parbox[c][2.1em][c]{\dimexpr0.25\linewidth-2\fboxsep\relax}{\centering\color{black}12 Unvegetated open spaces}}\\
\colorbox[RGB]{65,190,185}{\parbox[c][2.1em][c]{\dimexpr0.25\linewidth-2\fboxsep\relax}{\centering\color{black}13 Inland wetlands}} & \colorbox[RGB]{0,0,0}{\parbox[c][2.1em][c]{\dimexpr0.25\linewidth-2\fboxsep\relax}{\centering\color{white}Unseen/Background}} &  & \\
\end{tabular}
\endgroup
\end{minipage}
\caption{Qualitative comparison across incremental tasks in Berlin (AUGS2BER), with the shared class-color legend.}
\label{fig:ab_berlin_tasks}
\end{figure}

We compare DTBC with CV-based continual learning methods JASCL~\cite{pandey2026jascl} and XIL~\cite{choi2026xil}, domain-generalization methods GeCo~\cite{zang2026geco} and SoMA~\cite{yun2025soma}, and remote sensing domain-adaptation methods DCA~\cite{wu2022dca} and SJT-Net~\cite{zeng2025sjt}. All methods are adapted to the multimodal BC-CIS protocol. The AUGS2BER results in Table~\ref{tab:ab_all_tasks} show that DTBC achieves the highest OA, mIoU, and mF1 in both regions at every task. After all three tasks, DTBC reaches 28.79\% mIoU in Augsburg and 24.06\% in Berlin, exceeding the strongest baseline, JASCL, by 11.72 and 11.96 percentage points, respectively. Unlike GeCo and SoMA, whose performance drops sharply after class expansion, DTBC preserves substantially higher accuracy in subsequent tasks. Its advantage over JASCL and XIL further suggests that continual adaptation benefits from explicitly stabilizing multimodal representations under regional shifts. At Task~1, old classes learned in Augsburg achieve 33.03\% mIoU in Berlin, while new classes learned in Berlin achieve 26.82\% in Augsburg, demonstrating recognition of class--region combinations without direct supervision in both directions. Figures~\ref{fig:ab_augsburg_tasks} and~\ref{fig:ab_berlin_tasks} show that DTBC better preserves the spatial arrangement of urban fabric, vegetation, and water across tasks. In contrast, GeCo, SoMA, DCA, and SJT-Net increasingly assign large areas to newly introduced vegetation classes, while JASCL and XIL retain more structure but still exhibit substantial class confusion. This advantage may reflect the combined effect of masked semantic recovery and historical constraints, which promote robustness to observation changes while limiting the drift of previously learned representations.

\begin{table}[!t]
\setlength{\aboverulesep}{1.5pt}
\setlength{\belowrulesep}{1.5pt}
\renewcommand{\arraystretch}{0.94}

\centering\footnotesize
\caption{Quantitative comparison under the 4--2--1 BC-CIS protocol on KHA2KIP (\%).}
\label{tab:dfc_all_tasks}
\setlength{\tabcolsep}{1.5pt}
\begin{tabular*}{\linewidth}{@{\extracolsep{\fill}}lrrrrrr@{}}
\toprule
 & \multicolumn{3}{c}{Khabarovsk} & \multicolumn{3}{c}{Kippa Ring}\\
\cmidrule(lr){2-4}\cmidrule(lr){5-7}
Method & OA & mIoU & mF1 & OA & mIoU & mF1\\
\midrule
\multicolumn{7}{c}{\textit{Task 0}}\\
JASCL & 90.00 & 81.90 & 89.87 & 47.73 & 41.23 & 54.41\\
XIL & 50.68 & 30.45 & 41.34 & 49.73 & 20.01 & 28.84\\
GeCo & 93.86 & 88.37 & 93.73 & 71.52 & 60.81 & 73.57\\
SoMA & 93.93 & 88.47 & 93.80 & 74.94 & 63.33 & 75.58\\
DCA & 79.89 & 68.54 & 80.65 & 61.30 & 54.61 & 68.18\\
SJT-Net & 81.41 & 68.61 & 81.23 & 72.95 & 56.74 & 71.46\\
\textbf{Ours} & \textbf{97.40} & \textbf{95.09} & \textbf{97.47} & \textbf{75.47} & \textbf{65.60} & \textbf{77.73}\\
\midrule
\multicolumn{7}{c}{\textit{Task 1}}\\
JASCL & 70.02 & 42.45 & 51.17 & 33.00 & 17.68 & 26.74\\
XIL & 40.13 & 20.37 & 30.36 & 30.25 & 11.53 & 18.47\\
GeCo & 12.93 & 2.75 & 4.83 & 4.95 & 1.11 & 2.11\\
SoMA & 12.40 & 2.67 & 4.71 & 4.95 & 1.11 & 2.12\\
DCA & 13.63 & 2.27 & 4.00 & 4.98 & 0.99 & 1.90\\
SJT-Net & 13.53 & 2.79 & 4.94 & 4.90 & 1.04 & 1.99\\
\textbf{Ours} & \textbf{76.28} & \textbf{54.90} & \textbf{63.64} & \textbf{65.33} & \textbf{46.73} & \textbf{57.84}\\
\midrule
\multicolumn{7}{c}{\textit{Task 2}}\\
JASCL & 49.10 & 18.29 & 25.72 & 6.52 & 7.22 & 9.87\\
XIL & 26.67 & 12.03 & 20.47 & 22.29 & 7.96 & 13.42\\
GeCo & 38.76 & 5.54 & 7.98 & 1.50 & 0.21 & 0.42\\
SoMA & 38.76 & 5.54 & 7.98 & 1.50 & 0.21 & 0.42\\
DCA & 38.76 & 5.54 & 7.98 & 1.50 & 0.21 & 0.42\\
SJT-Net & 38.76 & 5.54 & 7.98 & 1.50 & 0.21 & 0.42\\
\textbf{Ours} & \textbf{78.36} & \textbf{55.38} & \textbf{65.11} & \textbf{57.11} & \textbf{39.72} & \textbf{50.04}\\
\bottomrule
\end{tabular*}
\end{table}

\begin{figure}[!t]
\centering\scriptsize
\setlength{\tabcolsep}{0pt}
\renewcommand{\arraystretch}{1.0}
\begin{tabular*}{\linewidth}{@{\extracolsep{\fill}}l*{8}{c}@{}}
 & \textbf{GT} & \textbf{JASCL} & \textbf{XIL} & \textbf{GeCo} & \textbf{SoMA} & \textbf{DCA} & \textbf{SJT-Net} & \textbf{Ours}\\[1mm]
\textbf{T0} & \includegraphics[width=0.105\linewidth]{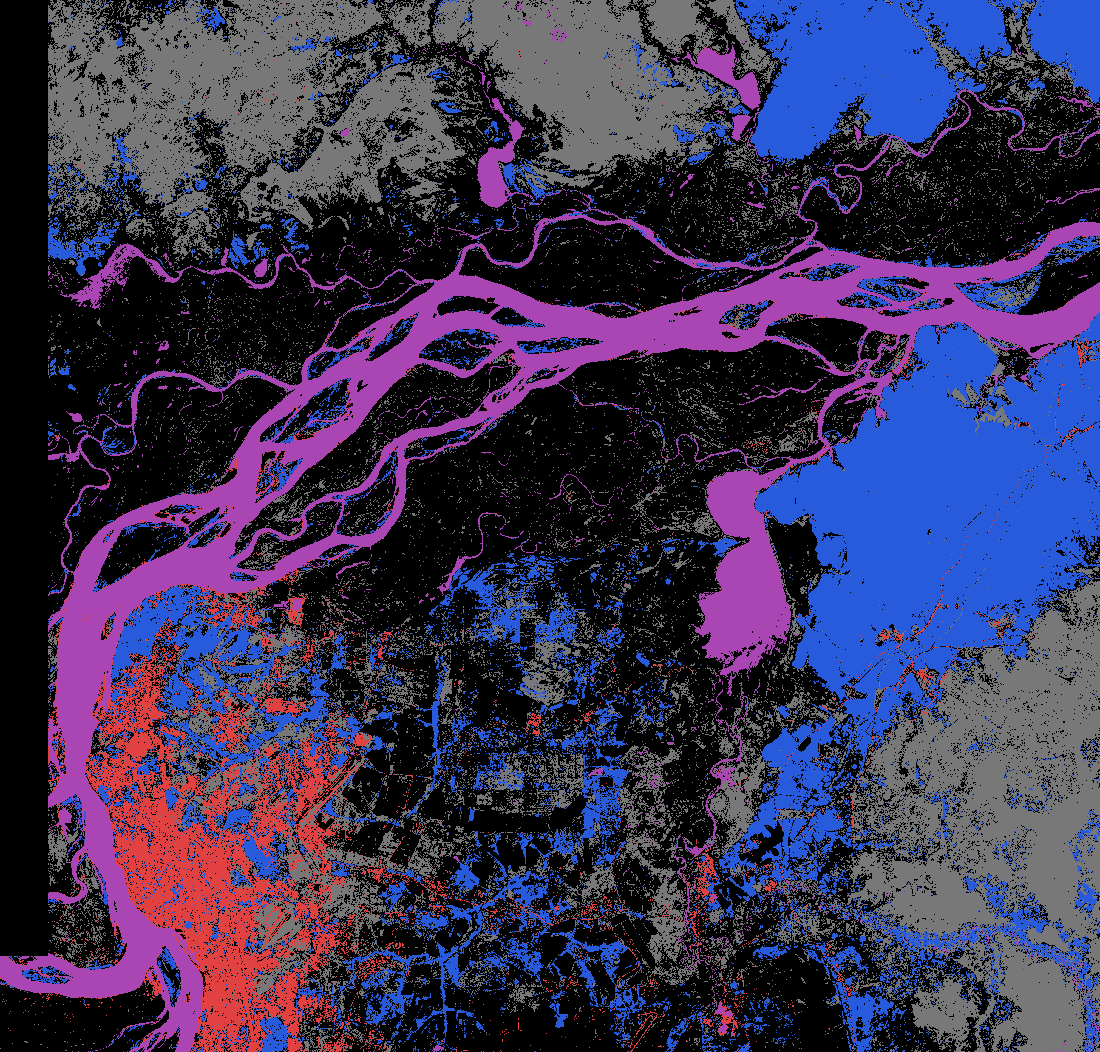} & \includegraphics[width=0.105\linewidth]{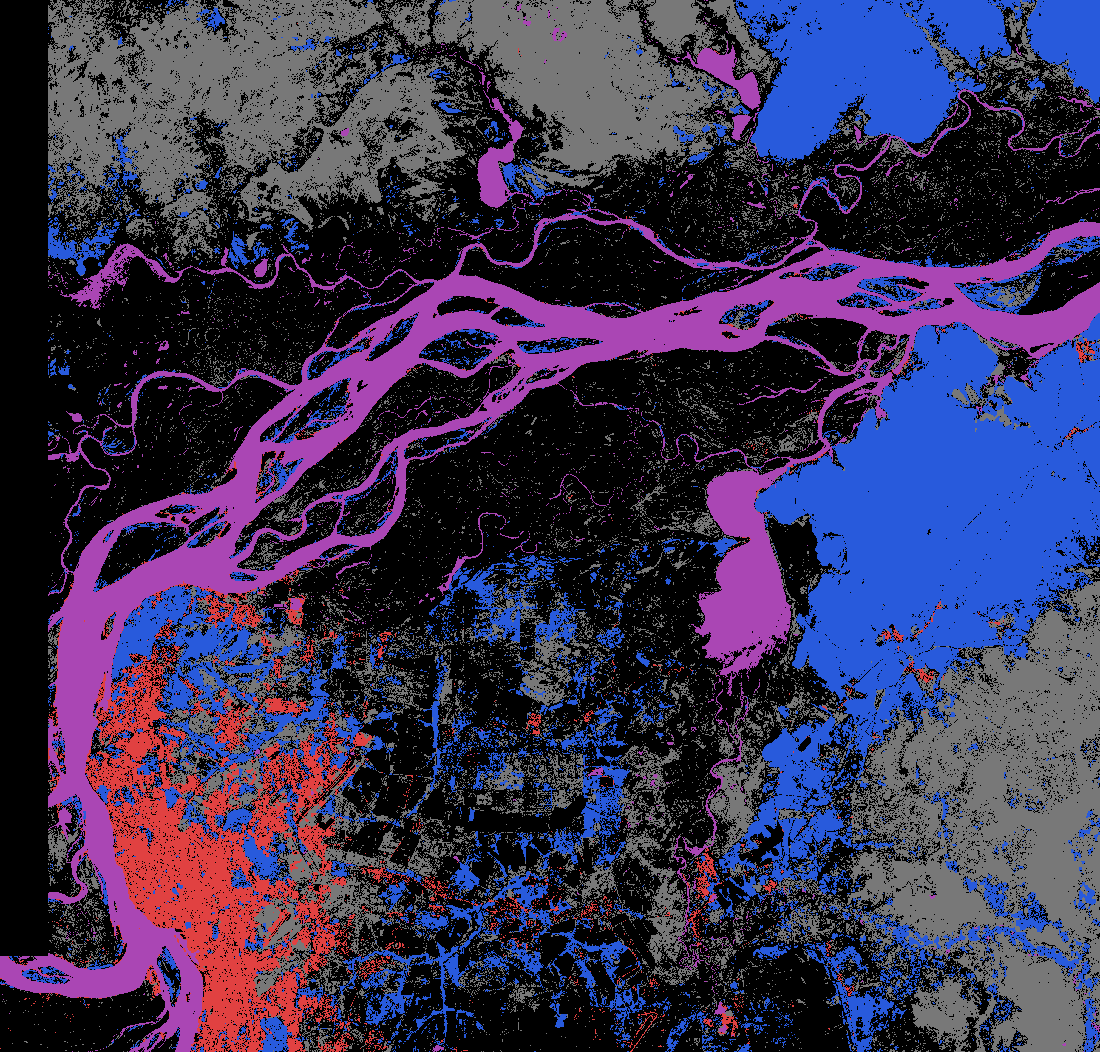} & \includegraphics[width=0.105\linewidth]{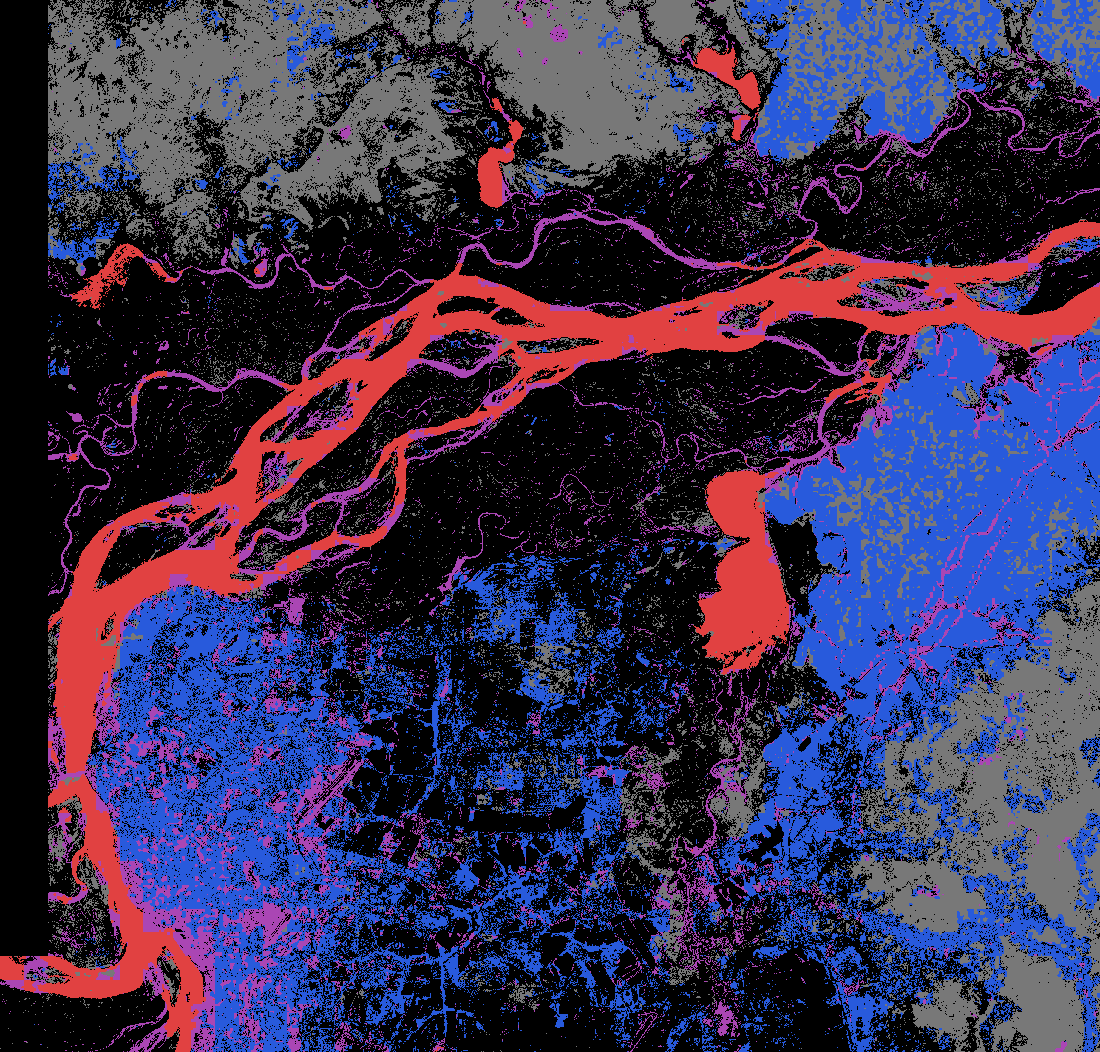} & \includegraphics[width=0.105\linewidth]{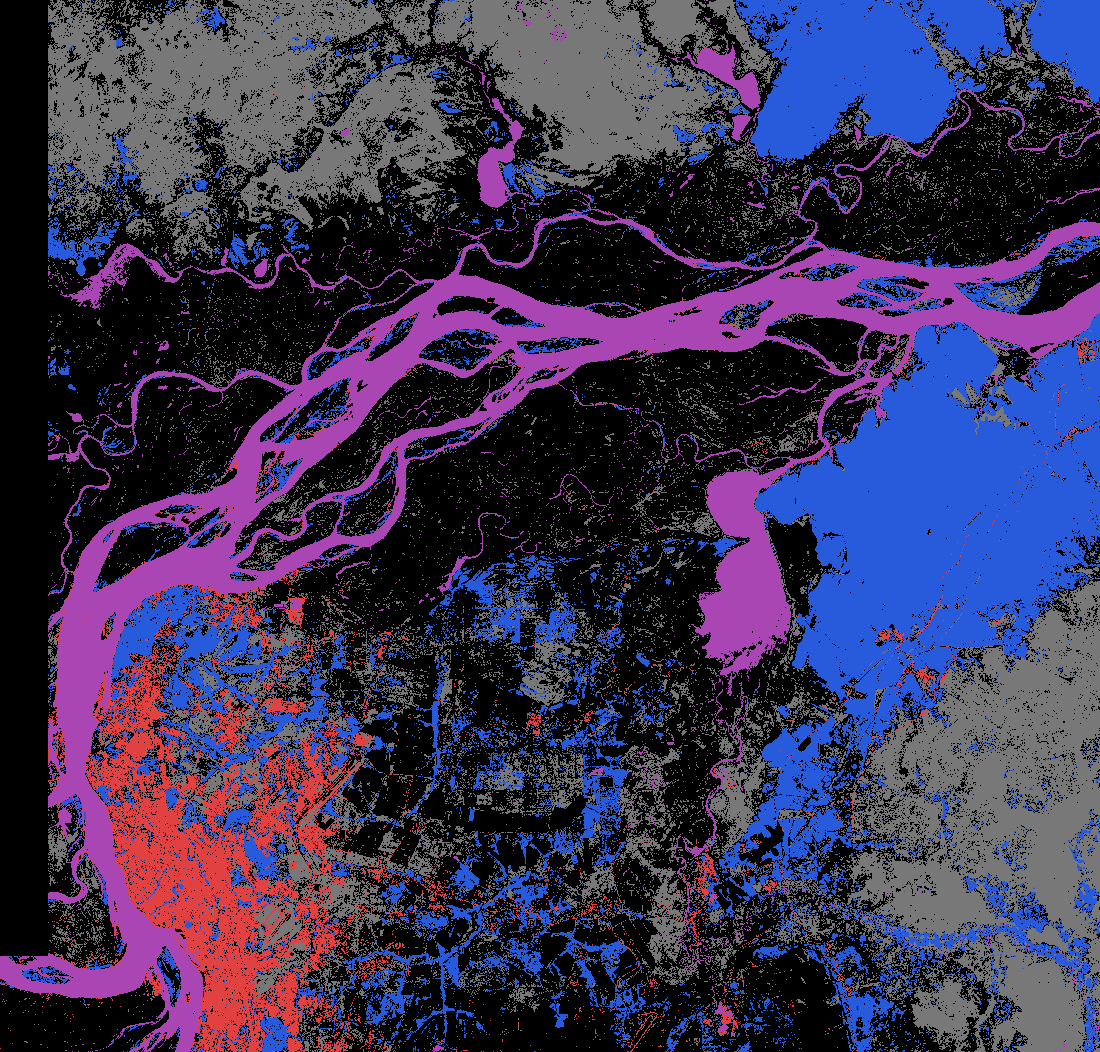} & \includegraphics[width=0.105\linewidth]{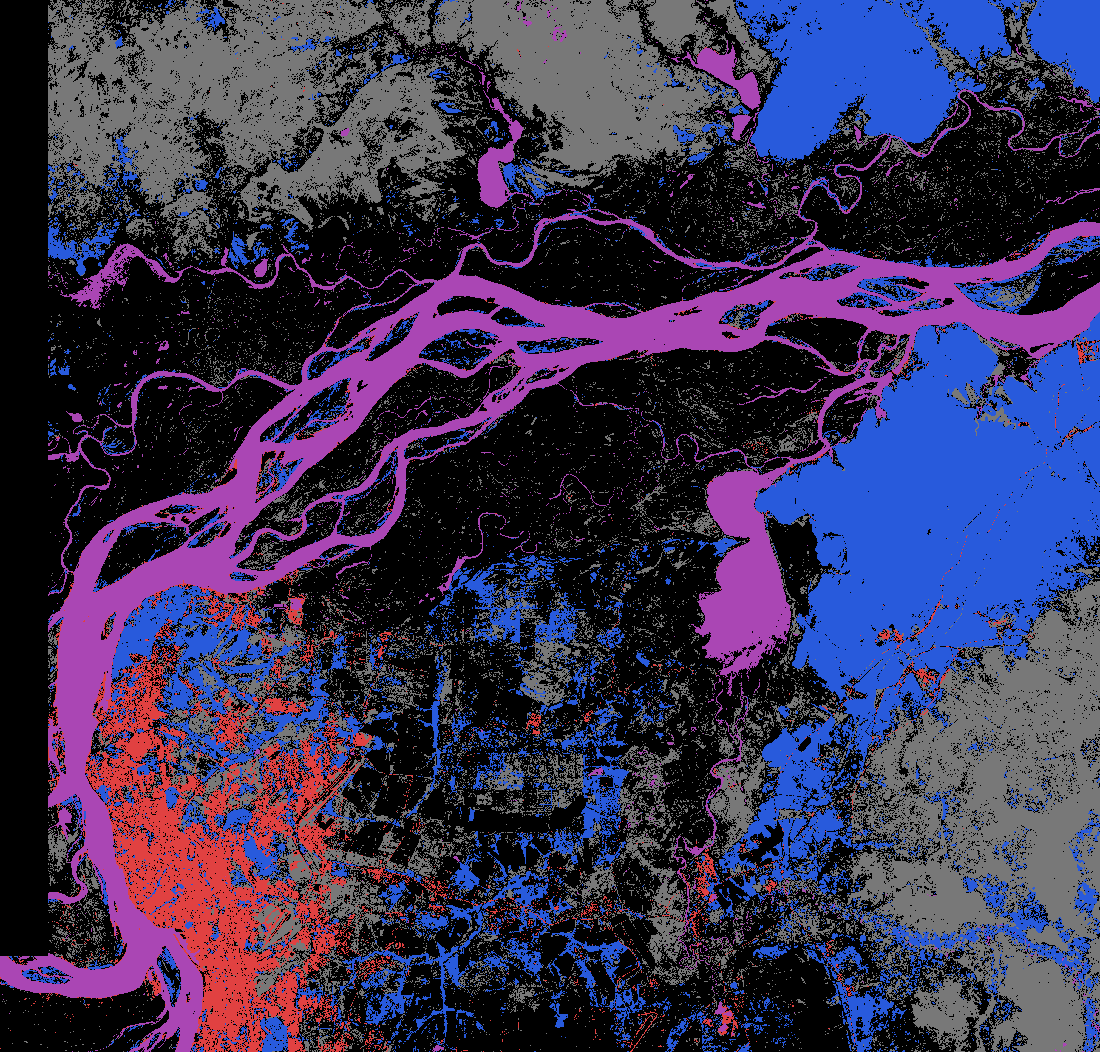} & \includegraphics[width=0.105\linewidth]{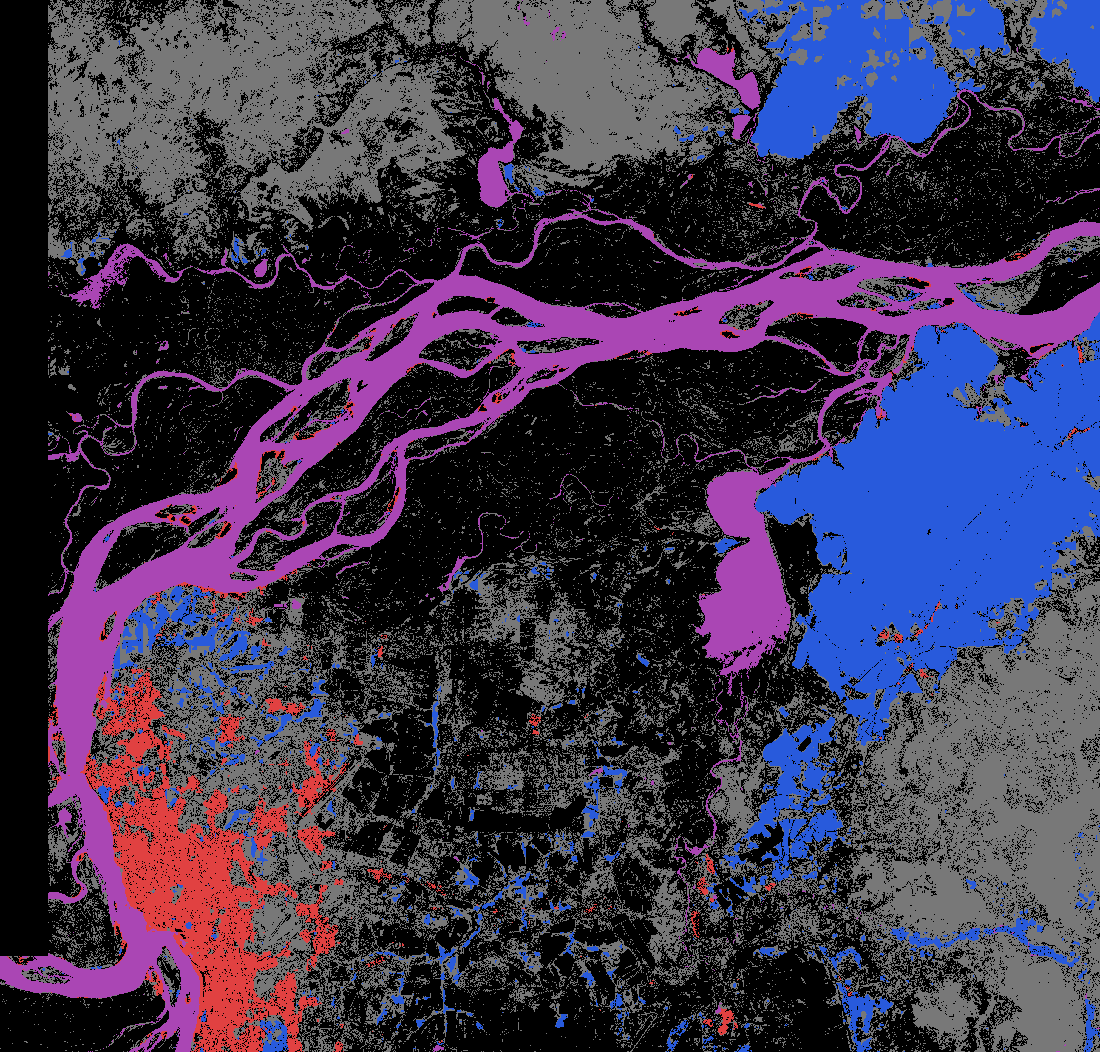} & \includegraphics[width=0.105\linewidth]{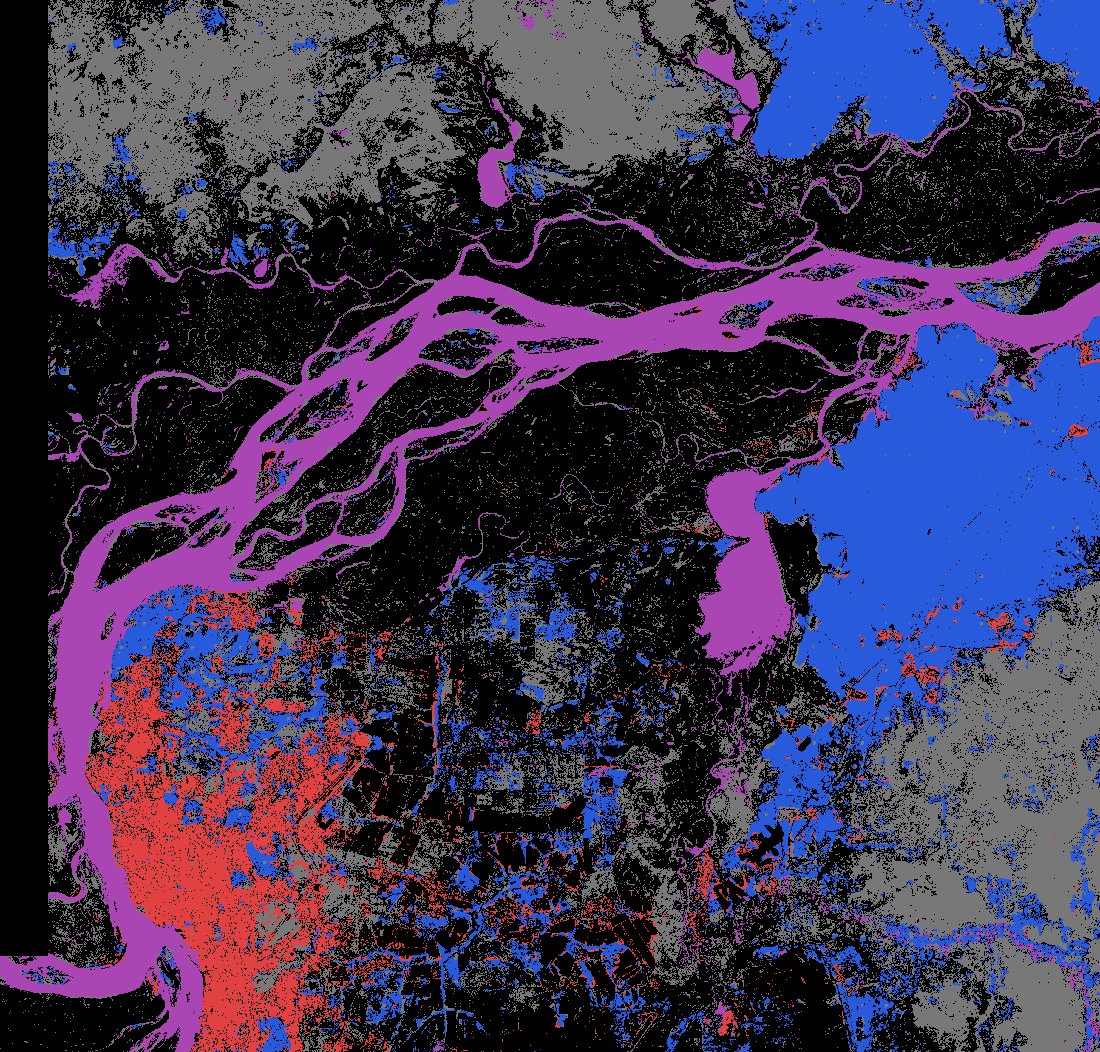} & \includegraphics[width=0.105\linewidth]{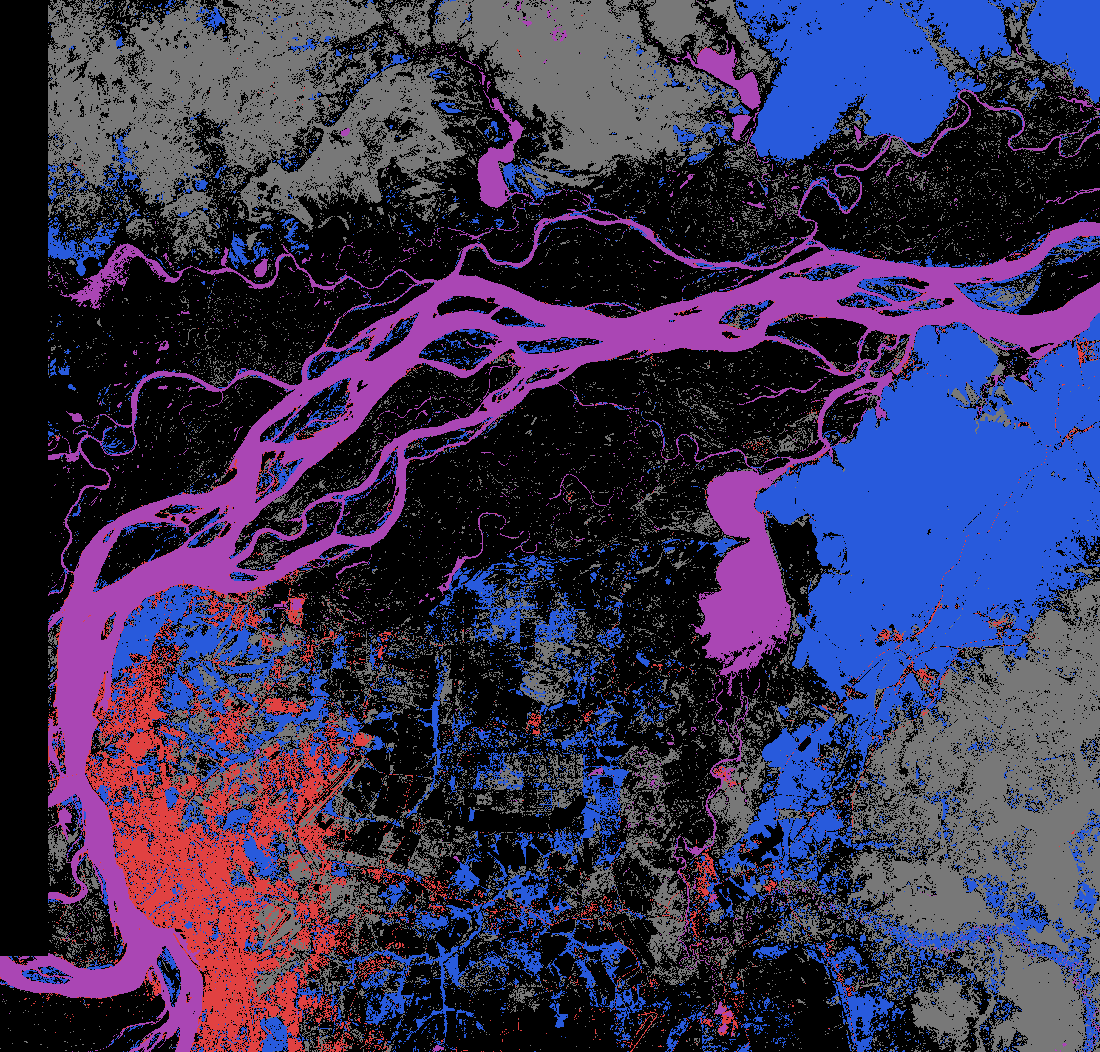}\\[1mm]
\textbf{T1} & \includegraphics[width=0.105\linewidth]{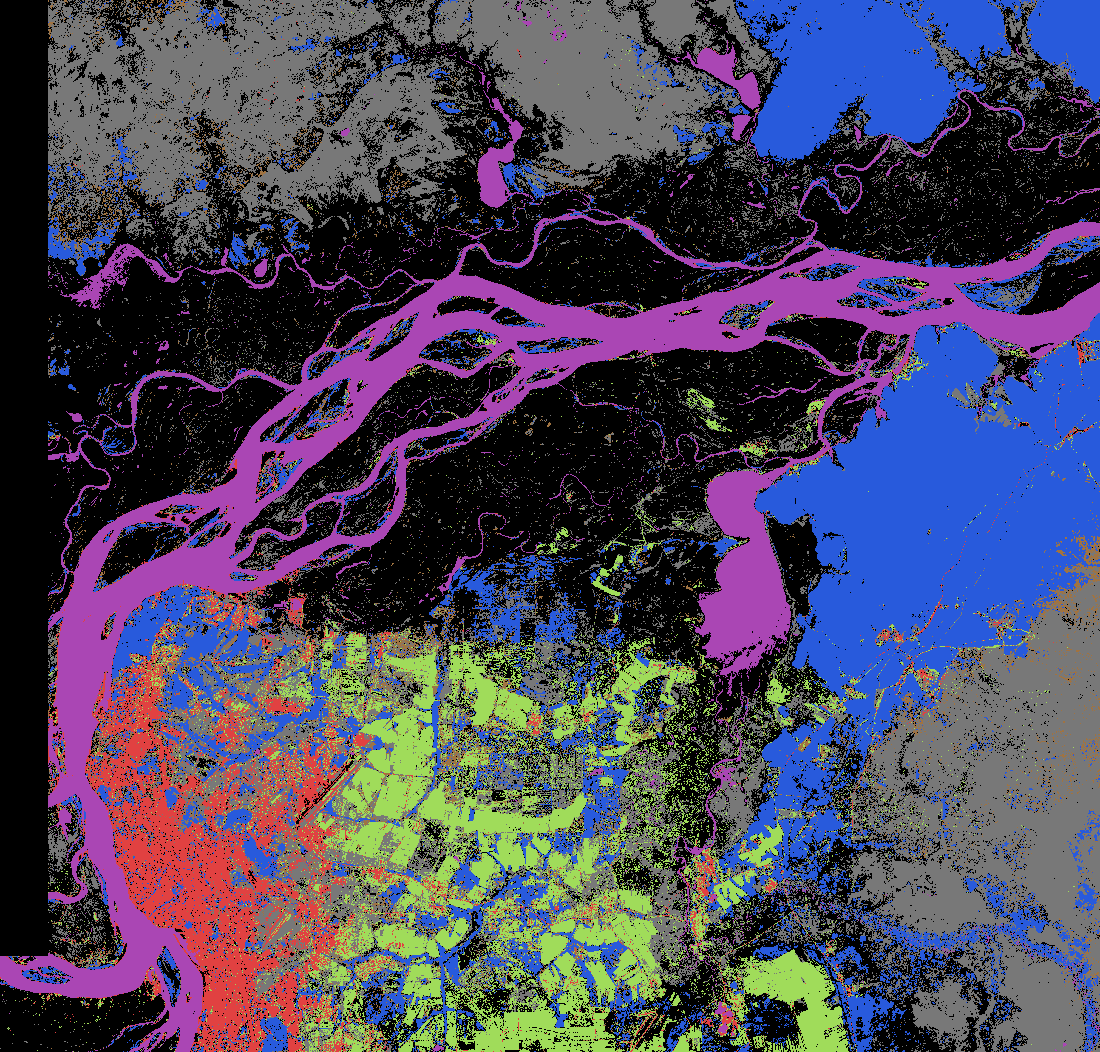} & \includegraphics[width=0.105\linewidth]{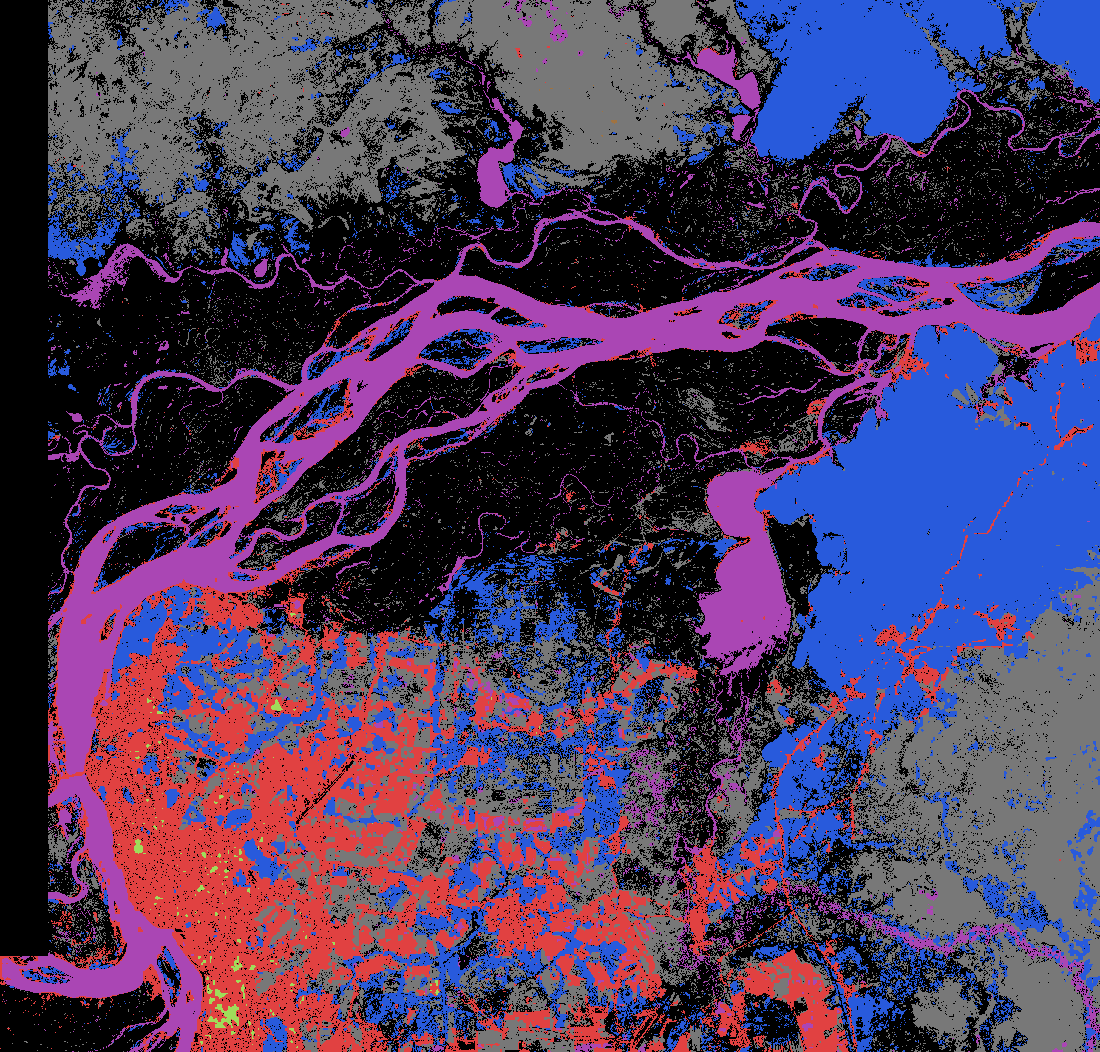} & \includegraphics[width=0.105\linewidth]{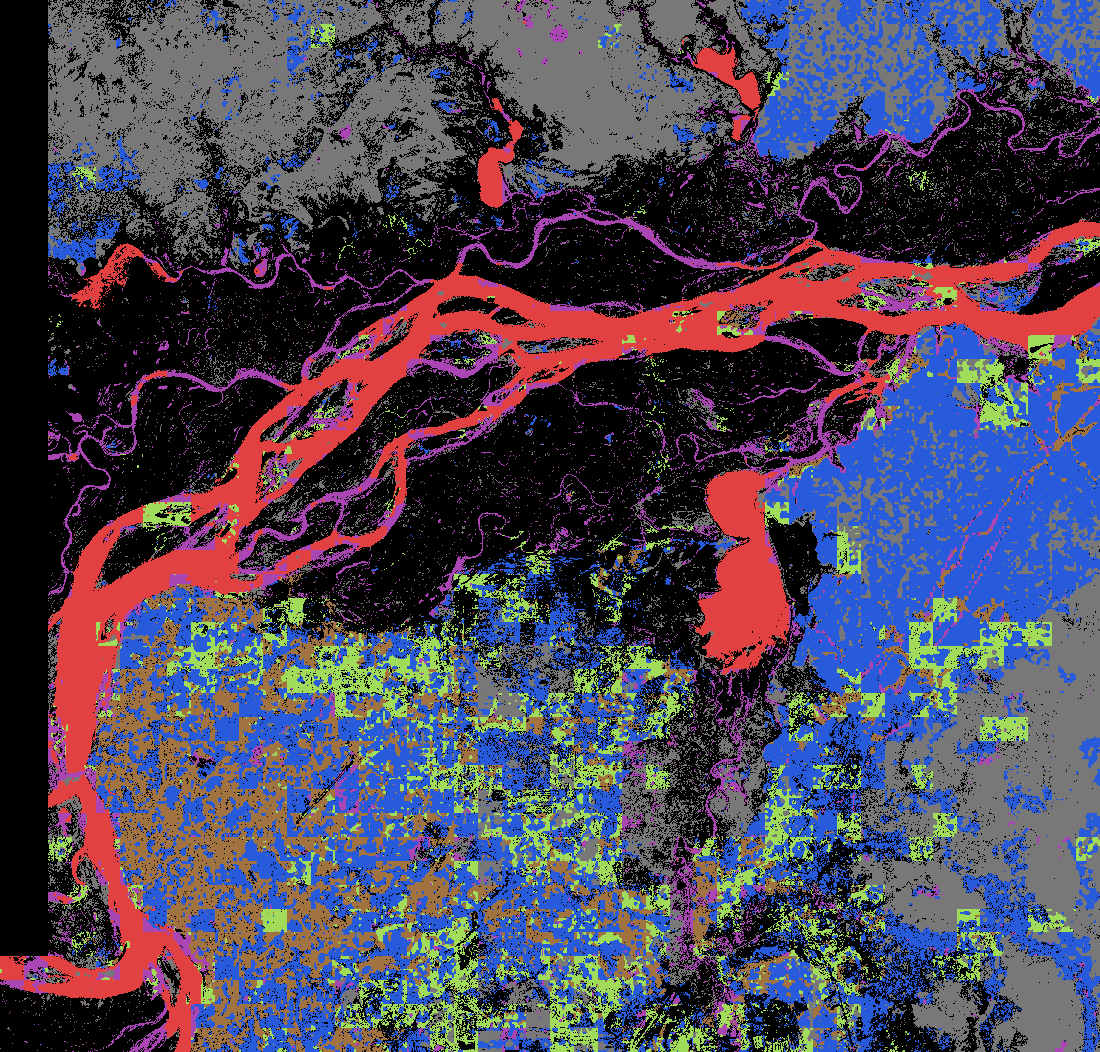} & \includegraphics[width=0.105\linewidth]{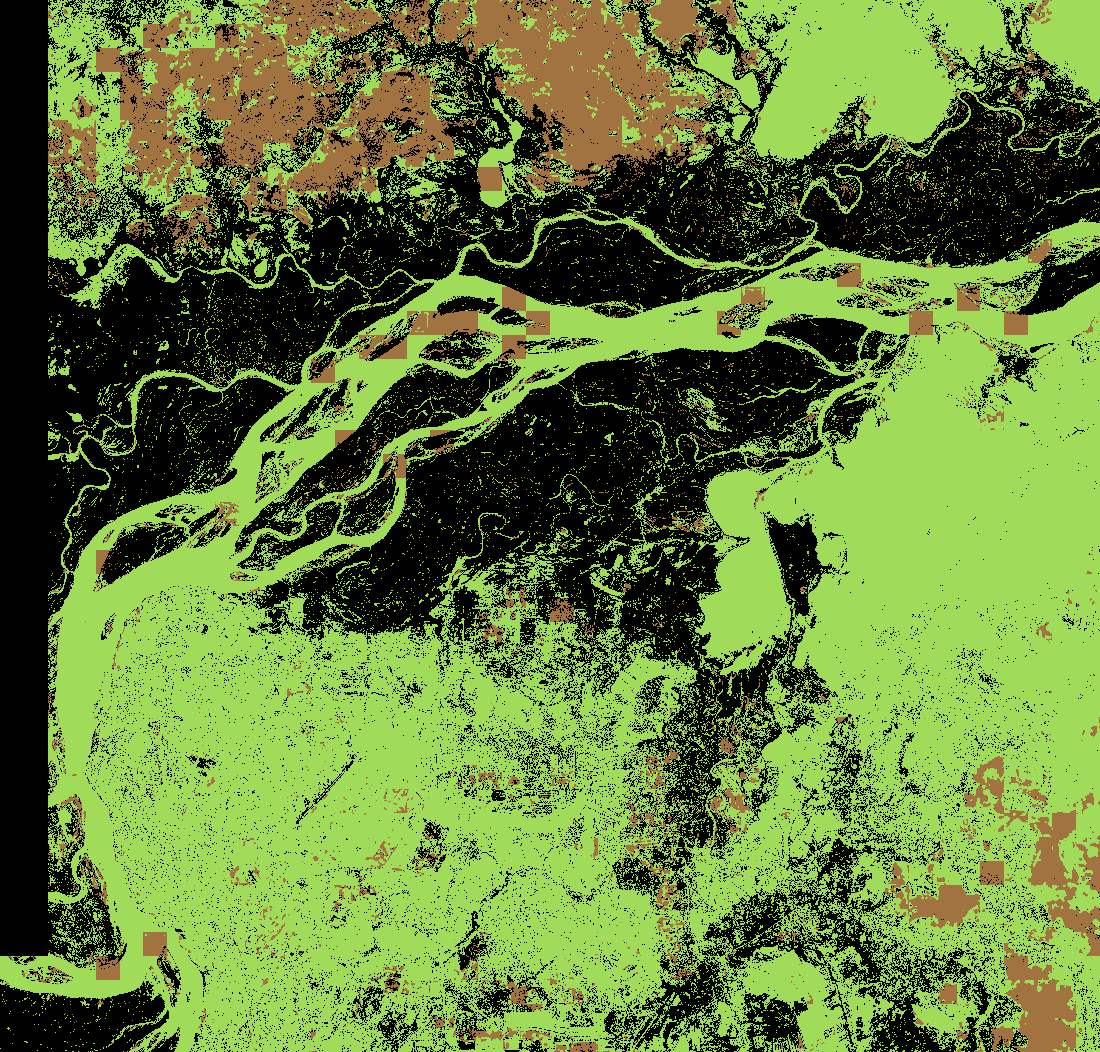} & \includegraphics[width=0.105\linewidth]{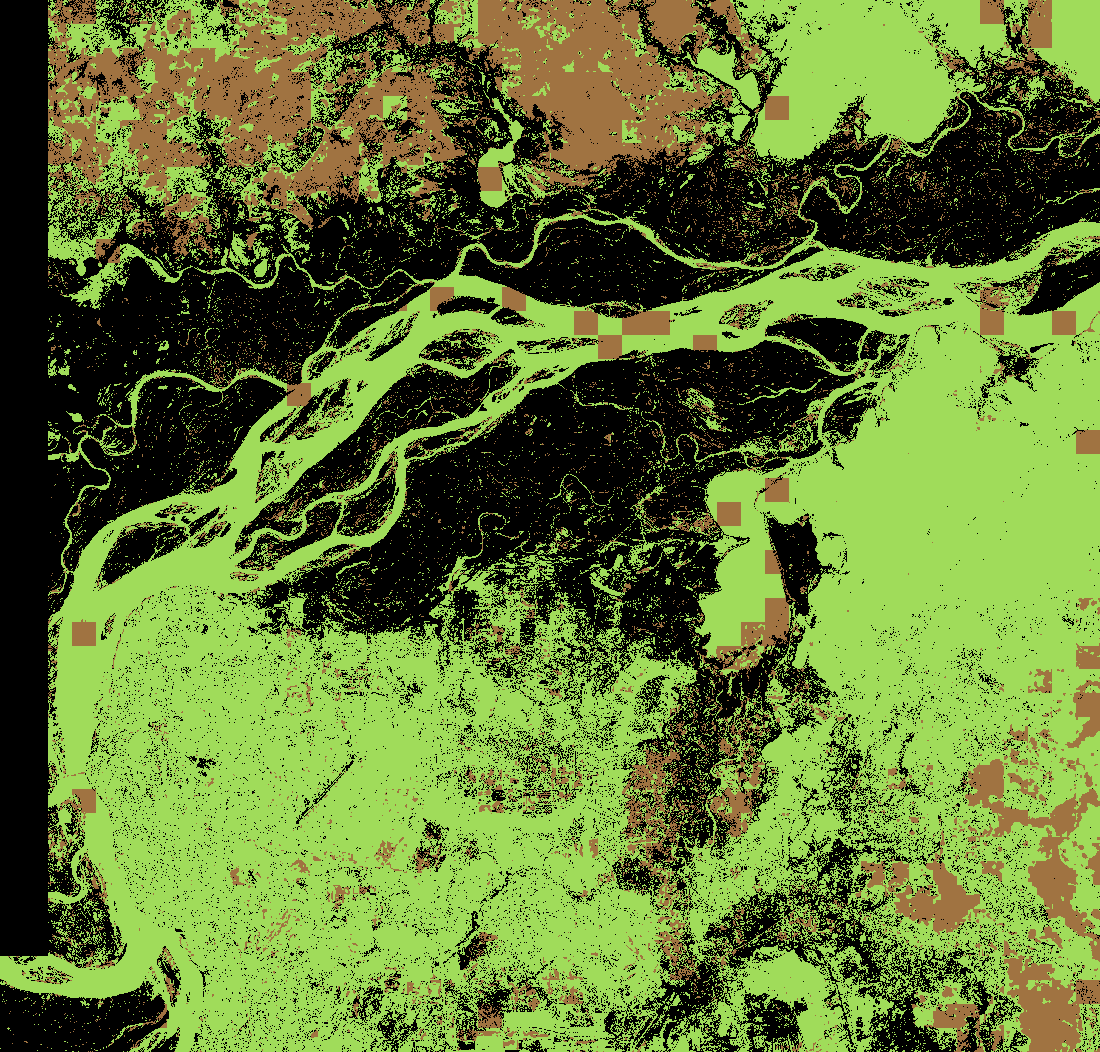} & \includegraphics[width=0.105\linewidth]{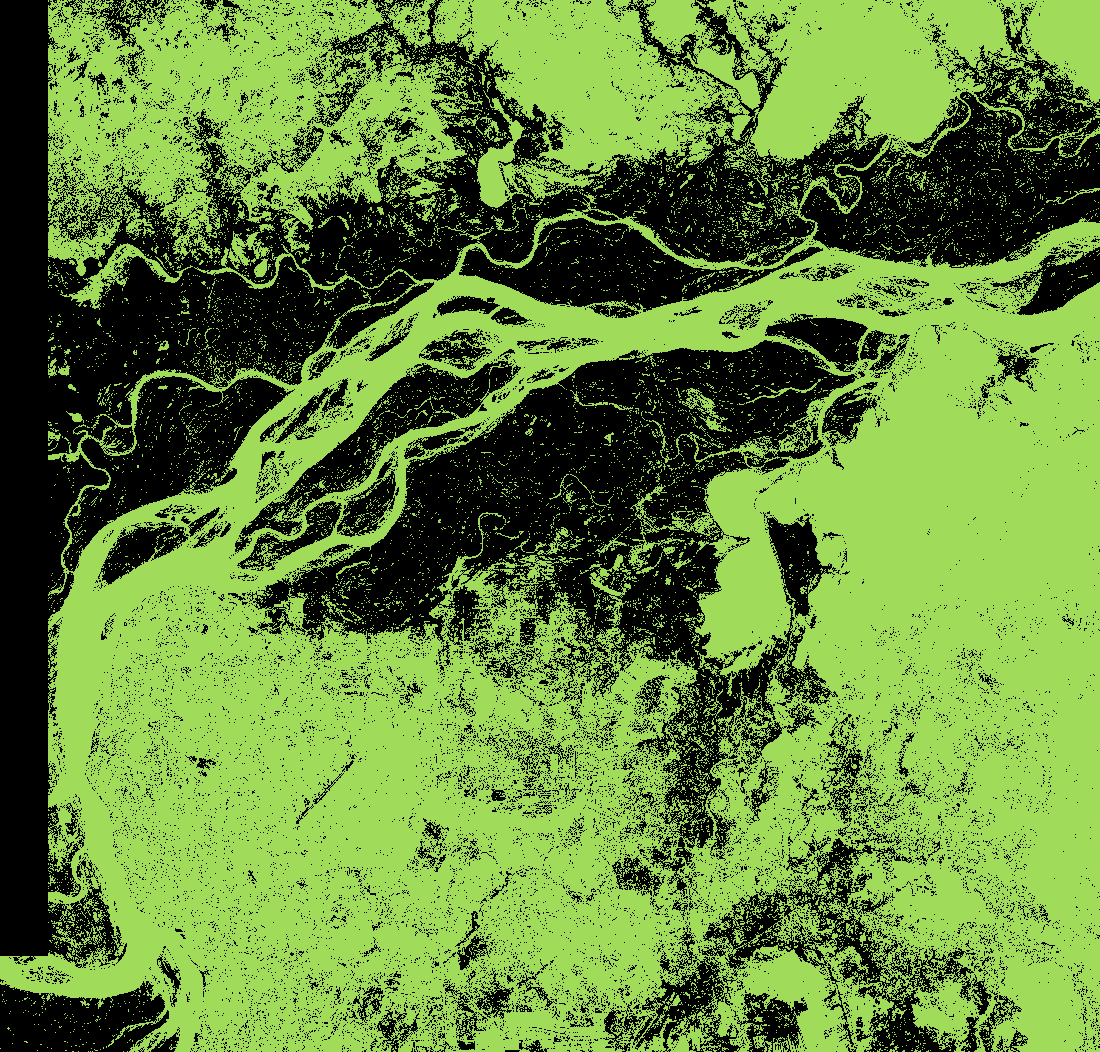} & \includegraphics[width=0.105\linewidth]{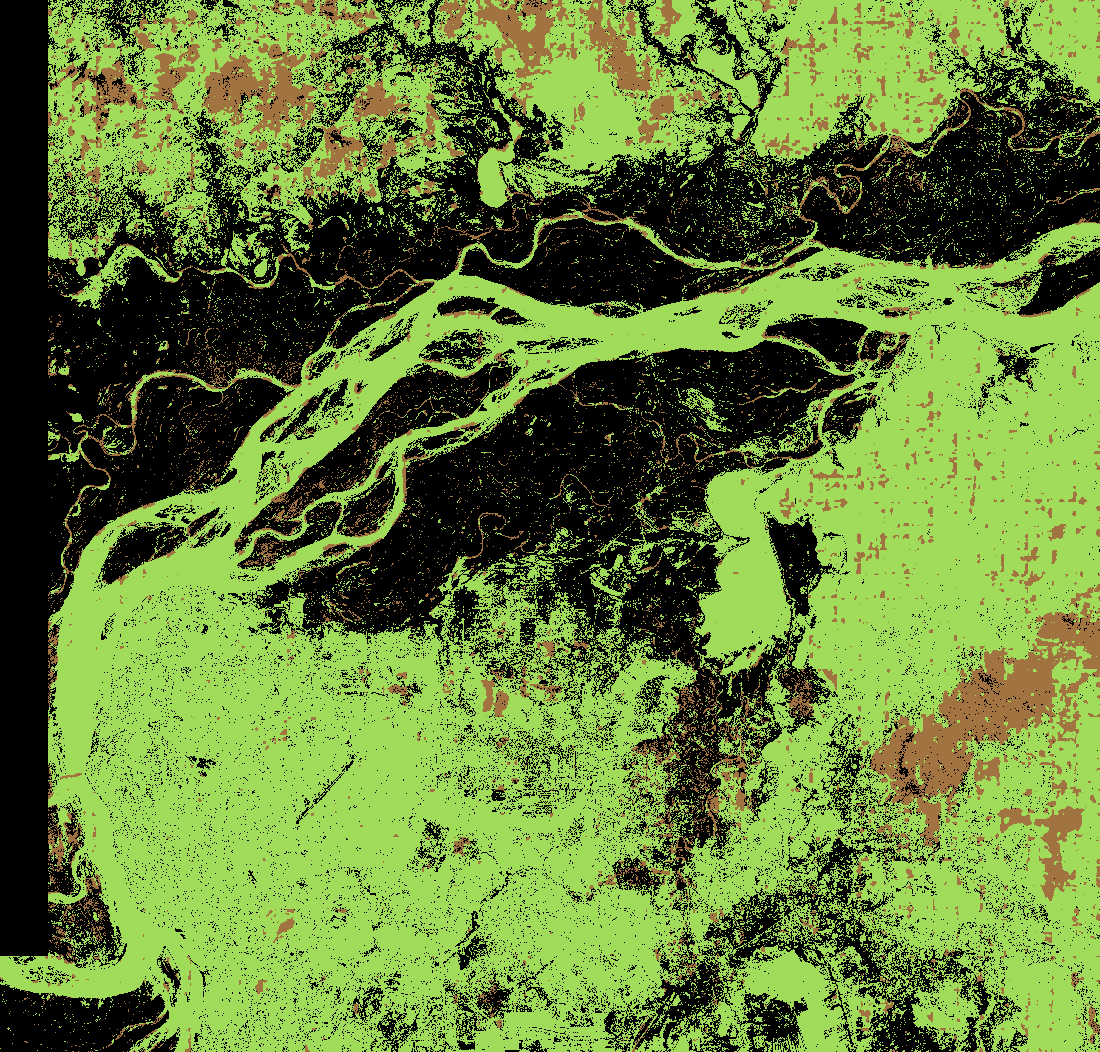} & \includegraphics[width=0.105\linewidth]{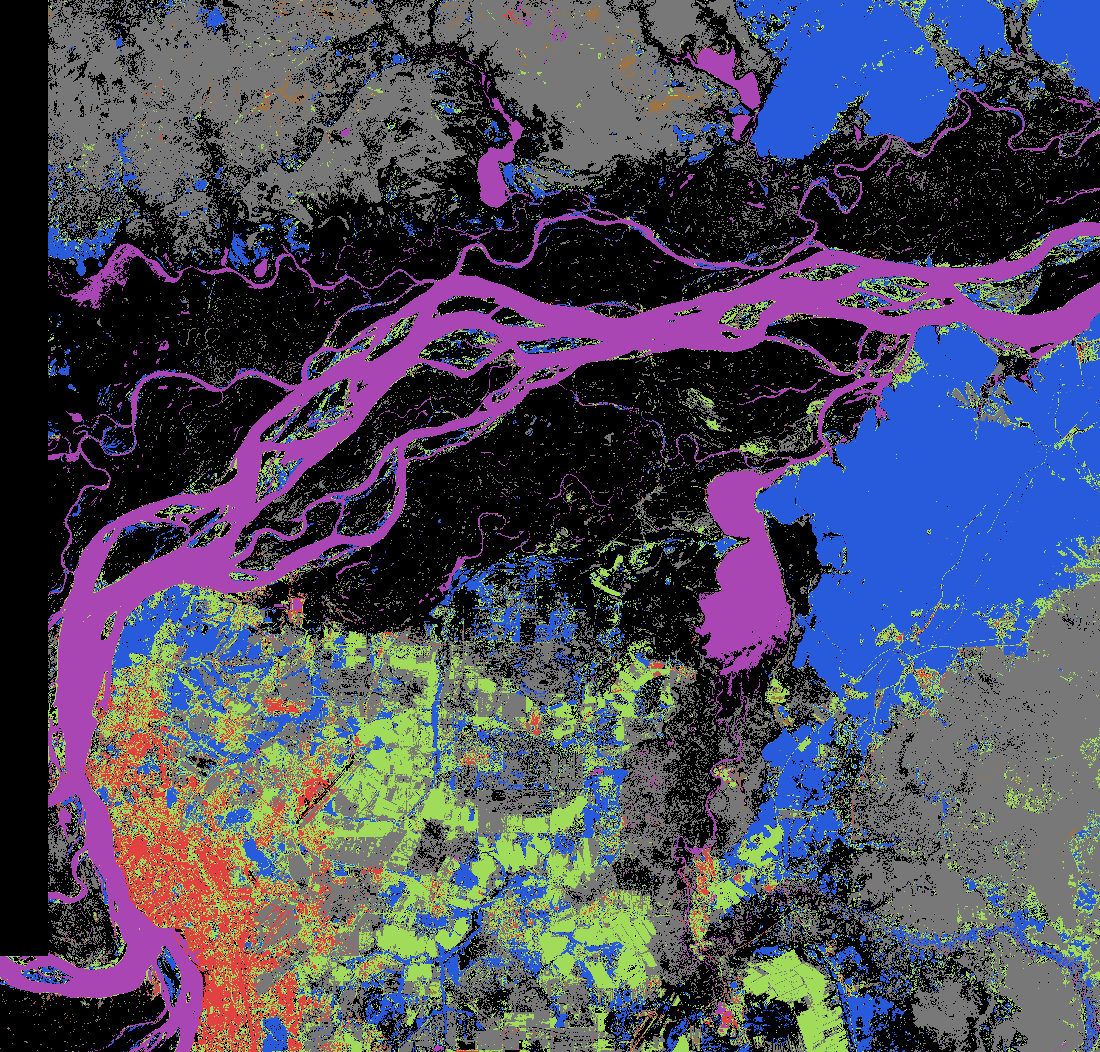}\\[1mm]
\textbf{T2} & \includegraphics[width=0.105\linewidth]{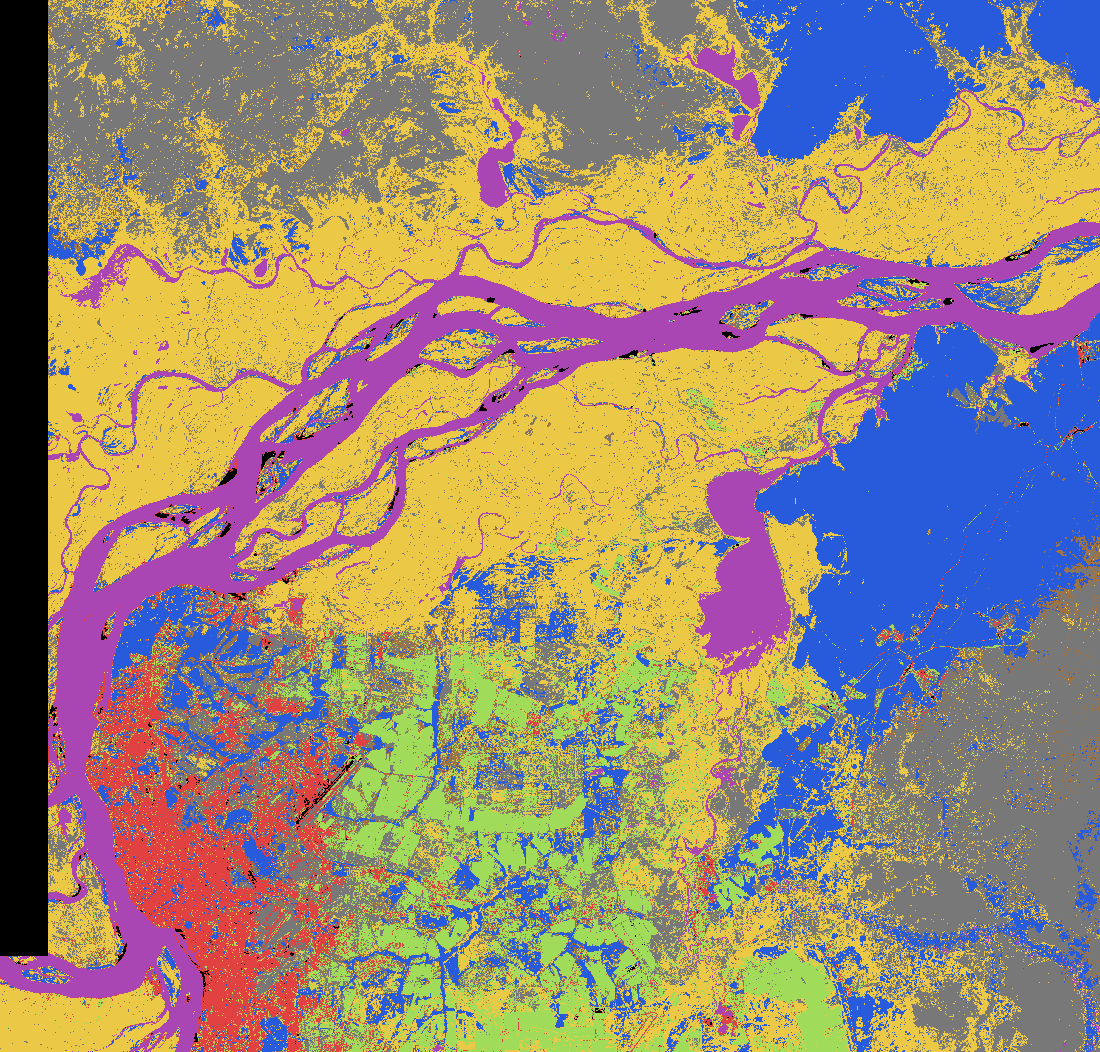} & \includegraphics[width=0.105\linewidth]{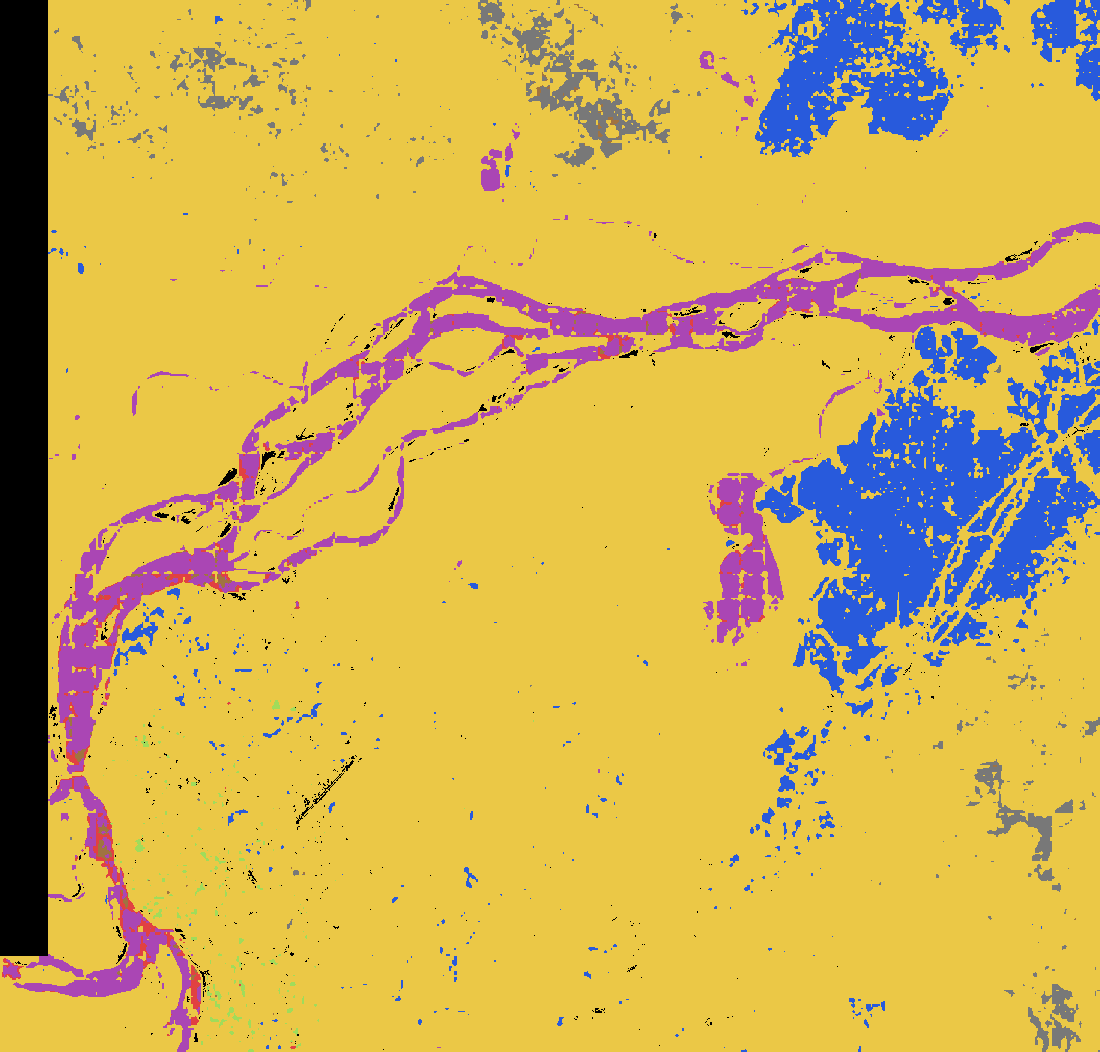} & \includegraphics[width=0.105\linewidth]{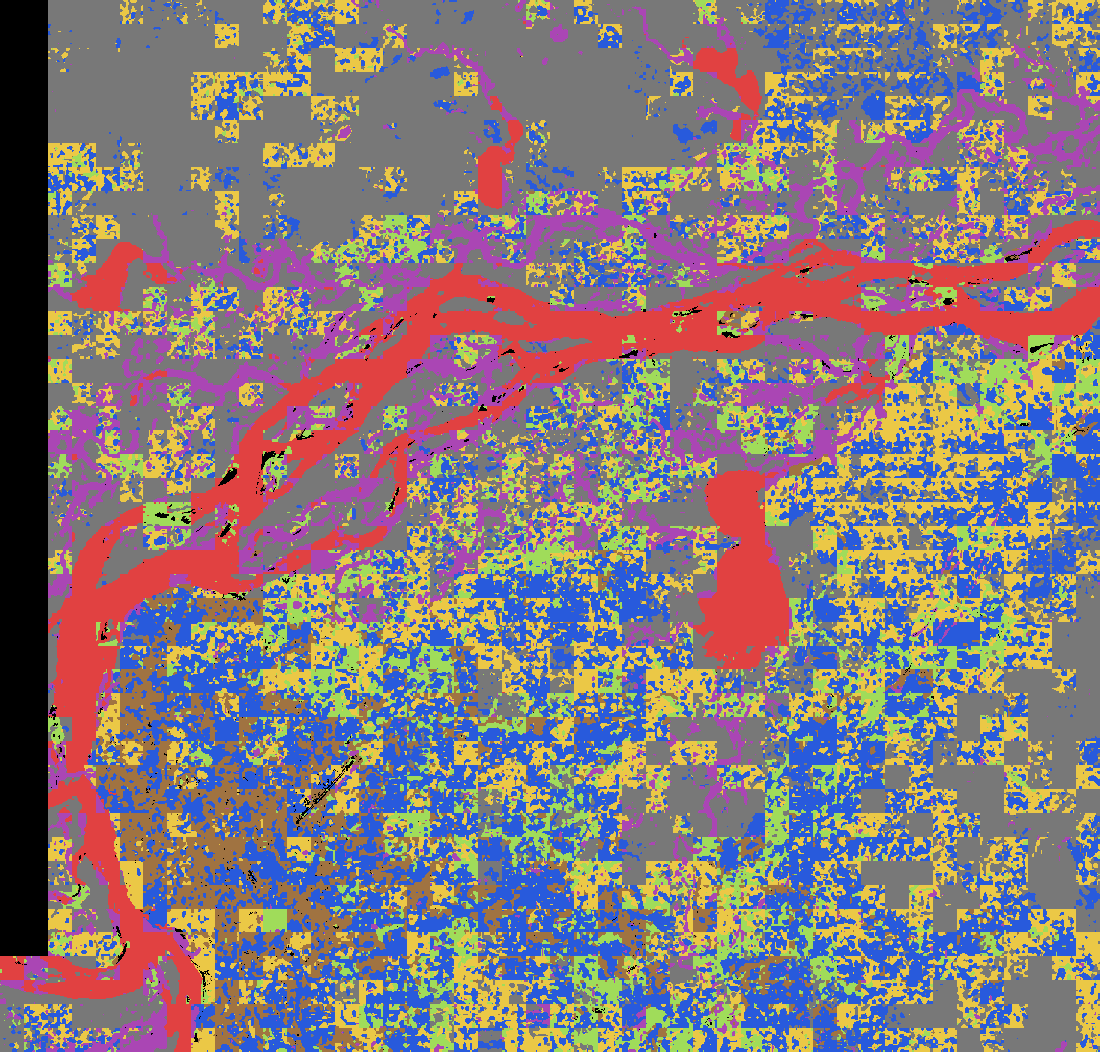} & \includegraphics[width=0.105\linewidth]{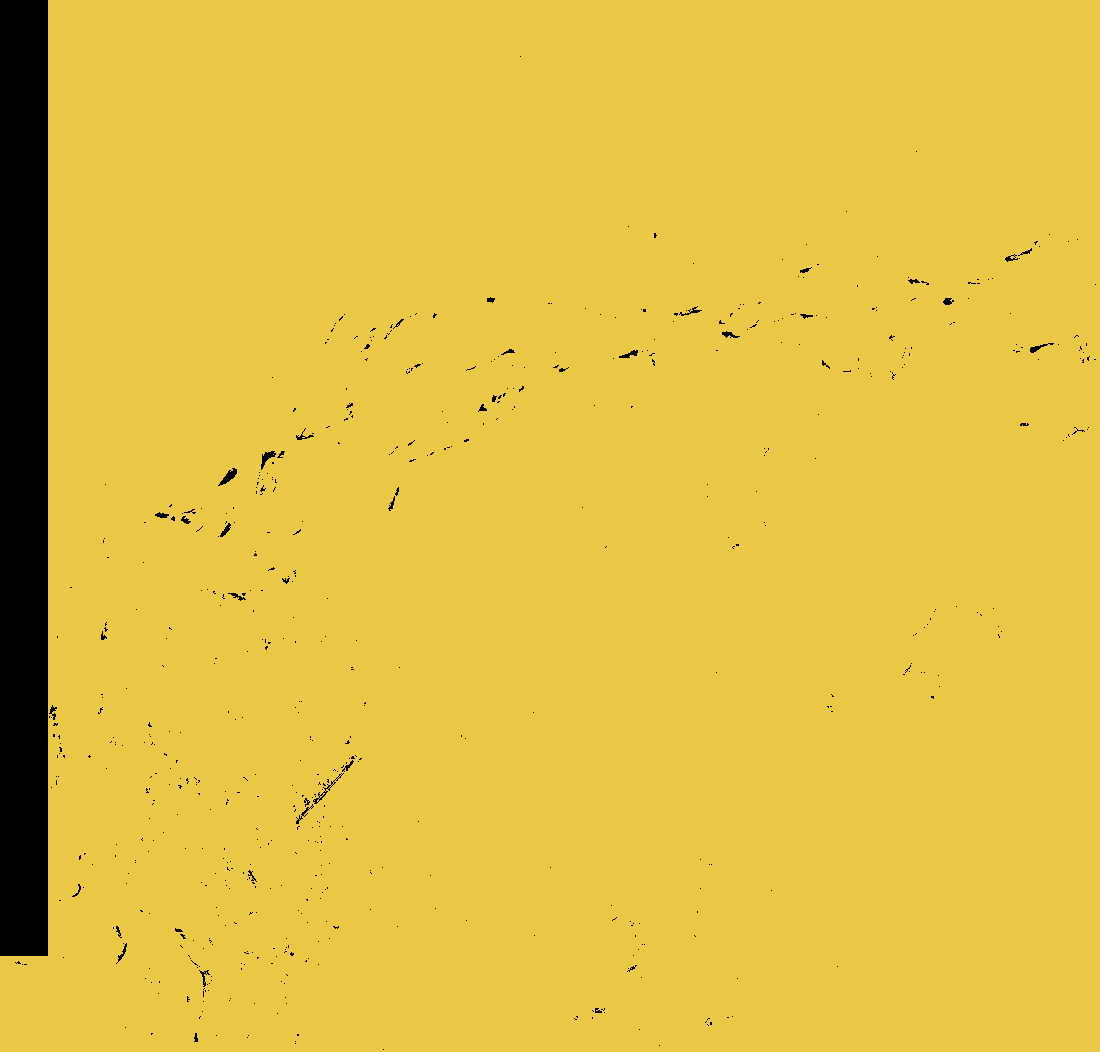} & \includegraphics[width=0.105\linewidth]{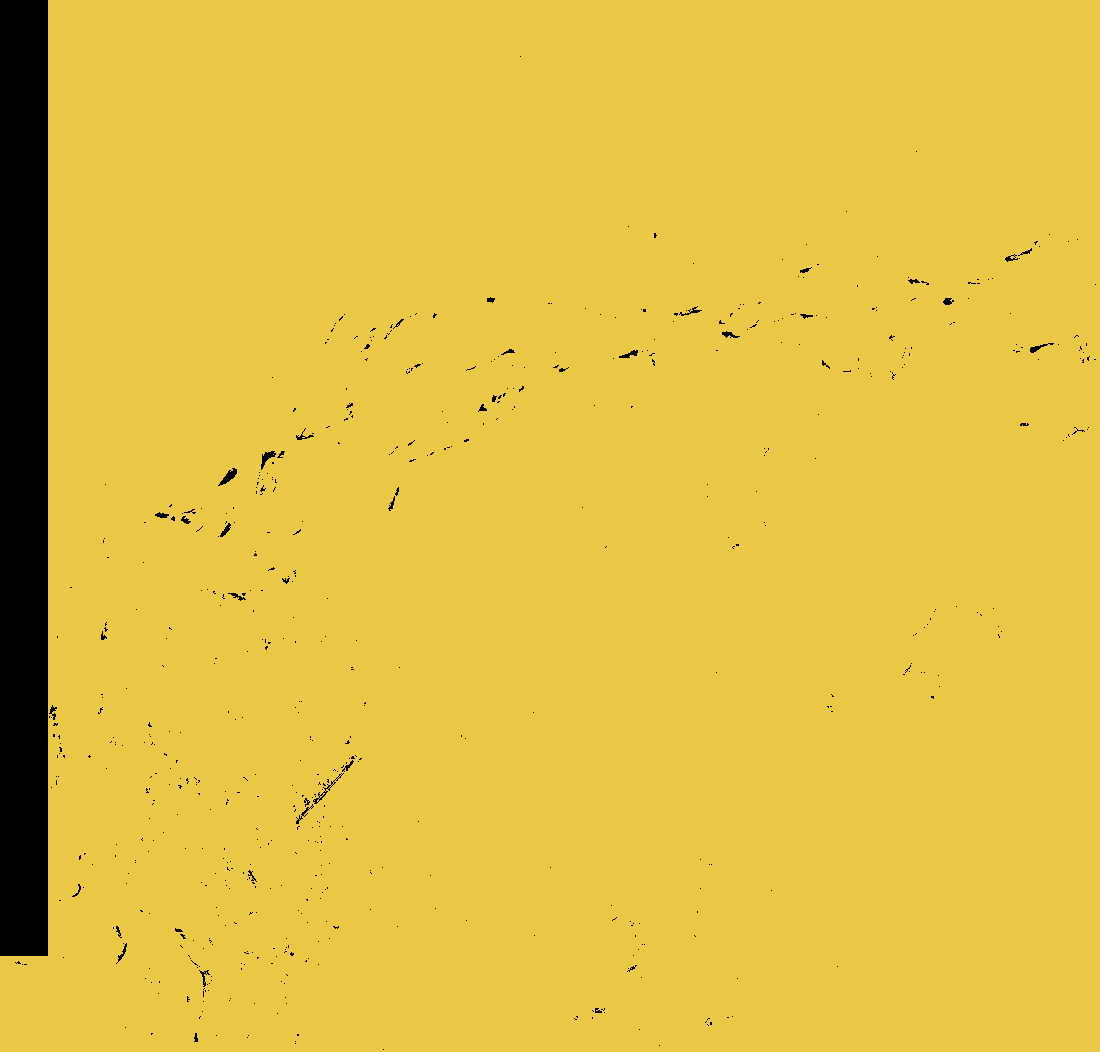} & \includegraphics[width=0.105\linewidth]{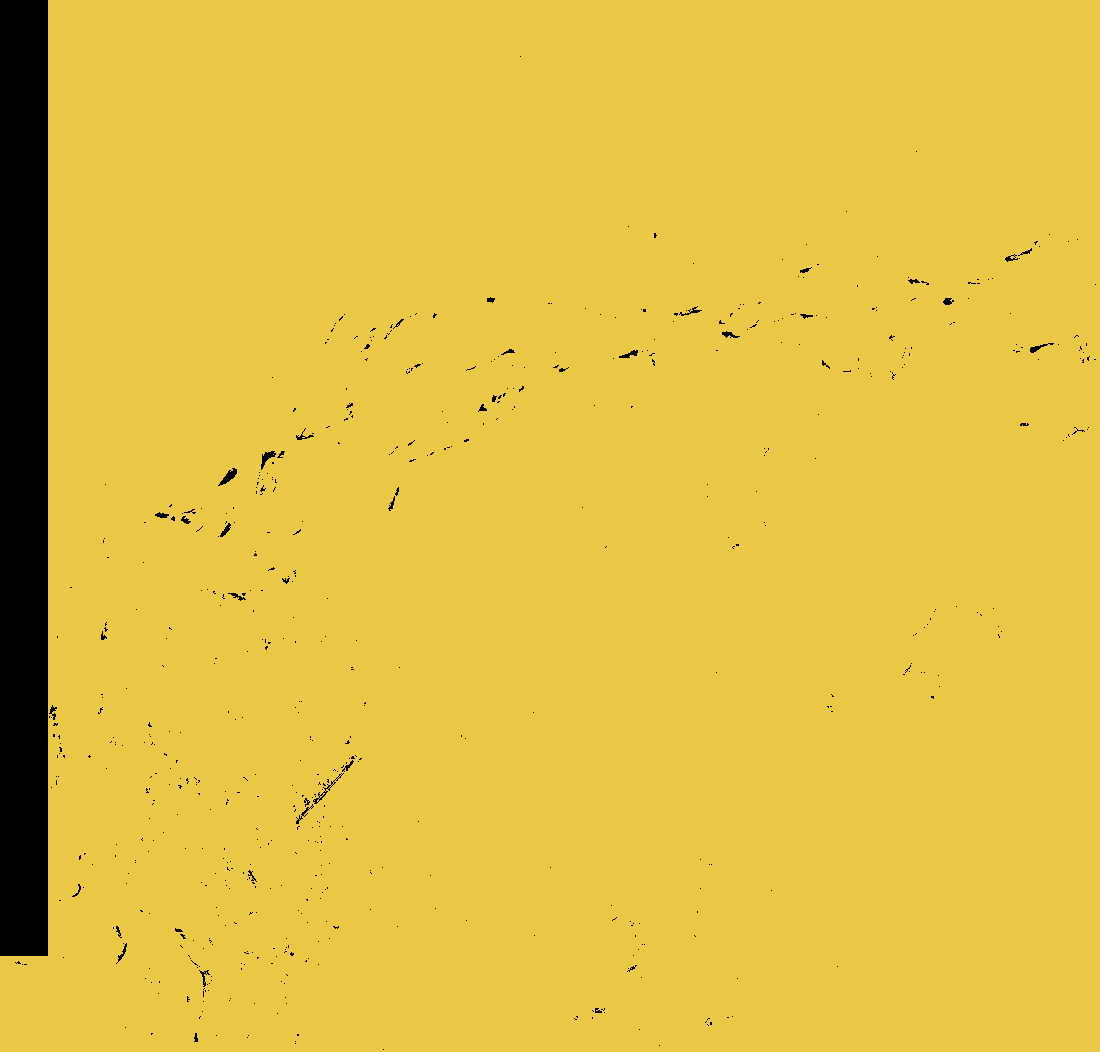} & \includegraphics[width=0.105\linewidth]{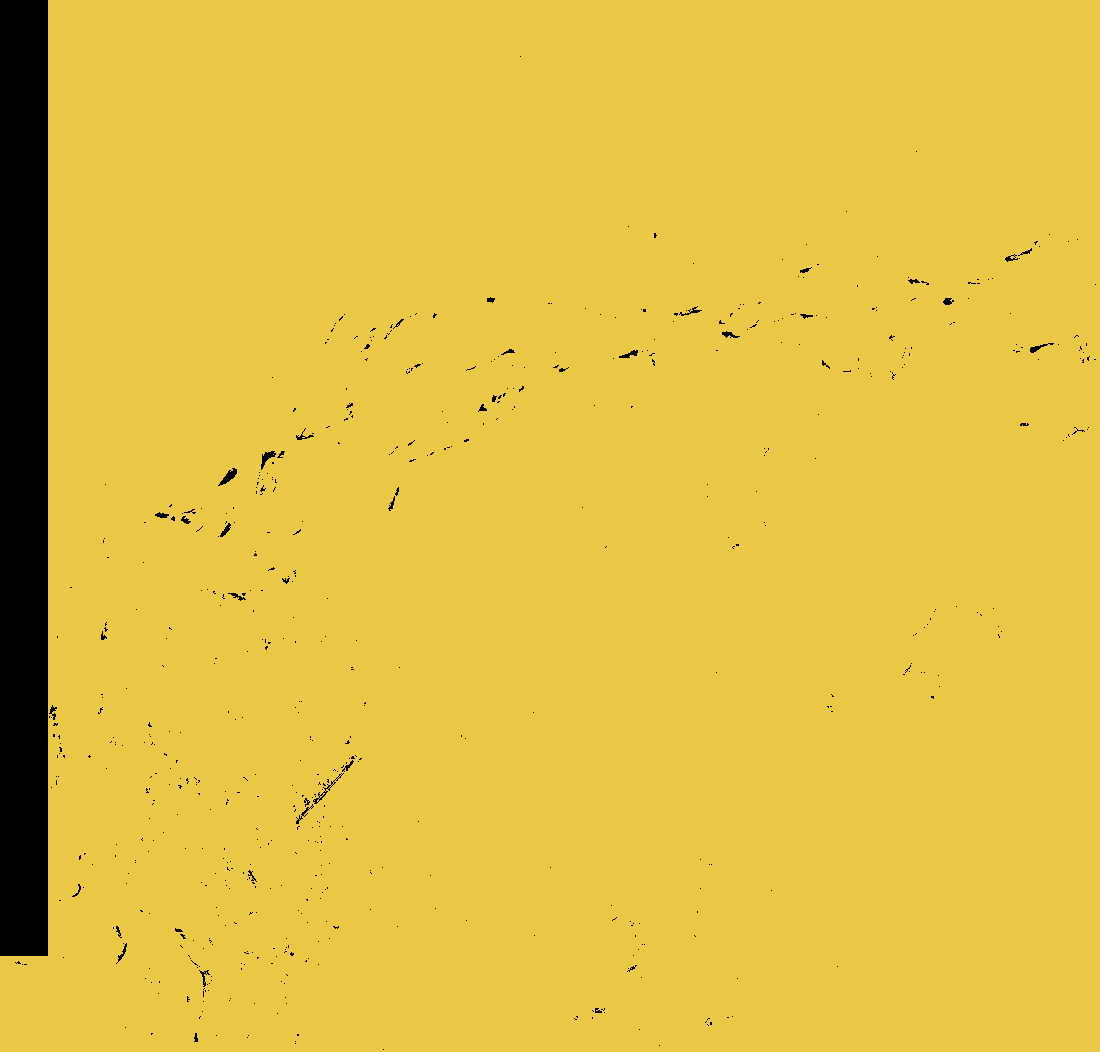} & \includegraphics[width=0.105\linewidth]{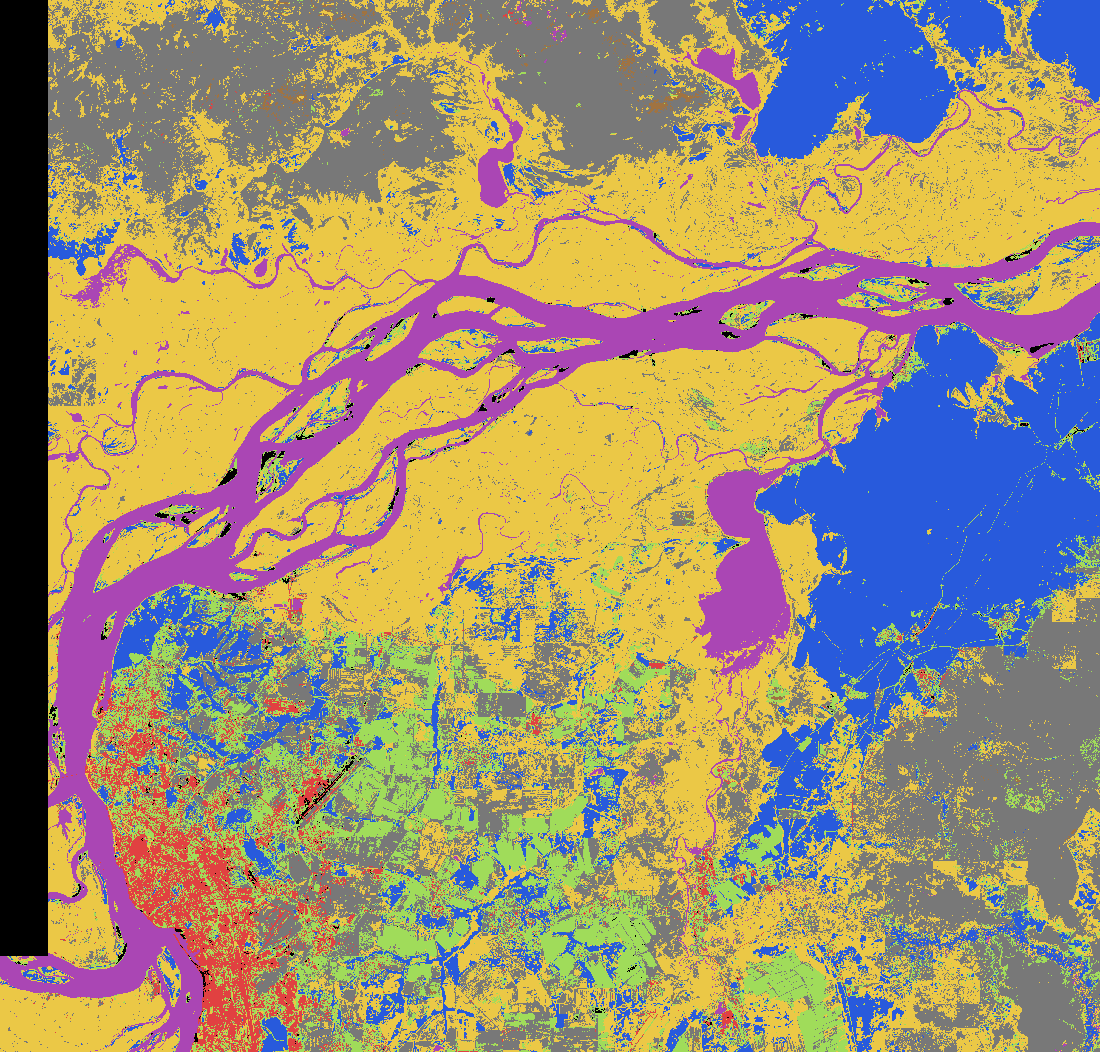}\\[1mm]
\end{tabular*}
\caption{Qualitative comparison across incremental tasks in Khabarovsk (KHA2KIP). The color legend is provided in Fig.~\ref{fig:dfc_kippa_ring_tasks}.}
\label{fig:dfc_khabarovsk_tasks}
\end{figure}

\begin{figure}[!t]
\centering\scriptsize
\setlength{\tabcolsep}{0pt}
\renewcommand{\arraystretch}{1.0}
\begin{tabular*}{\linewidth}{@{\extracolsep{\fill}}l*{8}{c}@{}}
 & \textbf{GT} & \textbf{JASCL} & \textbf{XIL} & \textbf{GeCo} & \textbf{SoMA} & \textbf{DCA} & \textbf{SJT-Net} & \textbf{Ours}\\[1mm]
\textbf{T0} & \includegraphics[width=0.105\linewidth]{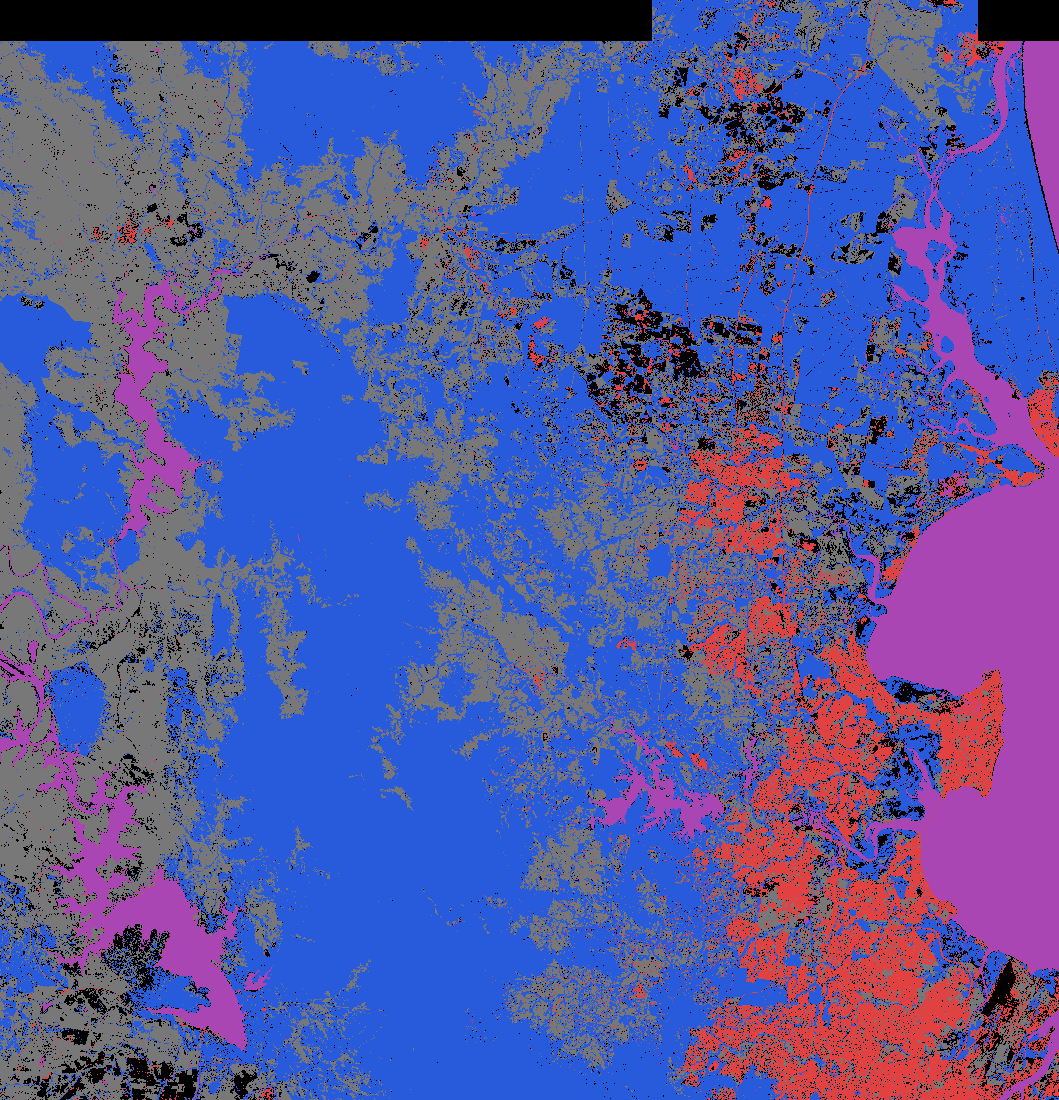} & \includegraphics[width=0.105\linewidth]{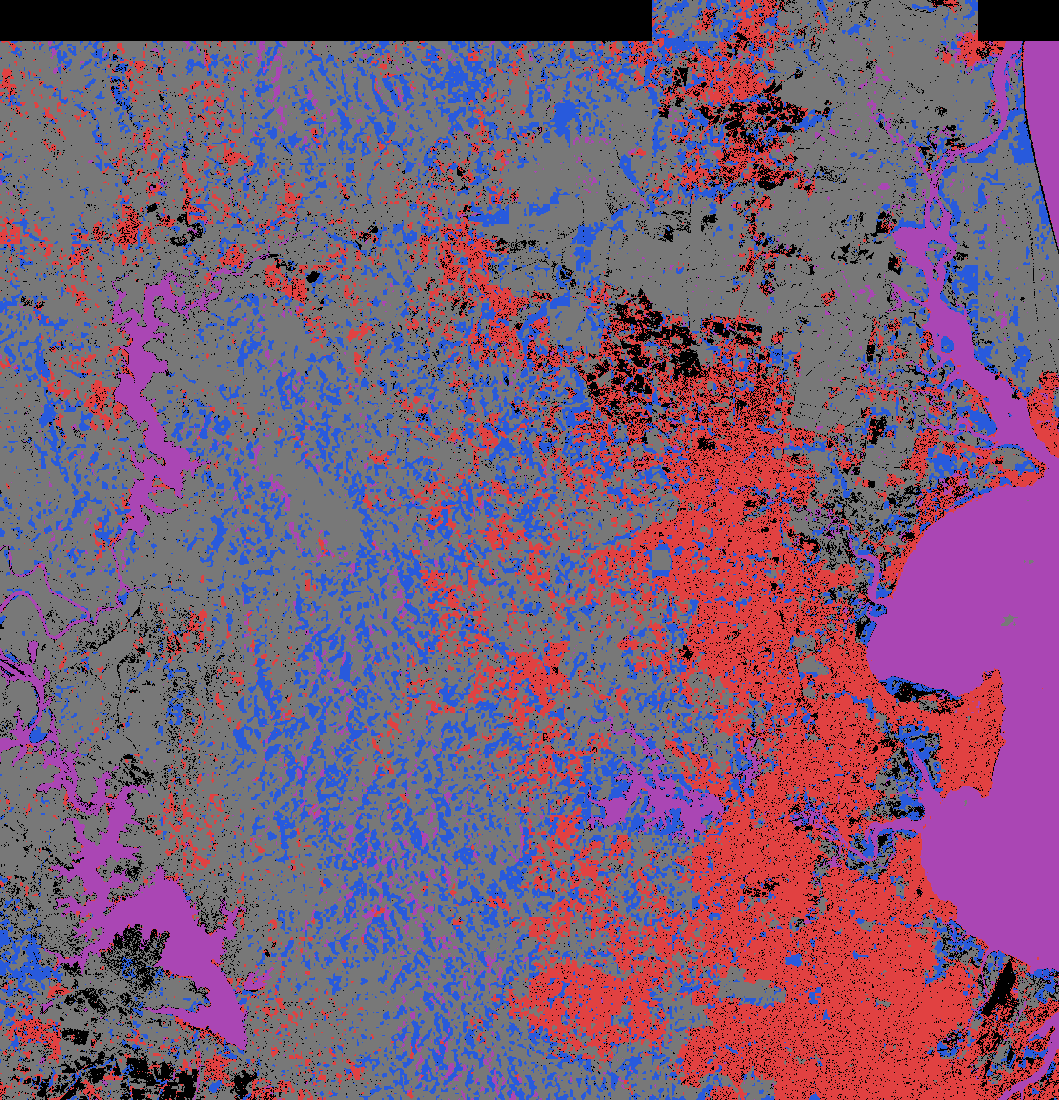} & \includegraphics[width=0.105\linewidth]{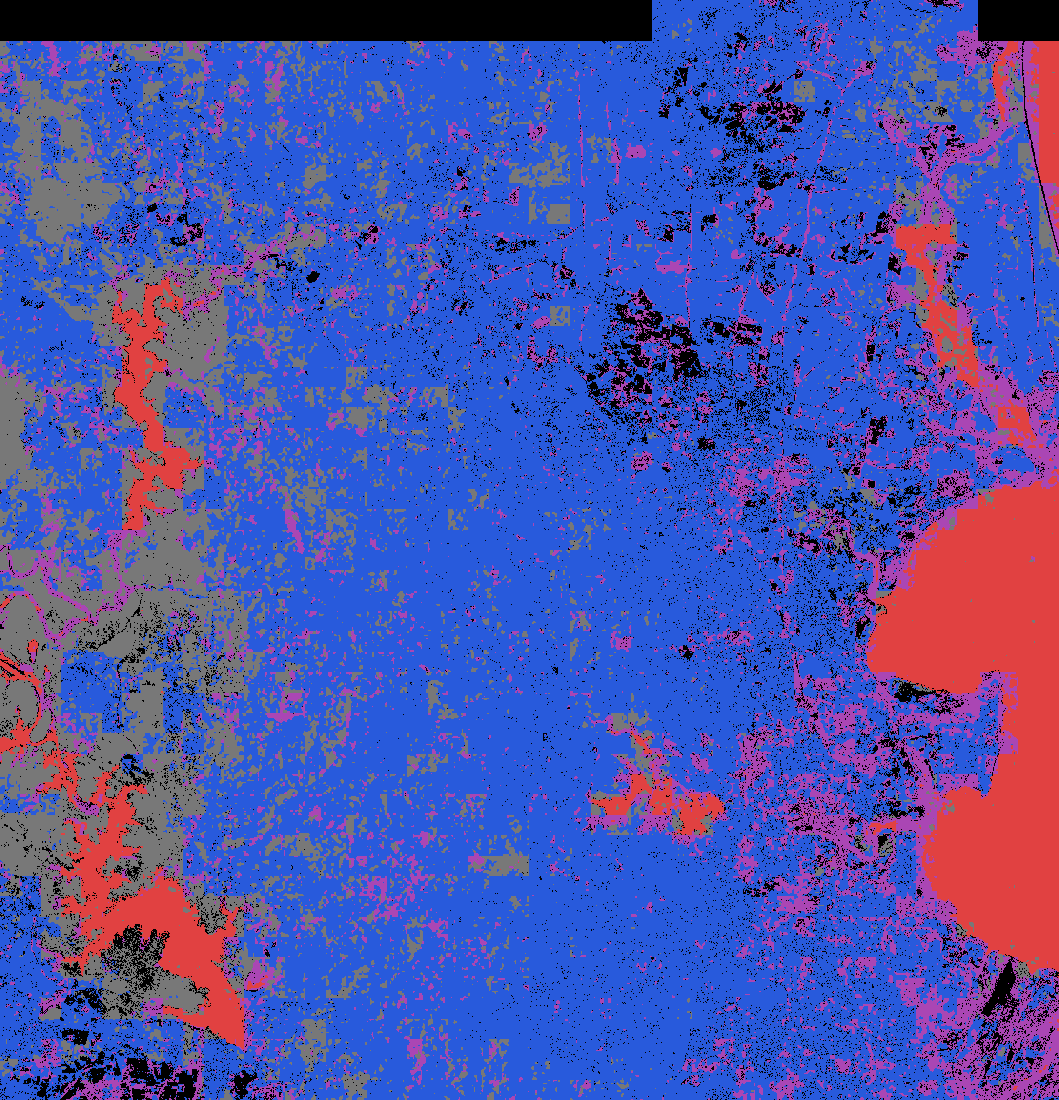} & \includegraphics[width=0.105\linewidth]{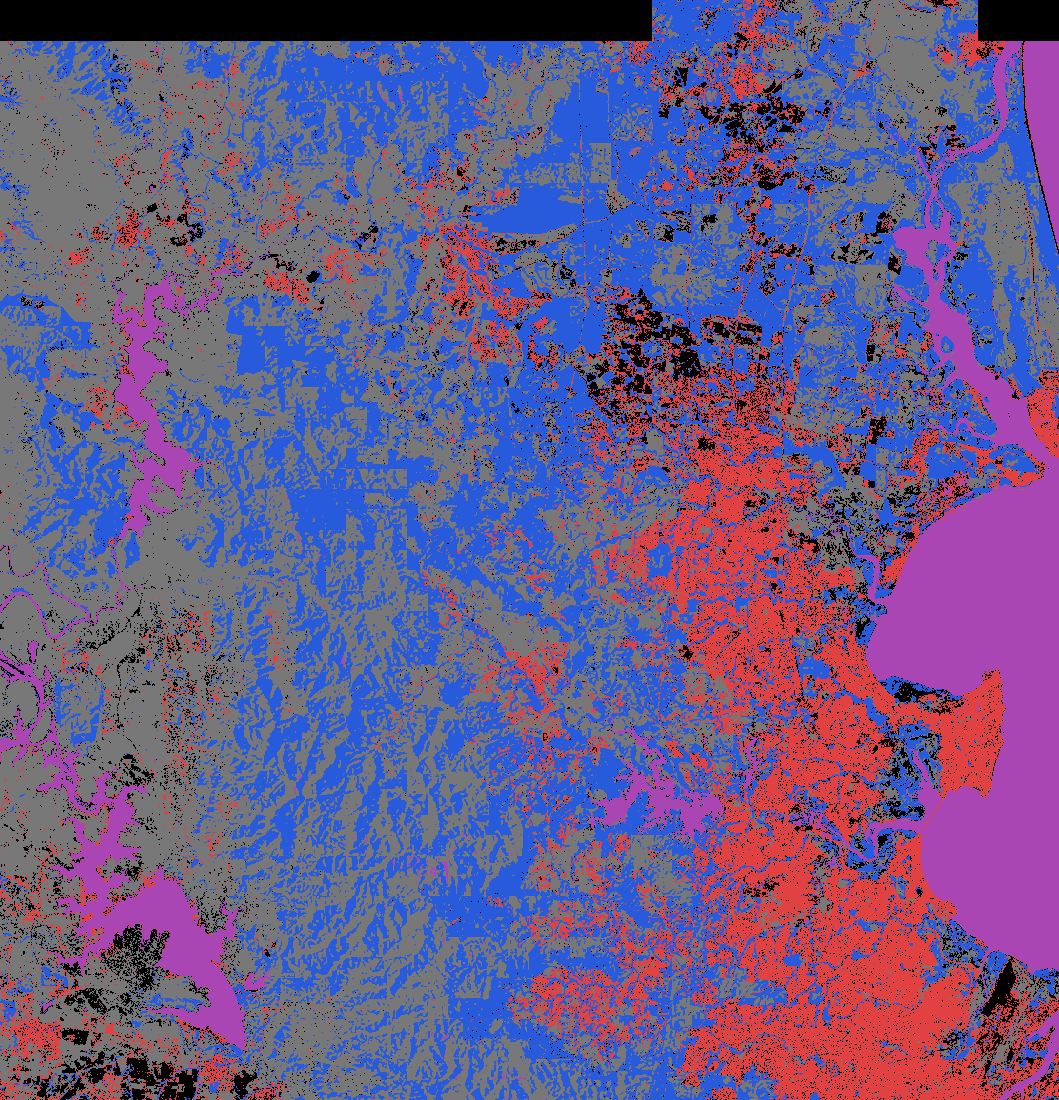} & \includegraphics[width=0.105\linewidth]{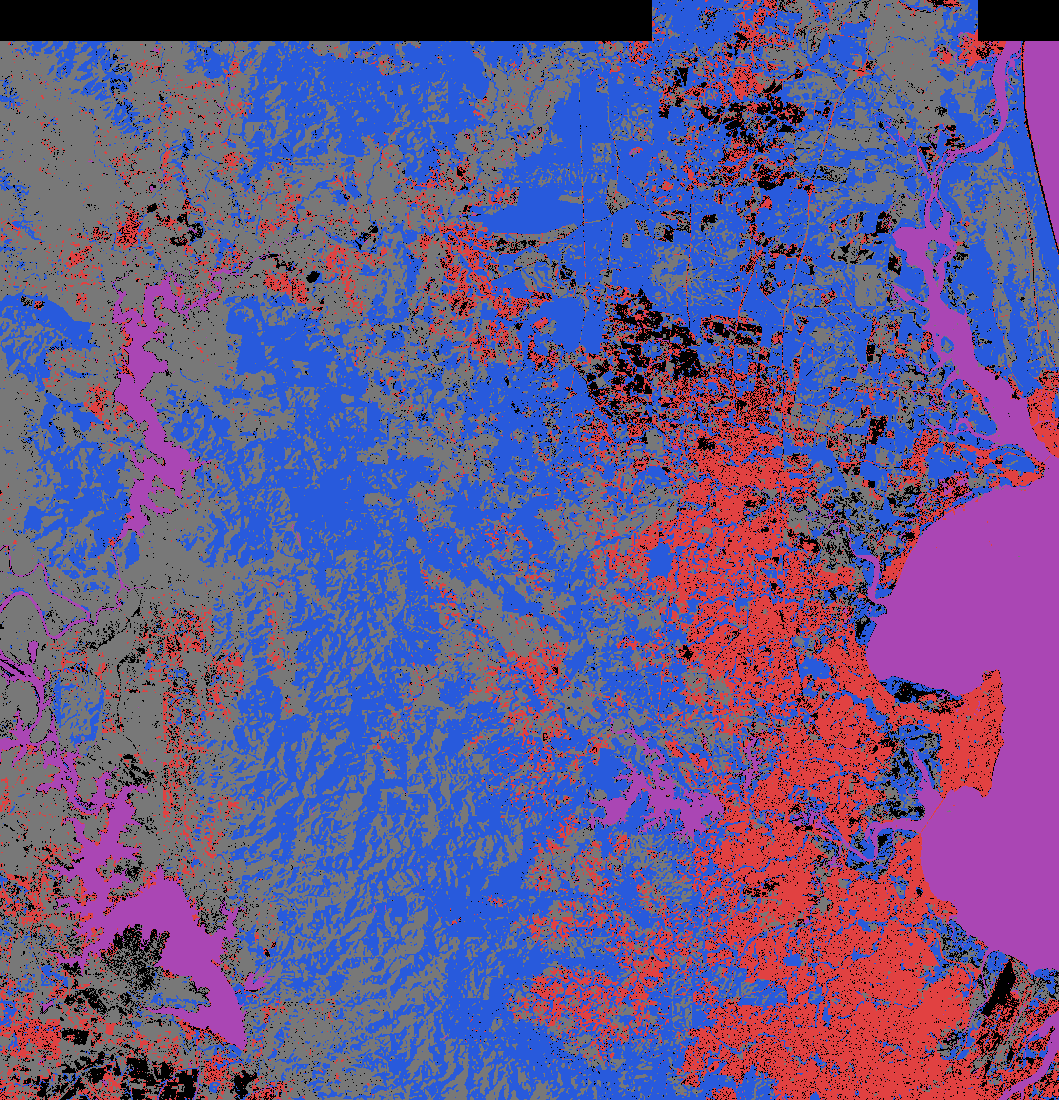} & \includegraphics[width=0.105\linewidth]{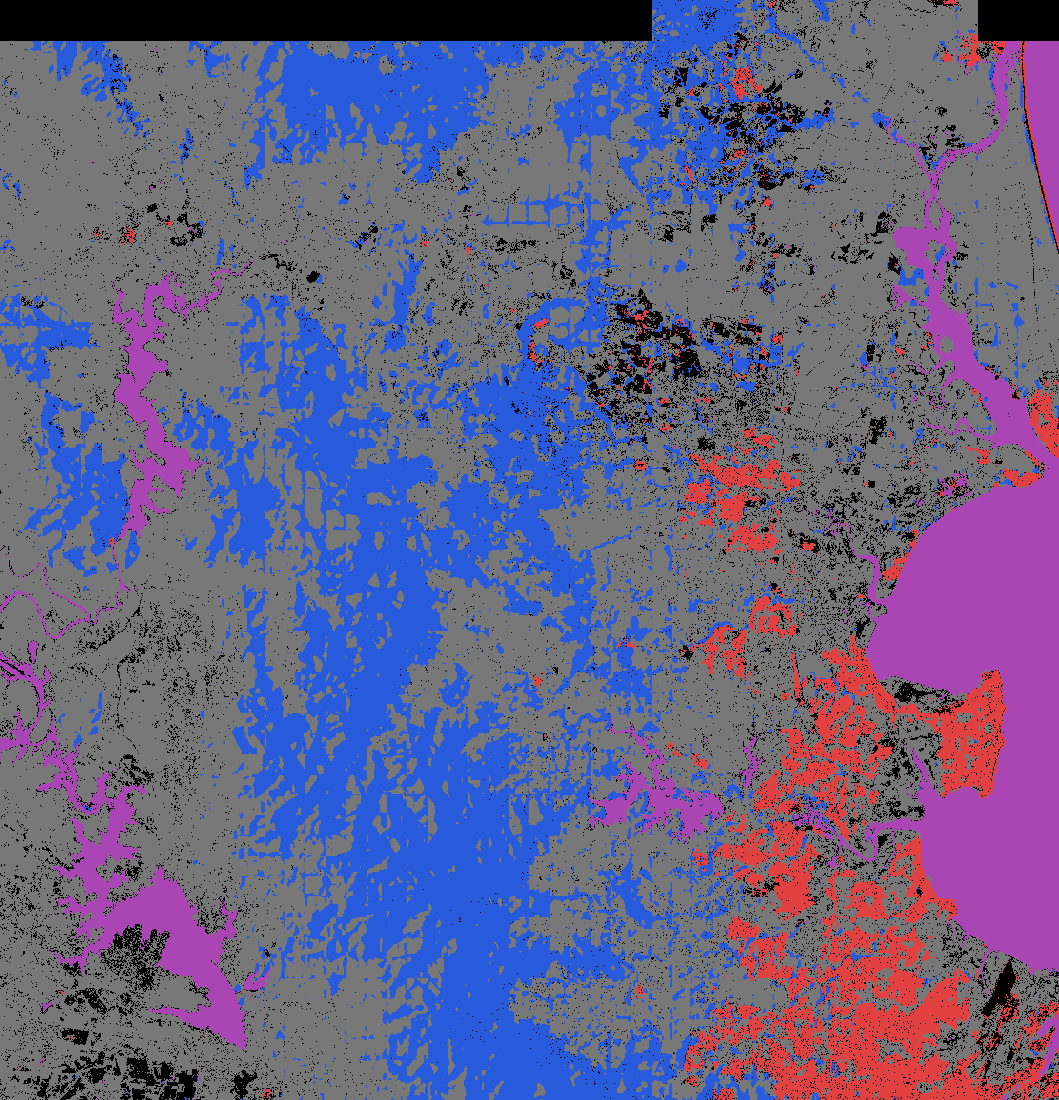} & \includegraphics[width=0.105\linewidth]{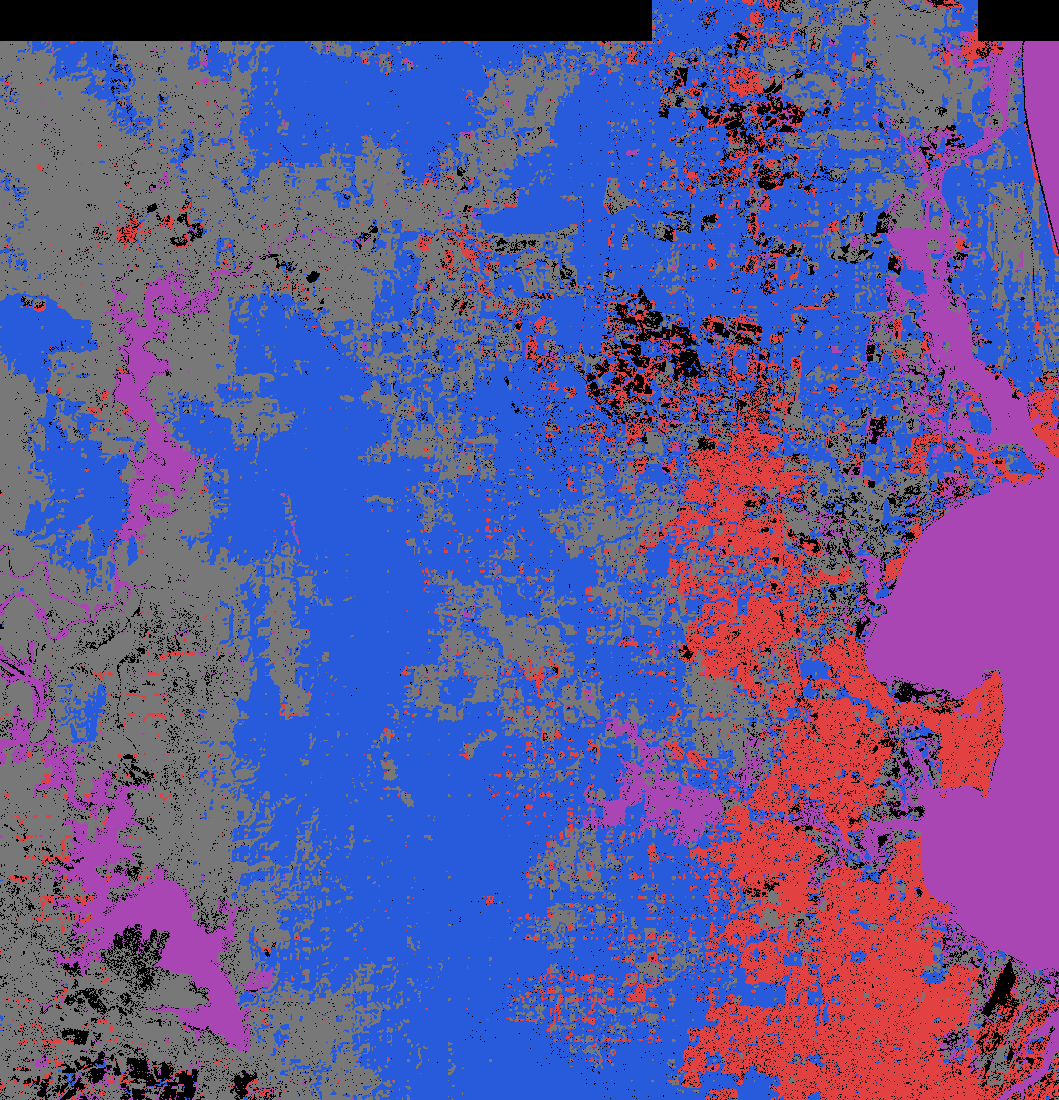} & \includegraphics[width=0.105\linewidth]{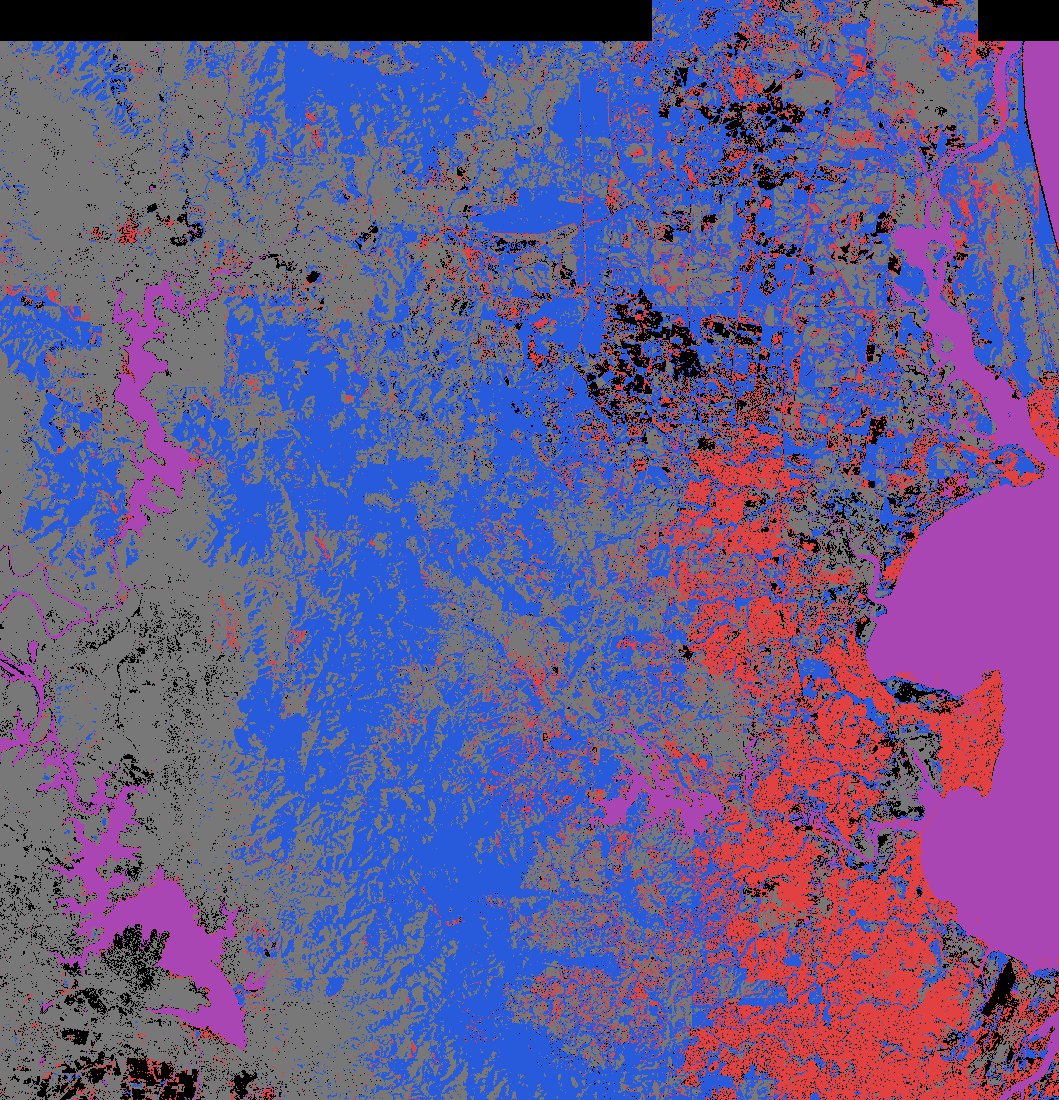}\\[1mm]
\textbf{T1} & \includegraphics[width=0.105\linewidth]{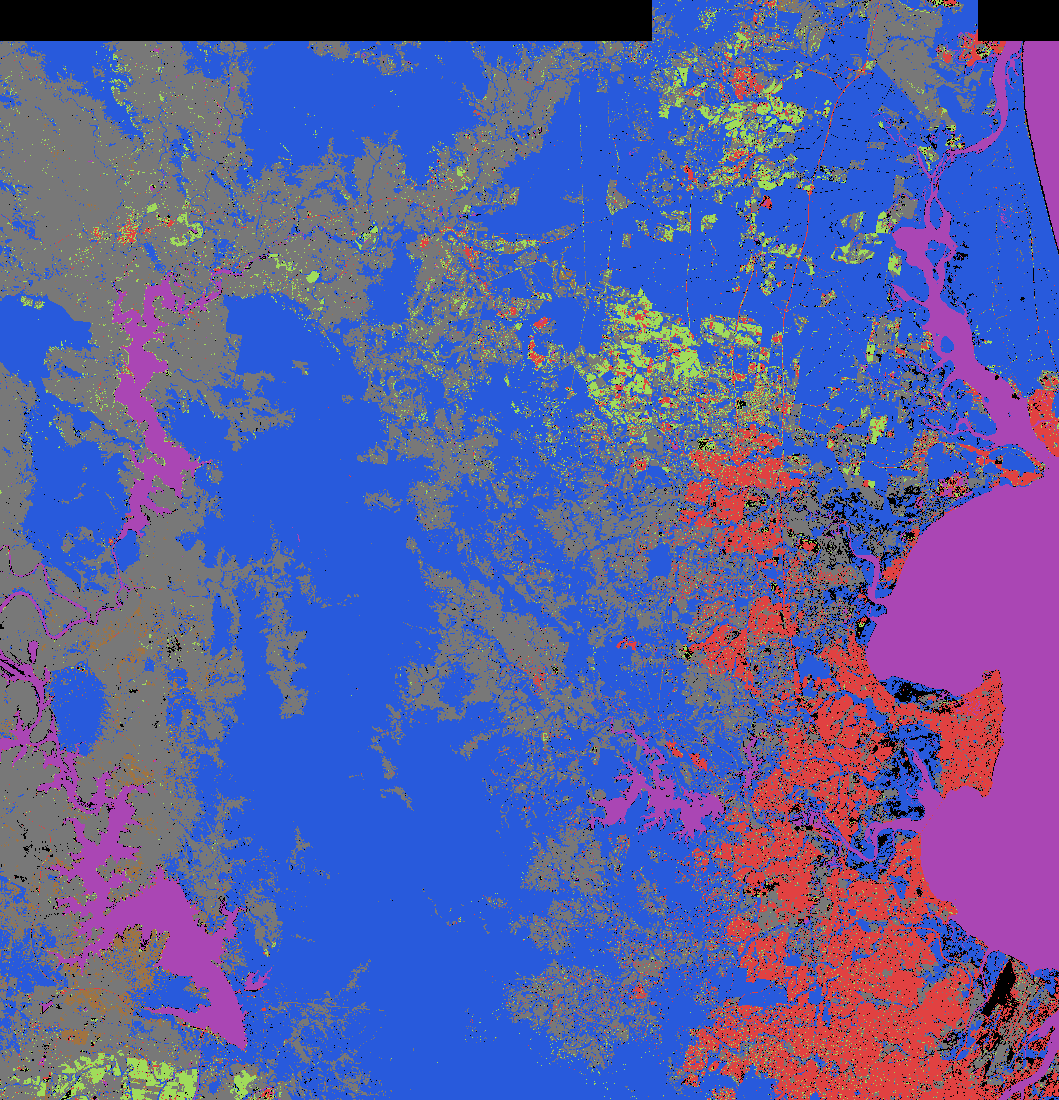} & \includegraphics[width=0.105\linewidth]{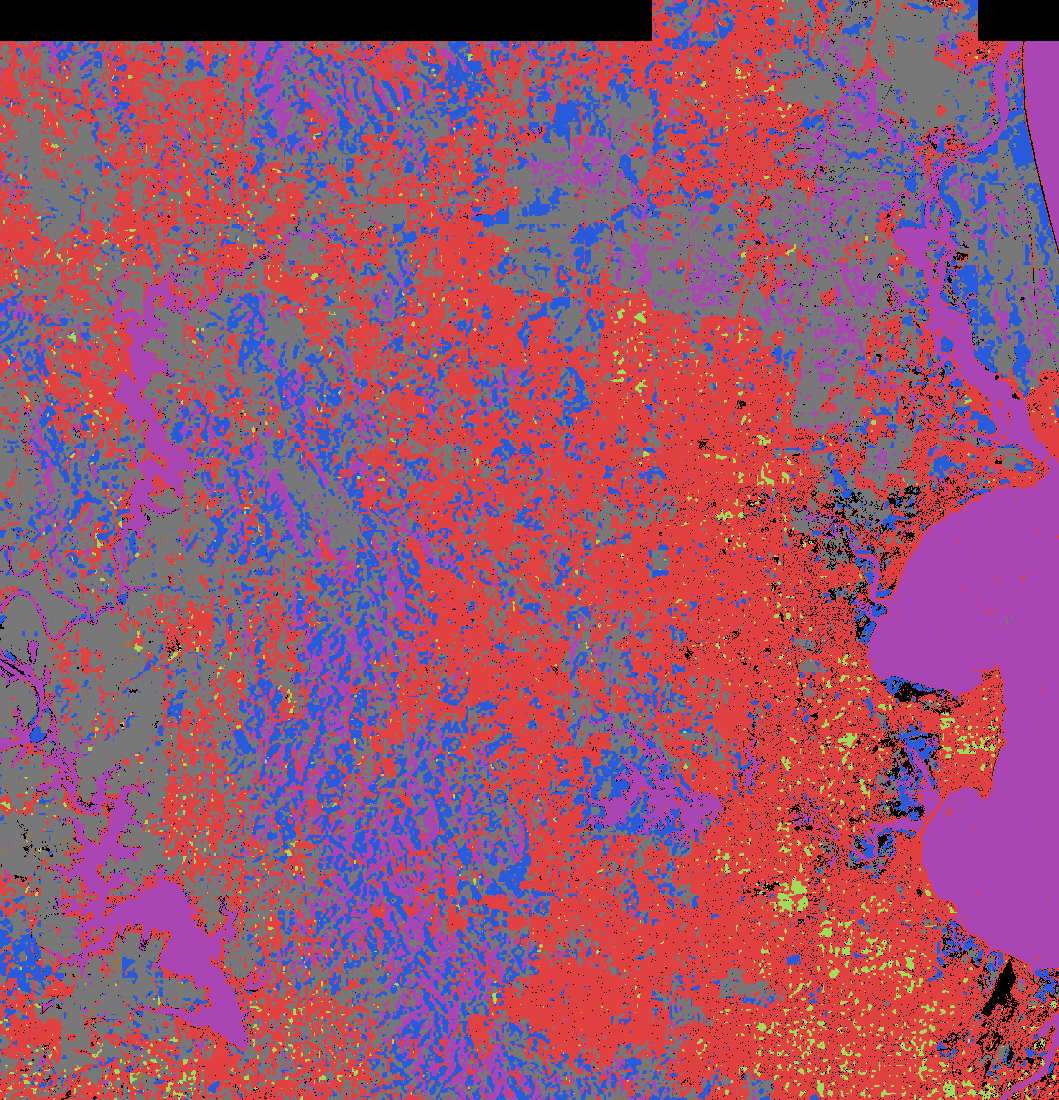} & \includegraphics[width=0.105\linewidth]{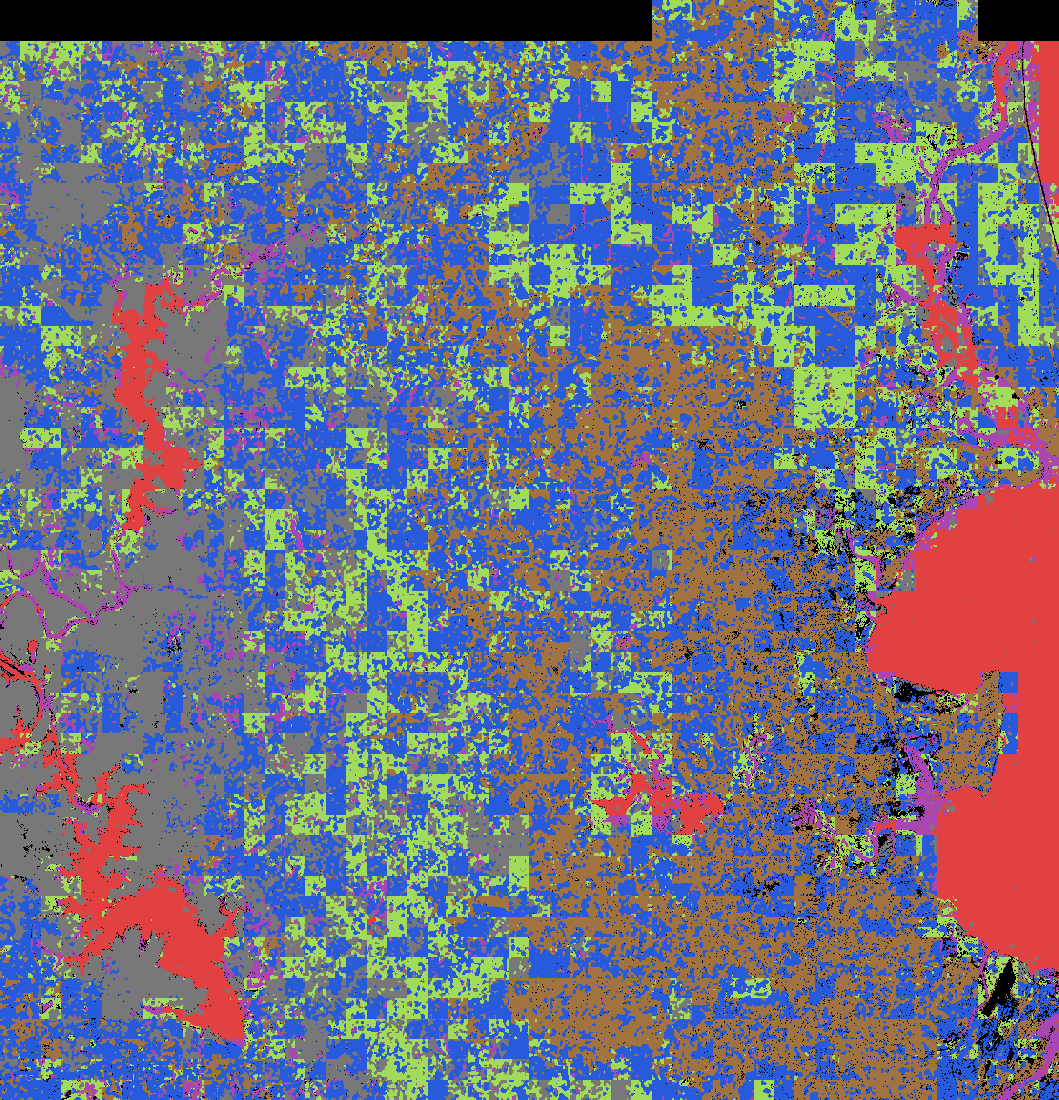} & \includegraphics[width=0.105\linewidth]{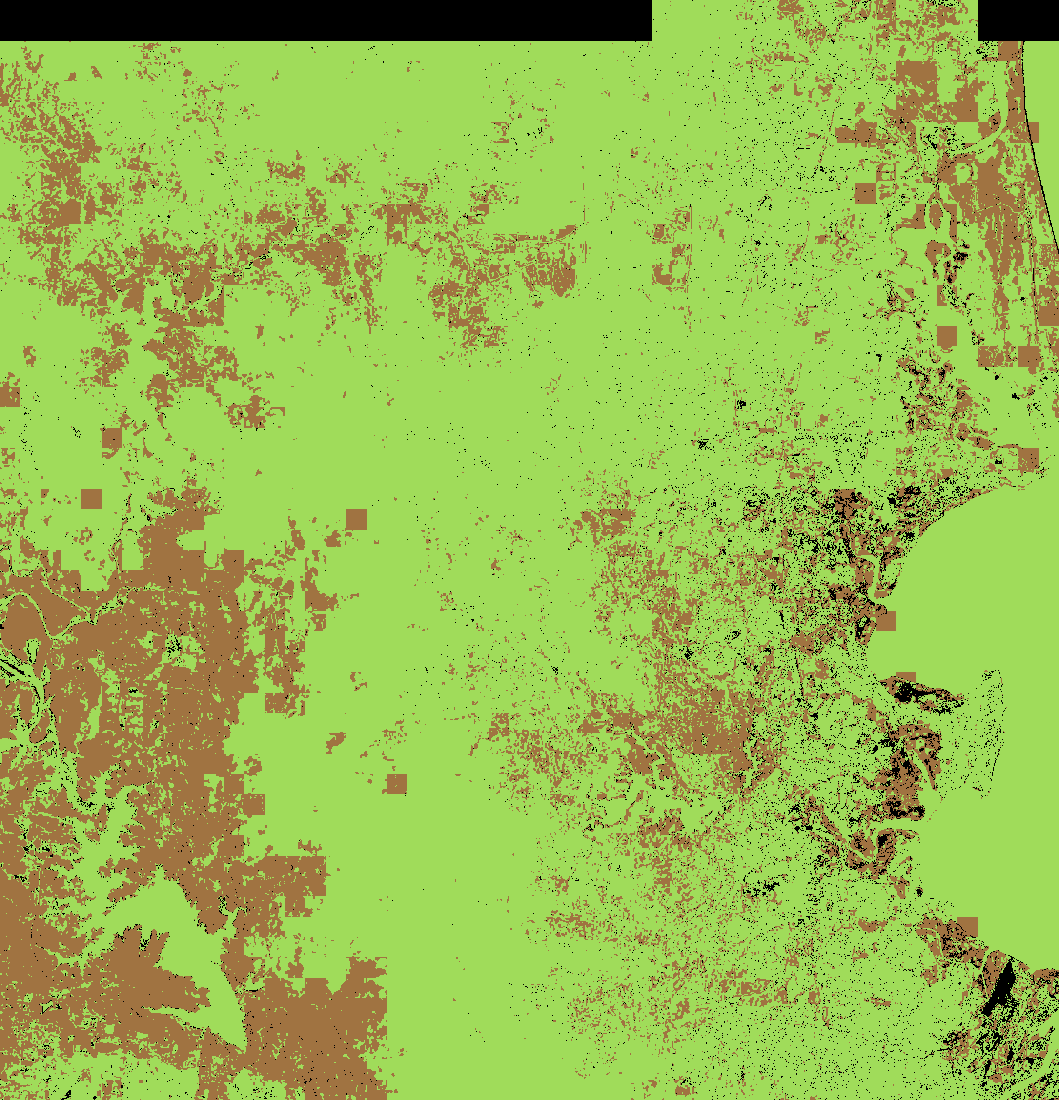} & \includegraphics[width=0.105\linewidth]{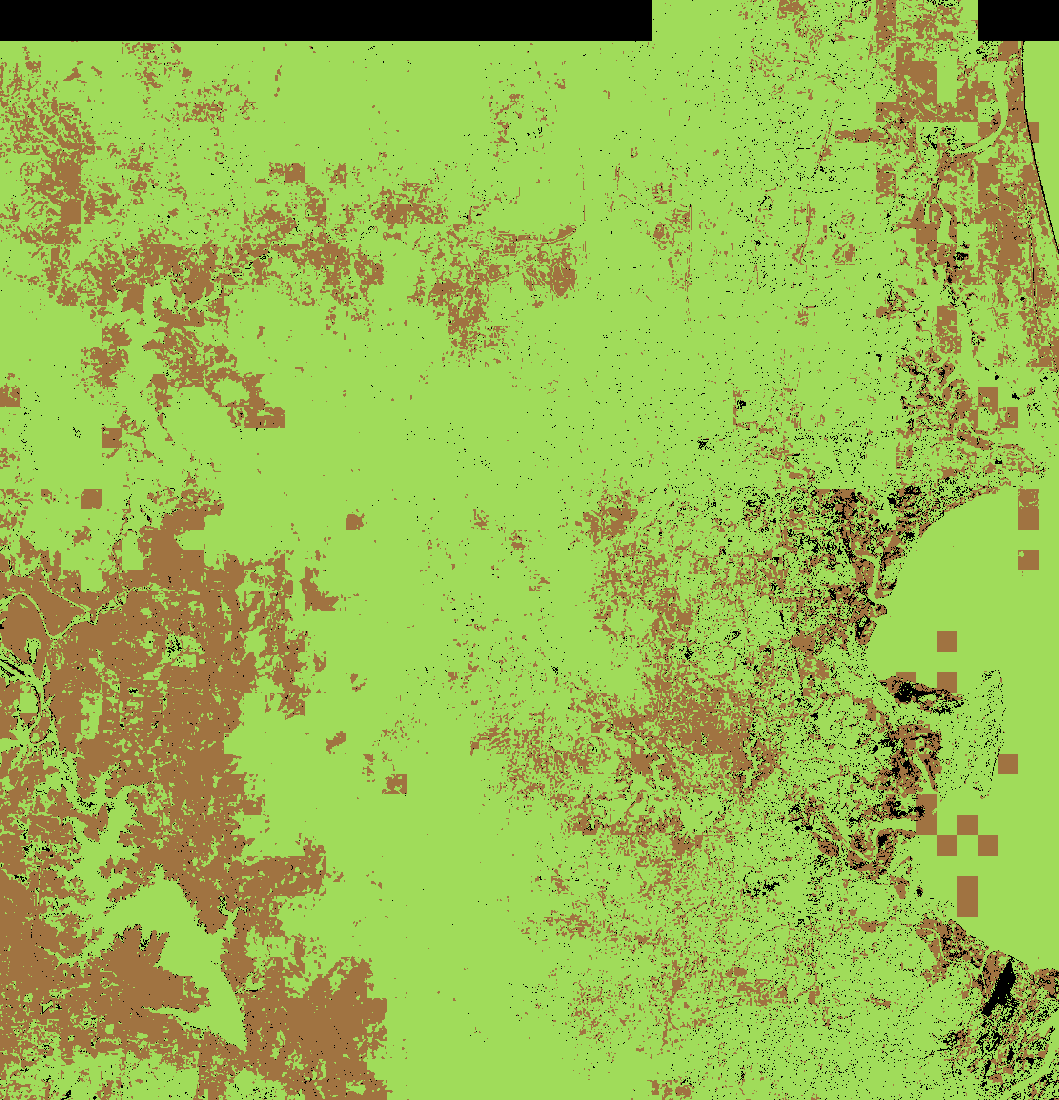} & \includegraphics[width=0.105\linewidth]{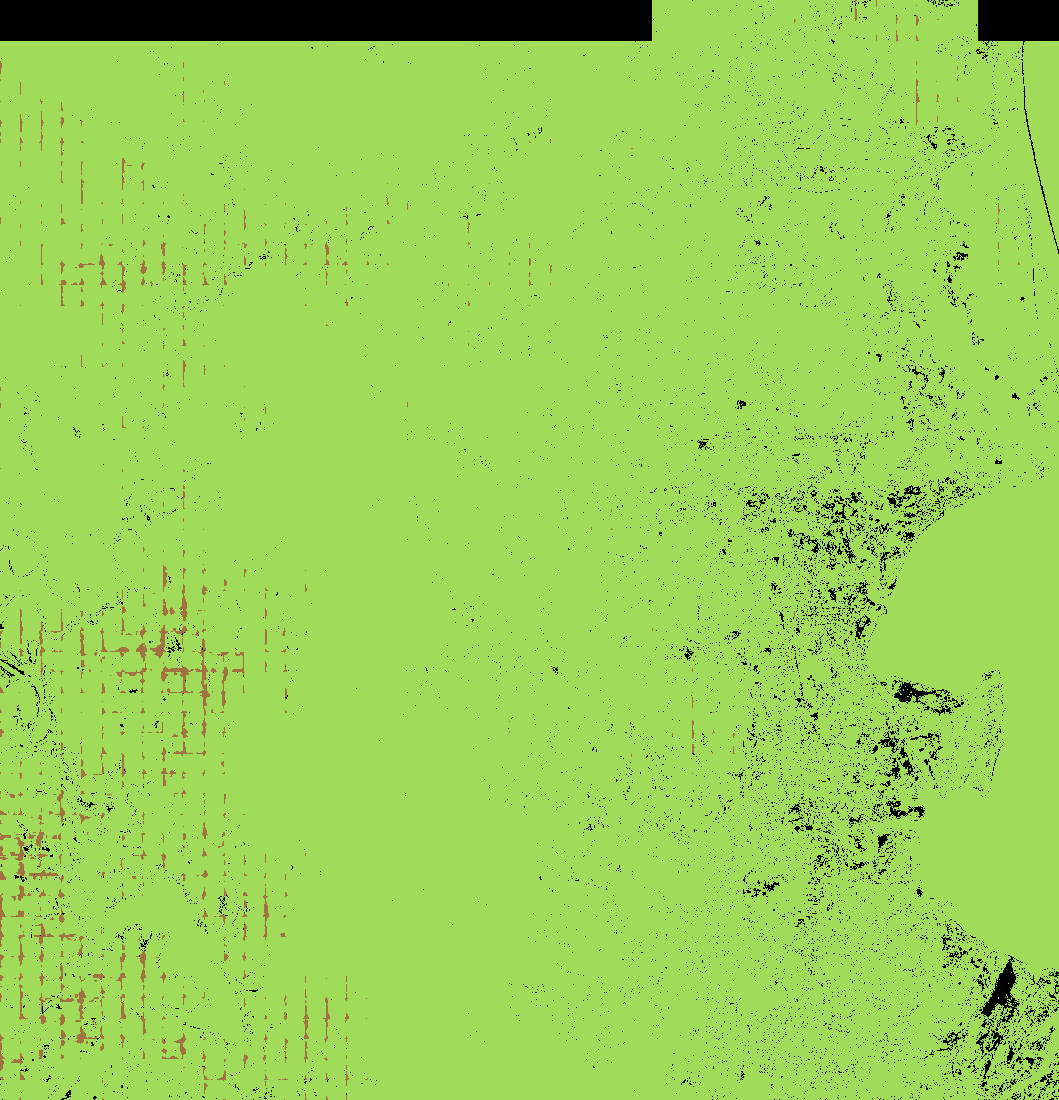} & \includegraphics[width=0.105\linewidth]{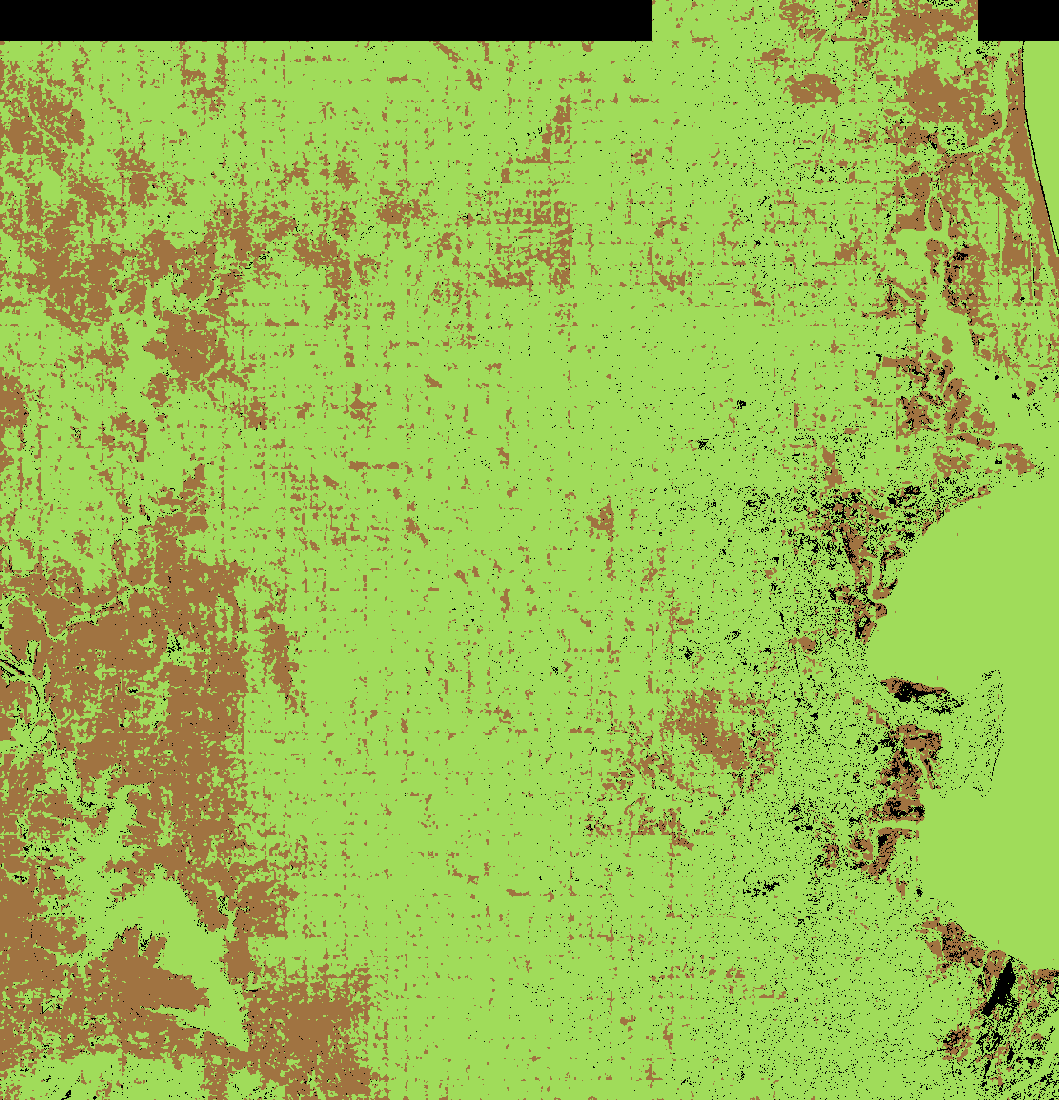} & \includegraphics[width=0.105\linewidth]{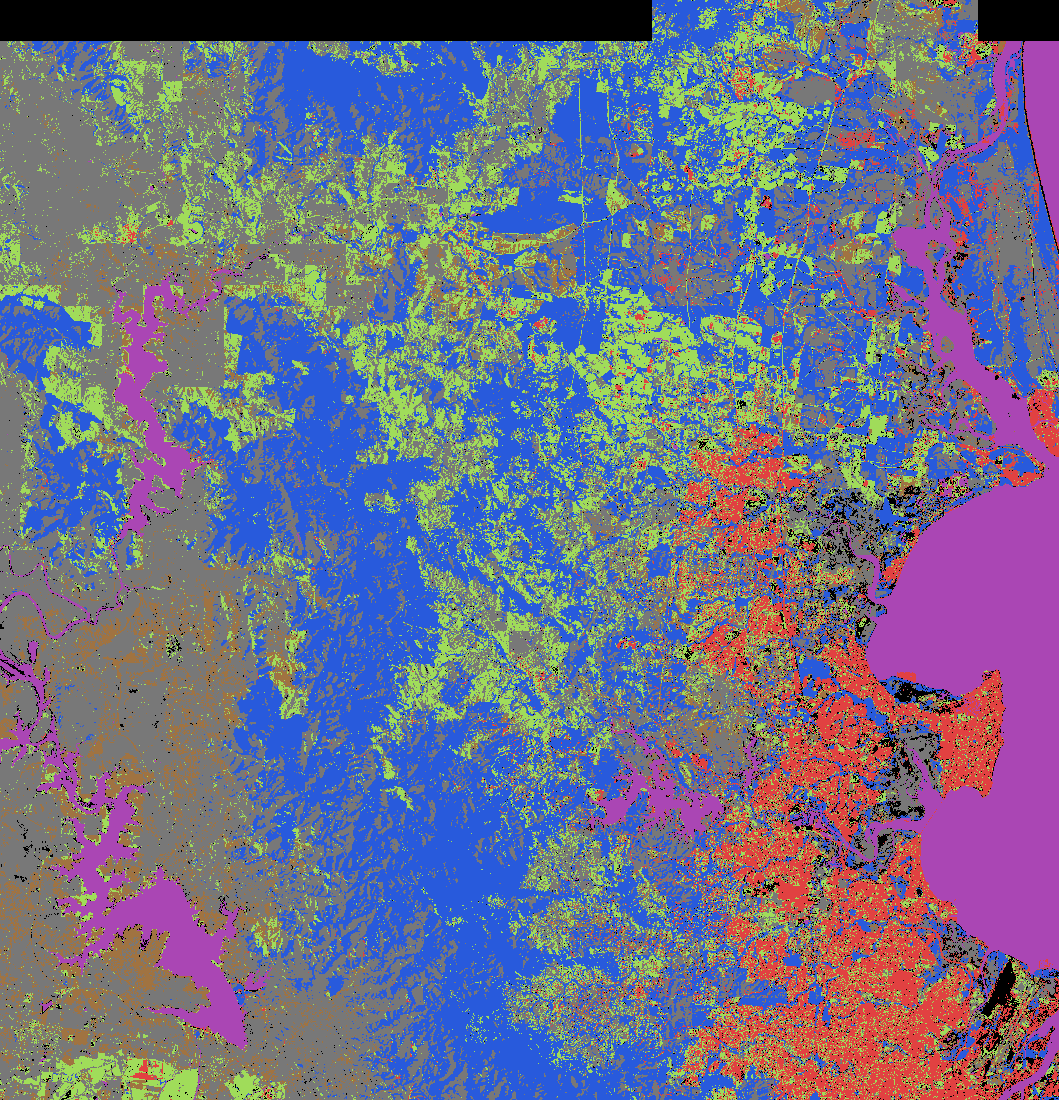}\\[1mm]
\textbf{T2} & \includegraphics[width=0.105\linewidth]{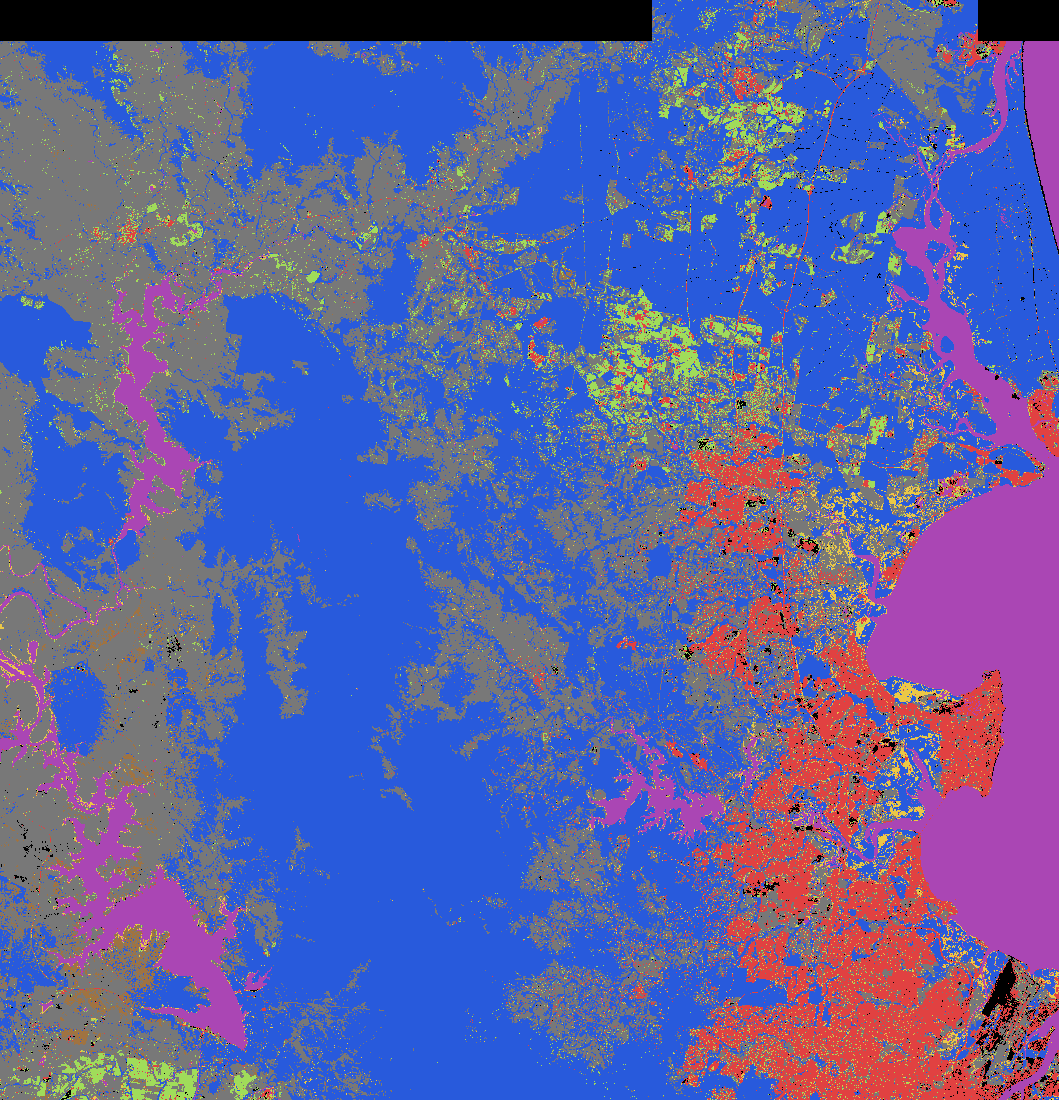} & \includegraphics[width=0.105\linewidth]{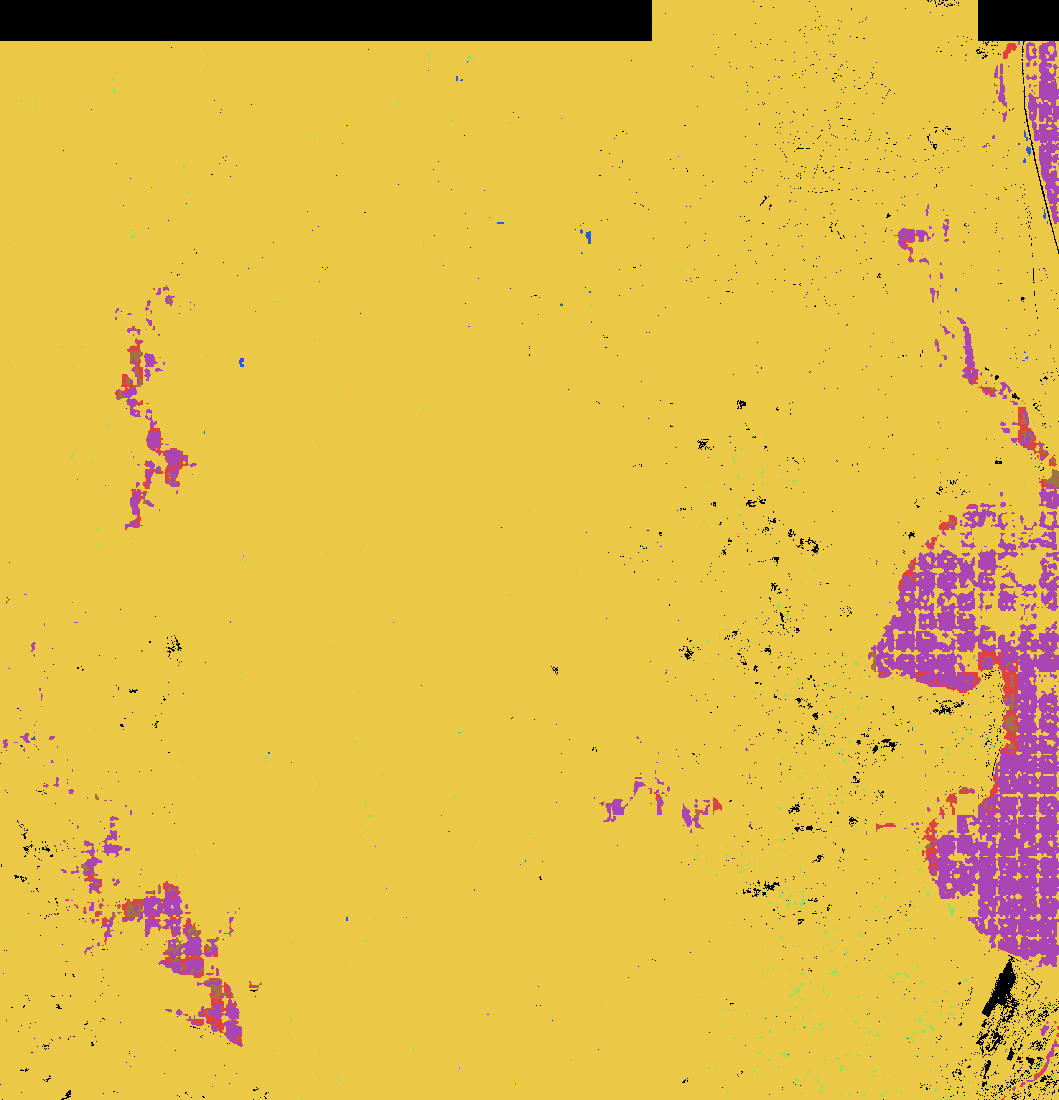} & \includegraphics[width=0.105\linewidth]{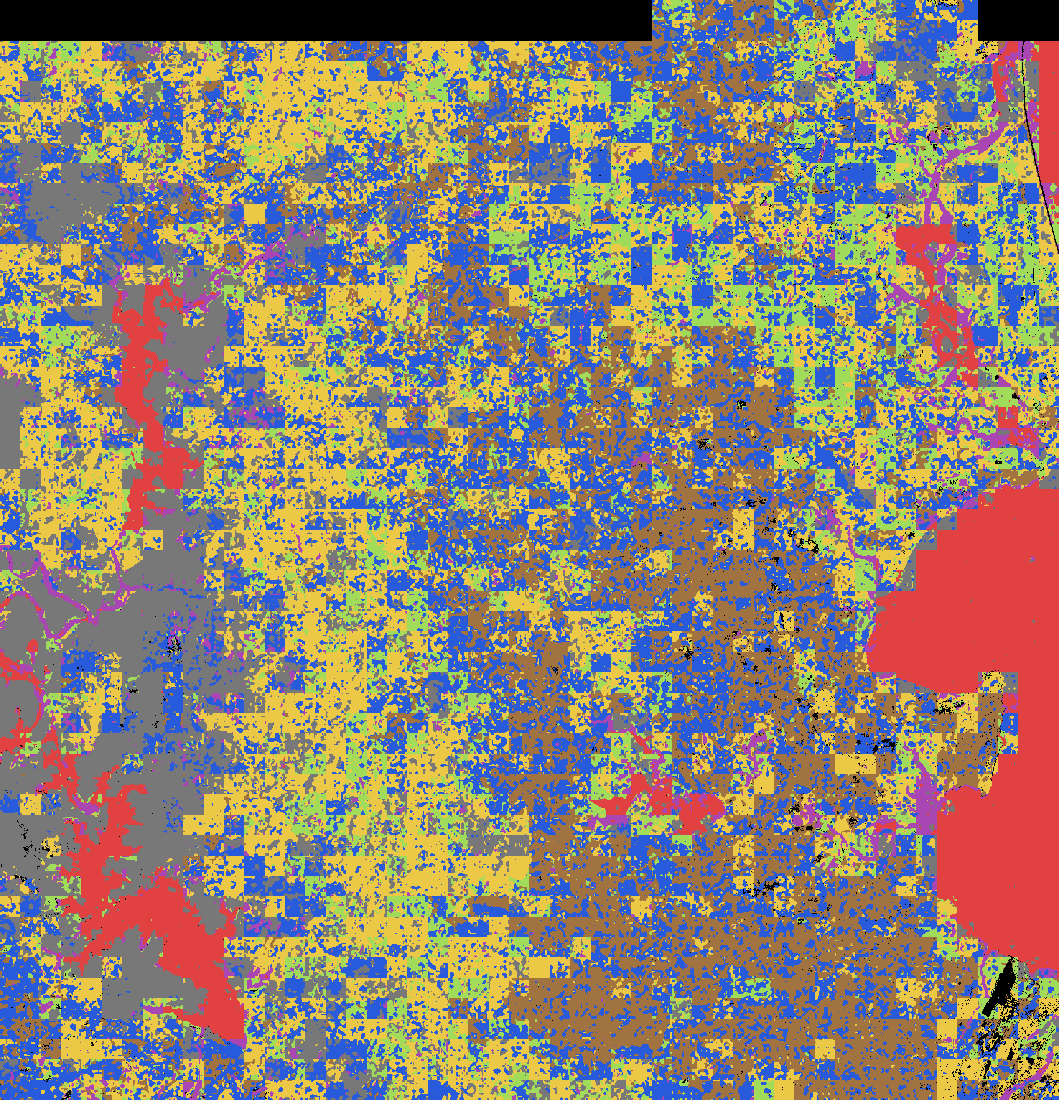} & \includegraphics[width=0.105\linewidth]{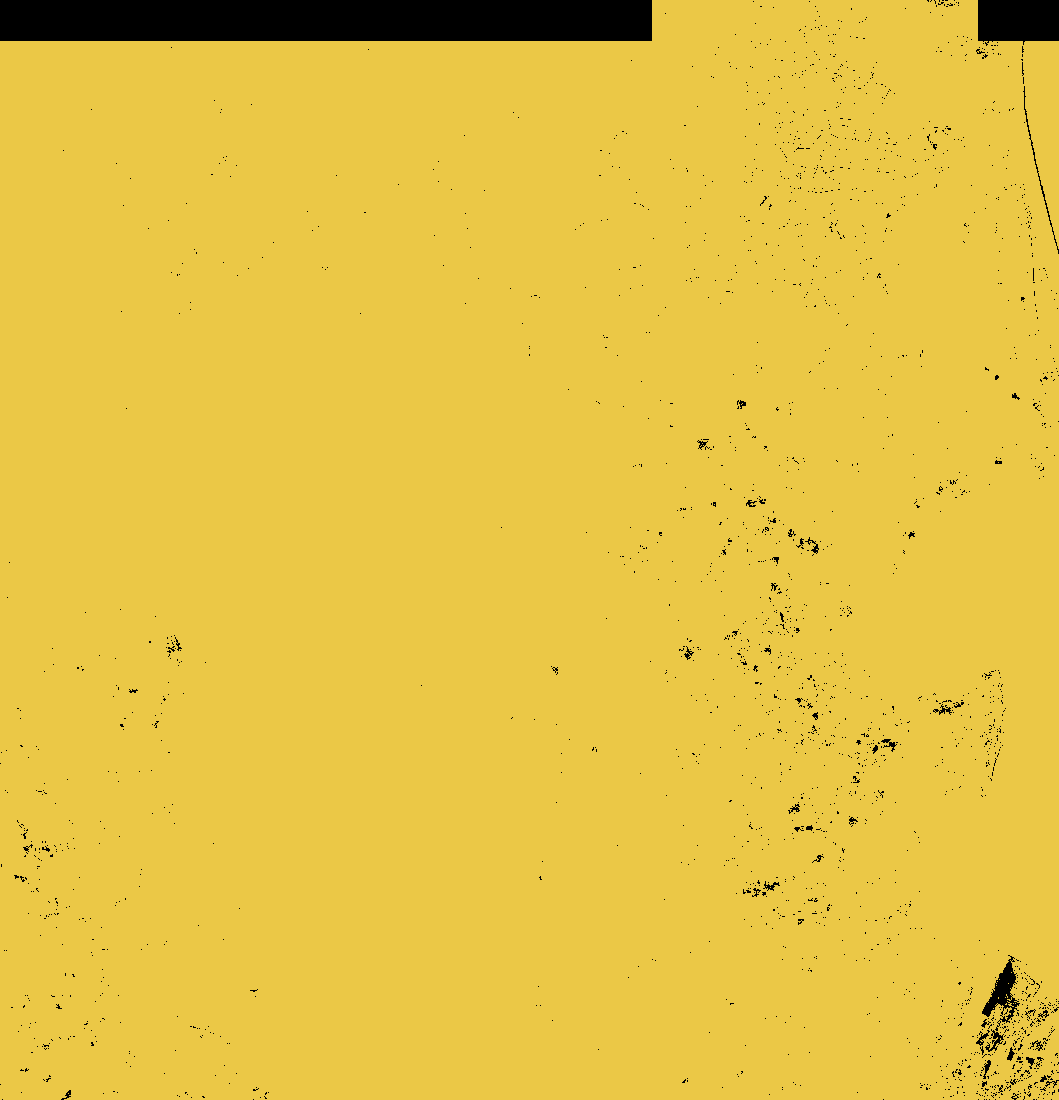} & \includegraphics[width=0.105\linewidth]{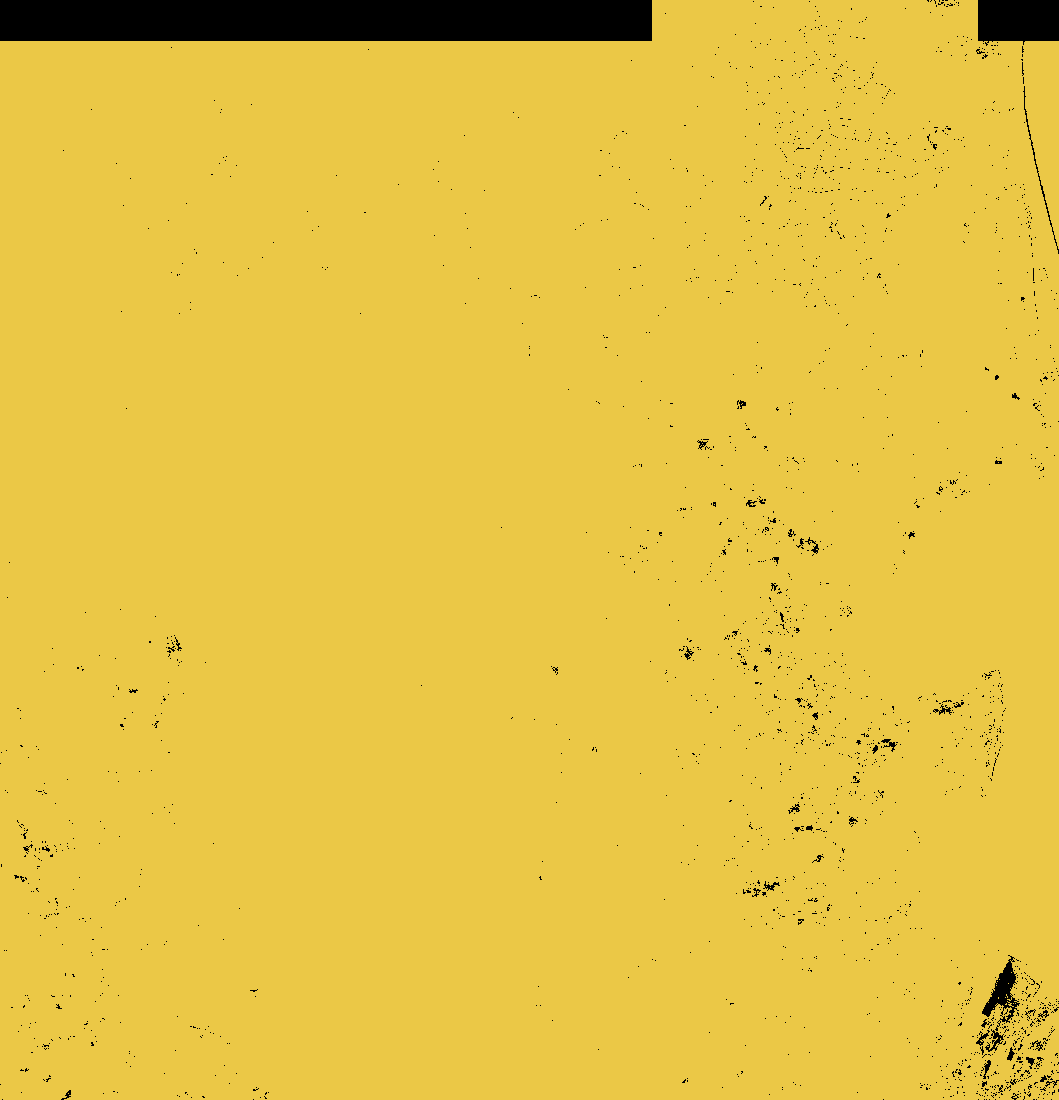} & \includegraphics[width=0.105\linewidth]{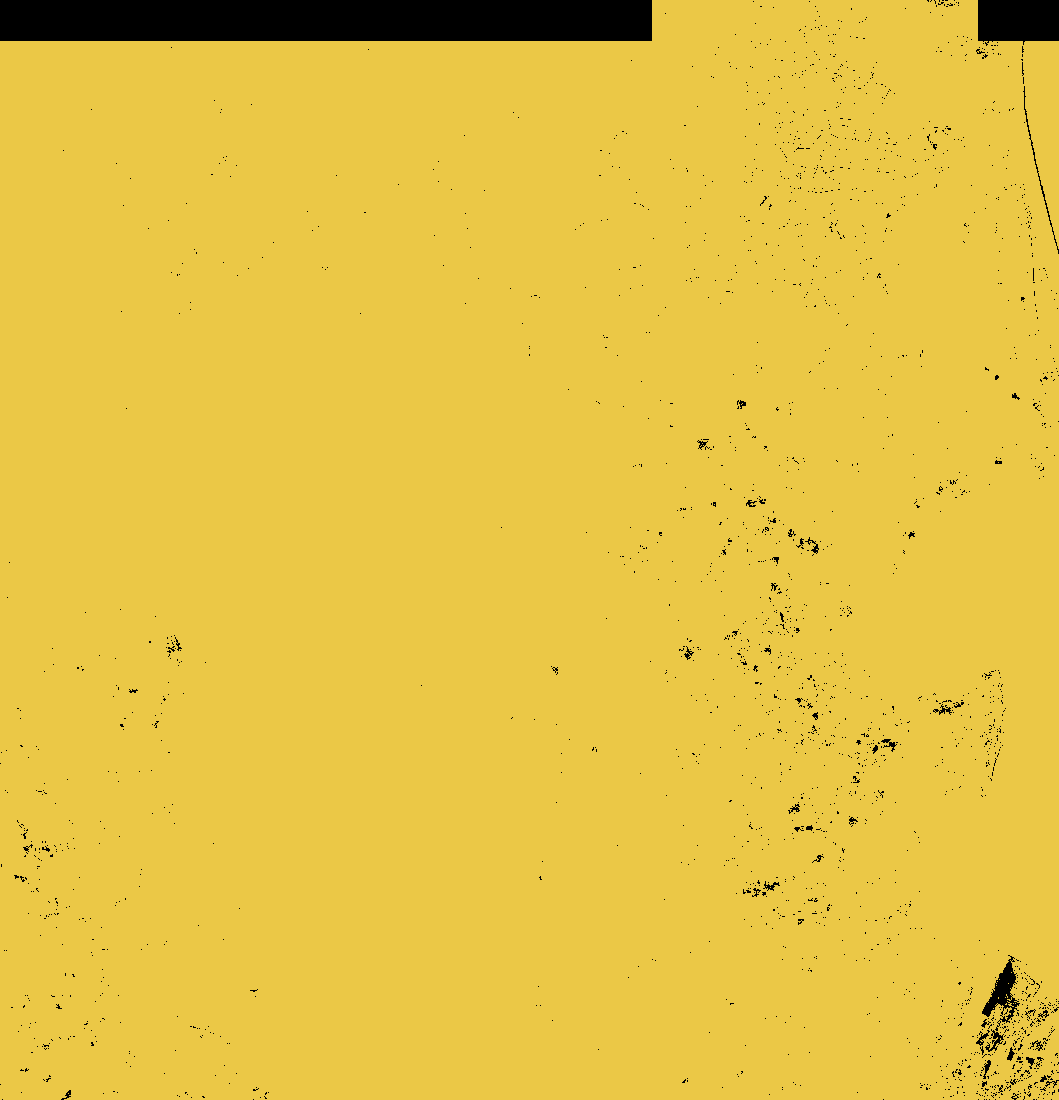} & \includegraphics[width=0.105\linewidth]{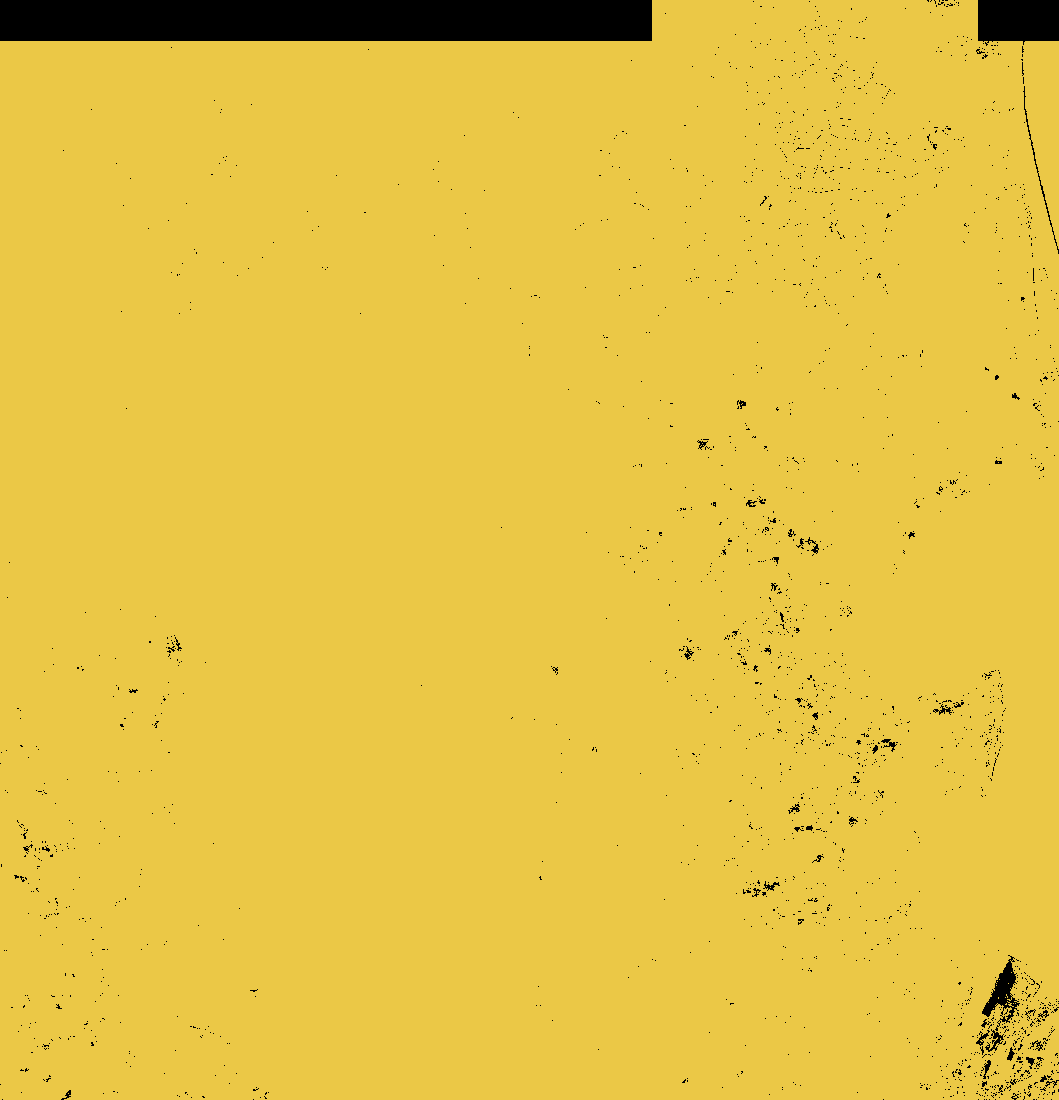} & \includegraphics[width=0.105\linewidth]{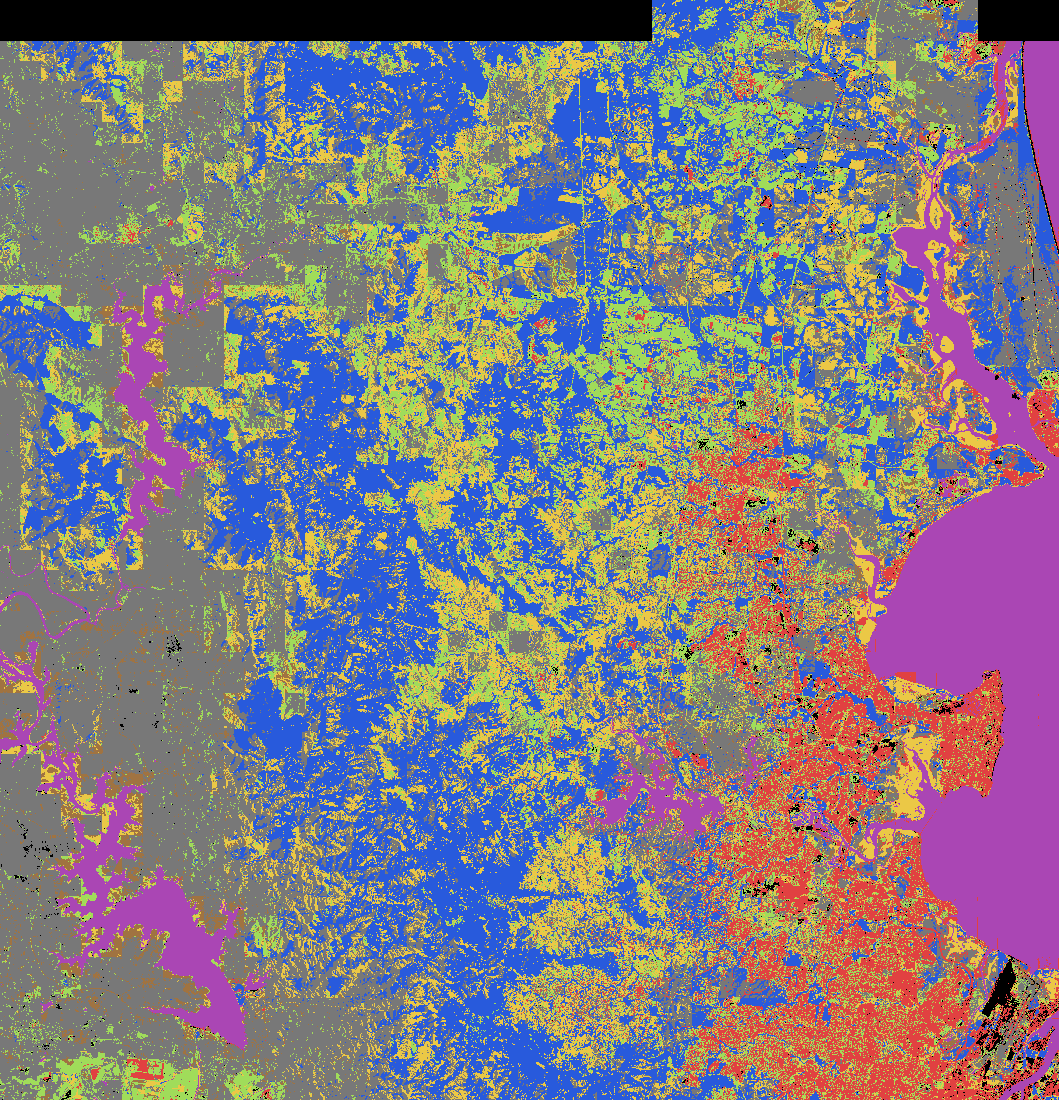}\\[1mm]
\end{tabular*}
\par\vspace{1mm}
\hfill\begin{minipage}{0.95\linewidth}
\begingroup
\fontsize{6}{6.5}\selectfont\normalfont\setlength{\fboxsep}{0.5pt}
\setlength{\tabcolsep}{0pt}
\renewcommand{\arraystretch}{1}
\begin{tabular}{@{}cccc@{}}
\colorbox[RGB]{40,90,220}{\parbox[c][2.1em][c]{\dimexpr0.25\linewidth-2\fboxsep\relax}{\centering\color{black}1 Forest}} & \colorbox[RGB]{120,120,120}{\parbox[c][2.1em][c]{\dimexpr0.25\linewidth-2\fboxsep\relax}{\centering\color{black}2 Grassland}} & \colorbox[RGB]{225,65,65}{\parbox[c][2.1em][c]{\dimexpr0.25\linewidth-2\fboxsep\relax}{\centering\color{black}3 Urban / built-up}} & \colorbox[RGB]{170,70,180}{\parbox[c][2.1em][c]{\dimexpr0.25\linewidth-2\fboxsep\relax}{\centering\color{black}4 Water}}\\
\colorbox[RGB]{160,115,65}{\parbox[c][2.1em][c]{\dimexpr0.25\linewidth-2\fboxsep\relax}{\centering\color{black}5 Shrubland}} & \colorbox[RGB]{160,220,90}{\parbox[c][2.1em][c]{\dimexpr0.25\linewidth-2\fboxsep\relax}{\centering\color{black}6 Cropland}} & \colorbox[RGB]{235,200,70}{\parbox[c][2.1em][c]{\dimexpr0.25\linewidth-2\fboxsep\relax}{\centering\color{black}7 Wetland}} & \colorbox[RGB]{0,0,0}{\parbox[c][2.1em][c]{\dimexpr0.25\linewidth-2\fboxsep\relax}{\centering\color{white}Unseen/Background}}\\
\end{tabular}
\endgroup
\end{minipage}
\caption{Qualitative comparison across incremental tasks in Kippa Ring (KHA2KIP), with the shared class-color legend.}
\label{fig:dfc_kippa_ring_tasks}
\end{figure}
The KHA2KIP results in Table~\ref{tab:dfc_all_tasks} extend the comparison to MSI--SAR observations. At Task~0, DTBC obtains 95.09\% and 65.60\% mIoU in Khabarovsk and Kippa Ring, compared with SoMA's 88.47\% and 63.33\%. After Task~2, DTBC maintains 55.38\% and 39.72\% mIoU, outperforming the strongest baselines in the respective regions, JASCL and XIL, by 37.09 and 31.76 percentage points. These gains at Task~2 show that DTBC's advantage extends to the two-modality setting under cumulative regional and class changes. DCA and SJT-Net also deteriorate despite accessing unlabeled data from the opposite region, suggesting that cross-domain alignment without explicit historical-category protection is insufficient when regional shifts coincide with class expansion. Figures~\ref{fig:dfc_khabarovsk_tasks} and~\ref{fig:dfc_kippa_ring_tasks} show widespread wetland overprediction by GeCo, SoMA, DCA, and SJT-Net at Task~2. JASCL and XIL also exhibit extensive class confusion, whereas DTBC retains more of the water, vegetation, and built-up structure in the reference maps. This difference may arise from preserving historical responses and class queries during expansion, reducing the tendency to assign previously learned categories to the newly supervised class. Nevertheless, old-class transfer to Kippa Ring reaches 63.28\% mIoU at Task~1, compared with 11.86\% for new-class transfer to Khabarovsk, indicating asymmetric transfer difficulty. Wetland overprediction in Kippa Ring also remains a limitation.

\subsection{Ablation Studies}
\label{sec:ablation}
The ablations in Table~\ref{tab:ab_modules} assess BSC and PCD on AUGS2BER. Removing BSC disables short-term guidance, feature masking, semantic recovery, and historical regularization; removing PCD disables historical-query freezing, unknown-category splitting, and set-valued supervision. During incremental tasks, all variants inherit preceding-task weights. Variants without BSC use a single learner and are therefore not compute-matched to Full.

\begin{table}[!htb]
\setlength{\aboverulesep}{1.5pt}
\setlength{\belowrulesep}{1.5pt}
\renewcommand{\arraystretch}{0.94}

\centering\footnotesize
\caption{Ablation of BSC and PCD on AUGS2BER (\%).}
\label{tab:ab_modules}
\setlength{\tabcolsep}{1.5pt}
\begin{tabular*}{\linewidth}{@{\extracolsep{\fill}}lrrrrrr@{}}
\toprule
 & \multicolumn{3}{c}{Augsburg} & \multicolumn{3}{c}{Berlin}\\
\cmidrule(lr){2-4}\cmidrule(lr){5-7}
Variant & OA & mIoU & mF1 & OA & mIoU & mF1\\
\midrule
\multicolumn{7}{c}{\textit{Task 0}}\\
Neither & \textbf{73.21} & \textbf{52.74} & \textbf{66.69} & 53.31 & 29.39 & 41.71\\
PCD only & 71.85 & 50.06 & 64.15 & 60.12 & 33.80 & 47.01\\
BSC only & 73.12 & 51.79 & 65.41 & 57.55 & 32.80 & 46.08\\
Full & 72.83 & 49.98 & 63.47 & \textbf{64.33} & \textbf{36.64} & \textbf{49.53}\\
\midrule
\multicolumn{7}{c}{\textit{Task 1}}\\
Neither & 17.87 & 3.46 & 5.57 & 15.28 & 2.95 & 5.13\\
PCD only & 28.65 & 10.65 & 15.43 & 23.88 & 13.51 & 19.39\\
BSC only & 56.31 & 31.60 & 43.23 & 58.85 & 29.80 & 42.28\\
Full & \textbf{66.46} & \textbf{38.15} & \textbf{50.45} & \textbf{63.02} & \textbf{31.60} & \textbf{43.89}\\
\midrule
\multicolumn{7}{c}{\textit{Task 2}}\\
Neither & 3.26 & 0.28 & 0.54 & 5.77 & 0.62 & 1.18\\
PCD only & 10.87 & 2.90 & 5.39 & 12.77 & 3.25 & 5.95\\
BSC only & 51.63 & 25.11 & 35.46 & 48.39 & 18.74 & 27.72\\
Full & \textbf{57.05} & \textbf{28.79} & \textbf{39.08} & \textbf{57.63} & \textbf{24.06} & \textbf{33.87}\\
\bottomrule
\end{tabular*}

\end{table}

At Task~0, Full improves Berlin mIoU by 7.25 percentage points over Neither, reaching 36.64\%, despite lower Augsburg mIoU (49.98\% vs.\ 52.74\%). Neither's higher source accuracy does not translate into stronger target recognition, suggesting greater reliance on source-specific patterns. Adding BSC to PCD and PCD to BSC improves Berlin mIoU by 2.84 and 3.84 percentage points, respectively. These gains precede historical forgetting, indicating that both components benefit cross-region recognition in addition to their roles in incremental learning.

At Task~2, the BSC-only variant achieves 25.11\%/18.74\% mIoU in Augsburg/Berlin, compared with 2.90\%/3.25\% for PCD only. This gap highlights the importance of stabilizing shared representations alongside class-query protection. Full achieves the highest mIoU in both regions at 28.79\%/24.06\%. However, its additional shared-parameter learning-rate reduction in Tasks~1--2 precludes attributing the improvement over BSC only exclusively to PCD. Full also yields lower new-class mIoU in Augsburg than BSC only (3.94\% vs.\ 5.67\%), revealing a trade-off between overall recognition and new-class acquisition.

\subsection{Further Analysis}
Further analysis examines class-wise recognition and learning-rate sensitivity on AUGS2BER.
\subsubsection{Class-Wise Incremental Results}
DTBC retains urban-fabric IoU of 50.67\%/57.58\% in Augsburg/Berlin after two incremental updates, as reported in Table~\ref{tab:ab_classwise}. Arable land declines more substantially, suggesting greater interference among vegetation categories. With historical labels withheld, learning permanent crops, pastures, and forests may shift decision boundaries shared with arable land despite historical regularization. Forests nevertheless reach 71.02\% IoU in Augsburg after being learned in Berlin, demonstrating new-class recognition in an earlier region without direct class-specific supervision. The low scores for permanent crops and wetlands indicate remaining category-level limitations, potentially associated with overlapping spectral--spatial signatures and regional appearance differences.

\begin{table}[!htb]
\setlength{\aboverulesep}{1.5pt}
\setlength{\belowrulesep}{1.5pt}
\renewcommand{\arraystretch}{0.94}

\centering\scriptsize
\caption{Per-class IoU across incremental tasks on AUGS2BER (\%).}
\label{tab:ab_classwise}
\setlength{\tabcolsep}{2pt}

\begin{tabular*}{\linewidth}{@{\extracolsep{\fill}}lrrrrrr@{}}
\toprule
& \multicolumn{3}{c}{Augsburg} & \multicolumn{3}{c}{Berlin}\\
\cmidrule(lr){2-4}\cmidrule(lr){5-7}
Class & T0 & T1 & T2 & T0 & T1 & T2\\
\midrule
1 Water & 53.5 & 48.3 & 52.0 & 28.4 & 31.1 & 31.0\\
2 Street & 12.2 & 10.5 & 9.7 & 6.9 & 5.2 & 5.4\\
3 Urban fabric & 53.1 & 52.9 & 50.7 & 59.0 & 58.9 & 57.6\\
4 Ind./comm./transport & 65.8 & 63.7 & 59.4 & 37.0 & 33.8 & 33.4\\
5 Mine/dump/constr. & 30.1 & 27.4 & 25.8 & 14.0 & 13.5 & 10.6\\
6 Artificial vegetation & 47.5 & 30.1 & 28.5 & 31.8 & 23.7 & 19.2\\
7 Arable land & 87.7 & 68.2 & 55.4 & 79.3 & 65.0 & 59.3\\
\midrule
8 Permanent crops & -- & 0.3 & 0.0 & -- & 1.6 & 0.0\\
9 Pastures & -- & 11.8 & 9.9 & -- & 23.6 & 16.7\\
10 Forests & -- & 68.3 & 71.0 & -- & 59.7 & 63.8\\
\midrule
11 Shrub & -- & -- & 7.0 & -- & -- & 15.7\\
12 Open spaces & -- & -- & 4.8 & -- & -- & 0.0\\
13 Inland wetlands & -- & -- & 0.0 & -- & -- & 0.0\\
\bottomrule
\end{tabular*}

\end{table}

\subsubsection{Sensitivity to the Shared Learning Rate}
\begin{figure}[!htb]
\centering
\includegraphics[width=\linewidth]{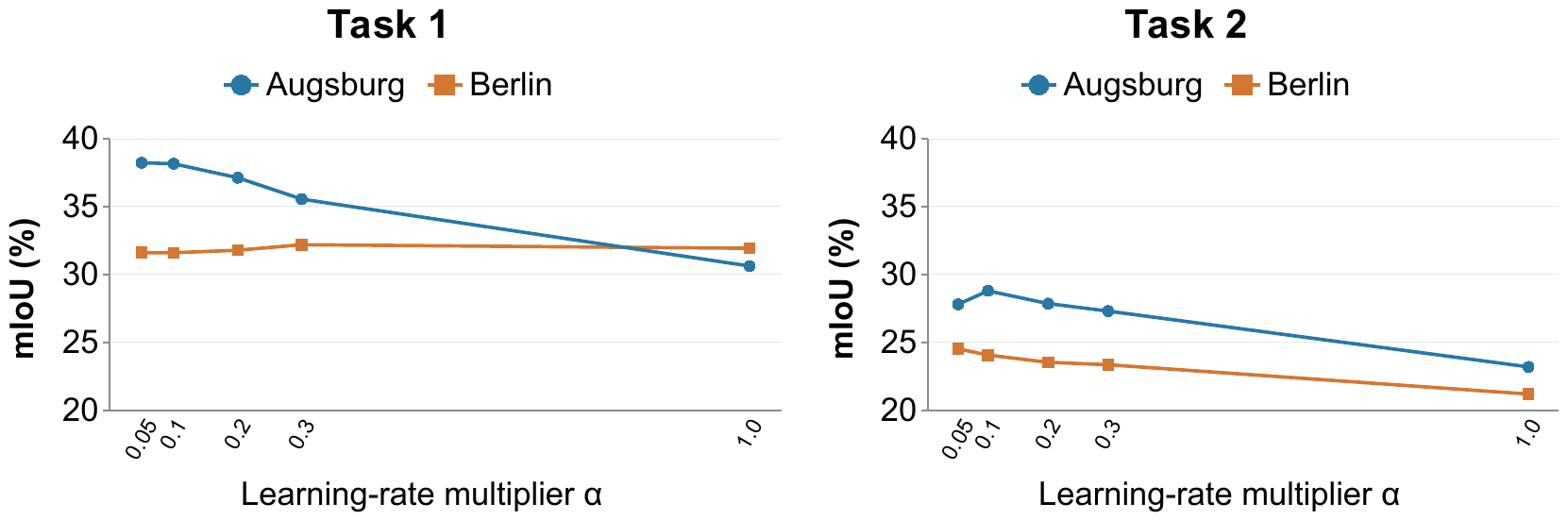}
\caption{Effect of the long-term shared-parameter learning-rate multiplier on AUGS2BER. Each setting uses one run initialized from the same Task~0 checkpoint.}
\label{fig:ab_lr_sensitivity}
\end{figure}

Figure~\ref{fig:ab_lr_sensitivity} examines sensitivity to the long-term shared-parameter learning-rate multiplier $\alpha\in\{0.05,0.1,0.2,0.3,1.0\}$ during incremental training, using identical Task~0 initialization and otherwise fixed settings. Compared with $\alpha=1$, setting $\alpha=0.1$ increases Augsburg/Berlin mIoU at Task~2 from 23.19\%/21.19\% to 28.79\%/24.06\%. The improvements of 5.60 and 2.87 percentage points suggest that slower long-term updates help limit representation drift during class expansion. The best setting is region-dependent: $\alpha=0.1$ performs best in Augsburg, whereas $\alpha=0.05$ achieves 24.53\% mIoU in Berlin, a marginal gain of 0.47 percentage points over $\alpha=0.1$. Thus, further reducing the update rate does not uniformly improve recognition; effective consolidation requires balancing historical stability with adaptation to current supervision.

\section{Conclusion}
\label{sec:conclusion}
We presented DTBC, a replay-free framework for bidirectional cross-domain class-incremental segmentation of multimodal remote sensing imagery. Its dual-timescale design couples rapid new-class acquisition with gradual semantic consolidation. BSC stabilizes class predictions under perturbed multimodal observations while preserving historical knowledge, and PCD progressively expands the class-query space while protecting historical queries. Experiments on AUGS2BER and KHA2KIP demonstrate stronger cross-region recognition and old-class retention than the adapted CV and remote sensing baselines. Improving the transfer of newly introduced categories across regions remains an important direction, particularly where regional appearance variation and category ambiguity limit bidirectional recognition.

\section*{LLM Usage Statement}
\label{sec:llm}
ChatGPT was used to assist with manuscript language polishing, grammar correction. OpenAI Codex was used to assist with code compilation. No generative AI tools were used for dataset generation, figure generation, or experimental execution. All research decisions and experimental results were determined by the authors.

\FloatBarrier
{
    \small
    \bibliographystyle{ieeenat_fullname}
    \bibliography{dtbcs_refs}

@inproceedings{choi2026xil,
 author={Choi, Heayoun and Jin, Hyundong and Kim, Eunwoo},
 title={{XIL}: Cross-Expanding Incremental Learning},
 booktitle={International Conference on Learning Representations},
 year={2026},
 url={https://proceedings.iclr.cc/paper_files/paper/2026/hash/1feb87871436031bdc0f2beaa62a049b-Abstract-Conference.html}
}

@article{hong2023crosscity,
 author={Hong, Danfeng and Zhang, Bing and Li, Hao and Li, Yuxuan and Yao, Jing and Li, Chenyu and Werner, Martin and Chanussot, Jocelyn and Zipf, Alexander and Zhu, Xiao Xiang},
 title={Cross-city matters: A multimodal remote sensing benchmark dataset for cross-city semantic segmentation using high-resolution domain adaptation networks},
 journal={Remote Sensing of Environment}, volume={299}, pages={113856}, year={2023},
 doi={10.1016/j.rse.2023.113856}
}

@inproceedings{hoyer2023mic,
 author={Hoyer, Lukas and Dai, Dengxin and Wang, Haoran and Van Gool, Luc},
 title={{MIC}: Masked Image Consistency for Context-Enhanced Domain Adaptation},
 booktitle={Proceedings of the IEEE/CVF Conference on Computer Vision and Pattern Recognition},
 pages={11721--11732}, year={2023},
 url={https://openaccess.thecvf.com/content/CVPR2023/html/Hoyer_MIC_Masked_Image_Consistency_for_Context-Enhanced_Domain_Adaptation_CVPR_2023_paper.html}
}

@inproceedings{cermelli2020mib,
 author={Cermelli, Fabio and Mancini, Massimiliano and Rota Bul\`o, Samuel and Ricci, Elisa and Caputo, Barbara},
 title={Modeling the Background for Incremental Learning in Semantic Segmentation},
 booktitle={Proceedings of the IEEE/CVF Conference on Computer Vision and Pattern Recognition},
 pages={9233--9242}, year={2020},
 url={https://openaccess.thecvf.com/content_CVPR_2020/html/Cermelli_Modeling_the_Background_for_Incremental_Learning_in_Semantic_Segmentation_CVPR_2020_paper.html}
}

@inproceedings{kim2024eclipse,
 author={Kim, Beomyoung and Yu, Joonsang and Hwang, Sung Ju},
 title={{ECLIPSE}: Efficient Continual Learning in Panoptic Segmentation with Visual Prompt Tuning},
 booktitle={Proceedings of the IEEE/CVF Conference on Computer Vision and Pattern Recognition},
 pages={3346--3356}, year={2024},
 url={https://openaccess.thecvf.com/content/CVPR2024/html/Kim_ECLIPSE_Efficient_Continual_Learning_in_Panoptic_Segmentation_with_Visual_Prompt_CVPR_2024_paper.html}
}

@inproceedings{yin2025eir,
 author={Yin, Hongmei and Feng, Tingliang and Lyu, Fan and Shang, Fanhua and Liu, Hongying and Feng, Wei and Wan, Liang},
 title={Beyond Background Shift: Rethinking Instance Replay in Continual Semantic Segmentation},
 booktitle={Proceedings of the IEEE/CVF Conference on Computer Vision and Pattern Recognition},
 pages={9839--9848}, year={2025},
 url={https://openaccess.thecvf.com/content/CVPR2025/html/Yin_Beyond_Background_Shift_Rethinking_Instance_Replay_in_Continual_Semantic_Segmentation_CVPR_2025_paper.html}
}

@inproceedings{pandey2026jascl,
 author={Pandey, Prashant and Kumar, Himanshu and Chowdary, Devineni Sri Venkatraya and Lall, Brejesh},
 title={Continual Segmentation under Joint Nonstationarity},
 booktitle={Proceedings of the 43rd International Conference on Machine Learning},
 year={2026}, volume={306}, pages={96212--96274}, series={Proceedings of Machine Learning Research},
 url={https://proceedings.mlr.press/v306/pandey26b.html}
}

@inproceedings{zang2026geco,
 author={Zang, Qi and Zhao, Dong and Pu, Nan and Li, Wenjing and Zhong, Zhun and Wang, Meng},
 title={{GeCo}: Geometry-Consistent Regularization for Domain Generalized Semantic Segmentation},
 booktitle={Proceedings of the IEEE/CVF Conference on Computer Vision and Pattern Recognition},
 year={2026}, pages={871--881}, url={https://github.com/DZhaoXd/GeCo}
}

@inproceedings{yun2025soma,
 author={Yun, Seokju and Chae, Seunghye and Lee, Dongheon and Ro, Youngmin},
 title={{SoMA}: Singular Value Decomposed Minor Components Adaptation for Domain Generalizable Representation Learning},
 booktitle={Proceedings of the IEEE/CVF Conference on Computer Vision and Pattern Recognition},
 year={2025}, pages={25602--25612}, url={https://github.com/ysj9909/SoMA}
}

@article{wu2022dca,
 author={Wu, Linshan and Lu, Ming and Fang, Leyuan},
 title={Deep Covariance Alignment for Domain Adaptive Remote Sensing Image Segmentation},
 journal={IEEE Transactions on Geoscience and Remote Sensing},
 year={2022}, volume={60}, pages={1--11}, doi={10.1109/TGRS.2022.3163278}
}

@article{zeng2025sjt,
 author={Zeng, Junying and Deng, Senyao and Zhai, Yikui and Jia, Xudong and Qin, Chuanbo and Coscia, Pasquale and Genovese, Angelo and Piuri, Vincenzo and Scotti, Fabio},
 title={Spatial Reconstruction and Joint Training in Transformer Network for Cross-Domain Remote Sensing Images Semantic Segmentation},
 journal={IEEE Transactions on Geoscience and Remote Sensing},
 year={2025}, volume={63}, pages={1--18}, doi={10.1109/TGRS.2025.3599841}
}

@article{robinson2021dfc,
 author={Robinson, Caleb and Malkin, Kolya and Jojic, Nebojsa and Chen, Huijun and Qin, Rongjun and Xiao, Changlin and Schmitt, Michael and Ghamisi, Pedram and H{\"a}nsch, Ronny and Yokoya, Naoto},
 title={Global Land-Cover Mapping With Weak Supervision: Outcome of the 2020 {IEEE GRSS} Data Fusion Contest},
 journal={IEEE Journal of Selected Topics in Applied Earth Observations and Remote Sensing},
 volume={14}, pages={3185--3199}, year={2021}, doi={10.1109/JSTARS.2021.3063849}
}

@inproceedings{yuan2024fusu,
  title={{FUSU}: A Multi-temporal-source Land Use Change Segmentation Dataset for Fine-grained Urban Semantic Understanding},
  author={Yuan, Shuai and Lin, Guancong and Zhang, Lixian and Dong, Runmin and Zhang, Jinxiao and Chen, Shuang and Zheng, Juepeng and Wang, Jie and Fu, Haohuan},
  booktitle={Advances in Neural Information Processing Systems},
  volume={37},
  year={2024}
}

@inproceedings{toker2022dynamicearthnet,
  title={{DynamicEarthNet}: Daily Multi-Spectral Satellite Dataset for Semantic Change Segmentation},
  author={Toker, Aysim and Kondmann, Lukas and Weber, Mark and Eisenberger, Marvin and Camero, Andr\'es and Hu, Jingliang and Hoderlein, Ariadna Pregel and \c{S}enaras, \c{C}a\u{g}lar and Davis, Timothy and Cremers, Daniel and Marchisio, Giovanni and Zhu, Xiao Xiang and Leal-Taix\'e, Laura},
  booktitle={Proceedings of the IEEE/CVF Conference on Computer Vision and Pattern Recognition},
  pages={21158--21167},
  year={2022}
}

@inproceedings{garnot2021pastis,
  title={Panoptic Segmentation of Satellite Image Time Series with Convolutional Temporal Attention Networks},
  author={Garnot, Vivien Sainte Fare and Landrieu, Loic},
  booktitle={Proceedings of the IEEE/CVF International Conference on Computer Vision},
  pages={4872--4881},
  year={2021}
}

@inproceedings{tarasiou2023tsvit,
  title={{ViTs for SITS}: Vision Transformers for Satellite Image Time Series},
  author={Tarasiou, Michail and Chavez, Erik and Zafeiriou, Stefanos},
  booktitle={Proceedings of the IEEE/CVF Conference on Computer Vision and Pattern Recognition},
  pages={10418--10428},
  year={2023}
}

@inproceedings{rebuffi2017icarl,
  author={Rebuffi, Sylvestre-Alvise and Kolesnikov, Alexander and Sperl, Georg and Lampert, Christoph H.},
  title={{iCaRL}: Incremental Classifier and Representation Learning},
  booktitle={Proceedings of the IEEE Conference on Computer Vision and Pattern Recognition},
  pages={2001--2010},
  year={2017}
}

@article{zhou2024class,
  author={Zhou, Da-Wei and Wang, Qi-Wei and Qi, Zhi-Hong and Ye, Han-Jia and Zhan, De-Chuan and Liu, Ziwei},
  title={Class-Incremental Learning: A Survey},
  journal={IEEE Transactions on Pattern Analysis and Machine Intelligence},
  volume={46},
  number={12},
  pages={9851--9873},
  year={2024}
}

@inproceedings{tsai2018adaptsegnet,
 author={Tsai, Yi-Hsuan and Hung, Wei-Chih and Schulter, Samuel and Sohn, Kihyuk and Yang, Ming-Hsuan and Chandraker, Manmohan},
 title={Learning to Adapt Structured Output Space for Semantic Segmentation},
 booktitle={Proceedings of the IEEE Conference on Computer Vision and Pattern Recognition}, year={2018},
 url={https://openaccess.thecvf.com/content_cvpr_2018/papers/Tsai_Learning_to_Adapt_CVPR_2018_paper.pdf}
}

@inproceedings{tranheden2021dacs,
 author={Tranheden, Wilhelm and Olsson, Viktor and Pinto, Juliano and Svensson, Lennart},
 title={{DACS}: Domain Adaptation via Cross-Domain Mixed Sampling},
 booktitle={Proceedings of the IEEE/CVF Winter Conference on Applications of Computer Vision}, year={2021}, pages={1379--1389}
}

@inproceedings{hoyer2022daformer,
 author={Hoyer, Lukas and Dai, Dengxin and Van Gool, Luc},
 title={{DAFormer}: Improving Network Architectures and Training Strategies for Domain-Adaptive Semantic Segmentation},
 booktitle={Proceedings of the IEEE/CVF Conference on Computer Vision and Pattern Recognition}, year={2022}, pages={9924--9935}
}

@article{hoyer2024domain,
 author={Hoyer, Lukas and Dai, Dengxin and Van Gool, Luc},
 title={Domain Adaptive and Generalizable Network Architectures and Training Strategies for Semantic Image Segmentation},
 journal={IEEE Transactions on Pattern Analysis and Machine Intelligence}, year={2024}, volume={46}, number={1}, pages={220--235}, doi={10.1109/TPAMI.2023.3320613}
}

@inproceedings{yue2019drpc,
 author={Yue, Xiangyu and Zhang, Yang and Zhao, Sicheng and Sangiovanni-Vincentelli, Alberto and Keutzer, Kurt and Gong, Boqing},
 title={Domain Randomization and Pyramid Consistency: Simulation-to-Real Generalization Without Accessing Target Domain Data},
 booktitle={Proceedings of the IEEE/CVF International Conference on Computer Vision}, year={2019}, pages={2100--2110}, url={https://arxiv.org/abs/1909.00889}
}

@inproceedings{choi2021robustnet,
 author={Choi, Sungha and Jung, Sanghun and Yun, Huiwon and Kim, Joanne T. and Kim, Seungryong and Choo, Jaegul},
 title={{RobustNet}: Improving Domain Generalization in Urban-Scene Segmentation via Instance Selective Whitening},
 booktitle={Proceedings of the IEEE/CVF Conference on Computer Vision and Pattern Recognition}, year={2021}, pages={11580--11590}
}

@inproceedings{wei2024rein,
 author={Wei, Zhixiang and Chen, Lin and Jin, Yi and Ma, Xiaoxiao and Liu, Tianle and Ling, Pengyang and Wang, Ben and Chen, Huaian and Zheng, Jinjin},
 title={Stronger Fewer \& Superior: Harnessing Vision Foundation Models for Domain Generalized Semantic Segmentation},
 booktitle={Proceedings of the IEEE/CVF Conference on Computer Vision and Pattern Recognition}, year={2024}, pages={28619--28630}
}

@inproceedings{douillard2021plop,
 author={Douillard, Arthur and Chen, Yifu and Dapogny, Arnaud and Cord, Matthieu},
 title={{PLOP}: Learning Without Forgetting for Continual Semantic Segmentation},
 booktitle={Proceedings of the IEEE/CVF Conference on Computer Vision and Pattern Recognition}, year={2021}, pages={4040--4050}
}

@inproceedings{cermelli2023comformer,
 author={Cermelli, Fabio and Cord, Matthieu and Douillard, Arthur},
 title={{CoMFormer}: Continual Learning in Semantic and Panoptic Segmentation},
 booktitle={Proceedings of the IEEE/CVF Conference on Computer Vision and Pattern Recognition}, year={2023}, pages={3010--3020}
}

@inproceedings{cha2021ssul,
 author={Cha, Sungmin and Kim, Beomyoung and Yoo, YoungJoon and Moon, Taesup},
 title={{SSUL}: Semantic Segmentation with Unknown Label for Exemplar-based Class-Incremental Learning},
 booktitle={Advances in Neural Information Processing Systems}, volume={34}, year={2021},
 url={https://proceedings.neurips.cc/paper/2021/hash/5a9542c773018268fc6271f7afeea969-Abstract.html}
}

@inproceedings{maracani2021recall,
 author={Maracani, Andrea and Michieli, Umberto and Toldo, Marco and Zanuttigh, Pietro},
 title={{RECALL}: Replay-Based Continual Learning in Semantic Segmentation},
 booktitle={Proceedings of the IEEE/CVF International Conference on Computer Vision}, year={2021}, pages={7026--7035}
}

@inproceedings{zhu2023memory,
 author={Zhu, Lanyun and Chen, Tianrun and Yin, Jianxiong and See, Simon and Liu, Jun},
 title={Continual Semantic Segmentation With Automatic Memory Sample Selection},
 booktitle={Proceedings of the IEEE/CVF Conference on Computer Vision and Pattern Recognition}, year={2023}, pages={3082--3092}
}
}

\clearpage
\appendix
\setcounter{equation}{0}
\setcounter{table}{0}
\setcounter{figure}{0}
\setcounter{algorithm}{0}
\renewcommand{\theHsection}{supp.\arabic{section}}
\renewcommand{\theHequation}{supp.\arabic{equation}}
\renewcommand{\theHtable}{supp.\arabic{table}}
\renewcommand{\theHfigure}{supp.\arabic{figure}}
\providecommand{\theHalgorithm}{}
\renewcommand{\theHalgorithm}{supp.\arabic{algorithm}}

\maketitlesupplementary
\raggedbottom
\setlength{\textfloatsep}{9pt plus 2pt minus 2pt}
\setlength{\floatsep}{7pt plus 2pt minus 2pt}
\setlength{\intextsep}{7pt plus 2pt minus 2pt}
\setlength{\dbltextfloatsep}{10pt plus 2pt minus 2pt}
\setlength{\dblfloatsep}{7pt plus 2pt minus 2pt}
\renewcommand{\thesection}{\Alph{section}}
\renewcommand{\theequation}{S\arabic{equation}}
\renewcommand{\thetable}{S\arabic{table}}
\renewcommand{\thefigure}{S\arabic{figure}}
\renewcommand{\thealgorithm}{S\arabic{algorithm}}
This supplement provides additional experimental settings in Sec.~\ref{sec:supp_protocols}, network and algorithm details in Sec.~\ref{sec:supp_implementation}, and computational cost and per-class results in Sec.~\ref{sec:supp_results}.

\section{Additional Experimental Settings}
\label{sec:supp_protocols}

\begin{figure*}[t]
\centering
\includegraphics[width=0.94\textwidth]{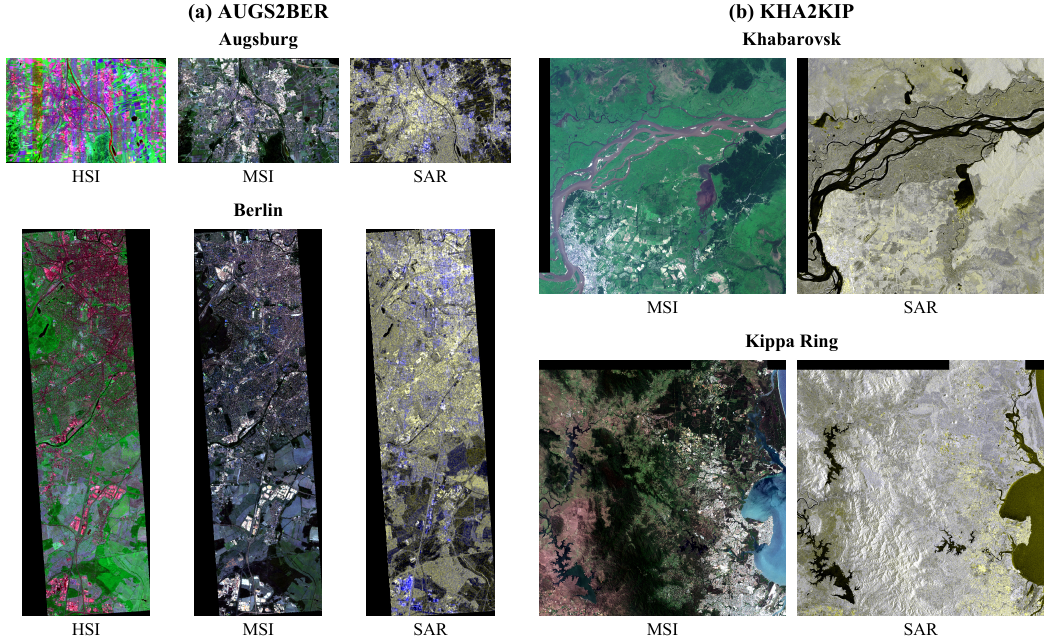}
\caption{Input modalities of (a) AUGS2BER (HSI, MSI, and SAR) and (b) KHA2KIP (MSI and SAR).}
\label{fig:supp_inputs}
\end{figure*}

\paragraph{AUGS2BER.}
The released Augsburg and Berlin grids measure $886\times1360$ and $2465\times811$ pixels, respectively, with 242 HSI, 4 MSI, and 2 SAR input channels~\cite{hong2023crosscity}. The first 242 channels of Berlin's supplied 244-channel HSI array are retained, without PCA. This fixed selection does not imply wavelength calibration. Label zero denotes unlabeled background. Figure~\ref{fig:supp_inputs}(a) shows the co-registered input modalities in both regions.

\paragraph{KHA2KIP.}
KHA2KIP comprises two regions selected from the IEEE GRSS Data Fusion Contest 2020 (DFC2020) dataset: Khabarovsk and Kippa Ring. They contain 486 and 684 original $256\times256$ patches, respectively. Each patch pairs SAR observations acquired by Sentinel-1 with multispectral imagery acquired by Sentinel-2, together with pixel-level DFC reference labels~\cite{robinson2021dfc}. Their mosaics span $5632\times5888$ and $6912\times6656$ pixels, respectively, on a 10-m grid. We retain ten MSI bands (B2--B8, B8A, B11, and B12) and two SAR polarizations. Seven shared land-cover categories are remapped to forest (1), grassland (2), urban/built-up (3), water (4), shrubland (5), cropland (6), and wetland (7), corresponding to original IDs 1, 4, 7, 10, 2, 6, and 5. Original unlabeled-background, savanna, snow/ice, and barren labels are mapped to zero. Their pixels are excluded from evaluation but remain eligible for unlabeled-pixel training losses within the acquired-image footprint. This is a custom seven-class incremental protocol using DFC reference labels, rather than the official contest split or its coarse-label weak-supervision setting. Figure~\ref{fig:supp_inputs}(b) shows the MSI and SAR inputs in both regions.

\paragraph{Data Preprocessing.}
For AUGS2BER, integer-encoded HSI in Augsburg is rescaled by $10^{-4}$; Berlin HSI and the supplied MSI and SAR values remain unchanged. This scale correction assumes the storage convention, as radiometric calibration metadata are unavailable. Channel-wise z-score statistics are computed over all unpadded pixels in Augsburg training tiles, independently of labels, and fixed across regions and tasks. For KHA2KIP, fixed sensor scaling follows the released baseline: MSI values are clipped to $[0,10000]$ and divided by 10000, whereas SAR values in dB are clipped to $[-25,0]$ and linearly mapped to $[0,1]$. Neither dataset uses target-dependent normalization statistics.

\paragraph{Data Partitioning.}
Both datasets use a target training, validation, and test ratio of 60\%, 20\%, and 20\%, respectively, with base random seed 42. AUGS2BER is split by tiles and KHA2KIP by spatial groups; the resulting sizes are reported in Table~1 of the main paper. Each task uses only training tiles containing current-class pixels, yielding 52, 51, and 52 tiles for AUGS2BER and 1192, 1424, and 1159 for KHA2KIP across Tasks~0--2. KHA2KIP introduces a single new class in Task~2. Each selected tile is sampled once per epoch in random order, with all current-class pixels supervised and other class identities withheld. Zero-label pixels in AUGS2BER and pixels outside the acquired-image footprint in KHA2KIP are excluded from training. Validation and test data are excluded from optimization.

\paragraph{Evaluation Metrics.}
Overall accuracy (OA), mean intersection-over-union (mIoU), and mean F1 (mF1) are evaluated separately for each region using held-out test pixels:
\begingroup
\allowdisplaybreaks[1]
\begin{align}
\mathrm{OA}&=\frac{\sum_c N_{cc}}{\sum_i\sum_j N_{ij}},\notag\\
\mathrm{mIoU}&=\frac{1}{|\mathcal C_t|}\sum_c
\frac{N_{cc}}{\sum_j N_{cj}+\sum_j N_{jc}-N_{cc}},\notag\\
\mathrm{mF1}&=\frac{1}{|\mathcal C_t|}\sum_c
\frac{2N_{cc}}{\sum_j N_{cj}+\sum_j N_{jc}}.
\label{eq:supp_metrics}
\end{align}
\endgroup
where $N_{ij}$ counts evaluated pixels with ground-truth class $i$ predicted as class $j$, and all sums run over the seen-class set $\mathcal C_t$.

Results are reported as percentages, with zero assigned to undefined class ratios. Class-group scores use the same all-seen predictions and confusion matrix. Qualitative maps also cover training and validation areas; black marks excluded pixels.

\paragraph{Training Settings.}
Models are trained independently for each benchmark using automatic mixed precision and seed 42. Right-angle rotations and horizontal flips are synchronized across modalities and labels. The long-term shared perception parameters use the learning-rate multiplier $\alpha=0.1$ in incremental tasks, while trainable long-term PMH parameters use the base learning rate. Evaluation uses final-epoch checkpoints.

The PMH uses $K=3$ queries per class and fixed scale $\gamma=10$. Base-task queries use zero-mean Gaussian initialization with standard deviation 0.02; biases are initialized to zero. Recovery uses temperature $\tau=2$, whereas correctness and confidence use short-term probabilities at unit temperature. The BSC loss weights are $\lambda_{\rm rec}=\lambda_{\rm hist}=\lambda_{\rm imp}=1$.

For each masked view, a masking ratio of 0.3 selects 19 of the 64 $16\times16$ blocks in each $128\times128$ tile, corresponding to $8\times8$ blocks in the input feature maps. Class weights are clipped to $[0.5,5]$.

\section{Additional Method Details}
\label{sec:supp_implementation}
\subsection{Dual-Timescale Framework}
The modality branches $E_{\mathrm{in}}^m$ use stride 2, producing $F_{\mathrm{in}}^m\in\mathbb R^{64\times64\times48}$ from $128\times128$ inputs. HSI in AUGS2BER and MSI in KHA2KIP use spectral projection followed by spatial encoding. MSI in AUGS2BER and SAR in both datasets use spatial encoding.

Attention aggregates sensor features at each spatial position. Learned query pooling produces a fused view at the same spatial resolution. Within each network, fused and modality-specific feature maps are processed by the same hierarchical encoder--decoder. Encoder channel dimensions are 48, 96, and 192 at spatial resolutions $64\times64$, $32\times32$, and $16\times16$. The coarsest level contains two spatial transformer layers with four attention heads and feed-forward dimension 384. The top-down decoder uses bilinear upsampling, $1\times1$ lateral projections, additive skip connections, and residual refinement. A $1\times1$ convolution block followed by a $1\times1$ convolution and bilinear upsampling produces $F_{\mathrm{emb}}\in\mathbb R^{128\times128\times192}$ for each output branch. Auxiliary sensor outputs incorporate cross-modal attention.

The fused and auxiliary sensor outputs within each network share class queries and biases.

\subsection{Bidirectional Semantic Consolidation}
Complementary and joint masks are sampled independently on a spatial block grid and resized by nearest-neighbor interpolation to the input feature resolution.

Recovery is computed from fused predictions. Short-term probabilities over $\mathcal N_t$ determine correctness and confidence. Each classwise recovery loss is normalized by the number of affected pixels within the minibatch and masked view. In incremental tasks with only one new class, $\mathcal L_{\rm rec}=0$; masked segmentation and historical constraints remain active.

For $t>0$, the historical confidence weight $\nu_p$ is obtained by subtracting the normalized entropy of $\bar p_p$ from one and linearly rescaling the result to the interval between a positive floor and one. Entropy is normalized by $\log(|\mathcal O_t|+1)$.

Importance tensors match the perception-parameter shapes; class queries and biases are excluded. At task completion, squared gradients of unweighted classwise mean cross-entropy on fused predictions are averaged over minibatches containing each current class, then across current classes. Computation uses all eligible current-task training tiles in evaluation mode without augmentation. Each resulting tensor is normalized by the mean of its elements, with a positive lower bound on the denominator, and clipped before being added to the decayed historical estimate to obtain $I_{t,j}$. The parameter-protection scale $s_{t-1,j}$ is computed from the root-mean-square magnitude of $\bar\Theta_{t-1,j}$ with a positive lower bound.

\subsection{Progressive Class Differentiation}
All short-term PMH parameters remain trainable. Class-weighted cross-entropy over $\Omega_t^{\rm lab}$ is normalized by the sum of valid-pixel weights. Each class weight is the square root of the ratio between the mean current-class pixel count and that class's pixel count, clipped to the bounds specified in Sec.~\ref{sec:supp_protocols}.

The set loss $\mathcal L_{\rm set}$ is computed for each output. For network $a$ and masking view $r$, $\mathcal L_{\rm seg}^{a,r}$ is a weighted sum of class-weighted cross-entropy and set losses from the fused and auxiliary sensor outputs, with auxiliary losses averaged across modalities. Fused cross-entropy has unit weight; the fused set loss and the two mean auxiliary losses are weighted separately.

\subsection{Optimization and Inference}
Loss terms with no eligible pixels are set to zero.

\begin{algorithm}[!htbp]
\caption{DTBC training and inference}
\label{alg:supp_dtbc}
\footnotesize
\setlength{\baselineskip}{9.5pt}
\algrenewcommand\algorithmicindent{0.8em}
\begin{algorithmic}[1]
\Require $\mathcal T=\{(d_t,\mathcal D_t,\mathcal N_t)\}_{t=0}^{T-1}$; views $\mathcal R=\{0,\mathrm c,\mathrm j\}$.
\State Initialize identical $S_0,L_0$ randomly and $I_{-1,j}=0$.
\For{$t=0,\ldots,T-1$}
  \State If $t>0$, initialize $S_t,L_t$ from $L_{t-1}$ and freeze a historical copy of the preceding long-term network.
  \State If $t>0$, expand both PMHs by unknown splitting with bias shift $-\log(|\mathcal N_t|+1)$; freeze historical queries and biases only in $L_t$.
  \For{each minibatch from $\mathcal D_t$ over the prescribed epochs}
    \State Update $S_t$ on complete observations using $\mathcal L_{\rm seg}^{S,0}$.
    \If{within the Task~0 warm-up}
      \State Copy the parameters of $S_0$ to $L_0$.
    \Else
      \State Sample independent complementary and joint masks of $F_{\mathrm{in}}^{L,m}$; retain the unmasked view.
      \State Obtain detached targets from updated $S_t$ and, if $t>0$, the frozen preceding long-term network in evaluation mode.
      \State Update $L_t$ using
      \Statex \hspace{\algorithmicindent}$\displaystyle\mathcal L_L=\frac{1}{|\mathcal R|}\sum_{r\in\mathcal R}\mathcal L_{\rm seg}^{L,r}+\lambda_{\rm rec}\mathcal L_{\rm rec}$
      \Statex \hspace{\algorithmicindent}$\phantom{\mathcal L_L={}}+\lambda_{\rm hist}\mathcal L_{\rm hist}+\lambda_{\rm imp}\mathcal L_{\rm imp}$,
      \Statex \hspace{\algorithmicindent}with historical losses omitted at $t=0$.
    \EndIf
  \EndFor
  \State Update $I_{t,j}$ and retain task-end $L_t$, $\bar\Theta_{t,j}$, and $s_{t,j}$; store no historical images.
  \State Infer in both regions using unmasked fused $L_t$ logits: $\widehat y_p=\arg\max_{c\in\mathcal C_t}\ell_{L,p,c}$.
\EndFor
\end{algorithmic}
\end{algorithm}

\section{Additional Quantitative Results}
\label{sec:supp_results}

\subsection{Computational Cost}
\label{sec:efficiency}
Inference complexity is measured at the final task for one $128\times128$ patch containing all modalities. Parameter counts include frozen weights and input projections and exclude training-only networks and duplicate model copies. DTBC is profiled separately using a fused-view-only path of the long-term network: modality encoding and fusion are retained, while subsequent encoding, decoding, and class matching process the fused view with unchanged weights. FLOPs count two operations per multiply--accumulate, including attention products. Fourier transforms and deformable sampling are estimated separately. Normalization, activations, and standard resizing are excluded for all methods. Trained backbones and prediction heads are retained.

\begin{table}[!htbp]
\centering\footnotesize
\setlength{\tabcolsep}{2.5pt}
\caption{Inference parameters and FLOPs at the final task.}
\label{tab:efficiency_parameters}
\begin{tabular*}{\linewidth}{@{\extracolsep{\fill}}lrrrr@{}}
\toprule
& \multicolumn{2}{c}{AUGS2BER} & \multicolumn{2}{c}{KHA2KIP} \\
\cmidrule(lr){2-3}\cmidrule(lr){4-5}
Method & \shortstack{Params\\(M)} & \shortstack{FLOPs\\(G)} & \shortstack{Params\\(M)} & \shortstack{FLOPs\\(G)} \\
\midrule
JASCL & 85.71 & 11.30 & 85.70 & 11.27 \\
XIL & 85.77 & 23.37 & 85.75 & 23.35 \\
GeCo & 329.48 & 49.51 & 329.48 & 49.44 \\
SoMA & 329.48 & 49.51 & 329.48 & 49.44 \\
DCA & 69.67 & 9.12 & 69.66 & 9.10 \\
SJT-Net & 206.19 & 89.55 & 206.19 & 89.52 \\
DTBC (Ours) & 3.30 & 11.57 & 3.25 & 10.55 \\
\bottomrule
\end{tabular*}
\end{table}

DTBC has the lowest parameter count among the evaluated implementations; its FLOPs are comparable to JASCL and higher than DCA.

\subsection{Per-Class Results on AUGS2BER}
Per-class IoU results on AUGS2BER at Tasks~0--2 are reported in Tables~\ref{tab:supp_ab_1}--\ref{tab:supp_ab_6}. Unseen classes are excluded.

\noindent\textbf{Augsburg.} The Augsburg results distinguish historical-class retention from new-class acquisition.

\begin{table}[!htbp]
\centering
\fontsize{7}{8.5}\selectfont
\captionsetup{type=table,hypcap=false,font=small,skip=4pt}
\setlength{\tabcolsep}{1pt}
\setlength{\aboverulesep}{1.5pt}
\setlength{\belowrulesep}{1.5pt}
\renewcommand{\arraystretch}{1.08}
\caption{Per-class IoU in Augsburg at Task~0 (\%).}
\label{tab:supp_ab_1}
\begin{tabular*}{\linewidth}{@{\extracolsep{\fill}}>{\raggedright\arraybackslash}p{0.39\linewidth}rrrrrrr@{}}
\toprule
Class & JASCL & XIL & GeCo & SoMA & DCA & SJT-Net & \shortstack{\textbf{DTBC}\\\textbf{(Ours)}}\\
\midrule
Surface water & 51.31 & 17.18 & 53.66 & \textbf{54.14} & 13.84 & 0.00 & 53.47\\
Street & 7.04 & 2.63 & 1.02 & 0.68 & 0.25 & 0.01 & \textbf{12.21}\\
Urban fabric & 46.57 & 46.80 & 50.67 & 49.53 & 50.71 & 26.85 & \textbf{53.13}\\
\mbox{Industrial/commercial/transport} & 52.87 & 53.54 & 60.77 & 60.93 & 54.68 & 42.21 & \textbf{65.77}\\
Mine dump construction & 8.83 & 7.14 & 14.28 & 17.04 & 7.31 & 0.00 & \textbf{30.12}\\
Artificial vegetated areas & 34.30 & 17.78 & 34.32 & 33.77 & 23.47 & 15.82 & \textbf{47.50}\\
Arable land & 79.30 & 81.70 & 82.47 & 81.03 & 66.46 & 47.77 & \textbf{87.66}\\
\midrule
mIoU & 40.03 & 32.40 & 42.46 & 42.44 & 30.96 & 18.95 & \textbf{49.98}\\
\bottomrule
\end{tabular*}
\end{table}

At Task~1, DTBC retains surface-water and industrial/commercial/transport IoU of 48.34\% and 63.71\%, compared with 11.37\% and 49.46\% for XIL, the strongest baseline for these categories. Meanwhile, forests learned in Berlin reach 68.34\% in Augsburg, exceeding DCA's 28.04\%. Thus, the gain extends to a newly introduced class without direct supervision in Augsburg, rather than arising solely from preserving base classes.

\begin{table}[!htbp]
\centering
\fontsize{7}{8.5}\selectfont
\captionsetup{type=table,hypcap=false,font=small,skip=4pt}
\setlength{\tabcolsep}{1pt}
\setlength{\aboverulesep}{1.5pt}
\setlength{\belowrulesep}{1.5pt}
\renewcommand{\arraystretch}{1.08}
\caption{Per-class IoU in Augsburg at Task~1 (\%).}
\label{tab:supp_ab_3}
\begin{tabular*}{\linewidth}{@{\extracolsep{\fill}}>{\raggedright\arraybackslash}p{0.39\linewidth}rrrrrrr@{}}
\toprule
Class & JASCL & XIL & GeCo & SoMA & DCA & SJT-Net & \shortstack{\textbf{DTBC}\\\textbf{(Ours)}}\\
\midrule
Surface water & 0.40 & 11.37 & 0.00 & 0.00 & 0.00 & 0.00 & \textbf{48.34}\\
Street & 0.00 & 2.13 & 0.00 & 0.00 & 0.00 & 0.00 & \textbf{10.55}\\
Urban fabric & 16.34 & 33.54 & 0.00 & 0.00 & 0.00 & 1.12 & \textbf{52.86}\\
\mbox{Industrial/commercial/transport} & 28.77 & 49.46 & 0.00 & 0.00 & 0.00 & 0.09 & \textbf{63.71}\\
Mine dump construction & 6.39 & 7.15 & 0.00 & 0.00 & 0.00 & 0.00 & \textbf{27.39}\\
Artificial vegetated areas & 2.26 & 14.65 & 0.00 & 0.00 & 0.00 & 0.00 & \textbf{30.06}\\
Arable land & 11.11 & 67.88 & 0.00 & 0.00 & 0.00 & 0.00 & \textbf{68.15}\\
Permanent crops & 0.00 & 0.00 & 0.00 & 0.09 & 0.00 & 0.00 & \textbf{0.34}\\
Pastures & 3.80 & 0.00 & 1.93 & 1.05 & 2.82 & 3.35 & \textbf{11.79}\\
Forests & 23.72 & 0.00 & 20.13 & 22.02 & 28.04 & 24.00 & \textbf{68.34}\\
\midrule
mIoU & 9.28 & 18.62 & 2.21 & 2.31 & 3.09 & 2.86 & \textbf{38.15}\\
\bottomrule
\end{tabular*}
\end{table}

At Task~2, DTBC still achieves 71.02\% for forests versus JASCL's 30.52\%, whereas GeCo, SoMA, DCA, and SJT-Net fall to zero. This contrast is consistent with historical constraints limiting the displacement of established class responses during subsequent updates. Retention remains category-dependent: XIL outperforms DTBC on arable land (63.42\% vs.\ 55.38\%), and permanent crops remain unrecognized by all methods. The latter results indicate unresolved discrimination among vegetation categories, rather than uniform improvement across the label space.

\begin{table}[!htbp]
\centering
\fontsize{7}{8.5}\selectfont
\captionsetup{type=table,hypcap=false,font=small,skip=4pt}
\setlength{\tabcolsep}{1pt}
\setlength{\aboverulesep}{1.5pt}
\setlength{\belowrulesep}{1.5pt}
\renewcommand{\arraystretch}{1.08}
\caption{Per-class IoU in Augsburg at Task~2 (\%).}
\label{tab:supp_ab_5}
\begin{tabular*}{\linewidth}{@{\extracolsep{\fill}}>{\raggedright\arraybackslash}p{0.39\linewidth}rrrrrrr@{}}
\toprule
Class & JASCL & XIL & GeCo & SoMA & DCA & SJT-Net & \shortstack{\textbf{DTBC}\\\textbf{(Ours)}}\\
\midrule
Surface water & 13.99 & 11.10 & 0.00 & 0.00 & 0.00 & 0.00 & \textbf{52.00}\\
Street & 1.86 & 1.65 & 0.00 & 0.00 & 0.00 & 0.00 & \textbf{9.74}\\
Urban fabric & 45.17 & 34.36 & 0.00 & 0.00 & 0.00 & 0.00 & \textbf{50.67}\\
\mbox{Industrial/commercial/transport} & 38.55 & 48.73 & 0.00 & 0.00 & 0.00 & 0.00 & \textbf{59.39}\\
Mine dump construction & 6.57 & 6.29 & 0.00 & 0.00 & 0.00 & 0.00 & \textbf{25.81}\\
Artificial vegetated areas & 19.60 & 14.00 & 0.00 & 0.00 & 0.00 & 0.00 & \textbf{28.52}\\
Arable land & 60.96 & \textbf{63.42} & 0.00 & 0.00 & 0.00 & 0.00 & 55.38\\
Permanent crops & \textbf{0.00} & \textbf{0.00} & \textbf{0.00} & \textbf{0.00} & \textbf{0.00} & \textbf{0.00} & \textbf{0.00}\\
Pastures & 0.00 & 0.00 & 0.00 & 0.00 & 0.00 & 0.00 & \textbf{9.91}\\
Forests & 30.52 & 0.00 & 0.00 & 0.00 & 0.00 & 0.00 & \textbf{71.02}\\
Shrub & 4.69 & 1.16 & 3.28 & 3.44 & 3.22 & 3.53 & \textbf{7.03}\\
Open spaces without vegetation & 0.00 & 0.05 & 0.00 & 0.00 & 0.00 & 0.00 & \textbf{4.78}\\
Inland wetlands & 0.00 & 0.00 & 0.03 & \textbf{0.10} & 0.00 & 0.00 & 0.02\\
\midrule
mIoU & 17.07 & 13.90 & 0.25 & 0.27 & 0.25 & 0.27 & \textbf{28.79}\\
\bottomrule
\end{tabular*}
\end{table}

\noindent\textbf{Berlin.} The Berlin results reveal gains across both initially transferred and locally introduced categories. At Task~0, DTBC achieves 79.34\% IoU for arable land and 31.82\% for artificial vegetated areas, compared with the strongest baseline scores of 44.81\% from JASCL and 23.71\% from GeCo. GeCo nevertheless performs better on surface water (33.65\% vs.\ 28.44\%), indicating that the initial transfer advantage is not universal.

\begin{table}[!htbp]
\centering
\fontsize{7}{8.5}\selectfont
\captionsetup{type=table,hypcap=false,font=small,skip=4pt}
\setlength{\tabcolsep}{1pt}
\setlength{\aboverulesep}{1.5pt}
\setlength{\belowrulesep}{1.5pt}
\renewcommand{\arraystretch}{1.08}
\caption{Per-class IoU in Berlin at Task~0 (\%).}
\label{tab:supp_ab_2}
\begin{tabular*}{\linewidth}{@{\extracolsep{\fill}}>{\raggedright\arraybackslash}p{0.39\linewidth}rrrrrrr@{}}
\toprule
Class & JASCL & XIL & GeCo & SoMA & DCA & SJT-Net & \shortstack{\textbf{DTBC}\\\textbf{(Ours)}}\\
\midrule
Surface water & 14.76 & 3.18 & \textbf{33.65} & 29.40 & 2.46 & 0.00 & 28.44\\
Street & 6.85 & 5.06 & 2.24 & 0.46 & 0.28 & 0.00 & \textbf{6.91}\\
Urban fabric & 52.60 & 35.79 & 53.39 & 51.45 & 56.05 & 35.33 & \textbf{59.00}\\
\mbox{Industrial/commercial/transport} & 32.08 & 20.18 & \textbf{40.49} & 36.02 & 14.25 & 28.93 & 36.95\\
Mine dump construction & 0.00 & 2.09 & 0.13 & 0.00 & 0.00 & 0.00 & \textbf{14.00}\\
Artificial vegetated areas & 15.71 & 3.46 & 23.71 & 19.14 & 15.31 & 17.73 & \textbf{31.82}\\
Arable land & 44.81 & 1.08 & 12.45 & 3.76 & 0.00 & 31.06 & \textbf{79.34}\\
\midrule
mIoU & 23.83 & 10.12 & 23.72 & 20.03 & 12.62 & 16.15 & \textbf{36.64}\\
\bottomrule
\end{tabular*}
\end{table}

At Task~1, DTBC retains 58.85\% for urban fabric versus XIL's 31.62\%, while acquiring forests at 59.68\% versus DCA's 31.84\%. These paired gains suggest a better balance between maintaining transferred categories and fitting current-region supervision.

\begin{table}[!htbp]
\centering
\fontsize{7}{8.5}\selectfont
\captionsetup{type=table,hypcap=false,font=small,skip=4pt}
\setlength{\tabcolsep}{1pt}
\setlength{\aboverulesep}{1.5pt}
\setlength{\belowrulesep}{1.5pt}
\renewcommand{\arraystretch}{1.08}
\caption{Per-class IoU in Berlin at Task~1 (\%).}
\label{tab:supp_ab_4}
\begin{tabular*}{\linewidth}{@{\extracolsep{\fill}}>{\raggedright\arraybackslash}p{0.39\linewidth}rrrrrrr@{}}
\toprule
Class & JASCL & XIL & GeCo & SoMA & DCA & SJT-Net & \shortstack{\textbf{DTBC}\\\textbf{(Ours)}}\\
\midrule
Surface water & 2.59 & 5.30 & 0.00 & 0.00 & 0.00 & 0.00 & \textbf{31.11}\\
Street & 0.00 & 0.88 & 0.00 & 0.00 & 0.00 & 0.00 & \textbf{5.19}\\
Urban fabric & 0.11 & 31.62 & 0.00 & 0.00 & 0.00 & 1.23 & \textbf{58.85}\\
\mbox{Industrial/commercial/transport} & 15.12 & 14.69 & 0.00 & 0.00 & 0.00 & 0.17 & \textbf{33.81}\\
Mine dump construction & 4.27 & 0.05 & 0.00 & 0.00 & 0.00 & 0.00 & \textbf{13.54}\\
Artificial vegetated areas & 0.01 & 0.74 & 0.00 & 0.00 & 0.00 & 0.00 & \textbf{23.73}\\
Arable land & 0.00 & 10.58 & 0.00 & 0.00 & 0.00 & 0.00 & \textbf{64.95}\\
Permanent crops & 0.00 & 0.00 & 0.00 & 0.00 & 0.00 & 0.00 & \textbf{1.60}\\
Pastures & 1.92 & 1.97 & 19.59 & 9.45 & 5.00 & 5.93 & \textbf{23.55}\\
Forests & 13.00 & 5.48 & 14.58 & 15.51 & 31.84 & 18.81 & \textbf{59.68}\\
\midrule
mIoU & 3.70 & 7.13 & 3.42 & 2.50 & 3.68 & 2.61 & \textbf{31.60}\\
\bottomrule
\end{tabular*}
\end{table}

At Task~2, pastures retain 16.72\% IoU versus JASCL's 4.99\%. However, open spaces without vegetation reach only 0.03\%, below SoMA's 7.66\%, and inland wetlands remain near zero. Regional appearance differences and ambiguity between related land-cover categories may contribute to these remaining failures.

\begin{table}[!htbp]
\centering
\fontsize{7}{8.5}\selectfont
\captionsetup{type=table,hypcap=false,font=small,skip=4pt}
\setlength{\tabcolsep}{1pt}
\setlength{\aboverulesep}{1.5pt}
\setlength{\belowrulesep}{1.5pt}
\renewcommand{\arraystretch}{1.08}
\caption{Per-class IoU in Berlin at Task~2 (\%).}
\label{tab:supp_ab_6}
\begin{tabular*}{\linewidth}{@{\extracolsep{\fill}}>{\raggedright\arraybackslash}p{0.39\linewidth}rrrrrrr@{}}
\toprule
Class & JASCL & XIL & GeCo & SoMA & DCA & SJT-Net & \shortstack{\textbf{DTBC}\\\textbf{(Ours)}}\\
\midrule
Surface water & 14.62 & 5.99 & 0.00 & 0.00 & 0.00 & 0.00 & \textbf{30.98}\\
Street & 0.67 & 0.89 & 0.00 & 0.00 & 0.00 & 0.00 & \textbf{5.43}\\
Urban fabric & 52.94 & 31.39 & 0.00 & 0.00 & 0.00 & 0.00 & \textbf{57.58}\\
\mbox{Industrial/commercial/transport} & 28.57 & 13.68 & 0.00 & 0.00 & 0.00 & 0.00 & \textbf{33.37}\\
Mine dump construction & 3.39 & 0.05 & 0.00 & 0.00 & 0.00 & 0.00 & \textbf{10.59}\\
Artificial vegetated areas & 5.04 & 0.72 & 0.00 & 0.00 & 0.00 & 0.00 & \textbf{19.16}\\
Arable land & 17.60 & 10.04 & 0.00 & 0.00 & 0.00 & 0.00 & \textbf{59.30}\\
Permanent crops & \textbf{0.21} & 0.00 & 0.00 & 0.00 & 0.00 & 0.00 & 0.00\\
Pastures & 4.99 & 1.27 & 0.00 & 0.00 & 0.00 & 0.00 & \textbf{16.72}\\
Forests & 25.54 & 3.94 & 0.00 & 0.00 & 0.00 & 0.00 & \textbf{63.85}\\
Shrub & 3.74 & 0.00 & 7.06 & 7.28 & 5.98 & 7.21 & \textbf{15.73}\\
Open spaces without vegetation & 0.00 & 0.01 & 0.00 & \textbf{7.66} & 0.00 & 0.00 & 0.03\\
Inland wetlands & 0.00 & 0.00 & \textbf{0.05} & 0.00 & 0.00 & 0.00 & 0.00\\
\midrule
mIoU & 12.10 & 5.23 & 0.55 & 1.15 & 0.46 & 0.55 & \textbf{24.06}\\
\bottomrule
\end{tabular*}
\end{table}

\FloatBarrier

\subsection{Per-Class Results on KHA2KIP}
\label{sec:supp_kha}
Per-class IoU results on KHA2KIP at Tasks~0--2 are reported in Tables~\ref{tab:supp_kha_0_khabarovsk}--\ref{tab:supp_kha_2_kippa_ring}.

\noindent\textbf{Khabarovsk.}

\begin{table}[!htbp]
\centering
\fontsize{7}{8.5}\selectfont
\captionsetup{type=table,hypcap=false,font=small,skip=4pt}
\setlength{\tabcolsep}{1pt}
\setlength{\aboverulesep}{1.5pt}
\setlength{\belowrulesep}{1.5pt}
\renewcommand{\arraystretch}{1.08}
\caption{Per-class IoU in Khabarovsk at Task~0 (\%).}
\label{tab:supp_kha_0_khabarovsk}
\begin{tabular*}{\linewidth}{@{\extracolsep{\fill}}>{\raggedright\arraybackslash}p{0.28\linewidth}rrrrrrr@{}}
\toprule
Class & JASCL & XIL & GeCo & SoMA & DCA & SJT-Net & \shortstack{\textbf{DTBC}\\\textbf{(Ours)}}\\
\midrule
Forest & 79.63 & 50.33 & 88.03 & 88.12 & 53.55 & 65.15 & \textbf{94.52}\\
Grassland & 80.18 & 56.77 & 86.54 & 86.70 & 64.72 & 68.90 & \textbf{93.51}\\
Urban/built-up & 73.85 & 0.75 & 81.82 & 81.91 & 66.34 & 61.92 & \textbf{93.23}\\
Water & 93.94 & 13.95 & 97.08 & 97.16 & 89.56 & 78.49 & \textbf{99.09}\\
\midrule
mIoU & 81.90 & 30.45 & 88.37 & 88.47 & 68.54 & 68.61 & \textbf{95.09}\\
\bottomrule
\end{tabular*}
\end{table}

At Task~1, DTBC retains urban/built-up and water IoU of 59.04\% and 97.94\%, exceeding JASCL's 40.90\% and 82.13\%. Cropland, annotated only in Kippa Ring, reaches 23.67\% in Khabarovsk, compared with GeCo's 14.99\%, demonstrating new-class transfer alongside old-class retention.

\begin{table}[!htbp]
\centering
\fontsize{7}{8.5}\selectfont
\captionsetup{type=table,hypcap=false,font=small,skip=4pt}
\setlength{\tabcolsep}{1pt}
\setlength{\aboverulesep}{1.5pt}
\setlength{\belowrulesep}{1.5pt}
\renewcommand{\arraystretch}{1.08}
\caption{Per-class IoU in Khabarovsk at Task~1 (\%).}
\label{tab:supp_kha_1_khabarovsk}
\begin{tabular*}{\linewidth}{@{\extracolsep{\fill}}>{\raggedright\arraybackslash}p{0.28\linewidth}rrrrrrr@{}}
\toprule
Class & JASCL & XIL & GeCo & SoMA & DCA & SJT-Net & \shortstack{\textbf{DTBC}\\\textbf{(Ours)}}\\
\midrule
Forest & 68.47 & 39.17 & 0.00 & 0.00 & 0.00 & 0.00 & \textbf{81.10}\\
Grassland & 63.16 & 49.36 & 0.00 & 0.00 & 0.00 & 0.00 & \textbf{67.59}\\
Urban/built-up & 40.90 & 0.72 & 0.00 & 0.00 & 0.00 & 0.00 & \textbf{59.04}\\
Water & 82.13 & 15.79 & 0.00 & 0.00 & 0.00 & 0.00 & \textbf{97.94}\\
Shrubland & 0.00 & \textbf{4.37} & 1.49 & 1.34 & 0.00 & 2.20 & 0.05\\
Cropland & 0.02 & 12.81 & 14.99 & 14.68 & 13.63 & 14.51 & \textbf{23.67}\\
\midrule
mIoU & 42.45 & 20.37 & 2.75 & 2.67 & 2.27 & 2.79 & \textbf{54.90}\\
\bottomrule
\end{tabular*}
\end{table}

At Task~2, DTBC maintains forest and grassland IoU of 77.72\% and 54.00\%; the strongest corresponding baseline scores are 25.72\% from JASCL and 24.33\% from XIL. In contrast, GeCo, SoMA, DCA, and SJT-Net predict wetland for every evaluated pixel, yielding zero IoU for all historical categories. Their nonzero wetland IoU therefore does not indicate selective wetland recognition. DTBC reaches 75.57\% for wetland while preserving other categories, consistent with reduced new-class domination. Shrubland remains a clear exception: XIL achieves 3.72\%, whereas DTBC falls to zero.

\begin{table}[!htbp]
\centering
\fontsize{7}{8.5}\selectfont
\captionsetup{type=table,hypcap=false,font=small,skip=4pt}
\setlength{\tabcolsep}{1pt}
\setlength{\aboverulesep}{1.5pt}
\setlength{\belowrulesep}{1.5pt}
\renewcommand{\arraystretch}{1.08}
\caption{Per-class IoU in Khabarovsk at Task~2 (\%).}
\label{tab:supp_kha_2_khabarovsk}
\begin{tabular*}{\linewidth}{@{\extracolsep{\fill}}>{\raggedright\arraybackslash}p{0.28\linewidth}rrrrrrr@{}}
\toprule
Class & JASCL & XIL & GeCo & SoMA & DCA & SJT-Net & \shortstack{\textbf{DTBC}\\\textbf{(Ours)}}\\
\midrule
Forest & 25.72 & 22.12 & 0.00 & 0.00 & 0.00 & 0.00 & \textbf{77.72}\\
Grassland & 4.01 & 24.33 & 0.00 & 0.00 & 0.00 & 0.00 & \textbf{54.00}\\
Urban/built-up & 0.00 & 0.65 & 0.00 & 0.00 & 0.00 & 0.00 & \textbf{59.90}\\
Water & 54.67 & 11.14 & 0.00 & 0.00 & 0.00 & 0.00 & \textbf{96.17}\\
Shrubland & 0.00 & \textbf{3.72} & 0.00 & 0.00 & 0.00 & 0.00 & 0.00\\
Cropland & 0.00 & 6.39 & 0.00 & 0.00 & 0.00 & 0.00 & \textbf{24.29}\\
Wetland & 43.61 & 15.87 & 38.76 & 38.76 & 38.76 & 38.76 & \textbf{75.57}\\
\midrule
mIoU & 18.29 & 12.03 & 5.54 & 5.54 & 5.54 & 5.54 & \textbf{55.38}\\
\bottomrule
\end{tabular*}
\end{table}

\noindent\textbf{Kippa Ring.} Initial transfer is competitive but uneven: DTBC trails SoMA on forest (62.68\% vs.\ 67.61\%) and DCA on urban/built-up (48.59\% vs.\ 49.24\%) at Task~0.

\begin{table}[!htbp]
\centering
\fontsize{7}{8.5}\selectfont
\captionsetup{type=table,hypcap=false,font=small,skip=4pt}
\setlength{\tabcolsep}{1pt}
\setlength{\aboverulesep}{1.5pt}
\setlength{\belowrulesep}{1.5pt}
\renewcommand{\arraystretch}{1.08}
\caption{Per-class IoU in Kippa Ring at Task~0 (\%).}
\label{tab:supp_kha_0_kippa_ring}
\begin{tabular*}{\linewidth}{@{\extracolsep{\fill}}>{\raggedright\arraybackslash}p{0.28\linewidth}rrrrrrr@{}}
\toprule
Class & JASCL & XIL & GeCo & SoMA & DCA & SJT-Net & \shortstack{\textbf{DTBC}\\\textbf{(Ours)}}\\
\midrule
Forest & 21.14 & 55.16 & 60.57 & \textbf{67.61} & 32.98 & 62.64 & 62.68\\
Grassland & 30.27 & 12.03 & 46.89 & 49.90 & 44.13 & 50.64 & \textbf{53.31}\\
Urban/built-up & 28.53 & 0.10 & 40.00 & 40.12 & \textbf{49.24} & 38.87 & 48.59\\
Water & 84.96 & 12.75 & 95.78 & 95.69 & 92.08 & 74.83 & \textbf{97.81}\\
\midrule
mIoU & 41.23 & 20.01 & 60.81 & 63.33 & 54.61 & 56.74 & \textbf{65.60}\\
\bottomrule
\end{tabular*}
\end{table}

Its advantage becomes more pronounced during incremental learning.

\begin{table}[!htbp]
\centering
\fontsize{7}{8.5}\selectfont
\captionsetup{type=table,hypcap=false,font=small,skip=4pt}
\setlength{\tabcolsep}{1pt}
\setlength{\aboverulesep}{1.5pt}
\setlength{\belowrulesep}{1.5pt}
\renewcommand{\arraystretch}{1.08}
\caption{Per-class IoU in Kippa Ring at Task~1 (\%).}
\label{tab:supp_kha_1_kippa_ring}
\begin{tabular*}{\linewidth}{@{\extracolsep{\fill}}>{\raggedright\arraybackslash}p{0.28\linewidth}rrrrrrr@{}}
\toprule
Class & JASCL & XIL & GeCo & SoMA & DCA & SJT-Net & \shortstack{\textbf{DTBC}\\\textbf{(Ours)}}\\
\midrule
Forest & 17.49 & 38.09 & 0.00 & 0.00 & 0.00 & 0.00 & \textbf{63.05}\\
Grassland & 17.76 & 11.10 & 0.00 & 0.00 & 0.00 & 0.00 & \textbf{35.25}\\
Urban/built-up & 13.69 & 0.16 & 0.00 & 0.00 & 0.00 & 0.00 & \textbf{56.83}\\
Water & 53.83 & 14.79 & 0.00 & 0.00 & 0.00 & 0.00 & \textbf{97.99}\\
Shrubland & 0.32 & 0.23 & 1.10 & 1.07 & 0.95 & 0.81 & \textbf{5.43}\\
Cropland & 2.99 & 4.79 & 5.53 & 5.58 & 4.99 & 5.45 & \textbf{21.83}\\
\midrule
mIoU & 17.68 & 11.53 & 1.11 & 1.11 & 0.99 & 1.04 & \textbf{46.73}\\
\bottomrule
\end{tabular*}
\end{table}

At Task~2, forest and urban/built-up reach 53.63\% and 61.69\%, compared with 29.42\% and 0.16\% for XIL; water remains at 97.11\% versus JASCL's 48.81\%. Cropland also retains 25.67\% versus XIL's 5.63\%. These results suggest that persistent semantic consolidation is particularly useful for retaining category distinctions as supervision shifts to another region.

\begin{table}[!htbp]
\centering
\fontsize{7}{8.5}\selectfont
\captionsetup{type=table,hypcap=false,font=small,skip=4pt}
\setlength{\tabcolsep}{1pt}
\setlength{\aboverulesep}{1.5pt}
\setlength{\belowrulesep}{1.5pt}
\renewcommand{\arraystretch}{1.08}
\caption{Per-class IoU in Kippa Ring at Task~2 (\%).}
\label{tab:supp_kha_2_kippa_ring}
\begin{tabular*}{\linewidth}{@{\extracolsep{\fill}}>{\raggedright\arraybackslash}p{0.28\linewidth}rrrrrrr@{}}
\toprule
Class & JASCL & XIL & GeCo & SoMA & DCA & SJT-Net & \shortstack{\textbf{DTBC}\\\textbf{(Ours)}}\\
\midrule
Forest & 0.03 & 29.42 & 0.00 & 0.00 & 0.00 & 0.00 & \textbf{53.63}\\
Grassland & 0.00 & 7.52 & 0.00 & 0.00 & 0.00 & 0.00 & \textbf{30.22}\\
Urban/built-up & 0.00 & 0.16 & 0.00 & 0.00 & 0.00 & 0.00 & \textbf{61.69}\\
Water & 48.81 & 11.70 & 0.00 & 0.00 & 0.00 & 0.00 & \textbf{97.11}\\
Shrubland & 0.00 & 0.23 & 0.00 & 0.00 & 0.00 & 0.00 & \textbf{7.07}\\
Cropland & 0.14 & 5.63 & 0.00 & 0.00 & 0.00 & 0.00 & \textbf{25.67}\\
Wetland & 1.59 & 1.08 & 1.50 & 1.50 & 1.50 & 1.50 & \textbf{2.66}\\
\midrule
mIoU & 7.22 & 7.96 & 0.21 & 0.21 & 0.21 & 0.21 & \textbf{39.72}\\
\bottomrule
\end{tabular*}
\end{table}

\FloatBarrier
Wetland transfer remains weak despite the highest score among the compared methods: DTBC obtains only 2.66\%, far below its 75.57\% in Khabarovsk. This gap indicates that historical retention alone does not ensure cross-region recognition of the newly learned class.

\end{document}